\pdfoutput=1

\documentclass[10pt,twocolumn,letterpaper]{article}

\usepackage[pagenumbers]{cvpr} %
\usepackage{float}
\usepackage{bm}
\usepackage{algorithm}
\usepackage{algpseudocode}
\usepackage{stfloats}

\usepackage{makecell}
\usepackage{microtype}
\usepackage{multirow}
\usepackage{enumitem}
\usepackage{bbm}

\definecolor{darkgreen}{RGB}{0,128,0}

\definecolor{cvprblue}{rgb}{0.21,0.49,0.74}
\usepackage[pagebackref,breaklinks,colorlinks,allcolors=cvprblue]{hyperref}
\AtEndPreamble{%
  \crefname{algorithm}{Algorithm}{Algorithms}%
  \Crefname{algorithm}{Algorithm}{Algorithms}%
}

\def\paperID{298} %
\def\confName{3DV\xspace}
\def\confYear{2027\xspace}

\title{MELT: Unifying Light, Mechanics, and Heat \\ for Realistic Visual Simulation from and over Images}

\author{Qianfan Shen \qquad Chih-Hao Lin \qquad Shenlong Wang  \\
{\normalsize University of Illinois Urbana-Champaign} 
}

\begin{document}

\newcommand{\qf}[1]{{\color{black}#1}}

\twocolumn[{%
\renewcommand\twocolumn[1][]{#1}%
\maketitle
\begin{center}
    \centering
    \captionsetup{type=figure}
    \includegraphics[width=0.9\textwidth]{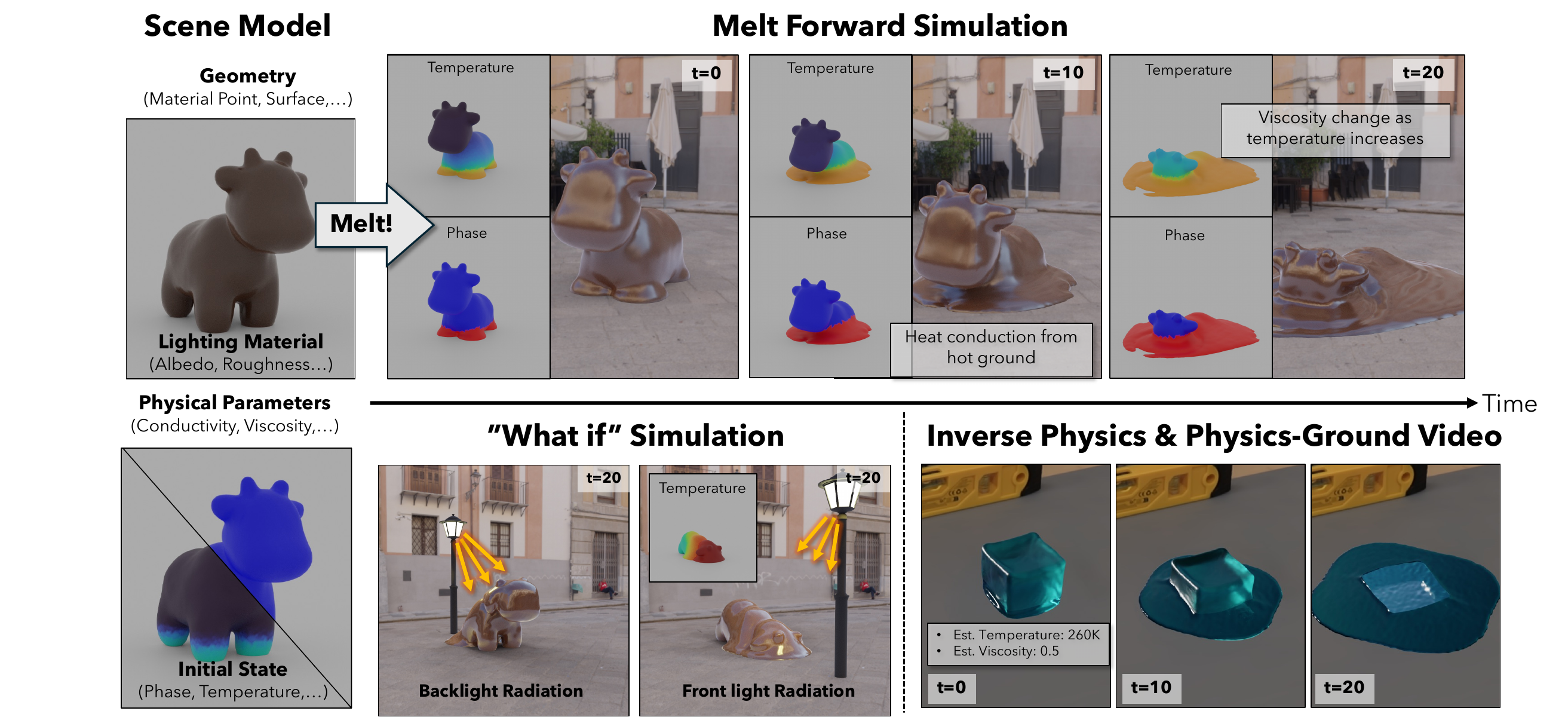}
    \captionof{figure}{ {\bf MELT} enables physically grounded melting, heating, and deformation directly from and over real images. Starting from a simulated or reconstructed scene with estimated materials and physical parameters, MELT performs thermomechanical–radiative simulation, solves inverse physics to recover temperature and viscosity from real videos and produces realistic image-to-video predictions.}
    \label{fig:teaser}
\end{center}%
\vspace{0.5em}
}]

\begin{abstract}
We present a unified framework for reconstructing and simulating thermo-mechanical-radiative phenomena from real-world images and videos—such as ice cream melting under sunlight. Prior works either rely on synthetic assets or fail to capture coupled heat transfer and phase-change dynamics. Our method addresses these challenges through two key innovations: (1) integrating thermo–mechanical–radiative interactions into the Material Point Method (MPM) for joint physical–visual simulation, and (2) reconstructing and inverting thermal and mechanical attributes (e.g., temperature, viscosity) directly from visual observations. This framework enables realistic, controllable, and physically grounded simulations of thermal processes. Experiments across synthetic and real-world data show superior visual fidelity and physical realism over existing approaches. Project page can be found at \url{https://qianfanshen.github.io/Melt/}.
\end{abstract}

\begin{table*}[t]
    \centering
    \caption{Comparison of different methods. MELT achieves comprehensive modeling across mechanical, thermal, and visual dimensions.}
    \renewcommand{\arraystretch}{1.1}
    \resizebox{\textwidth}{!}{%
    \begin{tabular}{lcccccc}
    \toprule
    Method &
    \multicolumn{1}{c}{\begin{tabular}[c]{@{}c@{}}Mechanical\\Dynamics\end{tabular}} &
    \multicolumn{1}{c}{\begin{tabular}[c]{@{}c@{}}Thermal\\Dynamics\end{tabular}} &
    \multicolumn{1}{c}{\begin{tabular}[c]{@{}c@{}}Convection \&\\Radiation\end{tabular}} &
    \multicolumn{1}{c}{\begin{tabular}[c]{@{}c@{}}Physical\\Plausibility\end{tabular}} &
    \multicolumn{1}{c}{\begin{tabular}[c]{@{}c@{}}Real\\Images\end{tabular}} &
    \multicolumn{1}{c}{\begin{tabular}[c]{@{}c@{}}Inverse\\Physics\end{tabular}}\\
    \midrule
    Mechanical Physical Sim~\cite{xing2022position,macklin2016xpbd, springmass,stomakhin2013material,brackbill1988flip} & {\bf\color{darkgreen}$\checkmark$} & {\bf\color{red}$\times$} & {\bf\color{red}$\times$} & {\bf\color{darkgreen}$\checkmark$} & {\bf\color{red}$\times$} & {\bf\color{red}$\times$} \\
    Thermo-Mechanical Sim~\cite{ding2019thermomechanical,stomakhin2014augmented} & {\bf\color{darkgreen}$\checkmark$} & {\bf\color{darkgreen}$\checkmark$} & {\bf\color{red}$\times$} & {\bf\color{darkgreen}$\checkmark$} & {\bf\color{red}$\times$} & {\bf\color{red}$\times$} \\
    Differentiable Physical Sim~\cite{difftachi,warp} & {\bf\color{darkgreen}$\checkmark$} & {\bf\color{red}$\times$} & {\bf\color{red}$\times$} & {\bf\color{darkgreen}$\checkmark$} & {\bf\color{red}$\times$} & {\bf\color{darkgreen}$\checkmark$} \\
    Physics-Informed Editing~\cite{hsu2025autovfx,li2025wonderplay,li2023climatenerf,gaussiansplashing, chen2025physgen3d} & {\bf\color{darkgreen}$\checkmark$} & {\bf\color{red}$\times$} & {\bf\color{red}$\times$} & {\bf\color{darkgreen}$\checkmark$} & {\bf\color{darkgreen}$\checkmark$} & {\bf\color{red}$\times$} \\
    Physical Twin Model~\cite{li2023pac,xie2024physgaussian,jiang2025phystwin} & {\bf\color{darkgreen}$\checkmark$} & {\bf\color{red}$\times$} & {\bf\color{red}$\times$} & {\bf\color{darkgreen}$\checkmark$} & {\bf\color{darkgreen}$\checkmark$} & {\bf\color{darkgreen}$\checkmark$} \\
    Generative Video Models~\cite{sora,wan21,forceprompting,motionprompting,gowithflow} & {\bf\color{red}$\times$} & {\bf\color{red}$\times$} & {\bf\color{red}$\times$} & {\bf\color{orange}$?$} & {\bf\color{darkgreen}$\checkmark$} & {\bf\color{red}$\times$} \\
    \midrule
    \textbf{MELT (Ours)} & {\bf\color{darkgreen}$\checkmark$} & {\bf\color{darkgreen}$\checkmark$} & {\bf\color{darkgreen}$\checkmark$} & {\bf\color{darkgreen}$\checkmark$} & {\bf\color{darkgreen}$\checkmark$} & {\bf\color{darkgreen}$\checkmark$} \\
    \bottomrule
    \end{tabular}%
    } %

    \label{table:comparison_methods}
\end{table*}

\section{Introduction}
\label{sec:intro}

\looseness=-1 Take a look at this photo: an animal-shaped chocolate has fallen onto the ground. It’s easy to imagine what it will look like ten minutes later—the chocolate will begin to melt under the heat, the liquid spreads and flows, forming a small sticky puddle. Humans intuitively reason about such processes qualitatively. Yet beneath these simple observations lie precise thermomechanical and radiative interactions governed by physics. Accurately modeling such dynamics is critical—whether to predict how ice caps melt under climate projections, estimate how long rainwater takes to evaporate, understand how materials deform under heat, or even infer surface temperature without direct contact. Our goal is to reconstruct and simulate these phenomena from and over real images, grounded in physics and rendered with photorealism.

For decades, researchers have sought to simulate the physical world computationally. Classical approaches in mechanics and graphics—rigid, deformable, fluid, and gaseous simulations—use particle- or voxel-based formulations such as mass-spring systems~\cite{terzopoulos1987elastically}, Position-Based Dynamics (PBD)~\cite{muller2007position}, and the Material Point Method (MPM)~\cite{stomakhin2013material}. Most of these efforts focus primarily on mechanical interactions, with only a few exceptions modeling the coupling between heat and forces, such as Augmented MPM and related thermomechanical extensions~\cite{stomakhin2014augmented,gao2018gpu,chen2021momentum}. While effective for isolated synthetic scenes, these methods typically assume idealized boundary conditions (e.g., Dirichlet boundary with fixed surface temperatures) and overlook real-world contexts such as environmental heat flux, radiation, or evaporation. As a result, they cannot faithfully model a wide range of phenomena, accurately capture coupled thermo–mechanical dynamics observed in real videos, or invert physical parameters from natural imagery.

To address these challenges, we introduce MELT, a unified framework for reconstructing and simulating thermomechanical–radiative phenomena from and over real-world images and videos.
MELT builds upon advances in physical simulation, 3D reconstruction, and inverse physics frameworks, yet introduces several key innovations that significantly enhance realism and capability.
First, we integrate thermomechanical–radiative coupling into the Material Point Method (MPM), unifying heat transfer, mechanical deformation, and radiative effects under realistic boundary conditions tailored to real environments. This enables MELT to capture complex phenomena such as ice cream melting under sunlight, or frozen drinks melting and evaporating at room temperature—all with accurate, time-calibrated behavior.
Second, MELT couples physical simulation with photorealistic rendering, enabling forward simulation to operate directly over images and achieve seamless alignment between simulated and observed visual cues. This allows us to insert and render “what-if” physical processes directly on a given image.
Finally, we introduce a physics-aware inverse framework that recovers geometry, appearance, and key physical parameters—such as temperature, heat source, and viscosity—from a single time-lapse video without requiring gradient-based optimization. This enables the measurement of real-world physical attributes simply by observing a video.
Together, these components enable MELT to produce visually realistic and physically grounded simulations directly from and over real-world observations.

Experiments across diverse materials demonstrate superior physical realism and visual fidelity compared to prior methods. We further compare MELT against various baselines, including the latest diffusion-based video prediction models, in terms of physical accuracy and real-world alignment. Our results show that MELT serves as a calibrated “world model” capable of predicting how matter evolves under heat—answering not only what will happen but also what if it happens differently—bridging visual observation and physical simulation within a unified framework.

In summary, our work makes three main contributions:
\begin{enumerate}
    \item We introduce MELT, a unified framework for thermomechanical–radiative simulation directly from and over real-world images and videos.
    \item We integrate thermomechanical–radiative coupling into MPM with realistic boundary conditions, enabling physically accurate simulation of melting, softening, and evaporation under natural environments.
    \item We develop a physics-aware inverse model that recovers geometry, appearance, and material parameters from time-lapse videos without gradient-based optimization.
\end{enumerate}

\begin{figure*}[!ht] 
    \centering
    \includegraphics[width=0.98\linewidth]{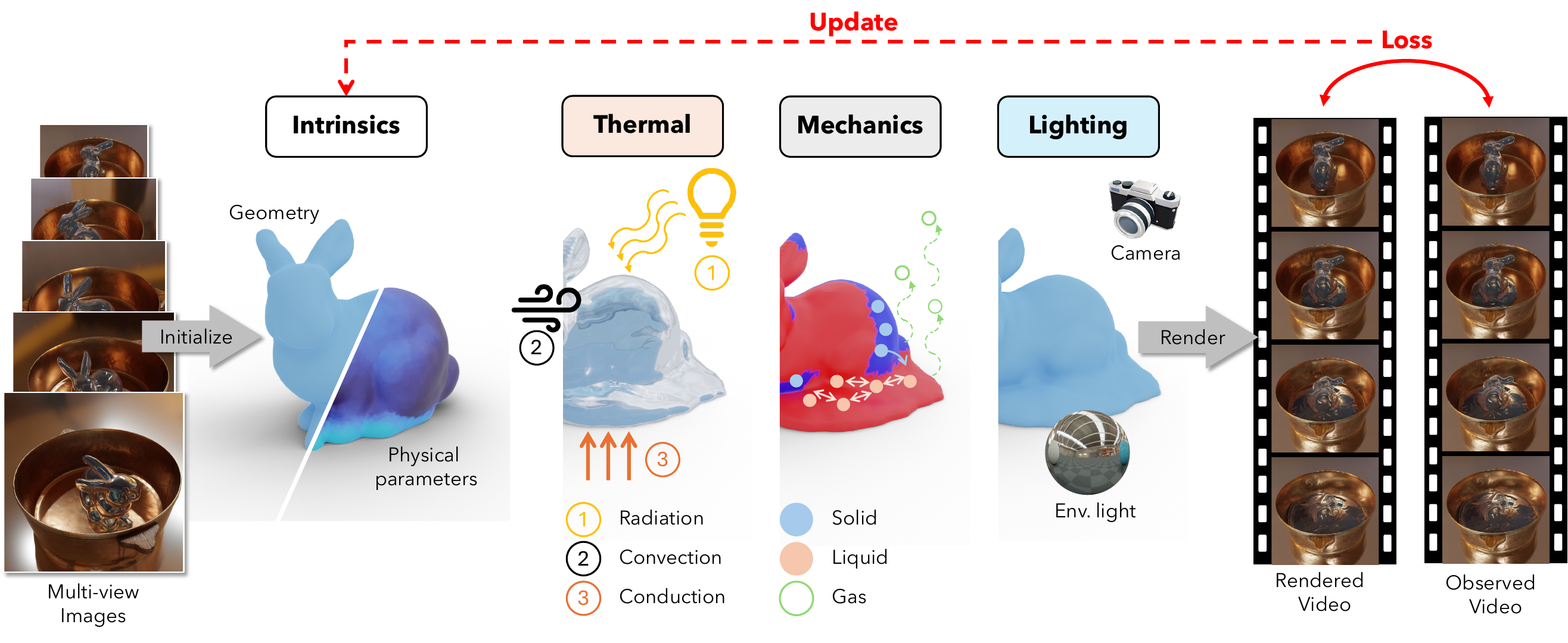}
    \vspace{-1em}
    \caption{{\bf Method Overview.} Our simulation framework unifies light, heat, and mechanics. It begins by reconstructing geometry and physical parameters from multi-view images, then simulates coupled thermal and mechanical dynamics—including radiation, convection, and conduction—and renders the evolving state under estimated lighting. The rendered video is compared with the observed sequence, and the resulting loss is used to update the intrinsic and physical parameters.} 
    \label{fig:pipeline}
    \vspace{-1em}
\end{figure*}

\section{Related Work}
\label{sec:related_work}

\paragraph{\textbf{Thermo-mechanical Dynamics Simulation.}}
A variety of methods in computer graphics have been developed to simulate coupled thermal and mechanical dynamics—including phase changes such as melting, solidification, and evaporation—primarily for visually plausible animation rather than real-world accuracy. Approaches based on the Material Point Method (MPM) are particularly prominent due to its ability to combine the strengths of grid-based and particle-based modeling~\cite{stomakhin2014augmented,chen2021momentum,gao2018gpu,ding2019thermomechanical}. Prior works have modeled solidification and melting~\cite{stomakhin2014augmented}, surface tension effects~\cite{chen2021momentum}, and thermal expansion in cooking and baking scenarios~\cite{ding2019thermomechanical}. Traditional grid-based fluid solvers (e.g., FLIP/PIC) and particle methods (e.g., PBD) have also been extended to thermo-mechanical effects~\cite{gao2017efficient,salazar2018heat,lii2014ice}, enabling the animation of multi-phase transitions among solid, liquid, and gas. \qf{Outside graphics, FEM-based methods~\cite{zienkiewicz2000finite,lewis1996finite} are widely used for engineering thermomechanical analysis, but are less suited to the extreme deformation and topology changes involved in melting and flow.} While these methods yield visually compelling results, they rely on simplifying assumptions—such as fixed ambient temperatures (Dirichlet boundaries), \qf{simplified boudary detection}, single-material systems, and one-way thermal coupling—which limit realism and generality. Modeling complex  thermal boundaries or multi-material interactions and phase changes remains challenging. Our forward simulation falls within this class but significantly extends it by supporting real-scene boundary conditions and multi-material dynamics, bridging graphics-level thermal models and real-world physical behavior.

\paragraph{\textbf{Dynamic Simulation over Images.}}
\looseness=-1 Physical simulation in graphics encompasses the modeling of rigid bodies, elastic and plastic materials, and fluids using particle-based, grid-based, or hybrid methods~\cite{muller2007position,macklin2016xpbd,brackbill1988flip,stomakhin2013material,springmass}. Traditional methods operate on artist-designed assets with fixed physical parameters, emphasizing forward simulation over real-world grounding. Inverse physics seeks to recover parameters from observations (e.g., positions, trajectories, masks~\cite{difftachi,warp}), but is largely confined to synthetic settings. \qf{Takahashi and Lin~\cite{takahashi2019video} similarly adopt derivative-free CMA-ES to recover fluid viscosity from video, but do not involve thermal parameters, phase change, or real-scene thermo-mechanical coupling.} More recently, several works have begun integrating physical simulation with image-based modeling to achieve more realistic results~\cite{hsu2025autovfx,li2023climatenerf,xie2024physgaussian,gaussiansplashing,li2023pac}. Others explore generative diffusion models to simulate visually plausible dynamics directly in image space~\cite{sora,wan21,stablevideodiffusion,forceprompting,motionprompting,gowithflow}. A few recent approaches attempt to unify generative models, physical simulation, and inverse physics to enable physically plausible, real-world-consistent behavior~\cite{li2023pac,li2025wonderplay,physmotion,xie2024physgaussian,chen2025physgen3d,jiang2025phystwin}. MELT belongs to this emerging paradigm but uniquely incorporates thermomechanical–radiative modeling directly over real-world imagery, filling a key gap left unaddressed by prior methods.

\section{Preliminaries: Physical Models}

\paragraph{\textbf{Thermo-Mechanical Equations.}} Thermo-mechanically coupling arises when material parameters may depend on temperature—for example, viscosity or stiffness often decrease as $\theta$ increases. We denote this dependence as
$
\eta(\mathbf{X},t) = \eta(\theta(\mathbf{X}, t),\mathbf{X}, t),
$ so that the Cauchy stress inherits temperature dependence through
$
\sigma = \sigma(\mathbf{F},\eta).
$
The coupled conservation laws for mechanical momentum, mass, and thermal energy form the following system:
\begin{subequations}
\label{eq:thermo-mech}
\begin{align}
\texttt{Momentum}: \rho \frac{D\mathbf{v}}{Dt}
  &= \nabla \cdot \sigma\!\left(
        \mathbf{F},
        \eta
       \right)
       + \rho \mathbf{g},
       \label{eq:thermo-mech-momentum}
       \\
\texttt{Mass}: \frac{D\rho}{Dt} &+ \rho \nabla \cdot \mathbf{v}
    = 0,
       \label{eq:thermo-mech-mass}
       \\
\texttt{Heat}: \rho c \frac{D\theta}{Dt}
    &= \nabla \cdot (\kappa \nabla \theta)
       + q^\mathrm{ext},
       \label{eq:thermo-mech-heat}
       \\
\texttt{Boundary}: \kappa \nabla \theta \cdot \mathbf{n}
    &= -h\,(\theta - \bar{\theta}) + b,
    \mathbf{x} \in \partial \Omega^t_P.
       \label{eq:thermo-mech-boundary}
\end{align}
\end{subequations}
\looseness=-1 Here, $\rho$ is the density, $\mathbf{v}$ the material velocity,
$\mathbf{g}$ gravitational acceleration,
${\sigma}(\mathbf{F},{\eta})$ the Cauchy stress tensor,
$c$ the heat capacity, ${\theta}$ the temperature field,
$\kappa$ thermal conductivity, $\mathbf{n}$ the boundary normal,
$h$ the convective heat transfer coefficient, $\bar{\theta}$ ambient temperature,
$b$ an imposed boundary heat flux, and $q^{ext}$ an external volumetric heat
source. Eq.~\eqref{eq:thermo-mech-momentum} gives acceleration from stress divergence and body forces, with stress set by deformation and temperature-dependent parameters.
Eq.~\eqref{eq:thermo-mech-mass} enforces density change via local volume variation.
Eq.~\eqref{eq:thermo-mech-heat} evolves temperature through advection, diffusion, and heat sources.
Eq.~\eqref{eq:thermo-mech-boundary} models boundary heat flux from conduction and convection. Together, they yield two-way coupling: temperature modulates mechanical response via $\eta$, while deformation and motion advect and reshape the temperature field.

\vspace{-0.5em}
\section{Method}
\label{sec:method}
We present a unified framework for reconstructing and simulating thermomechanical–radiative phenomena from and over real-world images and videos. 
This section is organized as follows: our forward simulator (Sec.~\ref{sec:method_sim}) introduces key innovation on modeling convection and radiation; Sec.~\ref{sec:method_render} describes realistic rendering coupled with our simulation; and Sec.~\ref{sec:method_inverse} discusses reconstruction and inverse simulation from images.

\begin{figure*}[t]
    \centering\setlength{\tabcolsep}{0.1em}
    \resizebox{0.9\textwidth}{!}{%
    \begin{tabular}{@{}lccclccc@{}}

    & \multicolumn{3}{c}{(a) Diverse Material} & & \multicolumn{3}{c}{(b) Diverse Environmental Conditions} \\

     \raisebox{3\normalbaselineskip}[0pt][0pt]{\rotatebox[origin=c]{90}{Chocolate}} &\frame{\includegraphics[width=0.2\textwidth]{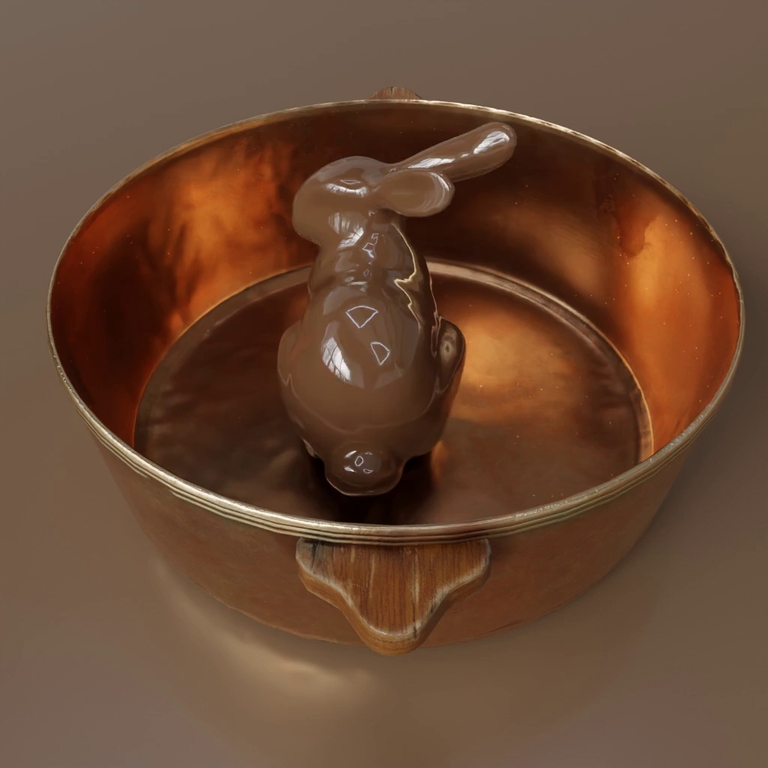}} &\frame{\includegraphics[width=0.2\textwidth]{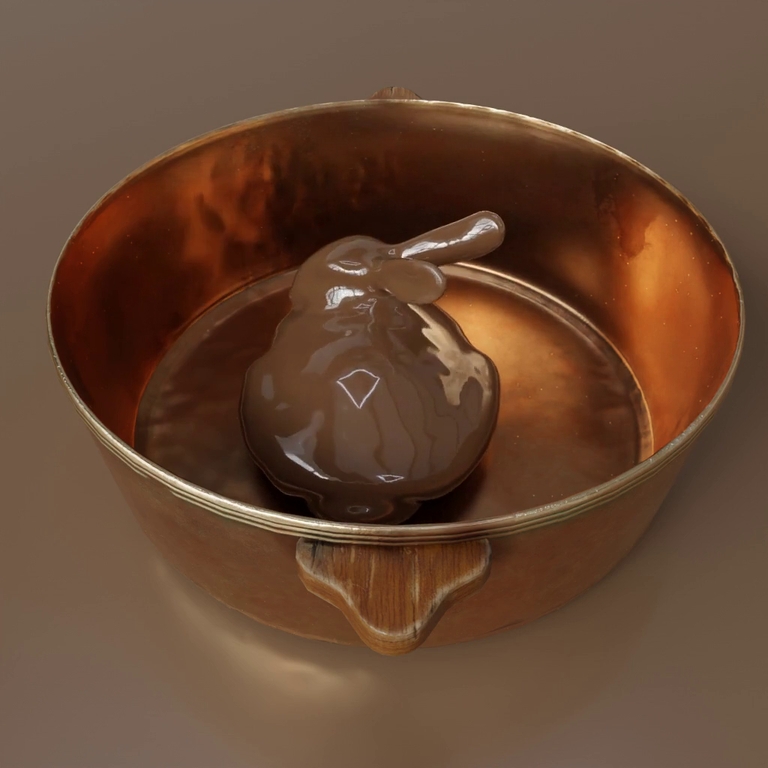}} &\frame{\includegraphics[width=0.2\textwidth]{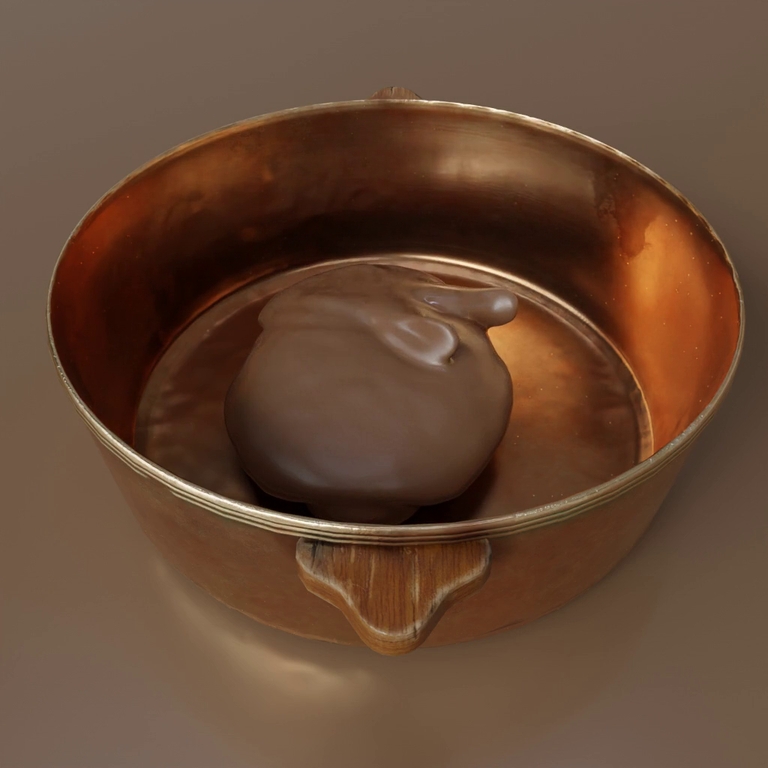}} 
     
     &\raisebox{3\normalbaselineskip}[0pt][0pt]{\rotatebox[origin=c]{90}{ Hot Ground}}
     &\frame{\includegraphics[width=0.2\textwidth]{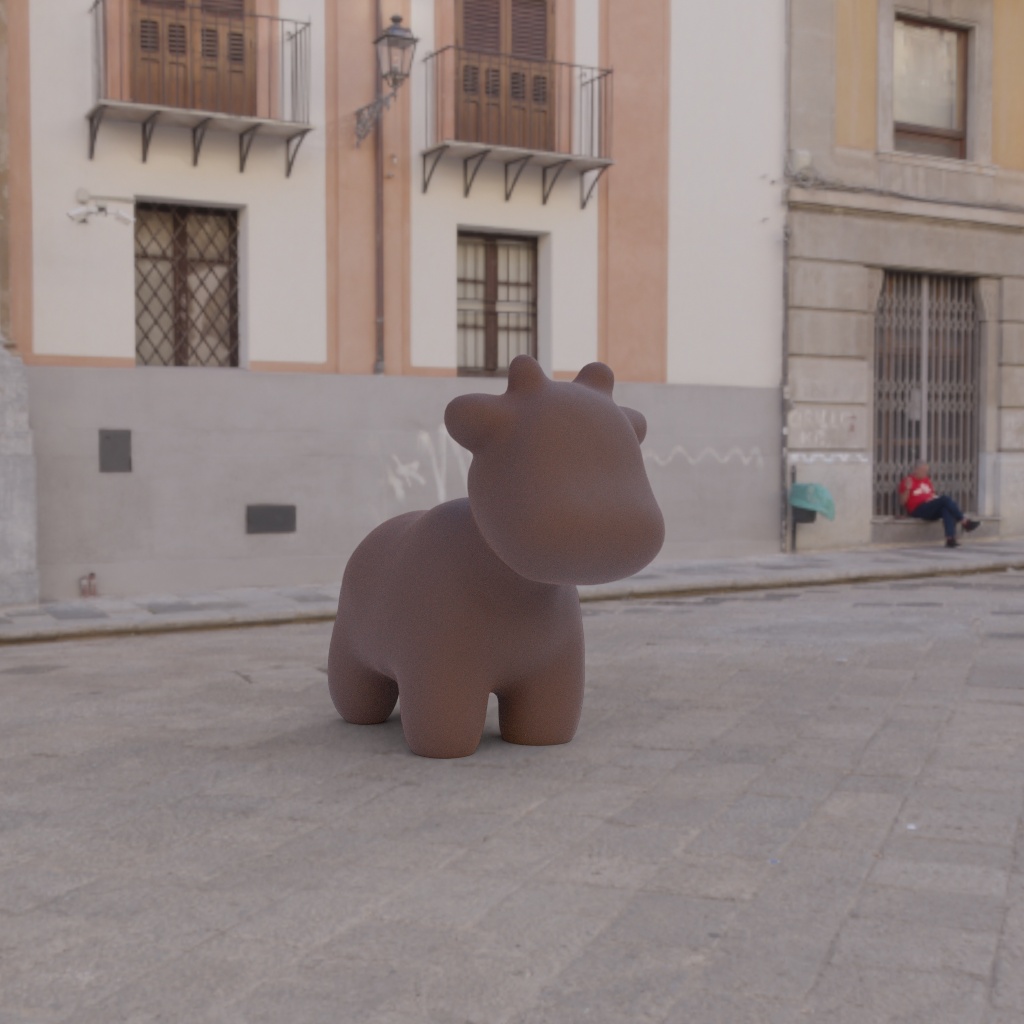}} &\frame{\includegraphics[width=0.2\textwidth]{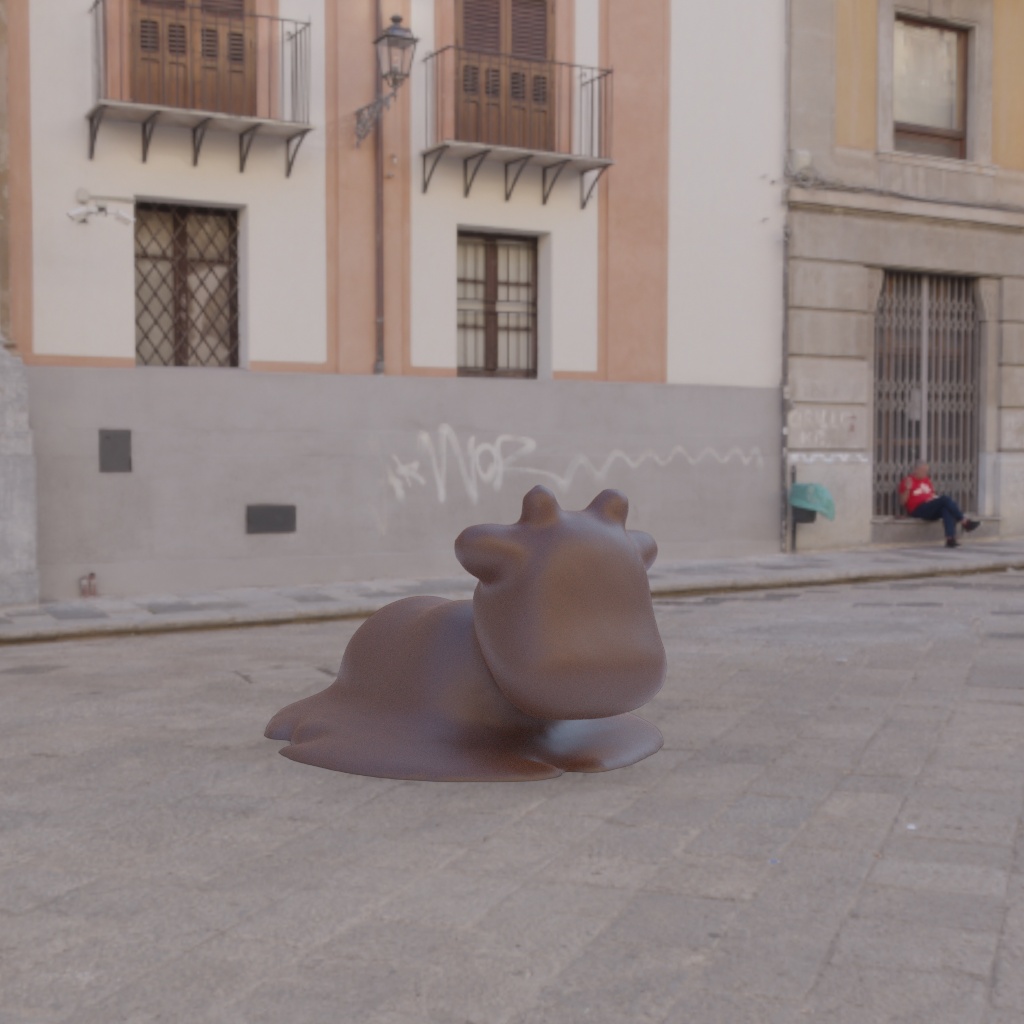}} &\frame{\includegraphics[width=0.2\textwidth]{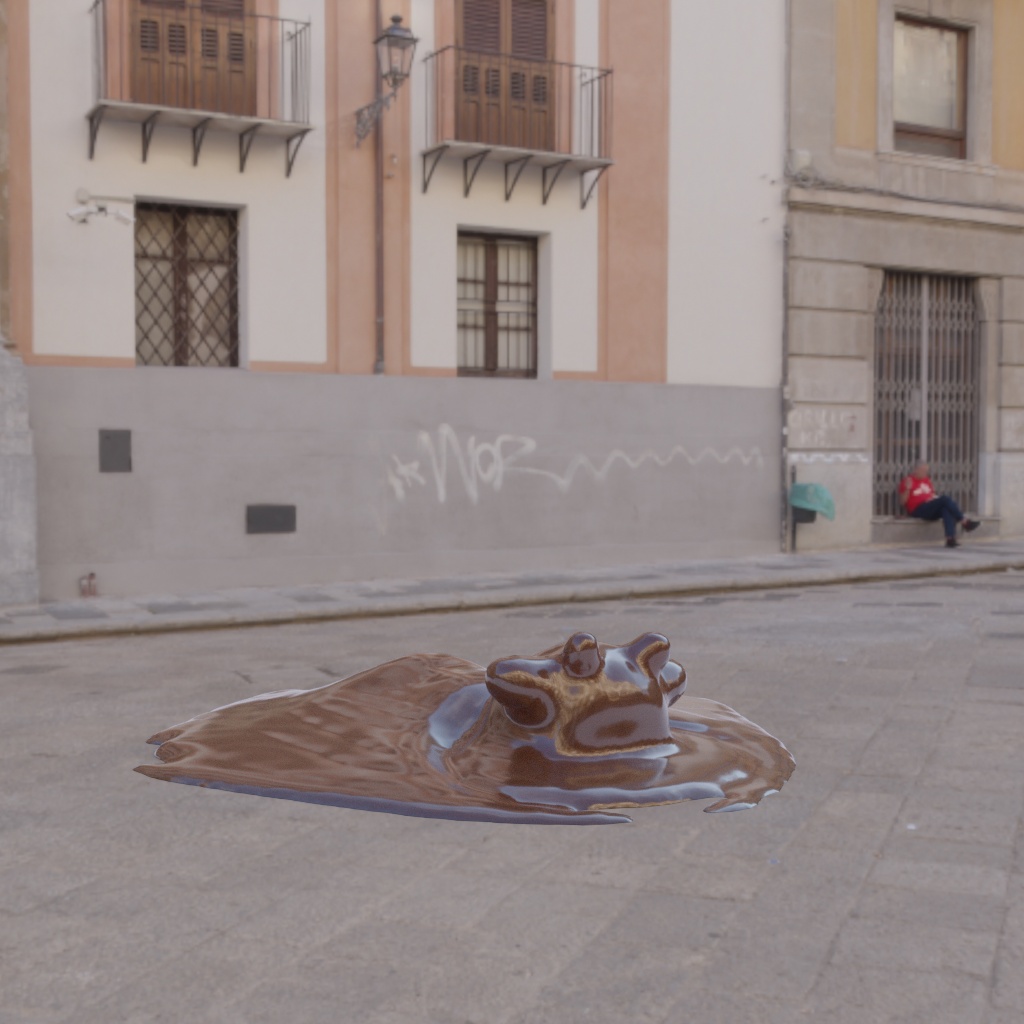}} \\

     \raisebox{3\normalbaselineskip}[0pt][0pt]{\rotatebox[origin=c]{90}{Ice Cream}} &\frame{\includegraphics[width=0.2\textwidth]{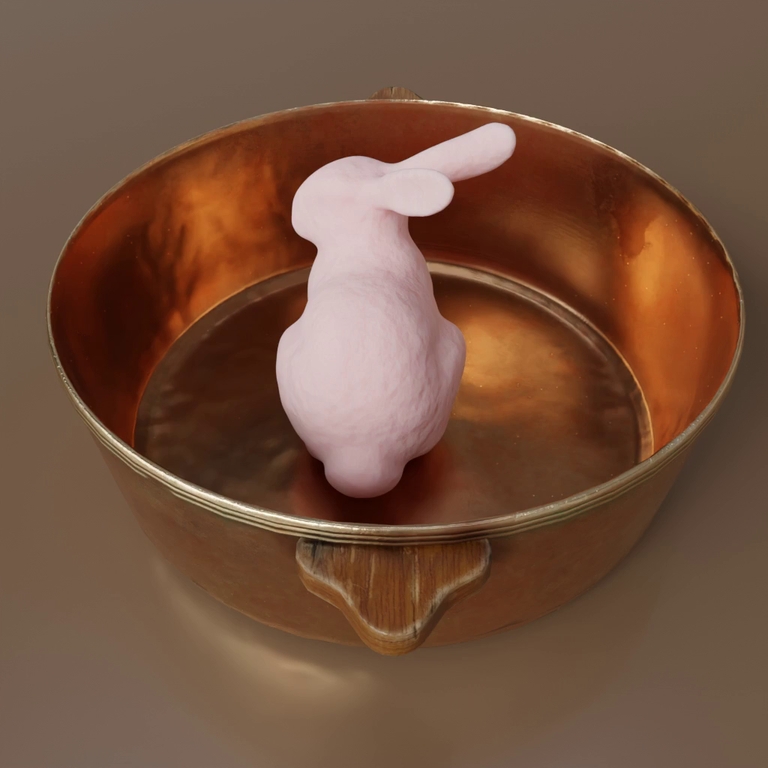}} &\frame{\includegraphics[width=0.2\textwidth]{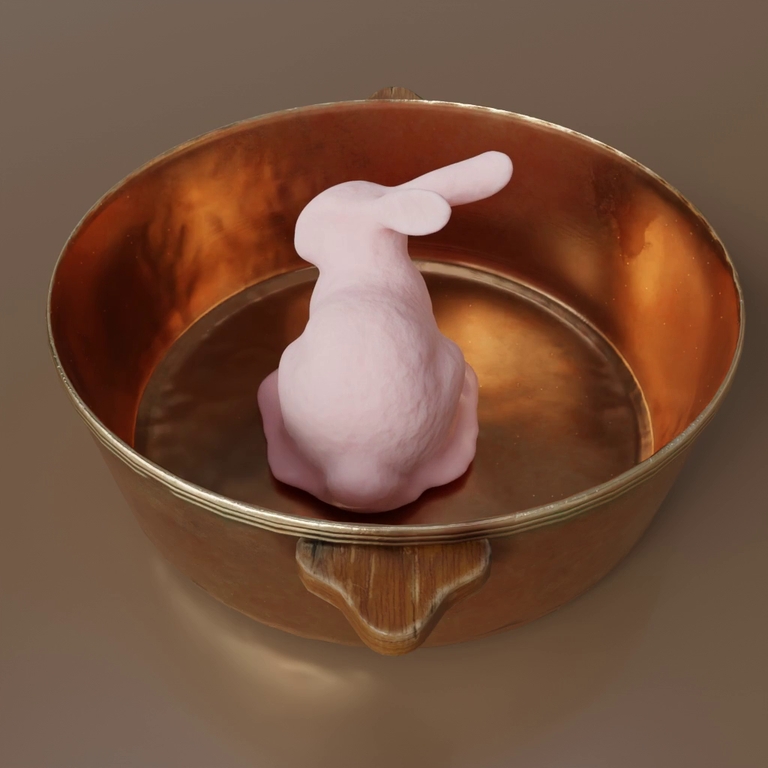}} &\frame{\includegraphics[width=0.2\textwidth]{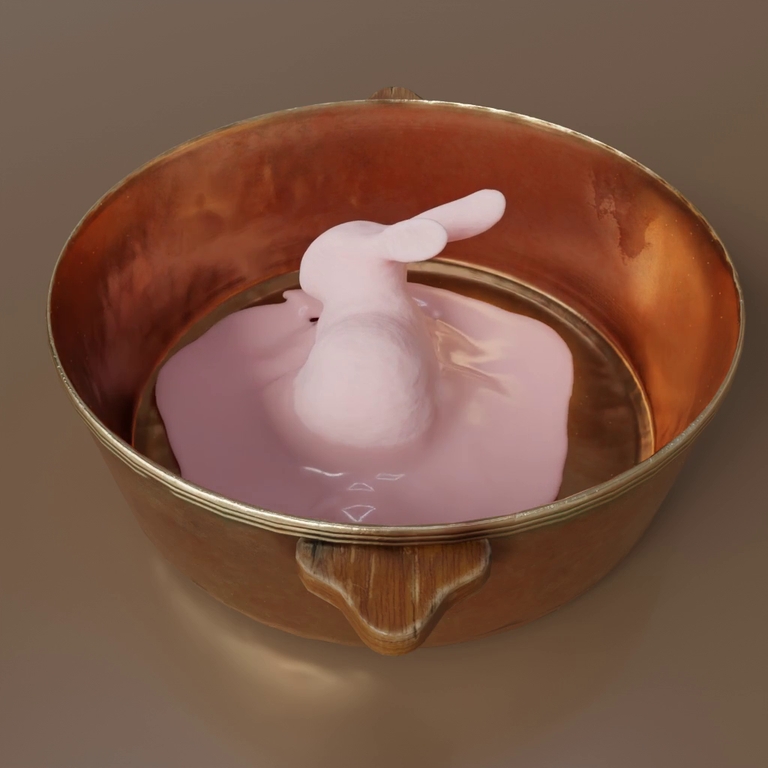}}  
     
     &\raisebox{3\normalbaselineskip}[0pt][0pt]{\rotatebox[origin=c]{90}{\small{Radiation (Front)}}}
     &\frame{\includegraphics[width=0.2\textwidth]{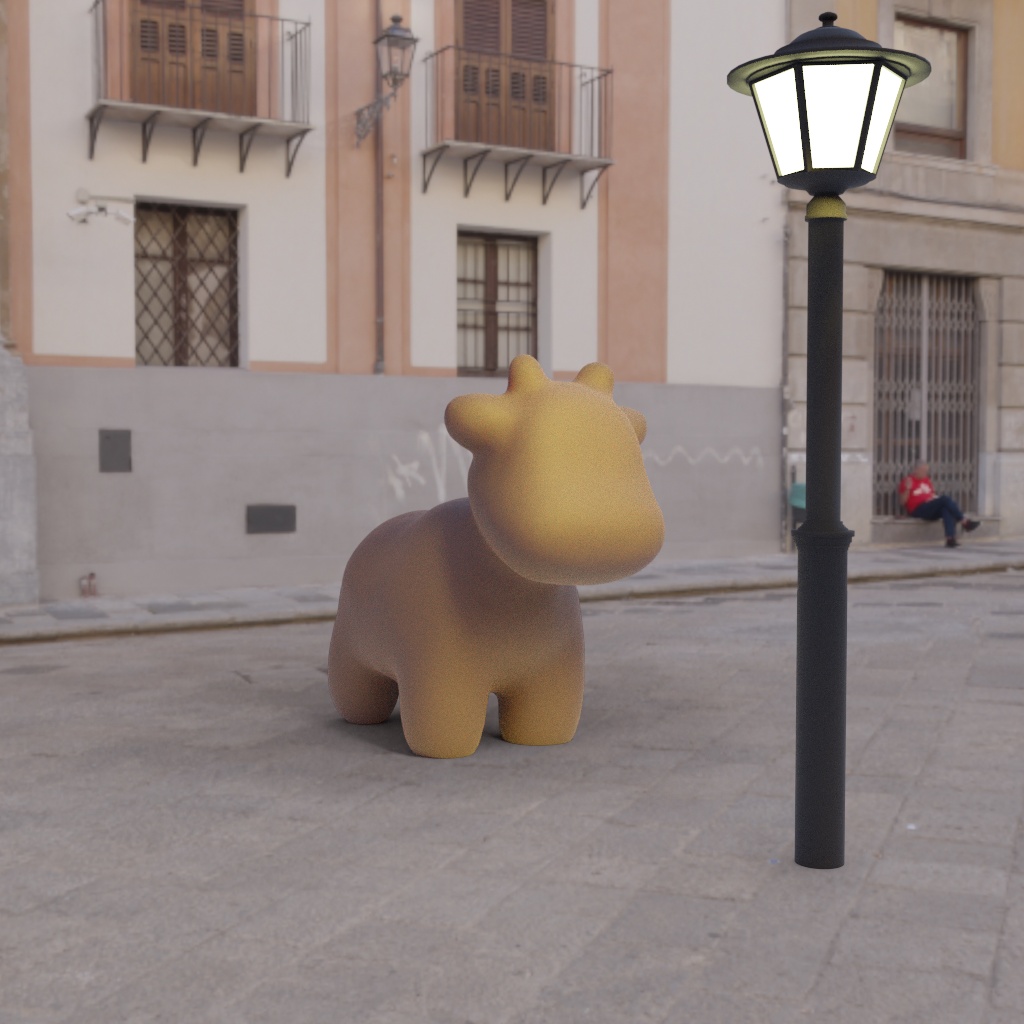}} &\frame{\includegraphics[width=0.2\textwidth]{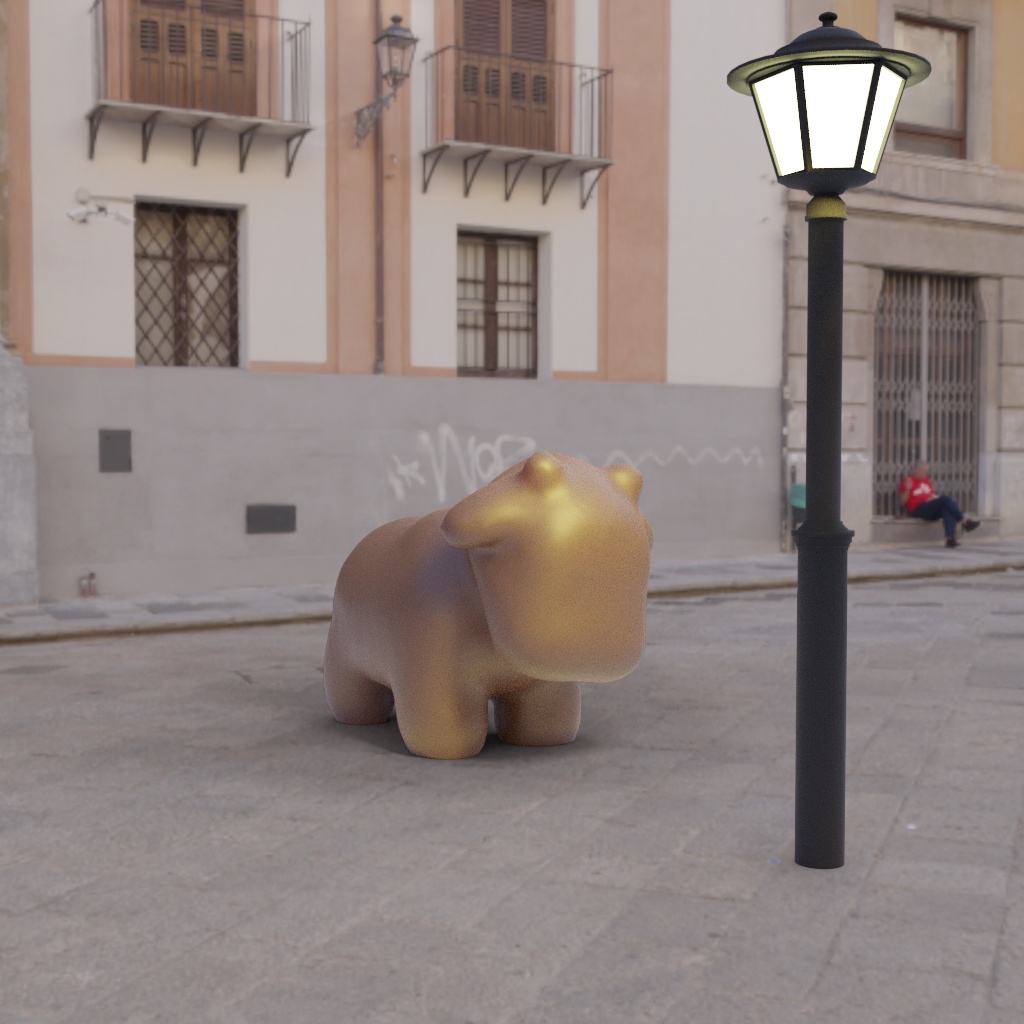}} &\frame{\includegraphics[width=0.2\textwidth]{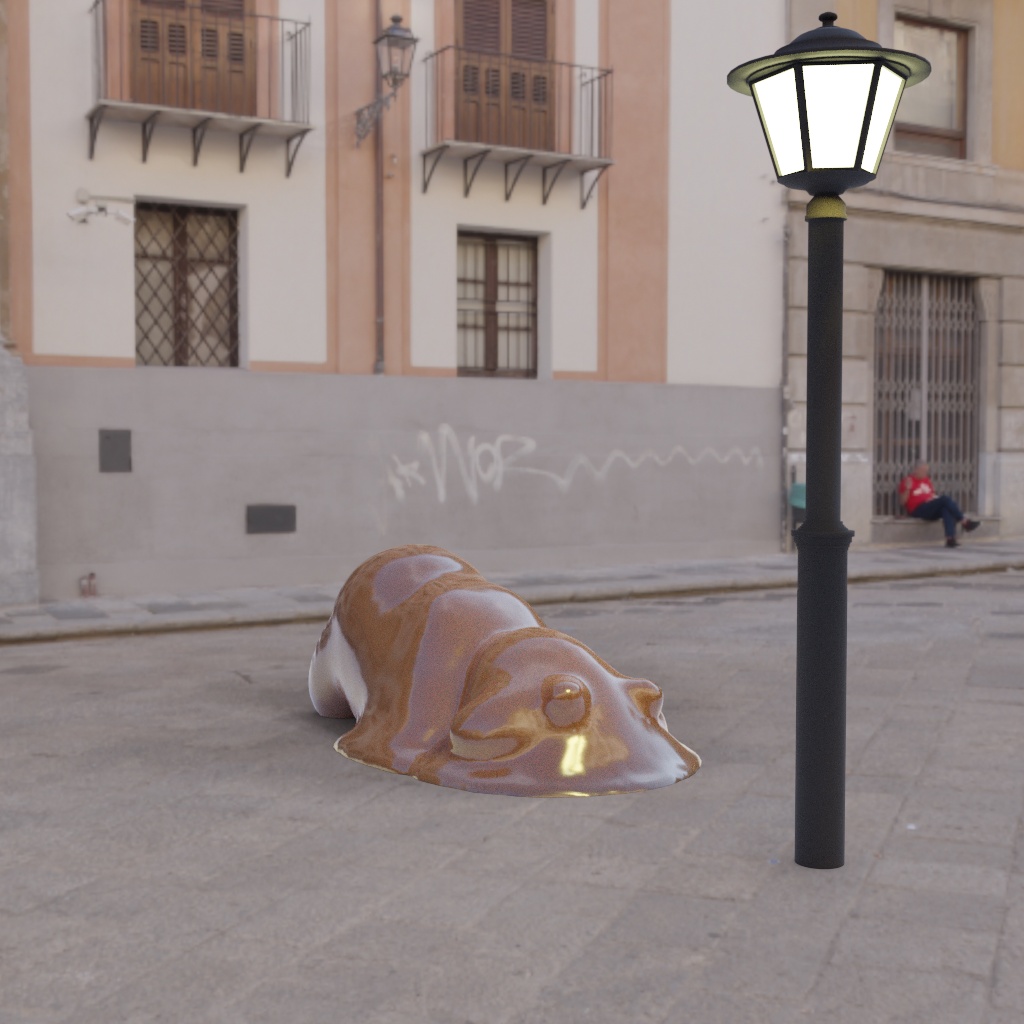}} \\

     \raisebox{3\normalbaselineskip}[0pt][0pt]{\rotatebox[origin=c]{90}{Jelly}} &\frame{\includegraphics[width=0.2\textwidth]{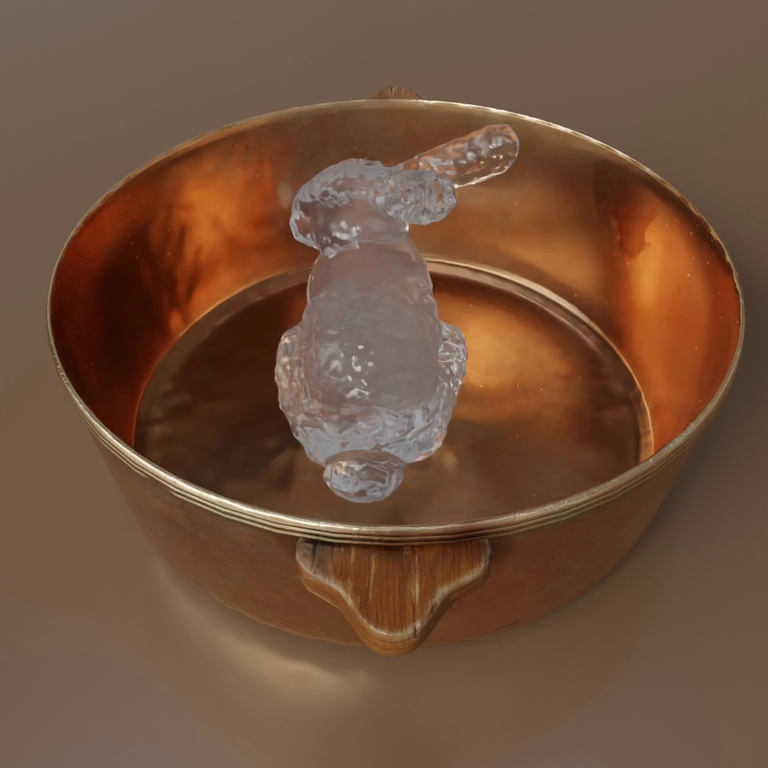}} &\frame{\includegraphics[width=0.2\textwidth]{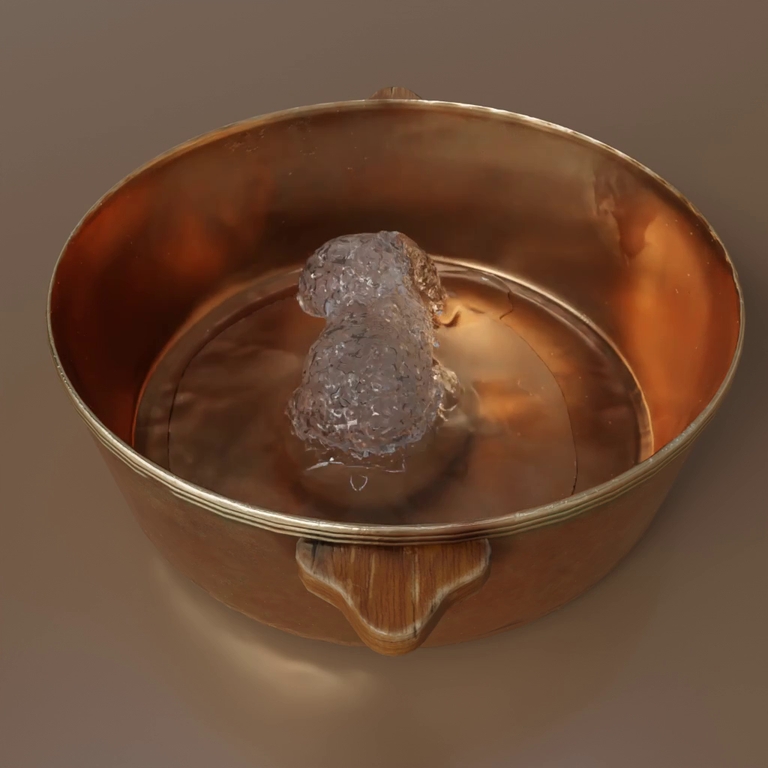}} &\frame{\includegraphics[width=0.2\textwidth]{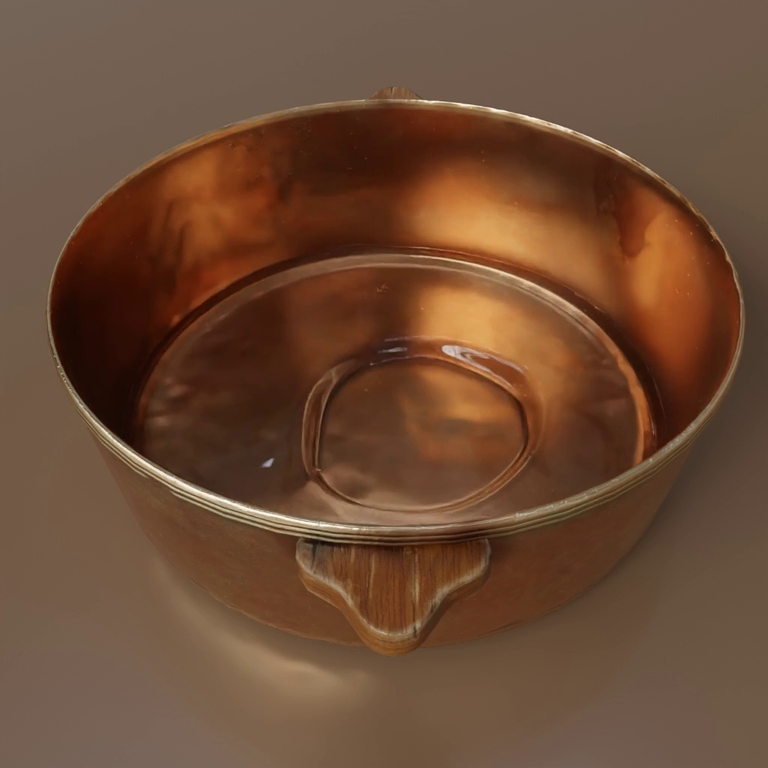}}  
     
     &\raisebox{3\normalbaselineskip}[0pt][0pt]{\rotatebox[origin=c]{90}{\small{Radiation (Back)}}}
     &\frame{\includegraphics[width=0.2\textwidth]{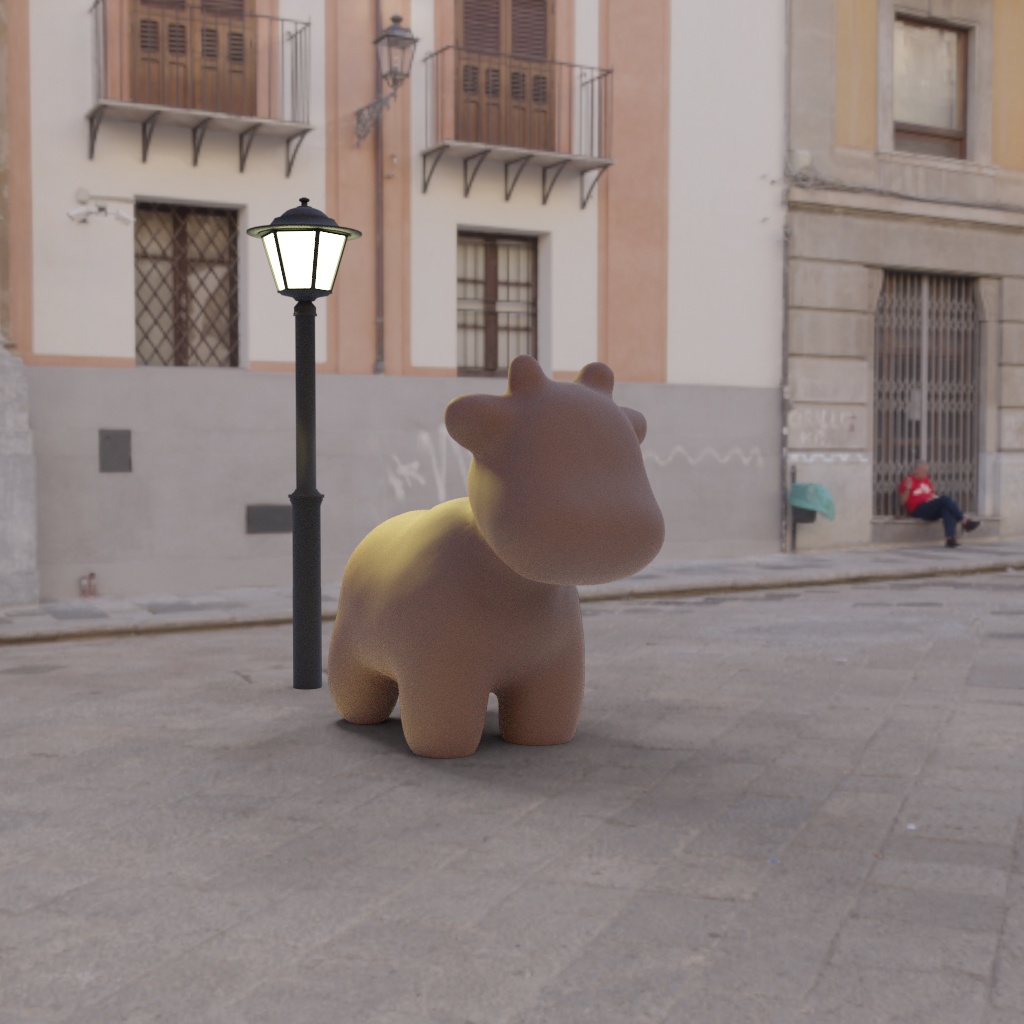}} &\frame{\includegraphics[width=0.2\textwidth]{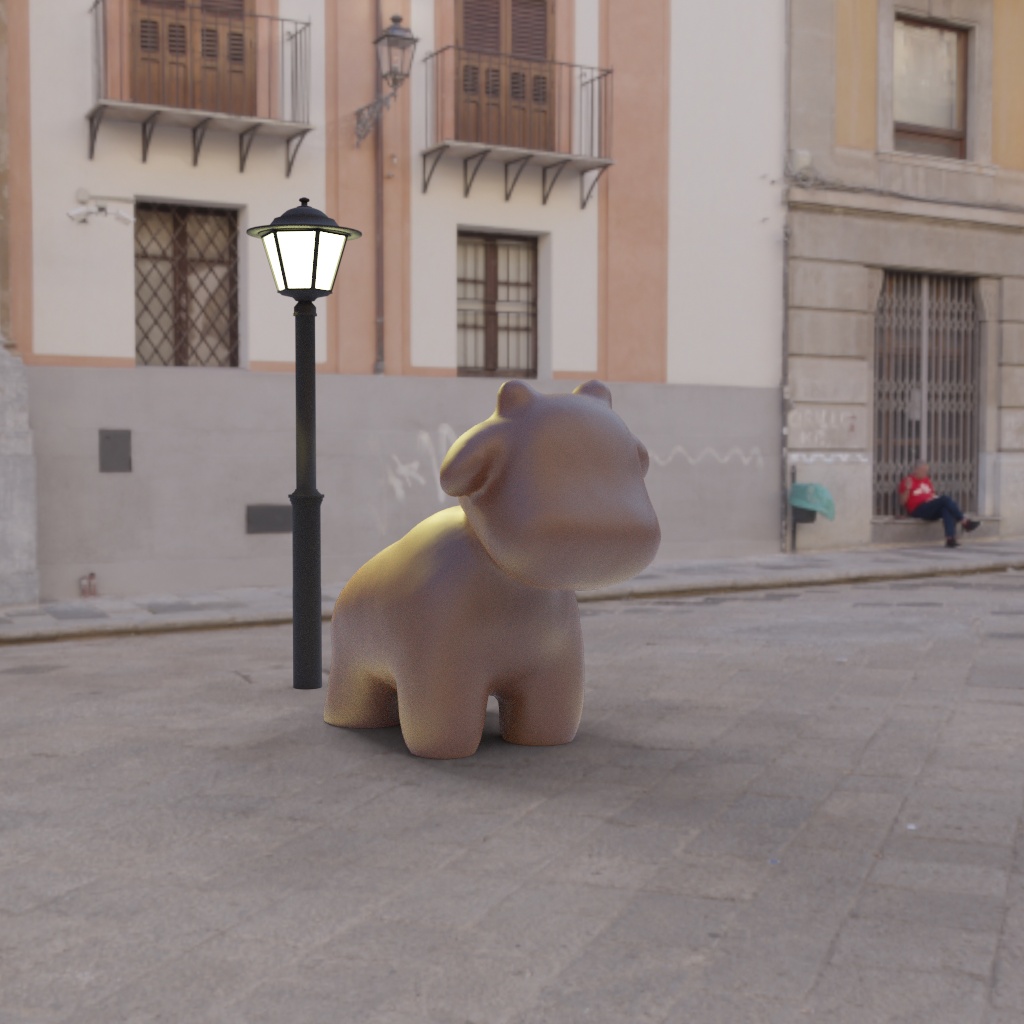}} &\frame{\includegraphics[width=0.2\textwidth]{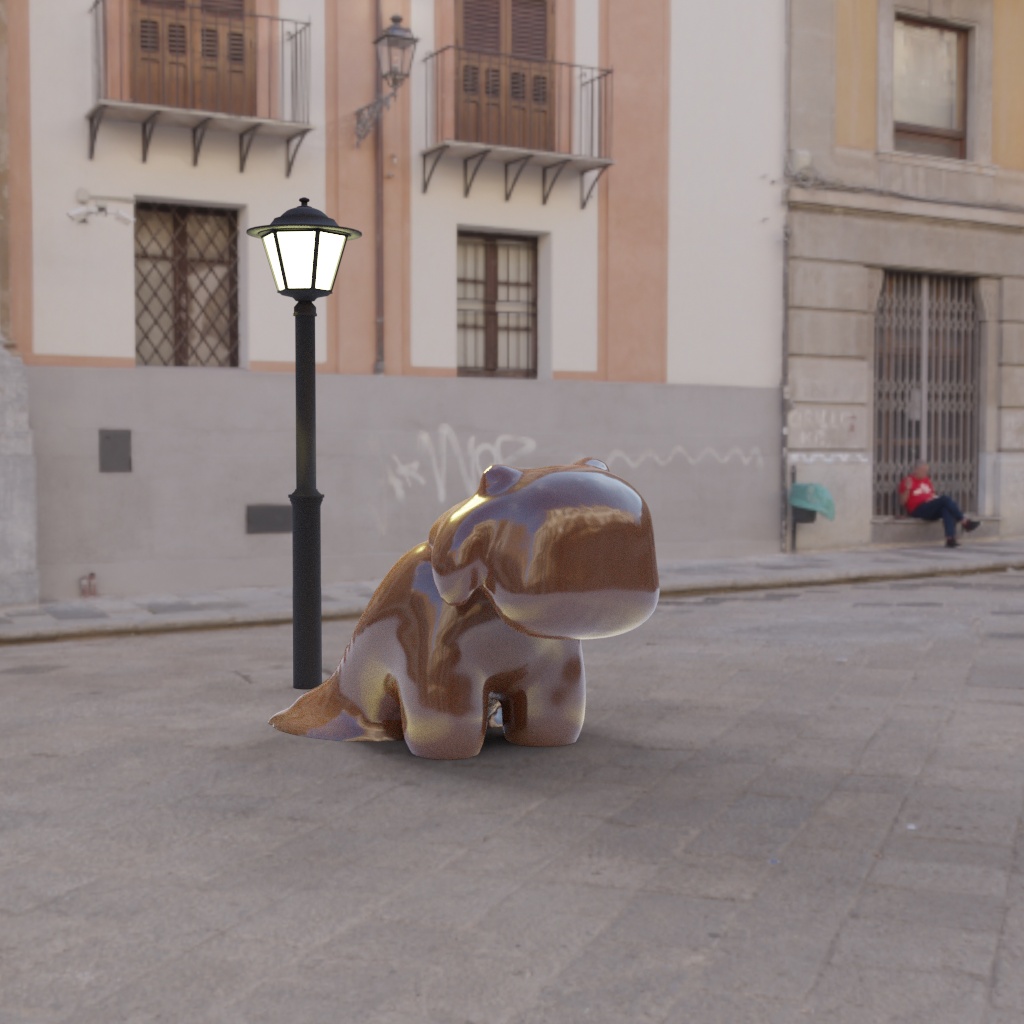}}\\

    & $t=0$ & $t=1$ & $t=2$ & & $t=0$ & $t=1$ & $t=2$ \\
    \end{tabular}%
    }
    \vspace{-1em}
    \caption{{\bf Simulation of diverse material behaviors and environmental conditions.} MELT simulates (a) thermomechanical melting under identical heating conditions for three material types—chocolate, ice cream, and ice, and (b) how the same object melts over time under different heating sources: heat conduction from a hot ground, front-side radiative heating, and back-side radiative heating. Each column shows its deformation over time, demonstrating distinct melting rates, viscosity changes, and surface appearance.}
     \vspace{-1em}
    \label{fig:diverse_mat_env}
\end{figure*}

\subsection{Forward Simulation}
\label{sec:method_sim}

\paragraph{\textbf{Problem Formulation.}}
We represent the physical scene using $N$ Lagrangian particles. 
The state of the $i$-th particle at time step $t$ is 
$
\mathbf{s}_i^t = \{\mathbf{x}_i^t,\, \mathbf{v}_i^t,\, \theta_i^t,\, p_i^t, s_i^t\},
$
where $\mathbf{x}_i^t = \Phi(\mathbf{X}_i,t)$ is the particle position obtained from the flow map, 
$\mathbf{v}_i^t$ is its velocity, 
$\theta_i^t$ its temperature, 
and $p_i^t$ its phase state (e.g., solid fraction). 
To model boundary heat transfer, we additionally assign each particle a binary indicator 
$s_i^t \in \{0,1\}$, 
where $s_i^t = 1$ marks a \emph{surface particle} whose temperature interacts with the environment via the boundary condition in Eq.~\eqref{eq:thermo-mech-boundary}. 
Each particle is associated with intrinsic material parameters 
$\eta_i = \{\mathbf{d}_i,\, \mathbf{h}_i\},$
where $\mathbf{d}_i \in \mathcal{D}$ contains mechanical properties 
(e.g., density, Young's modulus, Poisson's ratio) 
and $\mathbf{h}_i \in \mathcal{H}$ contains thermodynamic properties 
(e.g., thermal conductivity, specific heat, latent heat).
These surface particles are later used to instantiate convection, conduction, and radiation models.
The global particle state 
$
\mathcal{S}^t = \{\mathbf{s}_1^t,\dots,\mathbf{s}_N^t\}
$
evolves according to the thermo-mechanical system in Eq.~\eqref{eq:thermo-mech} under boundary conditions $\mathcal{B}$:
\begin{equation}
\label{eq:forward}
    \mathcal{S}^{t+1} = \mathcal{E}(\mathcal{S}^t,\eta, \mathcal{B}).
\end{equation}
The forward simulation operator $\mathcal{E}$ integrates both mechanical and thermal updates on the Eulerian grid, combining momentum conservation, mass conservation, and heat transport. 
Temperature evolution captures conduction, convection, and radiation, and directly drives phase transitions for each particle. These phase transitions modify particle parameters $\eta_i$, yielding a two-way coupling between thermal and mechanical states throughout the simulation.

\paragraph{\textbf{Scene Initialization from Images.}} \looseness=-1
Given multi-view real-world images, we first reconstruct a 3DGS scene and get the 3D mesh using PGSR~\cite{chen2024pgsr}. To initialize the Lagrangian particle set $\mathcal{S}^0 = \{\mathbf{s}_1^0, \dots, \mathbf{s}_N^0\}$, we sample reference particle positions $\mathbf{X}_i$ inside the reconstructed mesh. 
Directly filling the volume with 3D Gaussian Splatting primitives~\cite{xie2024physgaussian} leads to uneven particle densities and unstable simulation, so we adopt a hybrid sampling strategy.  We begin by placing candidate reference positions $\mathbf{X}_i$ on a dense grid restricted to the mesh interior, identified using a signed distance field with a safety margin to avoid boundary artifacts.  We then apply random jittering to break grid regularity and perform 3D Poisson disk sampling to enforce uniform spacing. This produces a stable and well-distributed initial particle configuration $\mathcal{S}^0$, from which particle states evolve over time as $\mathbf{s}_i^t$ during thermomechanical simulation. \qf{The pipeline is largely automated: camera poses are estimated with COLMAP~\cite{schonberger2016structure}, the scene is reconstructed with PGSR~\cite{chen2024pgsr}, foreground objects are separated using Grounded-SAM~\cite{ren2024grounded} masks, and particles are filled inside the extracted mesh; during simulation, users only specify boundary conditions and material properties.}

\paragraph{\textbf{Convection and Conduction.}}
\looseness=-1 Thermal interaction with the environment follows the boundary condition in Eq.~\eqref{eq:thermo-mech-boundary}, which we instantiate by explicitly modeling convective cooling and conductive heat transfer instead of relying on fixed-temperature constraints.

\looseness=-1 A particle is considered a surface particle at time $t$ if its indicator satisfies $s_i^t = 1$, meaning that it lies on the current free surface and is therefore subject to Eq.~\eqref{eq:thermo-mech-boundary}. For each such particle with reference volume $V_i$, we approximate its effective heat-transfer area as $A_i = V_i^{2/3}$. Newton’s law of cooling at the particle level is defined as:
\begin{equation}
\mathcal{Q}_i^t = -\,A_i\,h_{\text{env}}\,(\theta_i^t - \theta_{\text{env}}),
\end{equation} where $\text{env} \in \{\text{air},\,\text{cond}\}$ denotes air convection or conduction. $\mathcal{Q}_i^t$ represents the particle-level heat load, and is transferred to the Eulerian grid using standard MPM interpolation: $f_g^{\text{thermal}} \leftarrow f_g^{\text{thermal}} + \sum_{i: s_i^t=1} w_{gi}\,\mathcal{Q}_i^t$. This yields an explicit, particle-level realization of the Robin-type boundary condition in Eq.~\eqref{eq:thermo-mech-boundary}, enabling physically grounded convection and conduction effects that evolve with the material surface and improving realism over constant-temperature assumptions.

\paragraph{\textbf{Radiation.}} 
Radiative heat transfer becomes significant in high-irradiance settings where conduction and convection cannot only explain surface temperature changes. Within Eq.~\eqref{eq:thermo-mech-boundary}, radiation contributes to the boundary heat flux through the source term $b$, requiring careful handling of angular incidence, distance attenuation, and visibility between the emitter and the surface.
Please refer to the supplementary material for derivation details.

\paragraph{\textbf{Surface Particle Detection.}}
Accurate surface identification of changing topology is essential because only surface particles participate in convection and radiation. To maintain a reliable indicator $s_i^t$, we use a Lagrangian visibility test inspired by~\cite{xing2022position}, determining particle enclosure via a spherical-occlusion model rather than drift-prone grid isosurfaces.
A neighbor at distance $d$ blocks a spherical cap with half-angle $\delta = \arcsin(\min(1,\, r_{\text{eff}}/d))$, where $r_{\text{eff}} = \alpha h$ is the effective blocking radius. We discretize the viewing sphere into $M$ quasi-uniform directions using Fibonacci sampling~\cite{gonzalez2010measurement} and accumulate the blocked directions. A particle is classified as a free-surface particle ($s_i^t = 1$) if its unoccluded solid angle exceeds a threshold.

\paragraph{\textbf{Phase Change.}}
We adopt the latent-heat buffer method~\cite{stomakhin2014augmented}, where each particle stores excess energy in a buffer $L_i$ once it reaches the melting point, changing phase only when the buffer is filled or emptied. This produces stable, physically consistent transitions without abrupt jumps. Meanwhile, we account for changes in dynamics and lighting parameters during phase transitions. When a solid melts into a liquid, we switch the constitutive model accordingly and adopt a more liquid-like PBR appearance (e.g., lower roughness); conversely, we revert these settings when the material solidifies.

\paragraph{\textbf{MPM Solver for Thermomechanics.}}
To solve the forward simulation in Eq.~\ref{eq:forward}, we use an MPM solver with MLS shape functions~\cite{hu2018moving,gao2018gpu}. The simulation follows the standard P2G, grid update, and G2P pipeline. A key issue arises during G2P thermal transfer: pure PIC is overly dissipative, while pure FLIP~\cite{brackbill1988flip} amplifies surface noise. We therefore blend them adaptively using $\theta_i^{t+1} = \alpha_i\,\theta_i^{\text{PIC}} + (1-\alpha_i)\,\theta_i^{\text{FLIP}}$, assigning larger $\alpha_i$ near the surface to suppress noise and smaller $\alpha_i$ in the interior to preserve accurate conduction.

\qf{\subsection{Rendering}
\label{sec:method_render}
To render photorealistic video from simulated thermo-mechanical states, we define a rendering operator $\mathcal{G}$ mapping the mesh and appearance at time $t$ to an image:
\begin{equation}
    I_t = \mathcal{G}(\mathcal{M}^t, \mathbf{P}_t, \mathbf{L}_t),
\end{equation}
where $\mathbf{P}_t$ denotes the camera projection and $\mathbf{L}_t$ denotes the lighting configuration. The rendering operator supports generating albedo, ambient color, metallic, and roughness channels. At each time step, we extract a surface mesh $\mathcal{M}^t$ from the simulated particles configuration $\mathcal{S}^t$ using marching cubes applied to a density field~\cite{LBJB23}. Each particle carries a phase-dependent material label, which determines its PBR parameters and forms a material texture on $\mathcal{M}^t$.

After reconstructing the geometry, we render the simulated objects using a standard PBR pipeline~\cite{blender} with their respective 3D meshes and materials. To seamlessly integrate objects into real-world scenes, we sample the corresponding ambient color directly from the segmented object meshes. We then compute shadows and scene illumination utilizing the background mesh and environment map extracted by \textit{DiffusionLight-Turbo}~\cite{chinchuthakun2026diffusionlight}. Finally, we composite the rendered RGBA output of the simulated objects with the background image, which is synthesized from novel views using 3DGS primitives.}
We deliberately adopt stage-appropriate representations—3DGS for reconstruction and texture initialization, MPM particles for dynamics, marching cubes for evolving surfaces, and mesh-based PBR for rendering.

\subsection{Inverse Physics from Videos}
\label{sec:method_inverse}
Many thermo-mechanical properties—such as viscosity, thermal conductivity, or initial temperature—are unknown or hard to measure. Estimating them by watching videos lets us reconstruct the underlying process, re-simulate it under modified conditions, and answer counterfactual “what-if’’ questions—for instance, how quickly an object melts under sunlight or how heat diffuses when lighting changes.

\paragraph{\textbf{Formulation.}}Given video observations $\{I_t\}$ and the initialized scene state $\mathcal{S}^0$, our goal is to find the physical parameters $\boldsymbol{\xi}$ (e.g., viscosity, thermal conductivity, initial temperature field) that minimize the discrepancy between observed frames and those produced by forward simulation and rendering. Formally, we seek:
\begin{equation}
    \boldsymbol{\xi}^\star = 
    \arg\min_{\boldsymbol{\xi}} 
    \sum_{t} 
    \mathcal{L}\Bigl(\mathbf{M}^t_{\text{GT}},\,
    \mathbf{M}^t(\boldsymbol{\xi}, \mathbf{P}_t, \mathbf{L}_t)\Bigr),
\end{equation}
where $\mathbf{M}^t(\boldsymbol{\xi})$ is the mask rendered from the simulated state $\mathcal{S}^t$ under parameters $\boldsymbol{\xi}$ using \textit{VolumerRenderer} in PyTorch3D~\cite{pytorch3d}. In practice, we find that object masks play a central role in ensuring physically meaningful inversion. Masks are robust to imperfect inverse lighting and appearance recovery, and directly capture the geometric evolution of the material. Therefore, we formulate our optimization objective $\mathcal{L}$ using the Binary Cross Entropy (BCE) to quantify the discrepancy between rendered and observed masks. %

\paragraph{\textbf{Solver.}} 
This inverse problem is difficult: the forward simulation requires many tightly coupled thermo-mechanical substeps that make end-to-end differentiation unstable, and rendering introduces additional complex dependencies. While differentiable physics~\cite{warp,difftachi} and rendering~\cite{mitsuba3,pytorch3d} exist, backpropagating through long horizons still leads to numerical instability and unreliable gradients.
We therefore adopt a gradient-free approach using CMA-ES~\cite{cmaes}, which evolves a population of parameter candidates and adapts their sampling distribution based on fitness. Its derivative-free, robust exploration makes it well-suited for our complex, boundary-condition-heavy simulator and renderer.

\section{Experiments}
\label{sec:exp}

\begin{figure*}[t]
    \centering\setlength{\tabcolsep}{0.1em}
    \resizebox{1.0\textwidth}{!}{%
    \begin{tabular}{@{}lccc|ccc@{}}

     \raisebox{2\normalbaselineskip}[0pt][0pt]{\rotatebox[origin=c]{90}{{GT}}} &\frame{\includegraphics[width=0.2\textwidth]{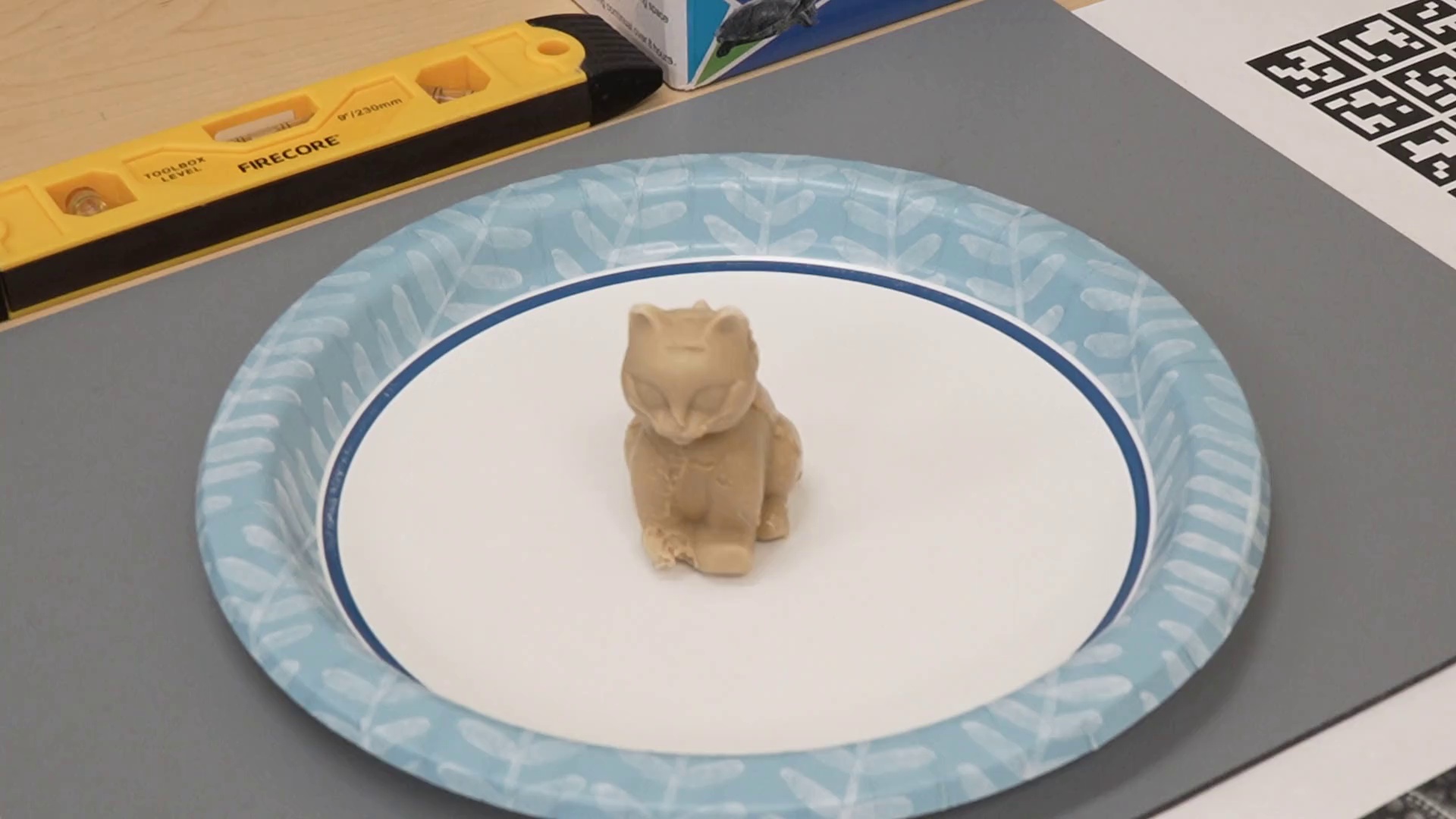}} &\frame{\includegraphics[width=0.2\textwidth]{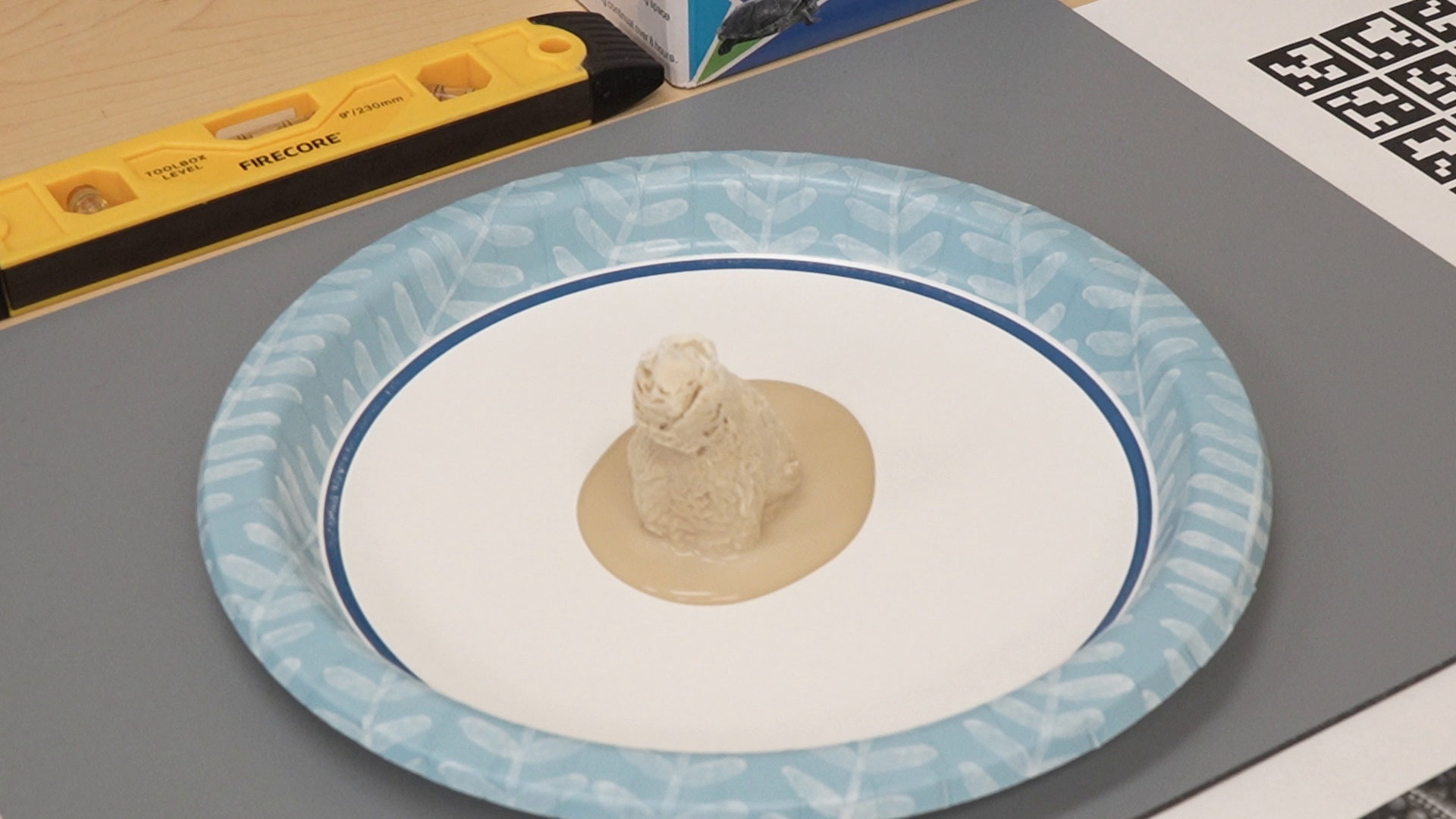}} &\frame{\includegraphics[width=0.2\textwidth]{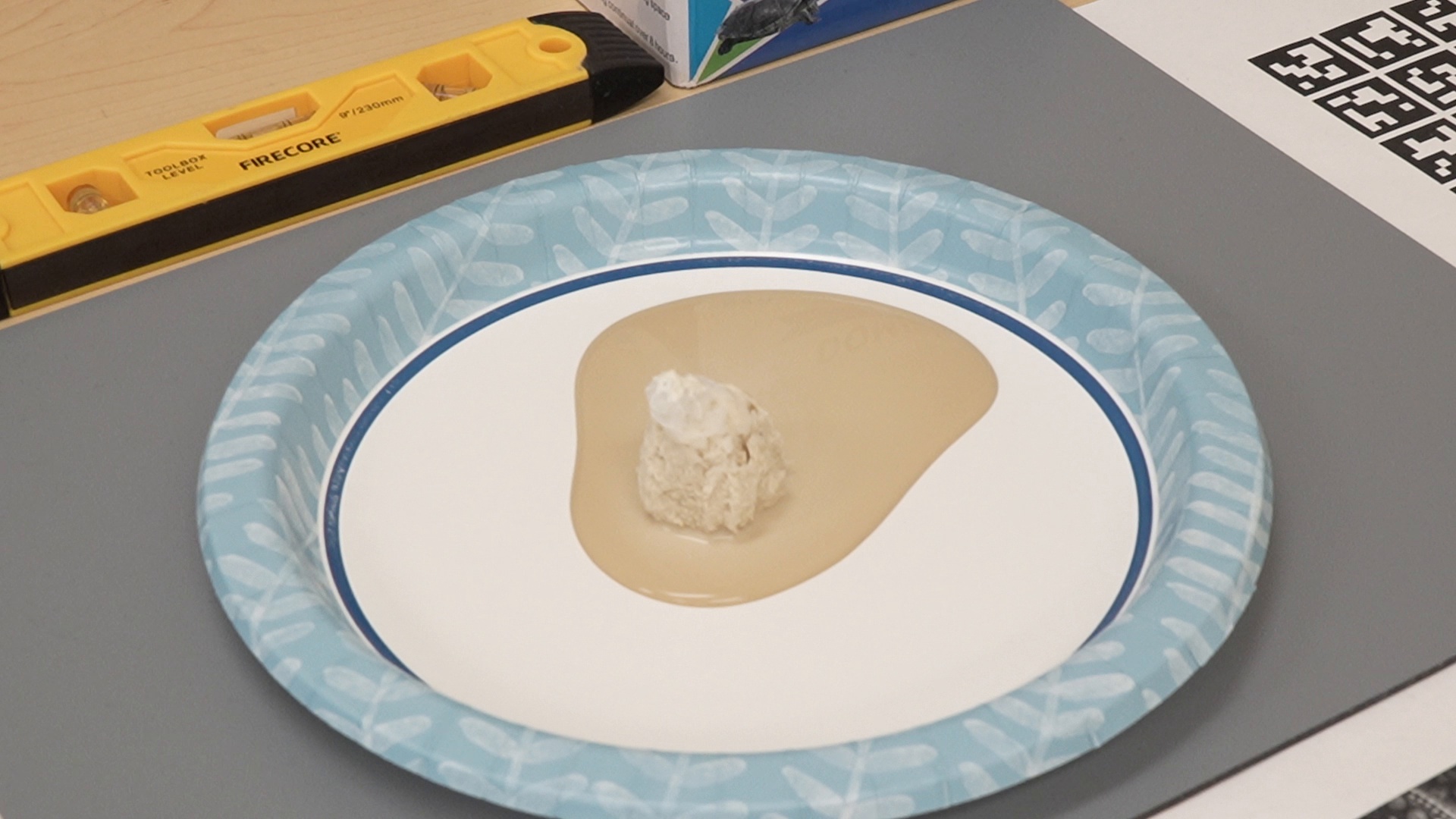}} &\frame{\includegraphics[width=0.2\textwidth]{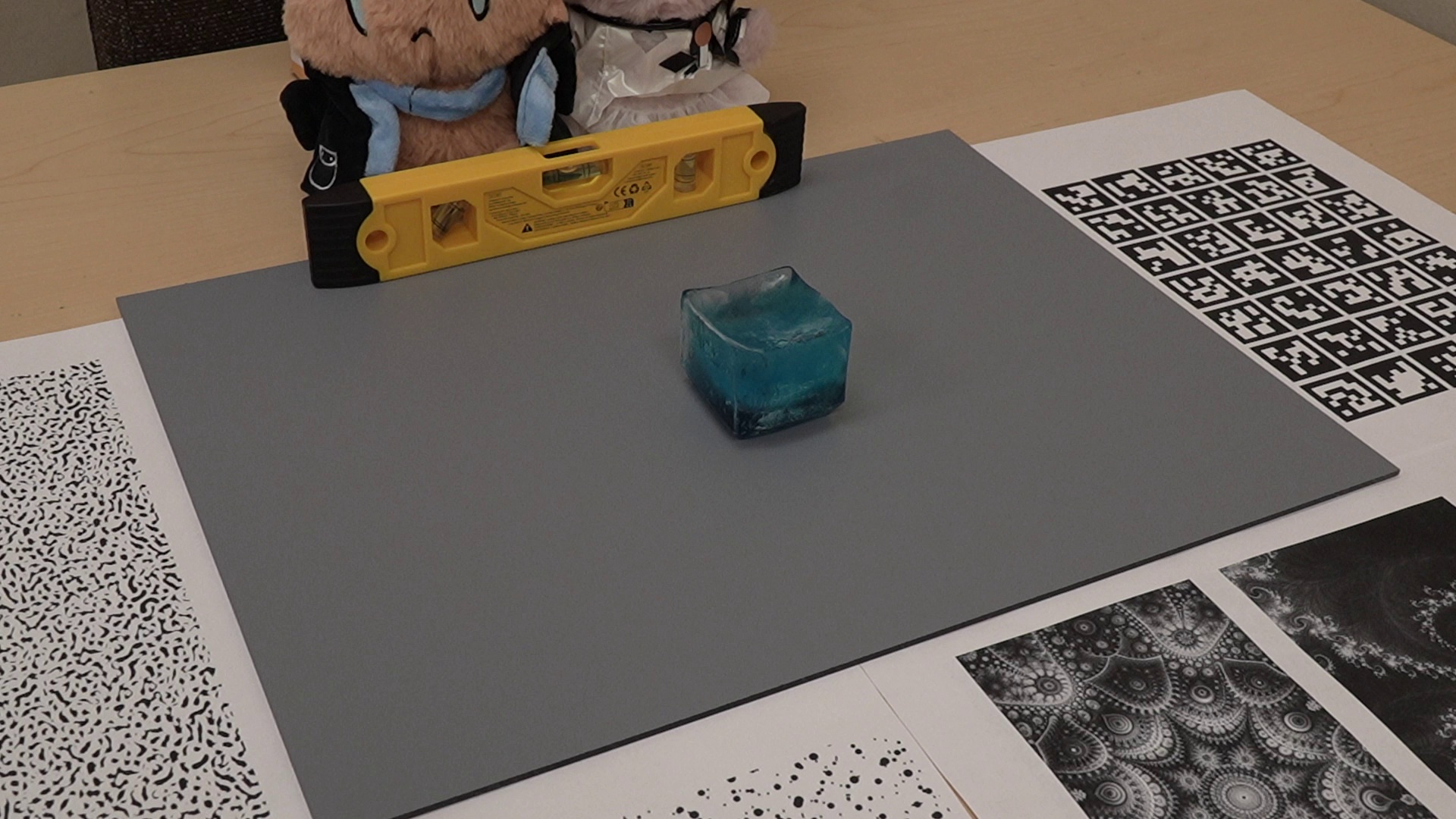}} & \frame{\includegraphics[width=0.2\textwidth]{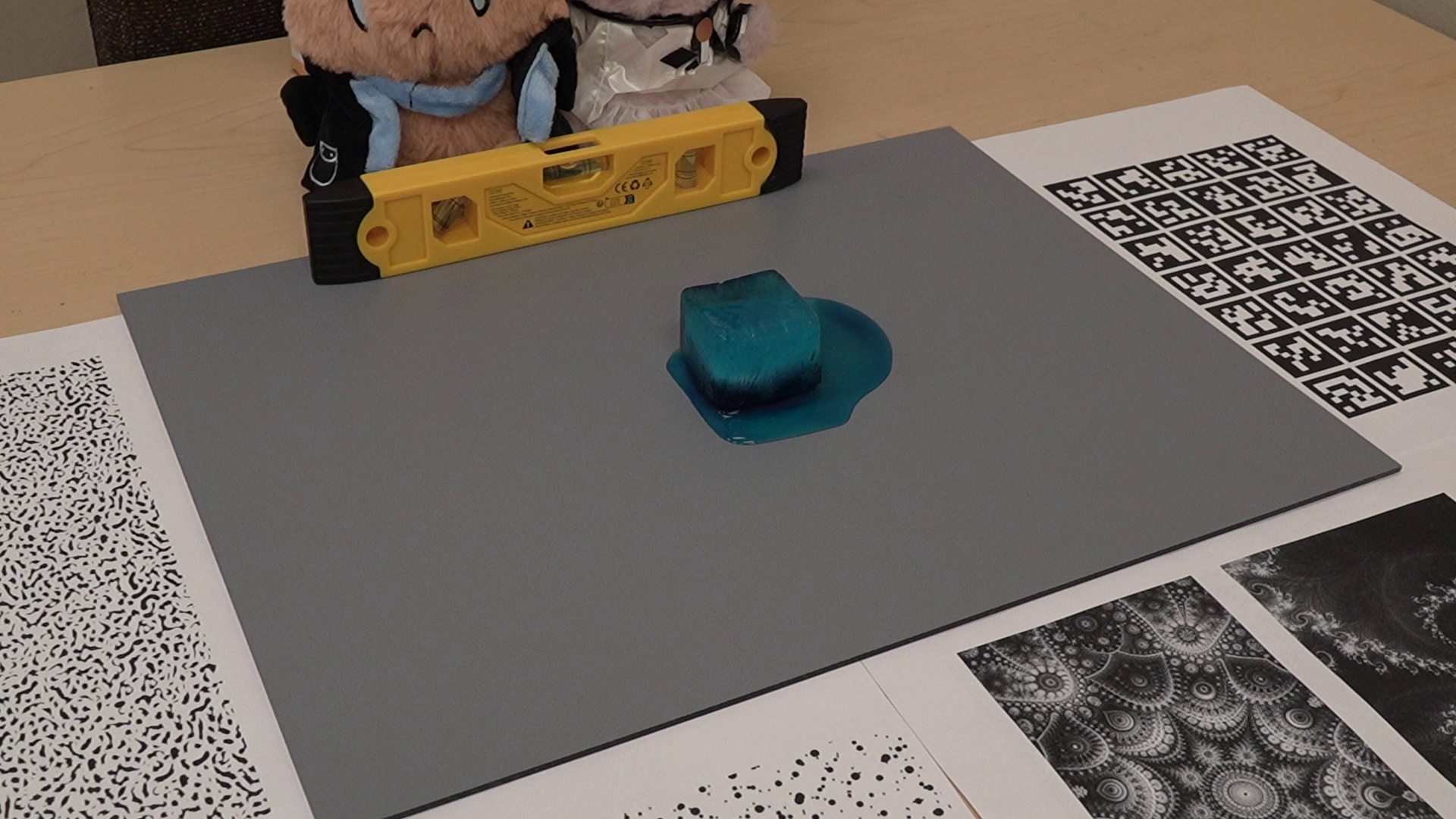}}
& \frame{\includegraphics[width=0.2\textwidth]{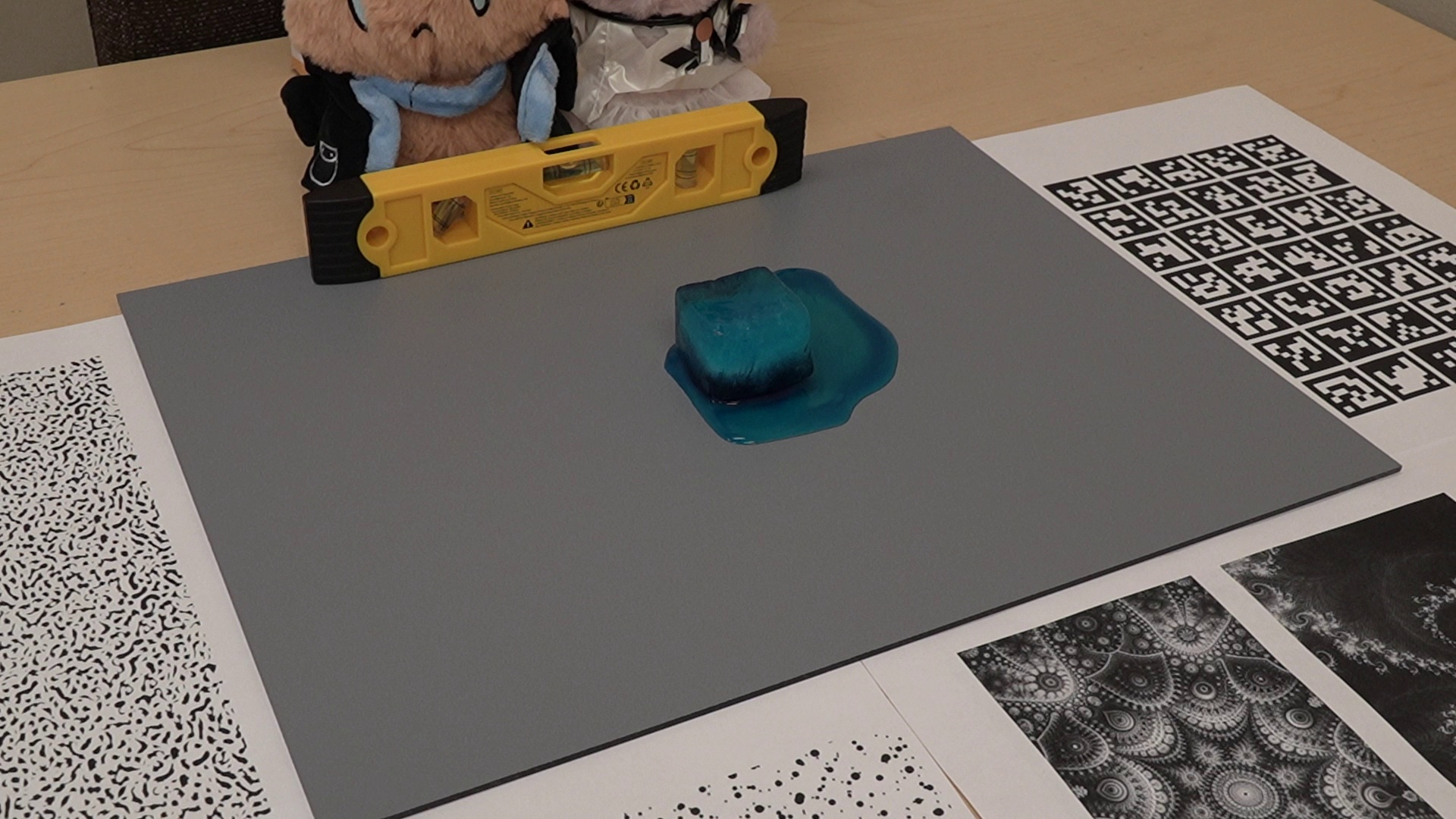}} \\

     \raisebox{2\normalbaselineskip}[0pt][0pt]{\rotatebox[origin=c]{90}{{\textbf{Ours}}}} &\frame{\includegraphics[width=0.2\textwidth]{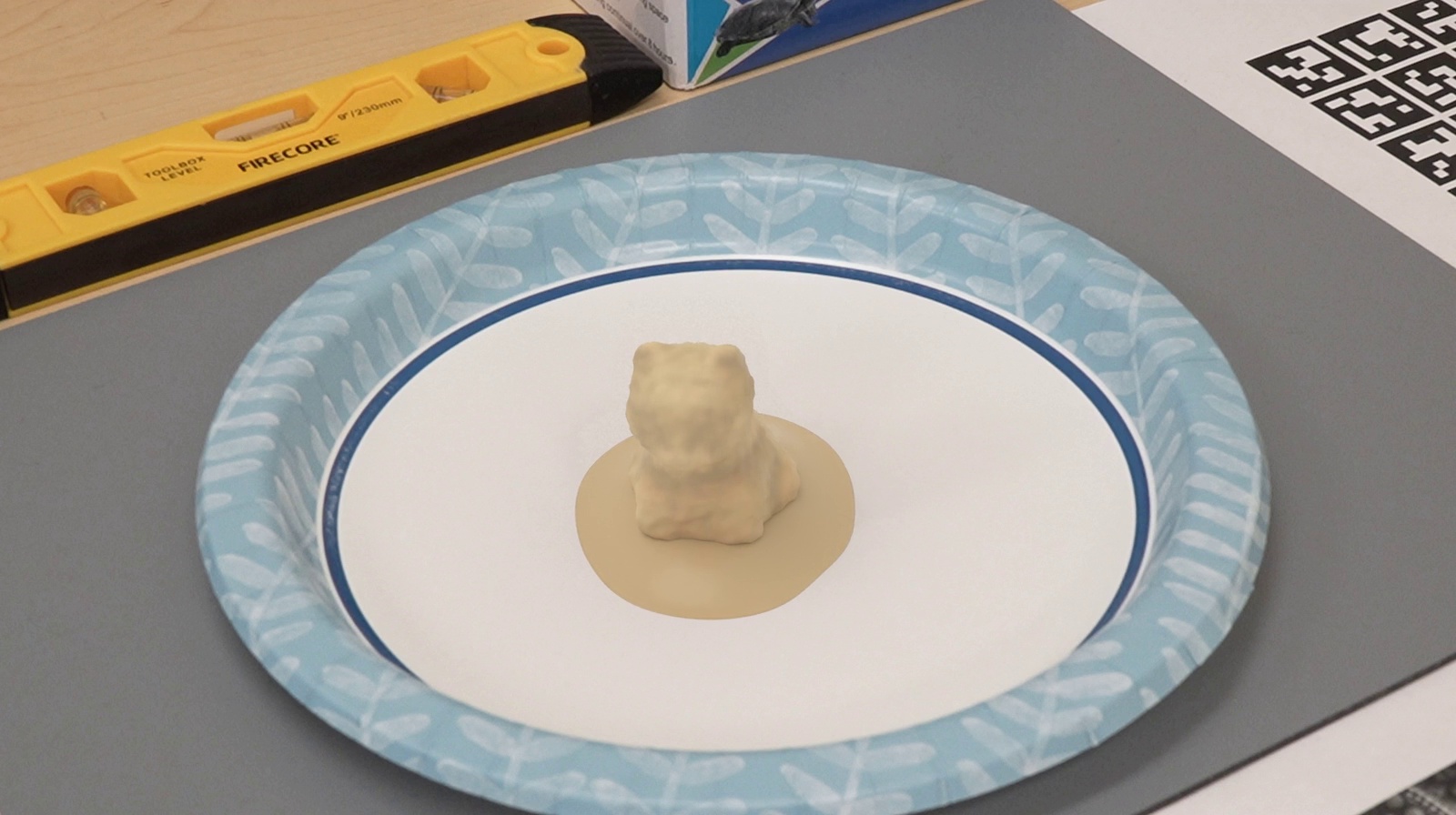}} &\frame{\includegraphics[width=0.2\textwidth]{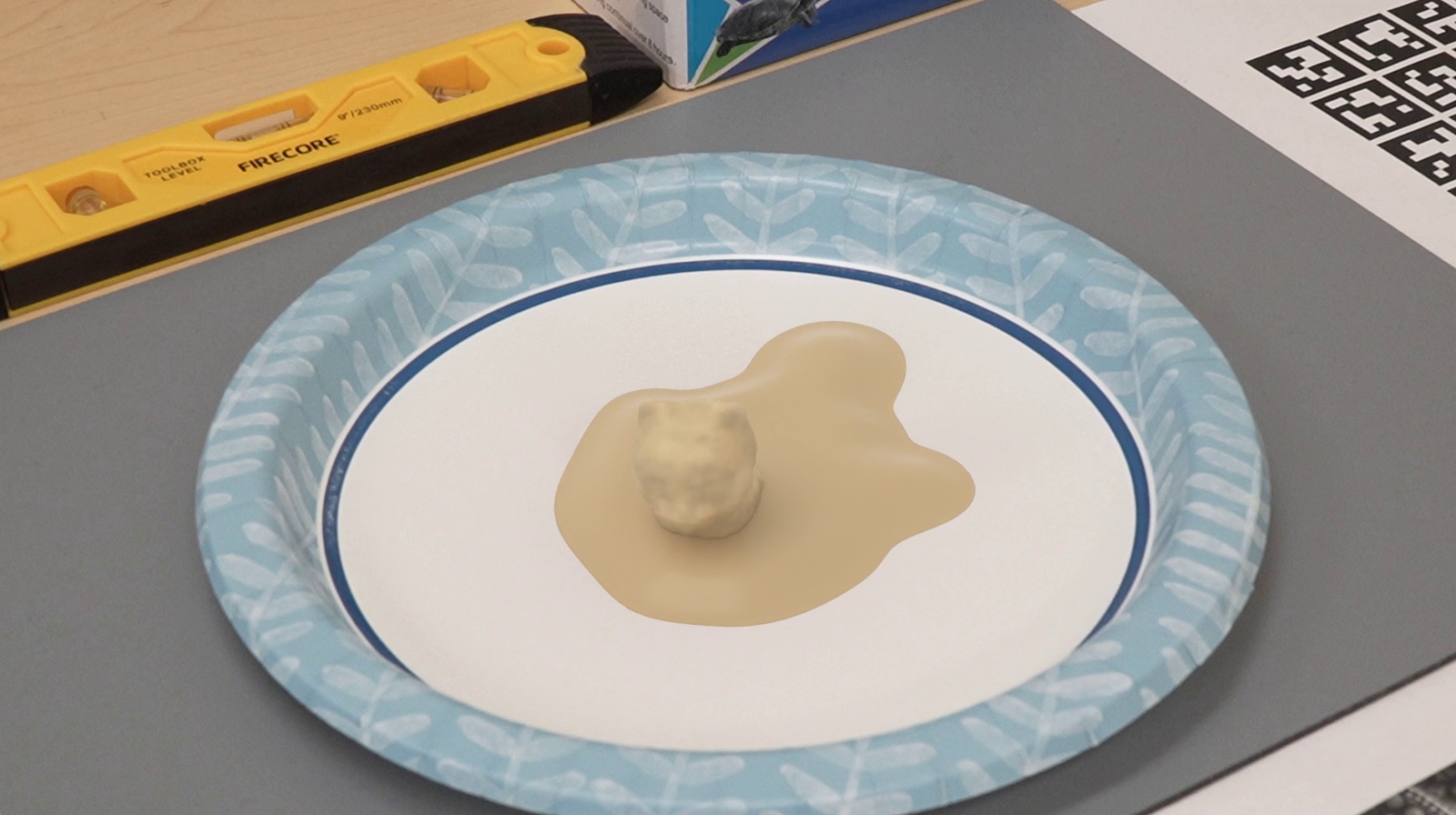}} &\frame{\includegraphics[width=0.2\textwidth]{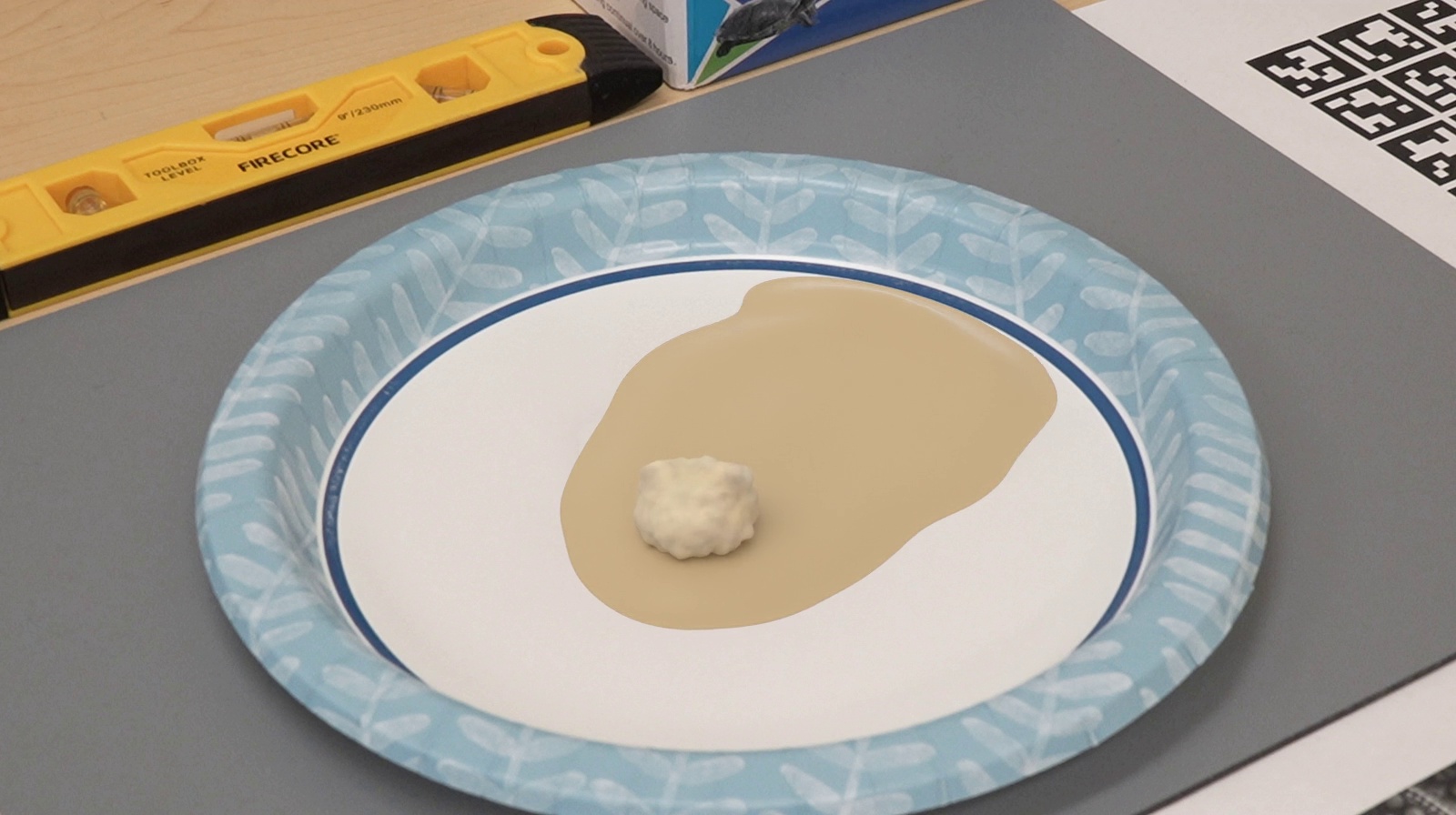}} &\frame{\includegraphics[width=0.2\textwidth]{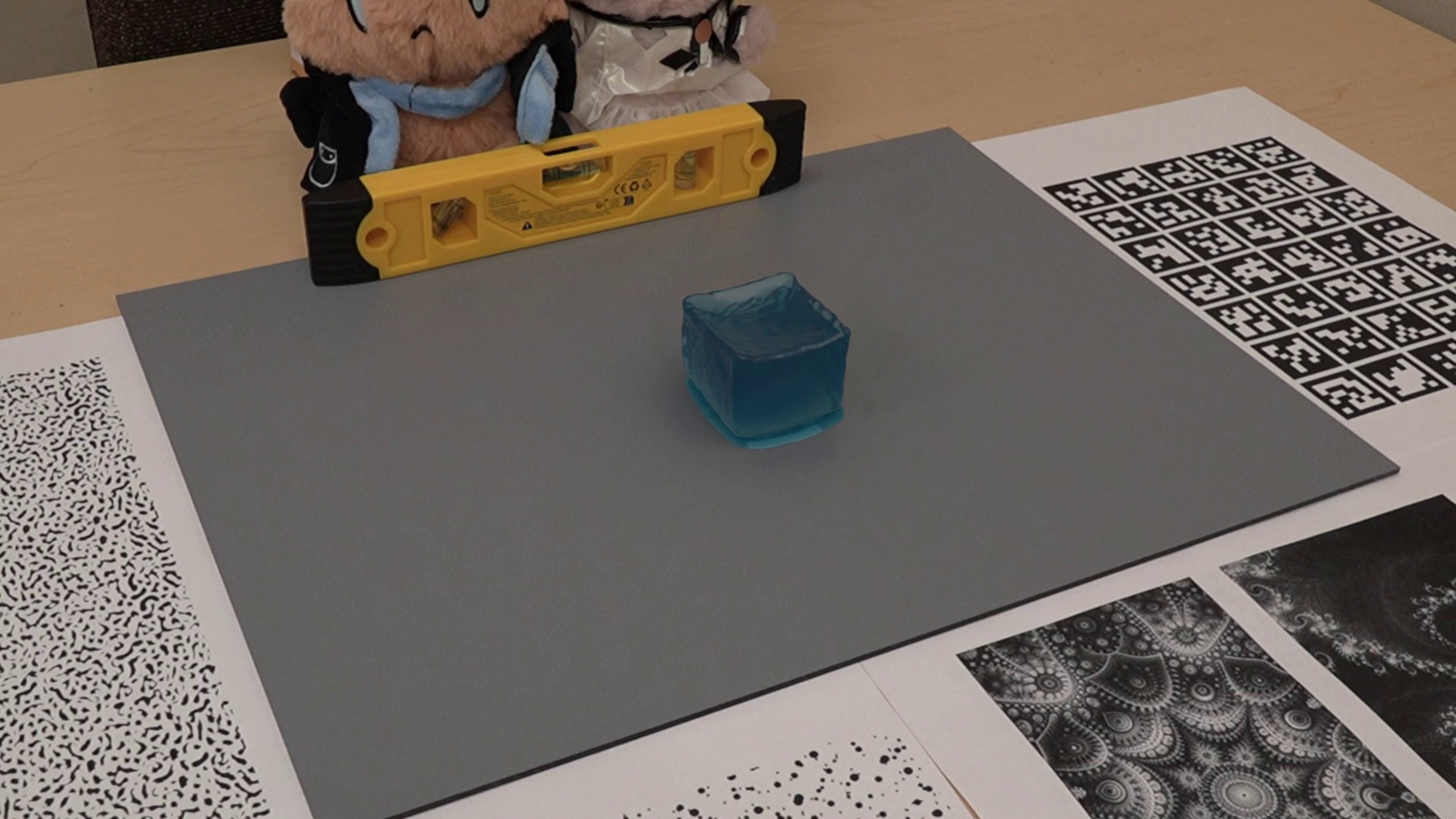}} &\frame{\includegraphics[width=0.2\textwidth]{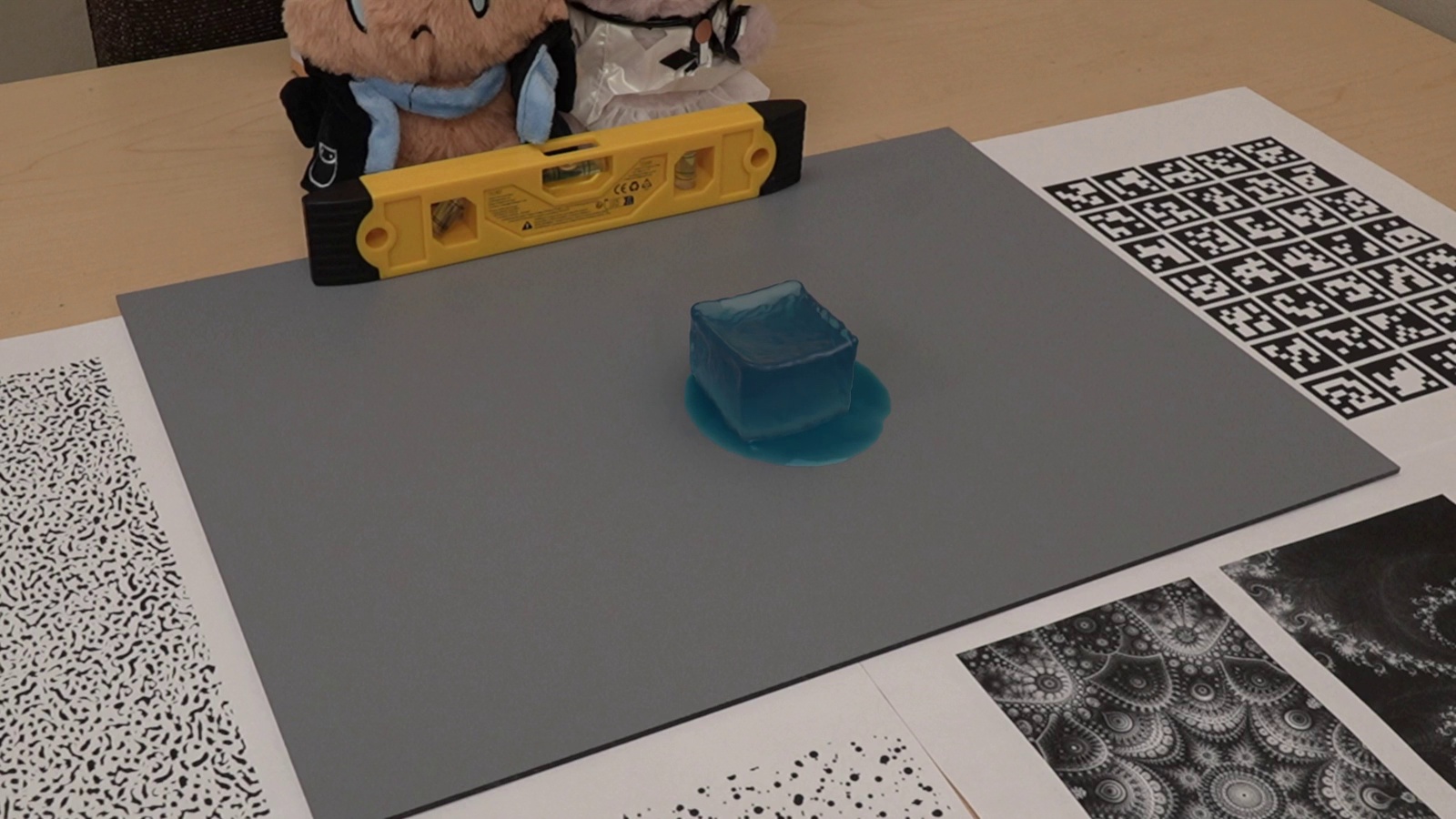}} &\frame{\includegraphics[width=0.2\textwidth]{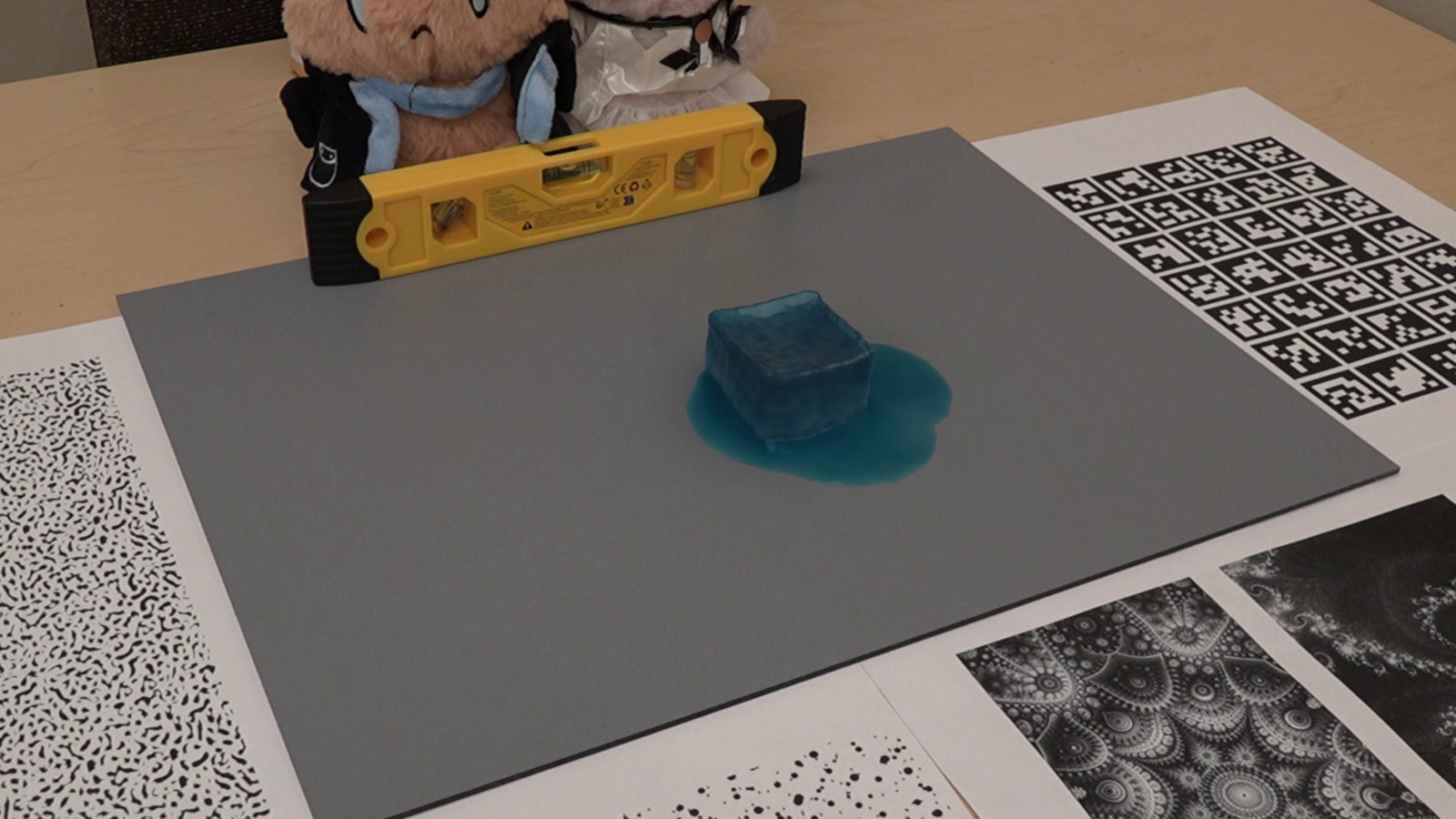}} \\

    \raisebox{2\normalbaselineskip}[0pt][0pt]{\rotatebox[origin=c]{90}{{Gen-4\cite{runway_gen4}}}} &\frame{\includegraphics[width=0.2\textwidth]{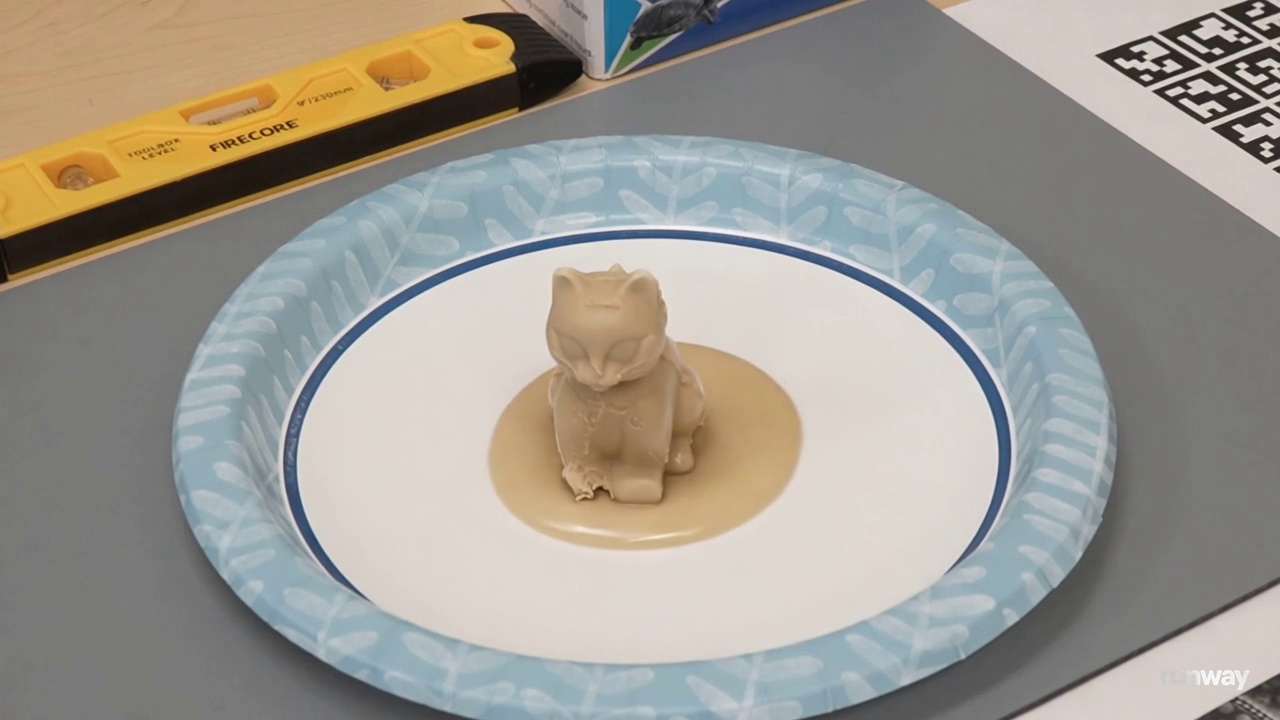}} &\frame{\includegraphics[width=0.2\textwidth]{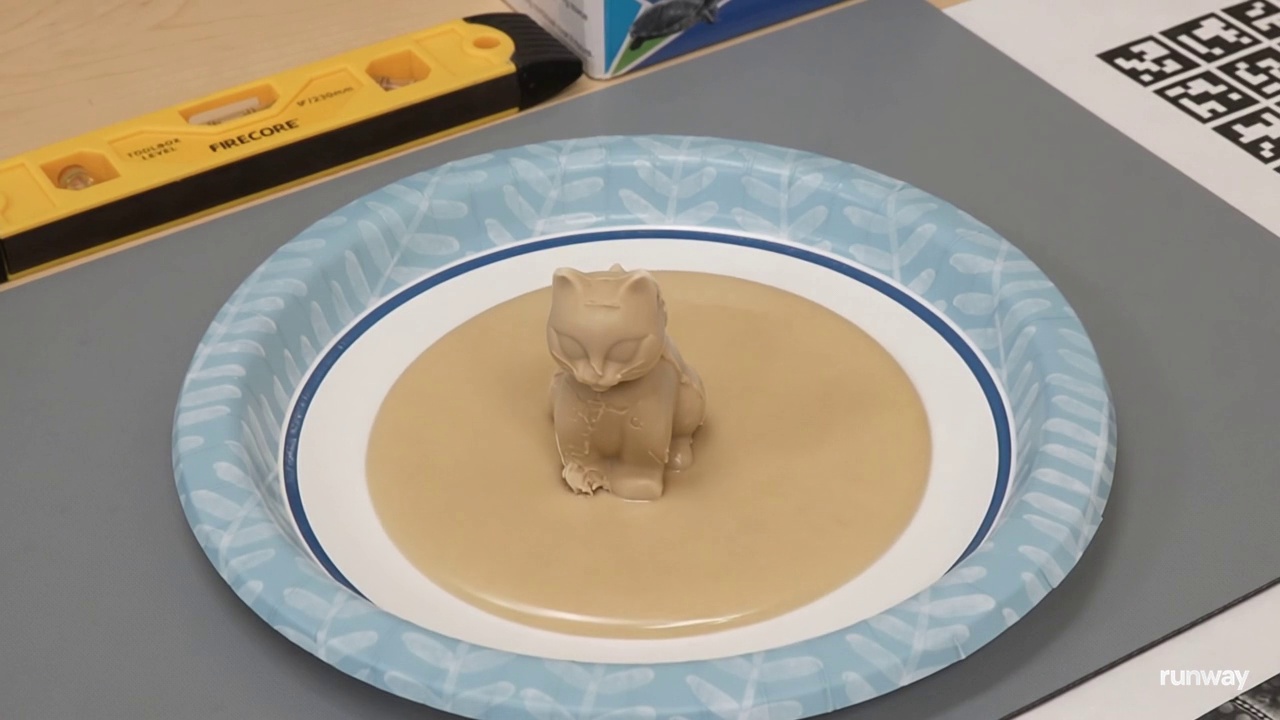}} &\frame{\includegraphics[width=0.2\textwidth]{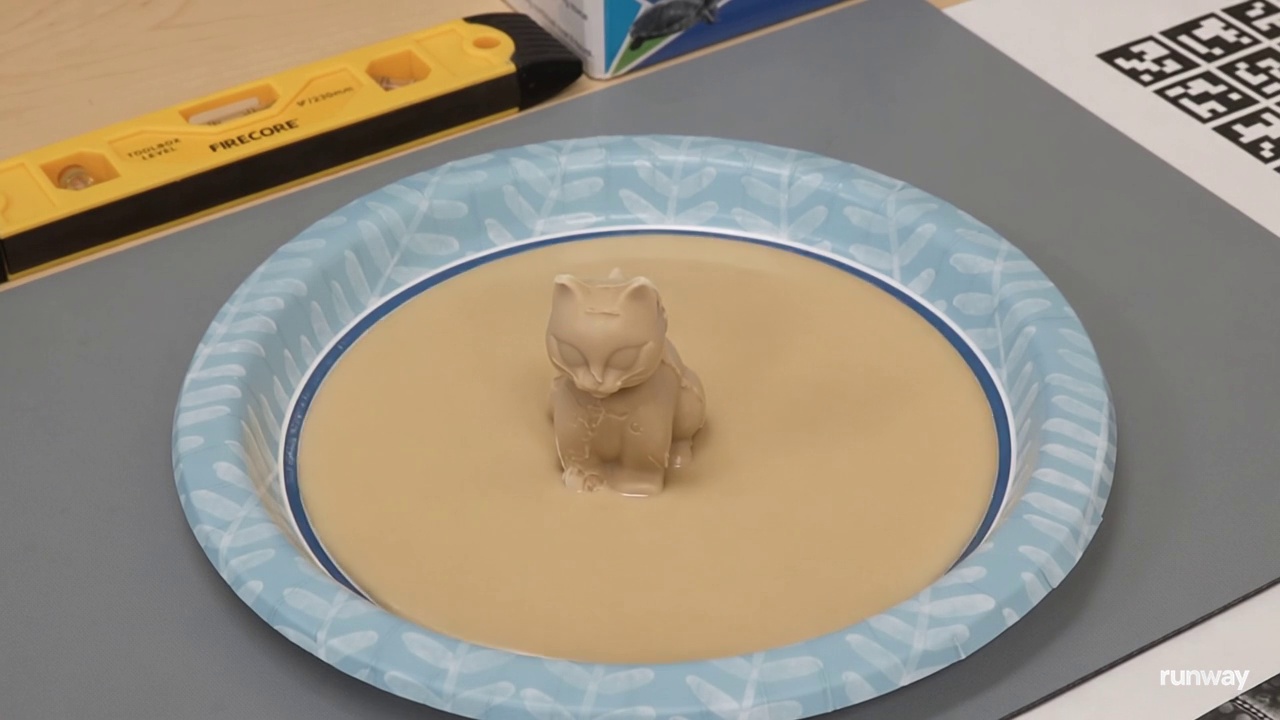}} &\frame{\includegraphics[width=0.2\textwidth]{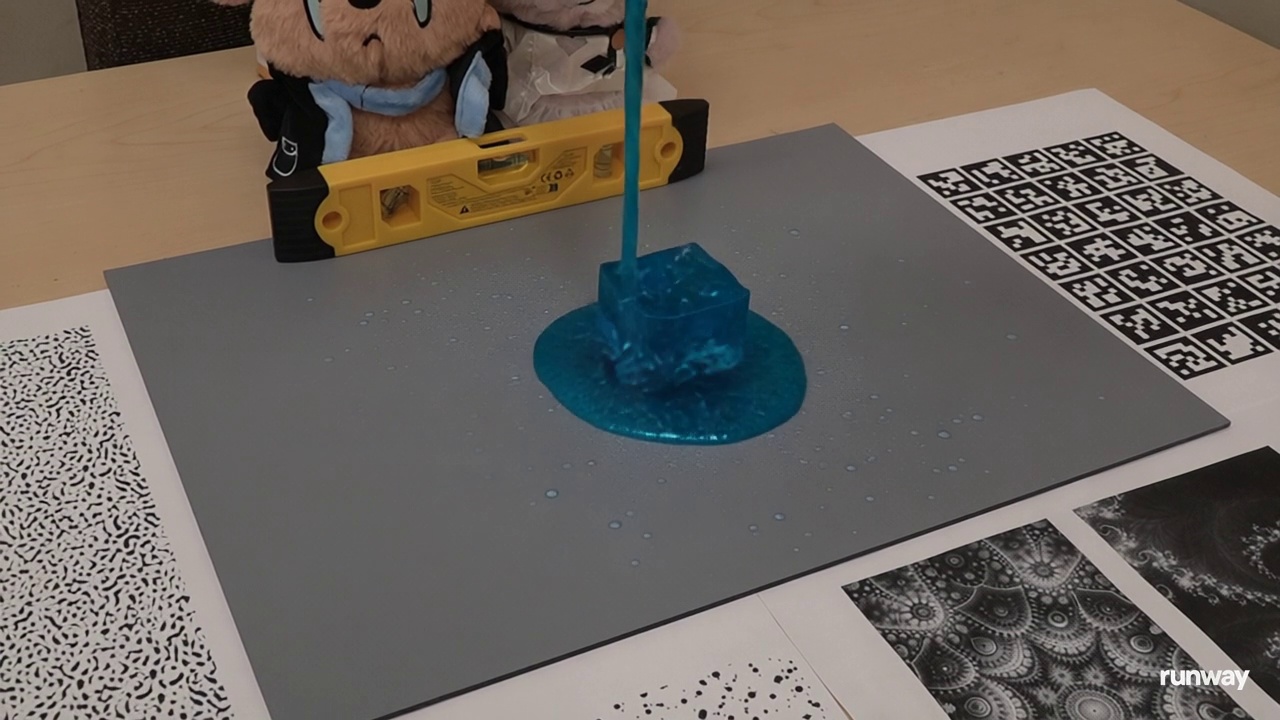}} &\frame{\includegraphics[width=0.2\textwidth]{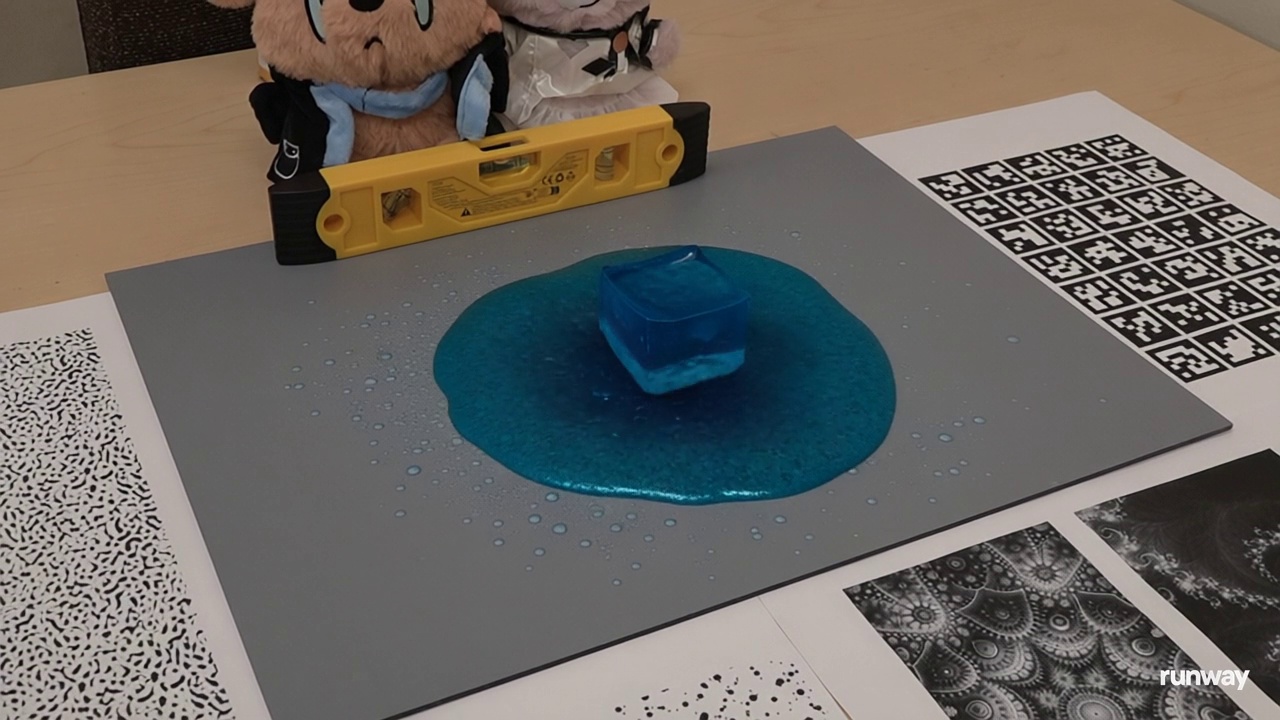}} &\frame{\includegraphics[width=0.2\textwidth]{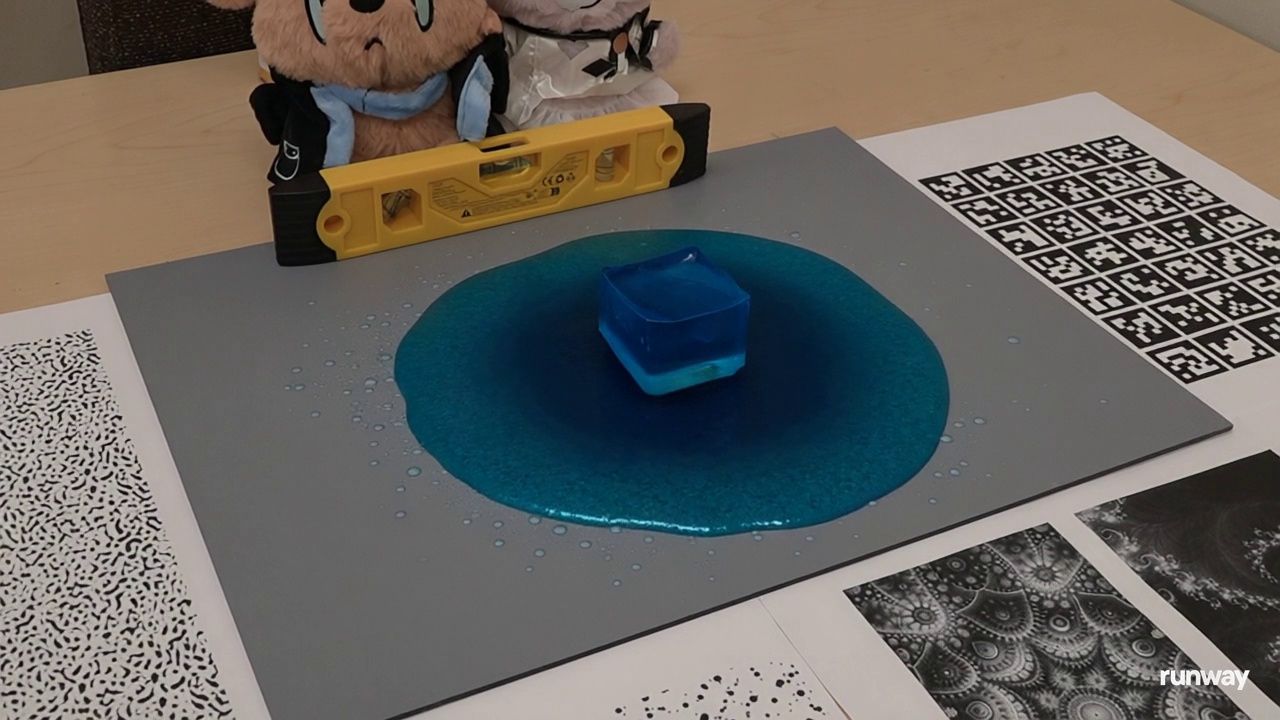}} \\

    \raisebox{2\normalbaselineskip}[0pt][0pt]{\rotatebox[origin=c]{90}{{CogVideoX\cite{yang2024cogvideox}}}} &\frame{\includegraphics[width=0.2\textwidth]{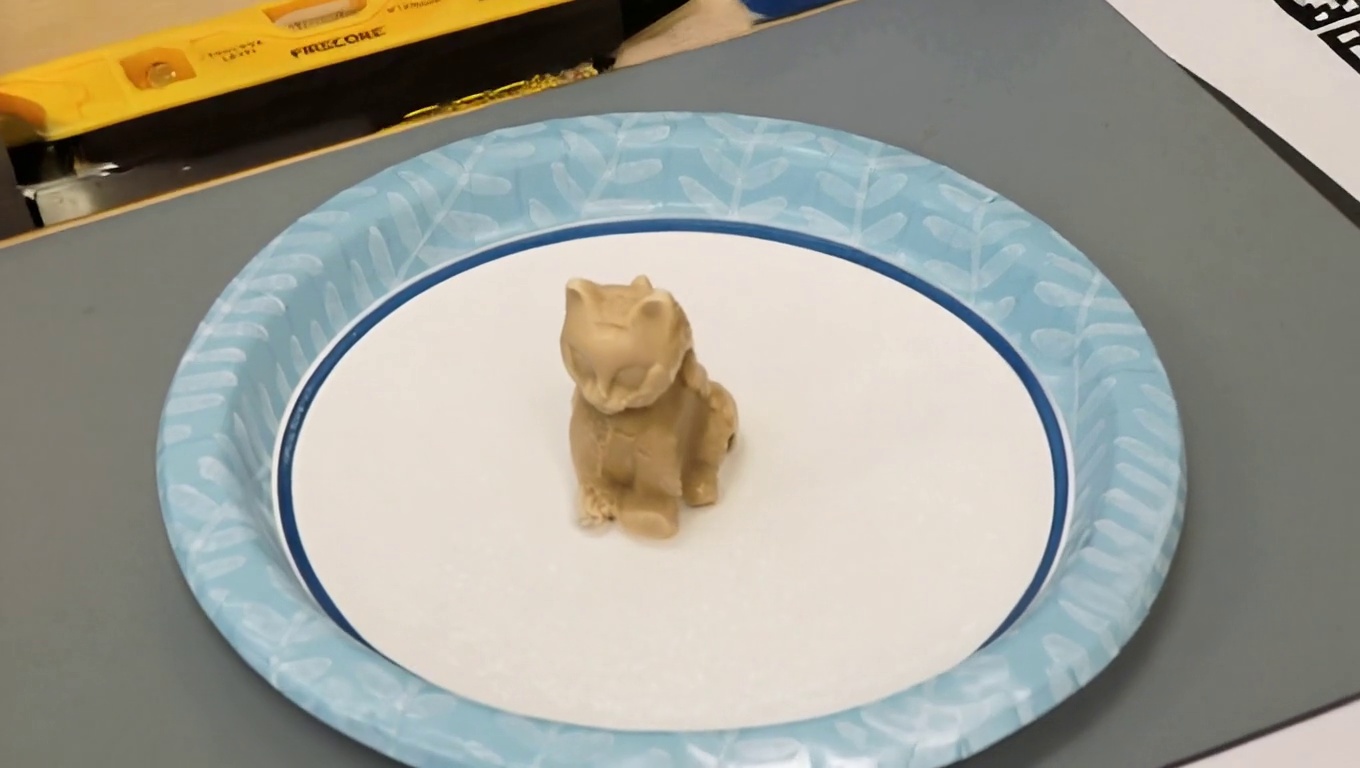}} &\frame{\includegraphics[width=0.2\textwidth]{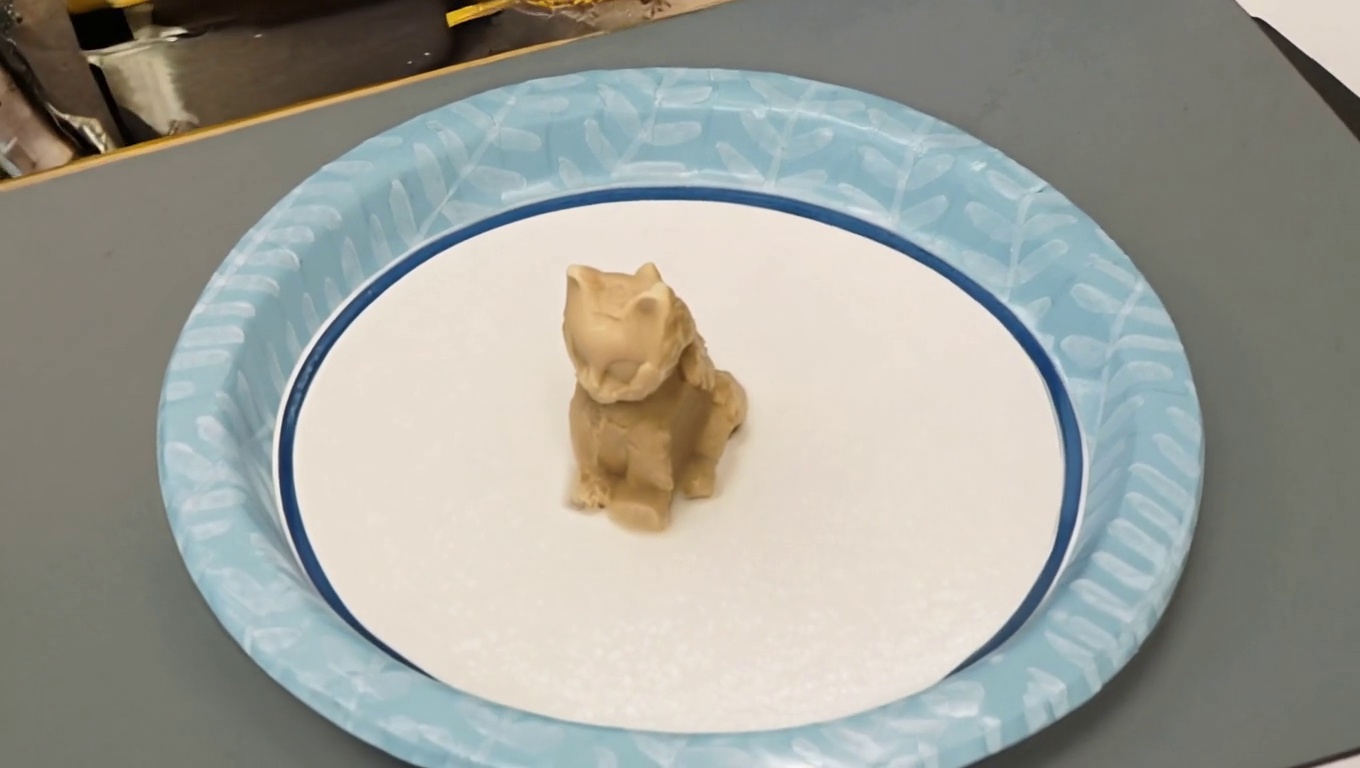}} &\frame{\includegraphics[width=0.2\textwidth]{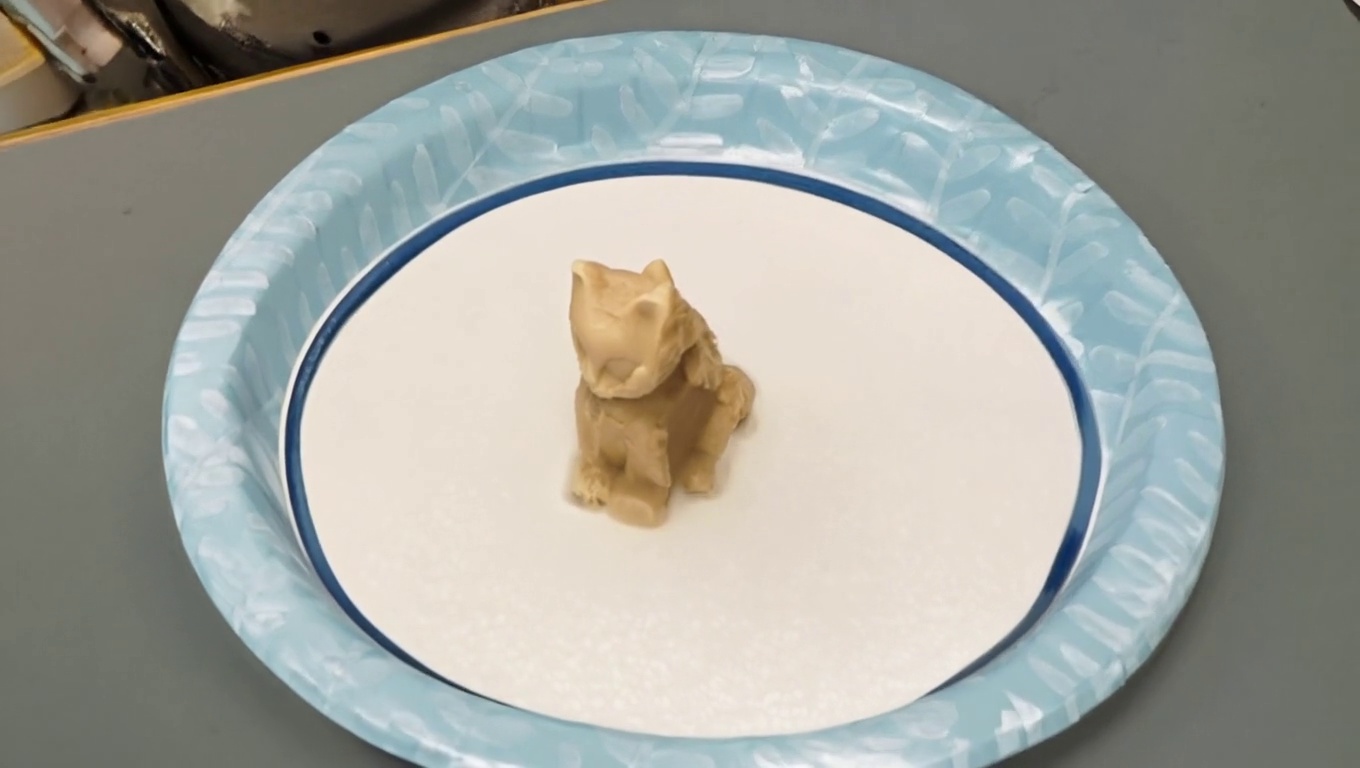}} &\frame{\includegraphics[width=0.2\textwidth]{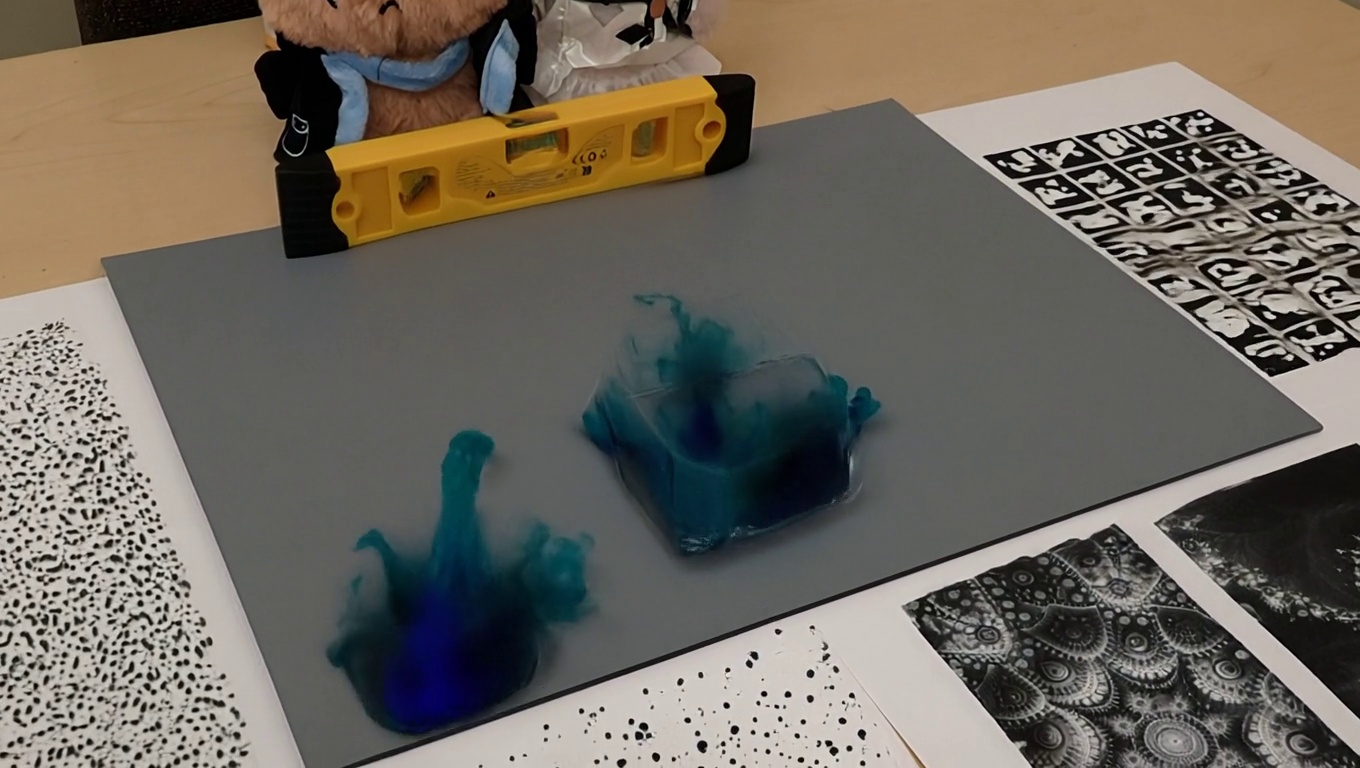}} &\frame{\includegraphics[width=0.2\textwidth]{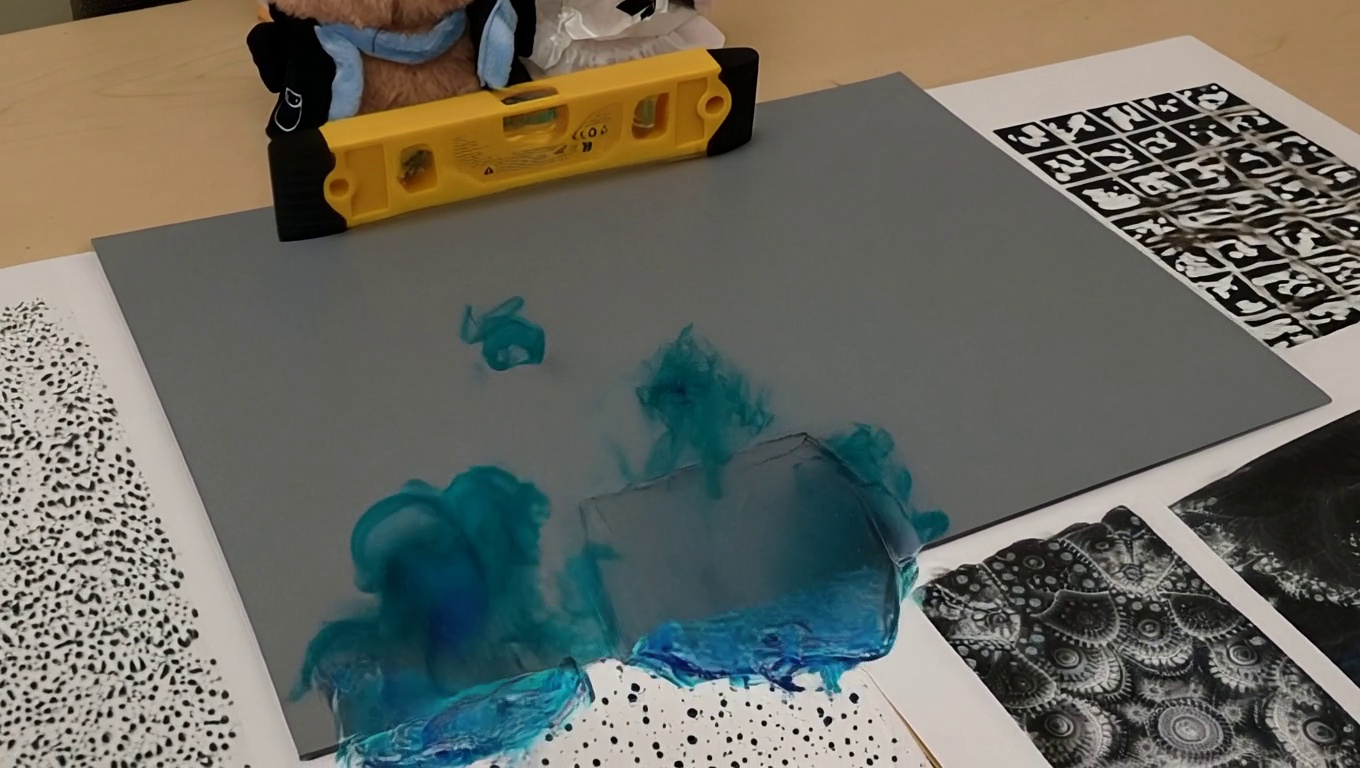}} &\frame{\includegraphics[width=0.2\textwidth]{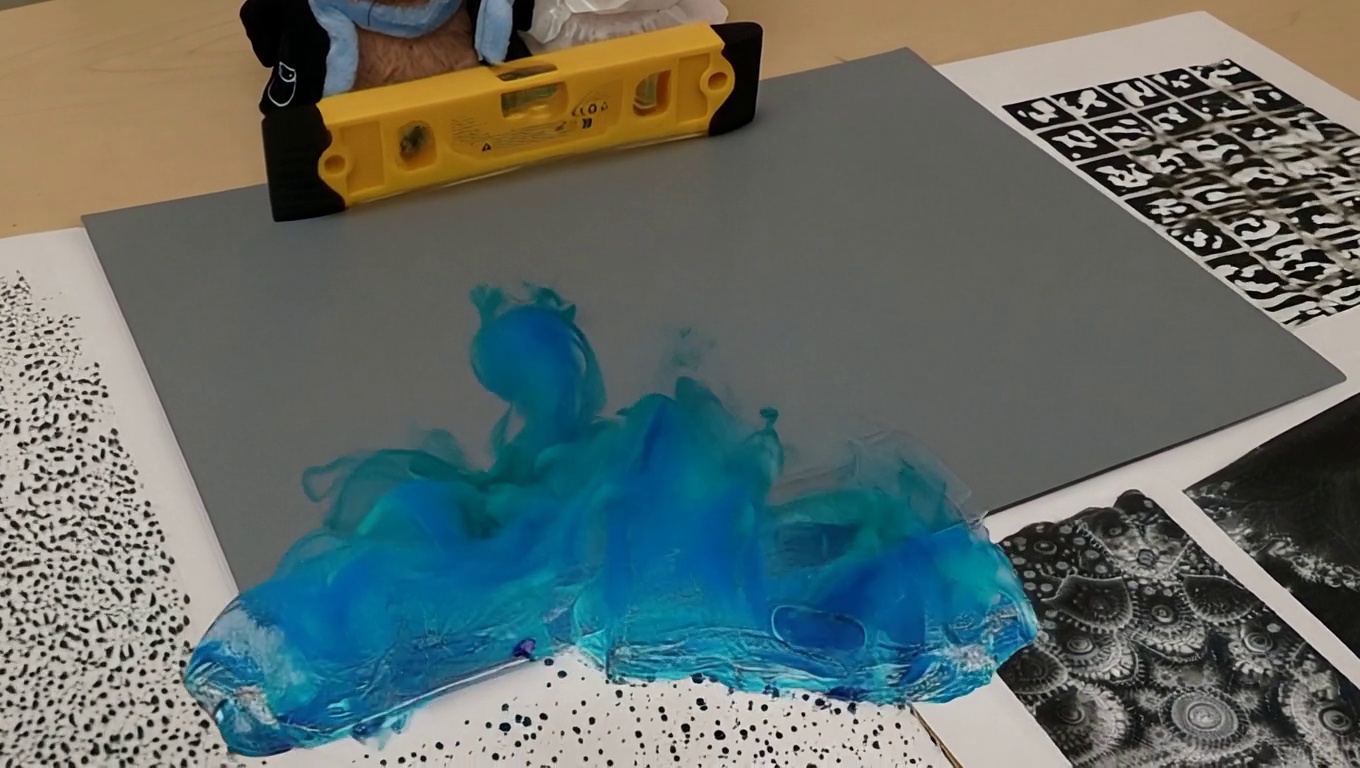}} \\

    \raisebox{2\normalbaselineskip}[0pt][0pt]{\rotatebox[origin=c]{90}{{Wan2.1\cite{wan21}}}} &\frame{\includegraphics[width=0.2\textwidth]{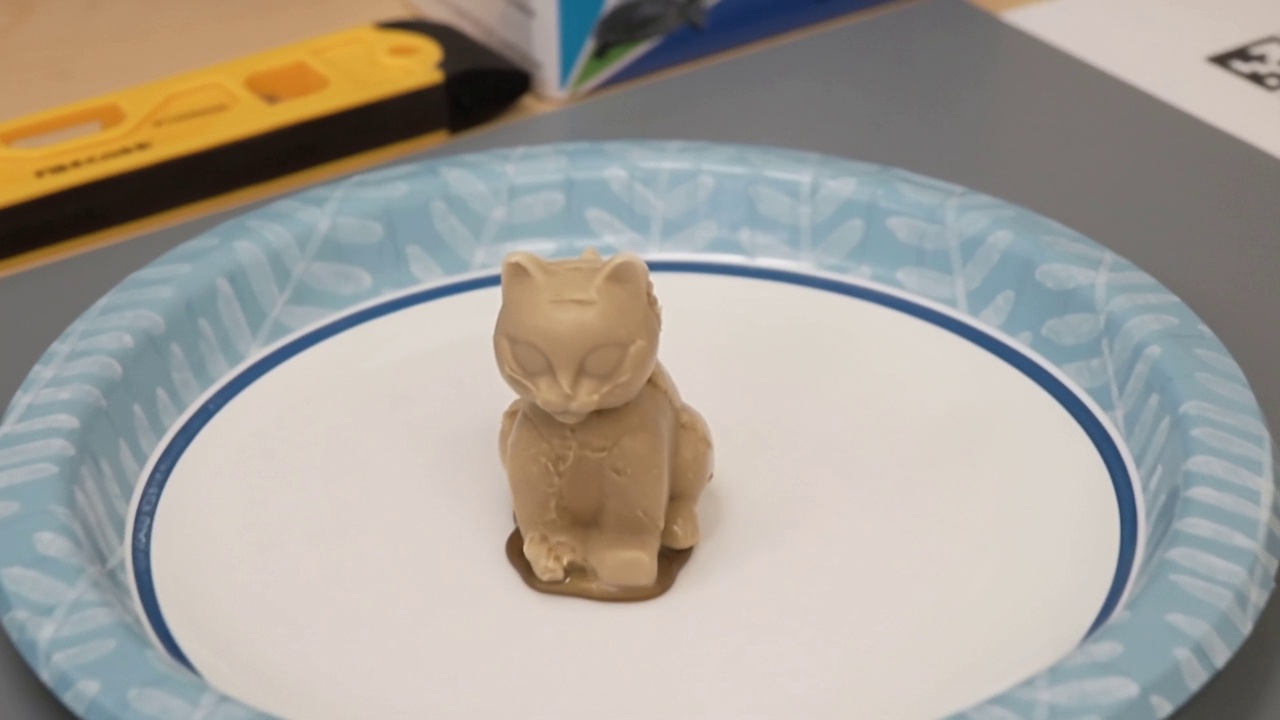}} &\frame{\includegraphics[width=0.2\textwidth]{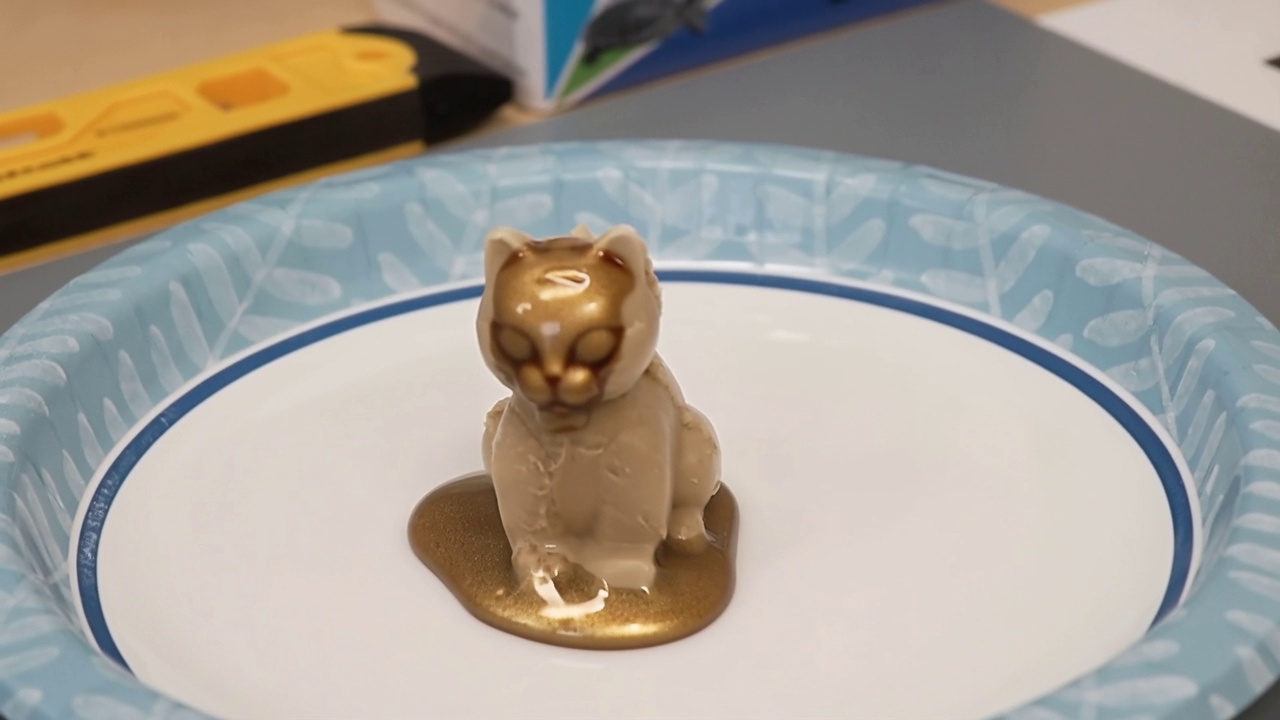}} &\frame{\includegraphics[width=0.2\textwidth]{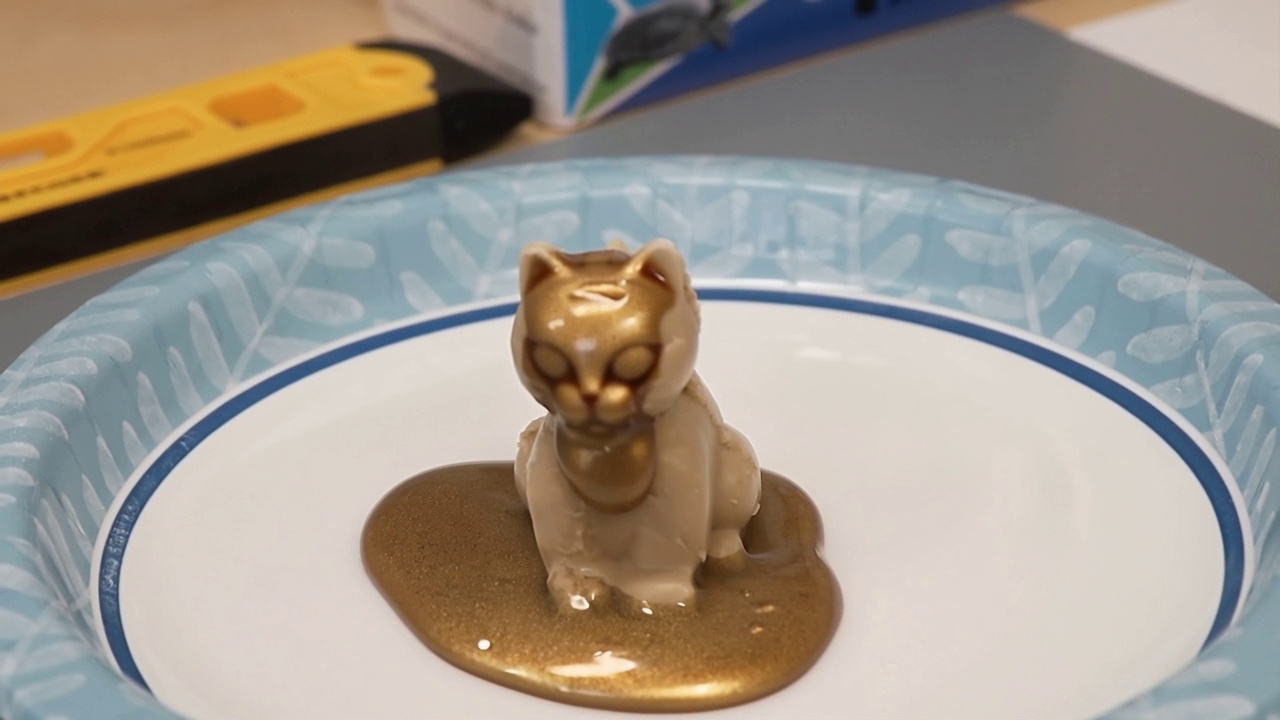}} &\frame{\includegraphics[width=0.2\textwidth]{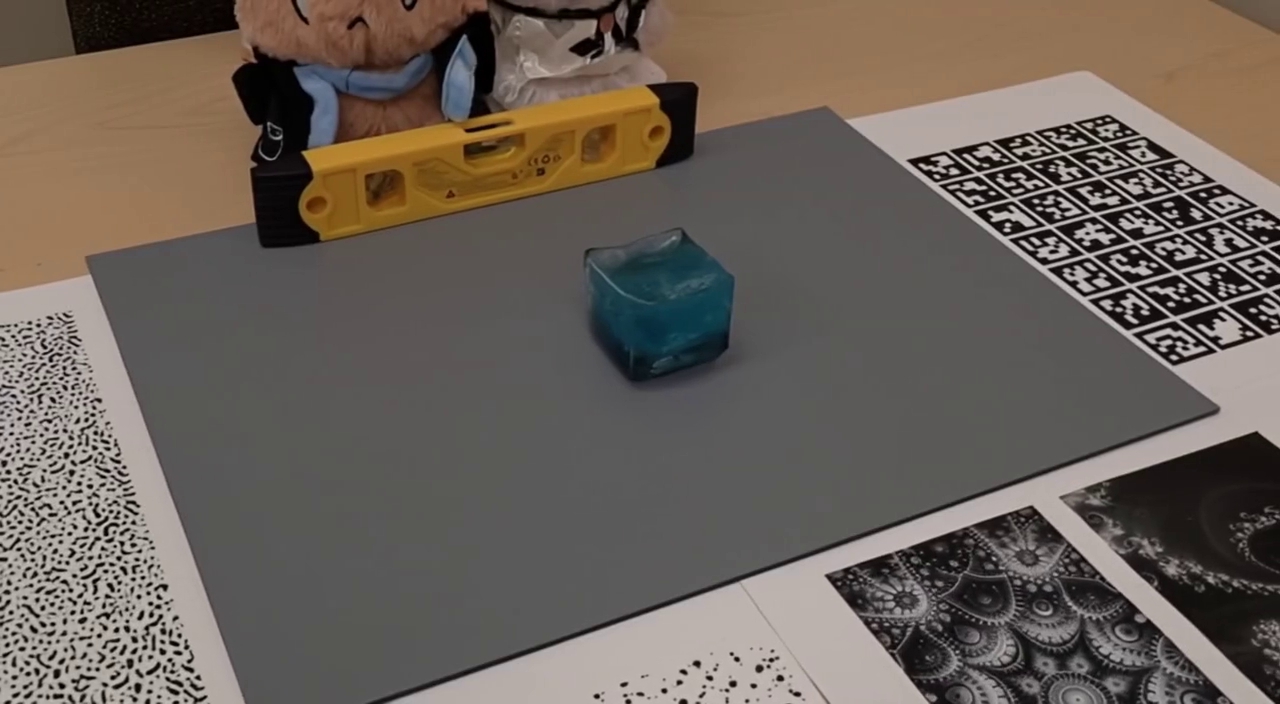}} &\frame{\includegraphics[width=0.2\textwidth]{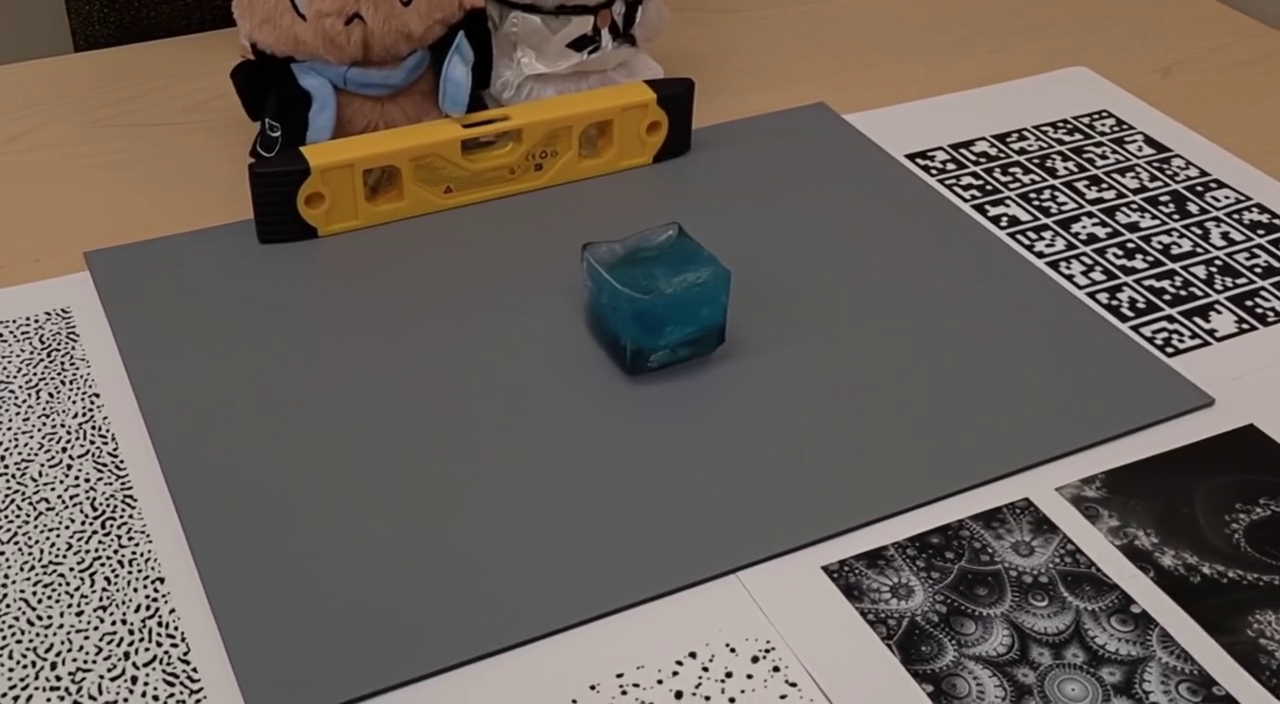}} &\frame{\includegraphics[width=0.2\textwidth]{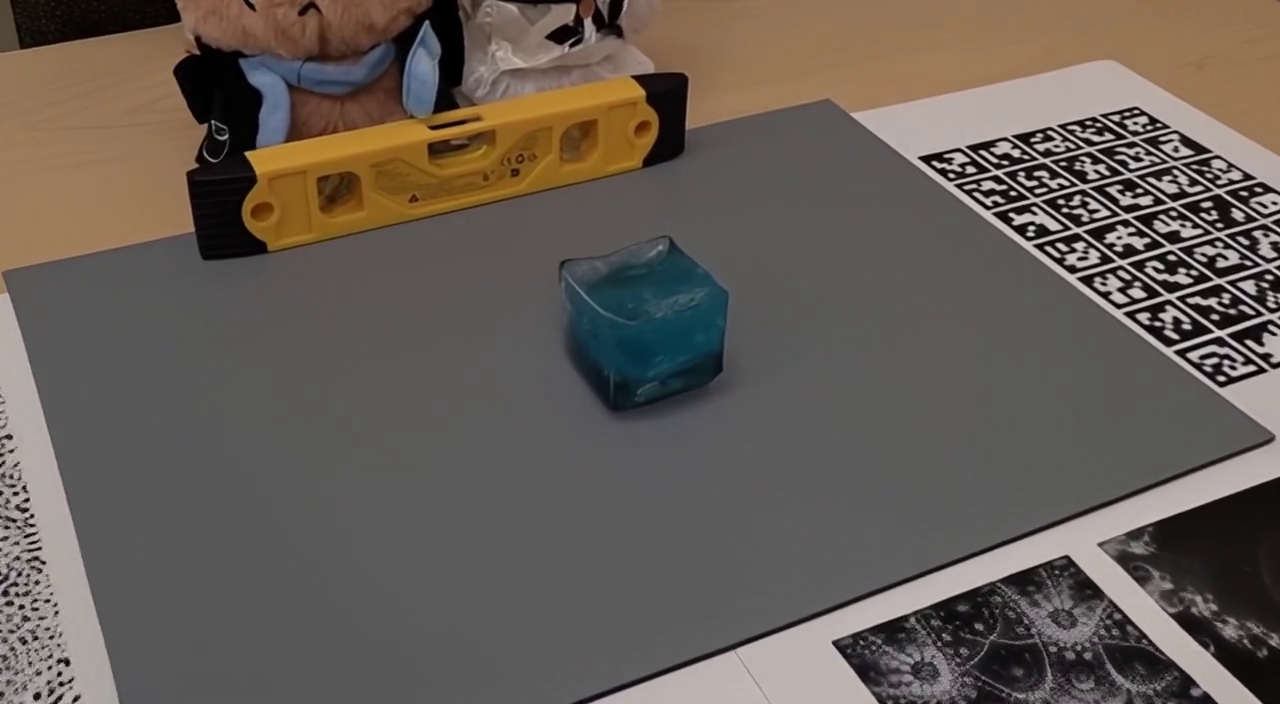}} \\

\raisebox{2\normalbaselineskip}[0pt][0pt]{\rotatebox[origin=c]{90}{{LTX~\cite{hacohen2024ltx}}}} &\frame{\includegraphics[height=0.11\textwidth, width=0.2\textwidth]{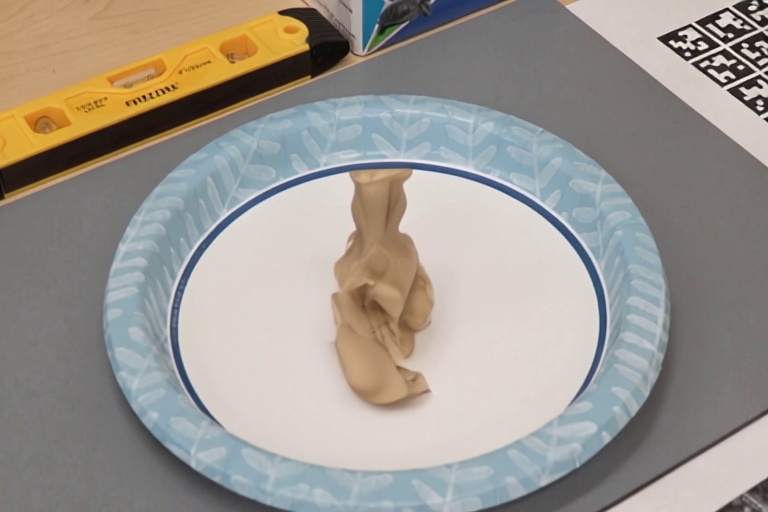}} &\frame{\includegraphics[height=0.11\textwidth, width=0.2\textwidth]{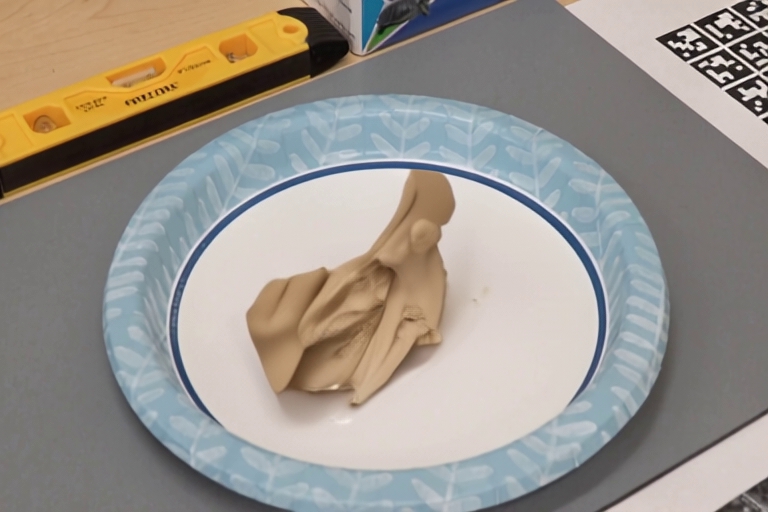}} &\frame{\includegraphics[height=0.11\textwidth, width=0.2\textwidth]{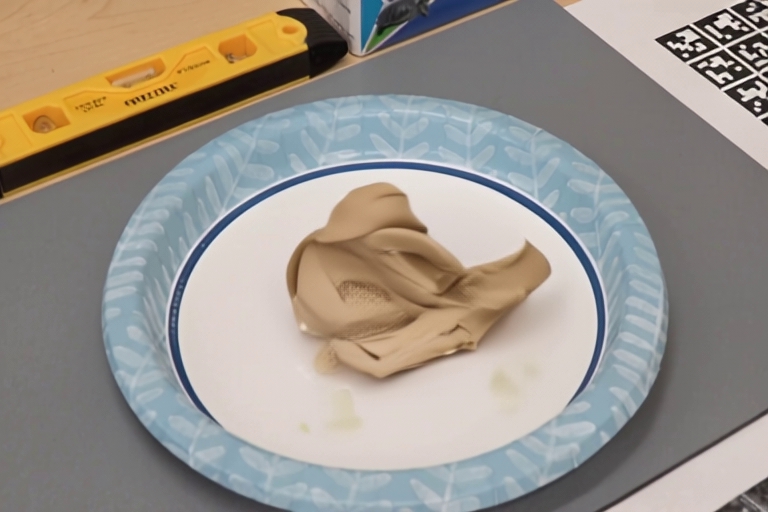}} &\frame{\includegraphics[width=0.2\textwidth]{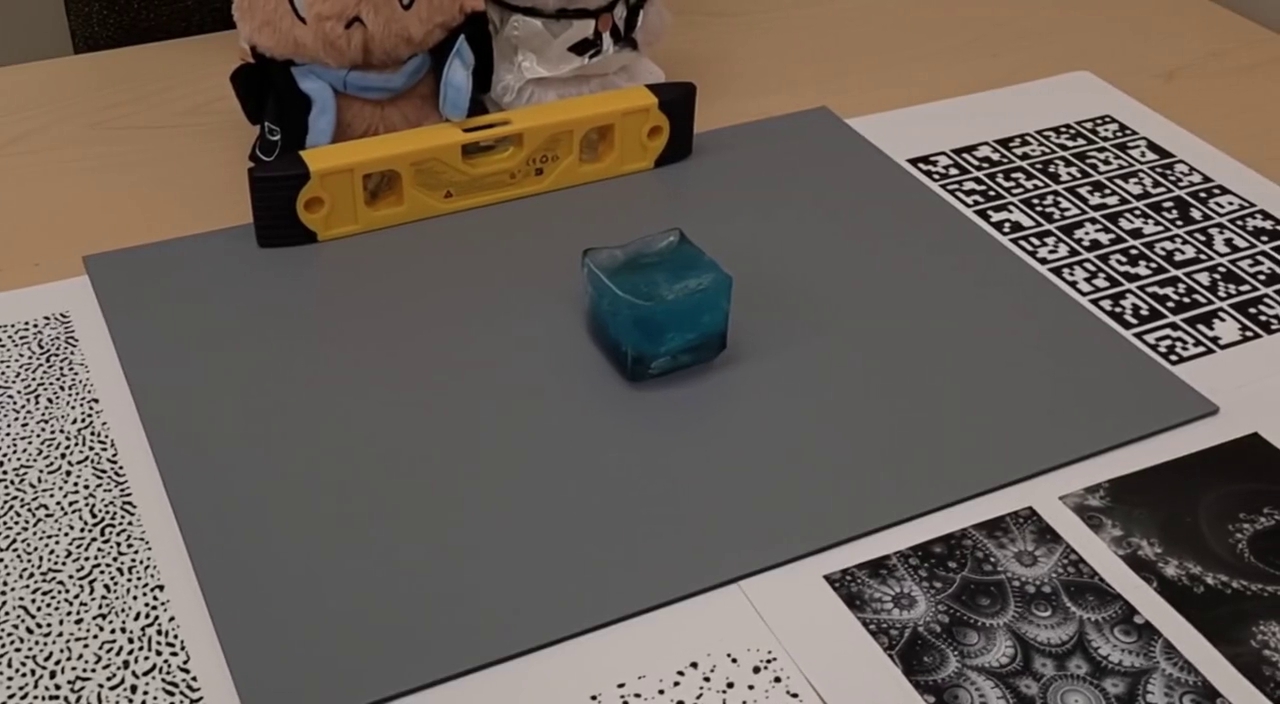}} &\frame{\includegraphics[width=0.2\textwidth]{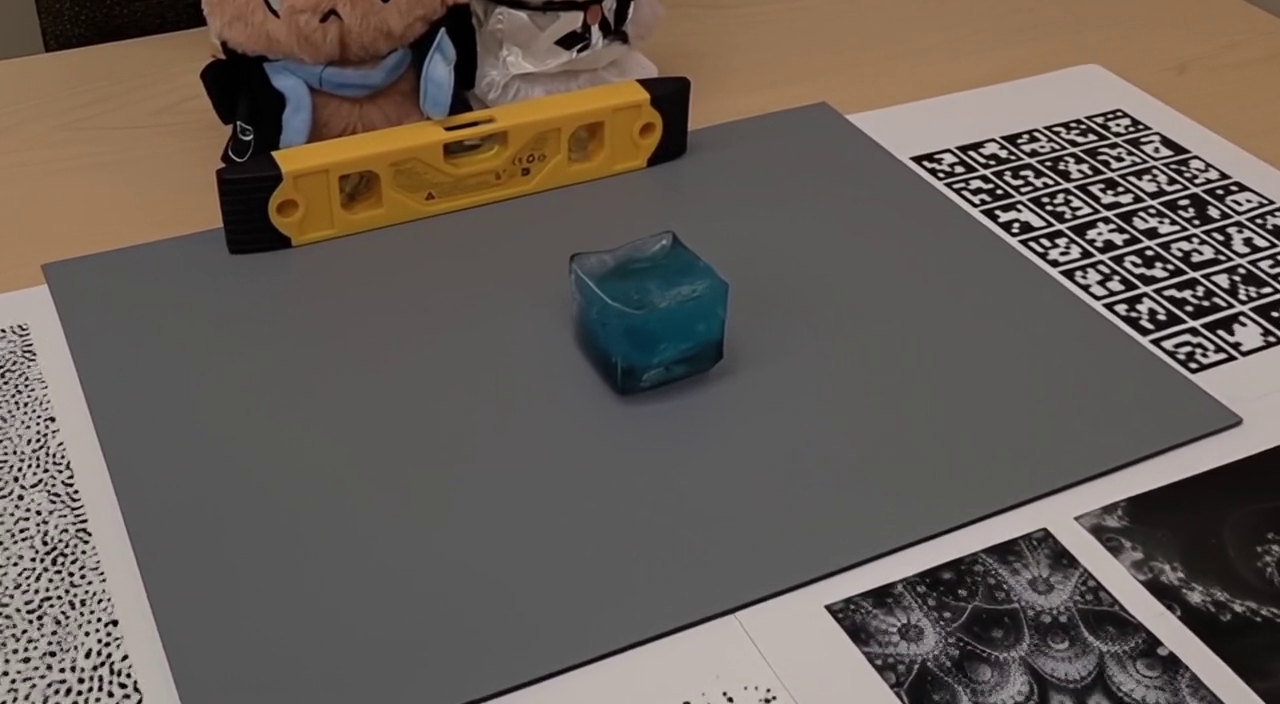}} &\frame{\includegraphics[width=0.2\textwidth]{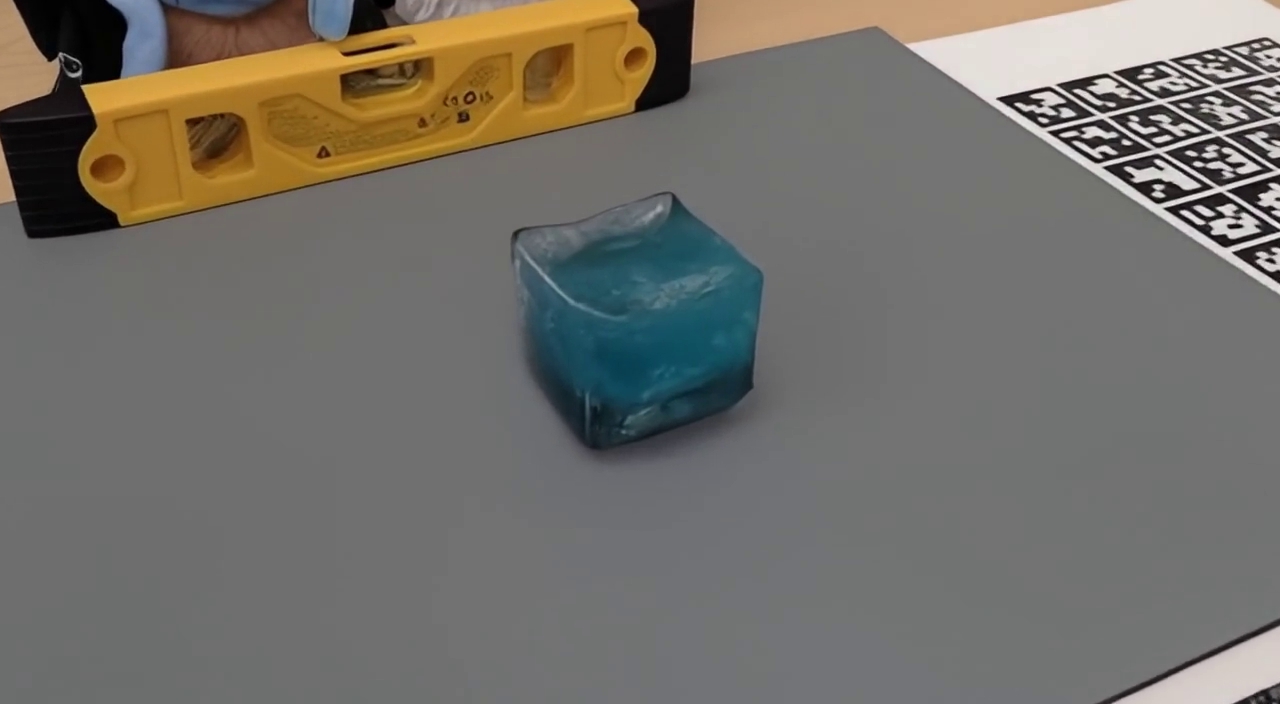}} \\

    & $t=10$ & $t=20$ & $t=30$ & $t=10$ & $t=20$ & $t=30$ \\
    \end{tabular}%
    }

    \caption{\qf{\textbf{Qualitative comparison of visual simulation.} The left and right columns depicts an ice cream or an ice cube melting solely due to bottom conduction. The first row is for real world reference. MELT produces realistic melting with consistent volume loss, stable geometry, and physically plausible flow. In contrast, video generation models exhibit artifacts such as mass violation, unrealistic deformations, and hallucinated forces; more importantly, their outputs lack temporally consistent evolution.}}
   
    \label{fig:qual_sim}
\end{figure*}

We evaluate MELT on forward simulation, inverse simulation, and physics-grounded image-to-video prediction. 
\subsection{Setup}
\paragraph{\textbf{Data collection.}}
We evaluate MELT on both synthetic and real-world datasets. Synthetic scenes are built in Blender with assets and PBR materials from online repositories~\cite{polyhaven}, rendered with Cycles, and assigned diverse physical parameters to generate varied thermo-mechanical behaviors. For real data, we capture \qf{four} melting scenes using ice cream models and dyed ice blocks; a static video provides 3D reconstruction via Gaussian splatting, and a DSLR timelapse records the melting process. Ground-truth masks are obtained with Grounded-SAM-2~\cite{ren2024grounded}.
\paragraph{\textbf{Baselines.}} 
To our knowledge, we are the first method capable of fully coupled thermo-mechanical simulation and rendering directly from real images or videos. Since our framework tackles two distinct challenges, we categorize our baseline comparisons accordingly. First, for the task of image-based forward simulation and generation, we compare against SOTA video generation models including Runway Gen-4~\cite{runway_gen4}, Kling 2.5 Turbo~\cite{kling_25_turbo}, CogVideoX~\cite{yang2024cogvideox}, LTX-Video~\cite{hacohen2024ltx} and Wan 2.1~\cite{wan21}—to evaluate visual realism and physical plausibility. Second, for the task of inverse physics and reconstruction, existing physical-twin frameworks~\cite{jiang2025phystwin,li2023pac,zhang2024physdreamer,lin2025omniphysgs} are unsuitable baselines as they handle only kinematic or elastic effects and omit thermodynamics. Consequently, we reimplement Augmented-MPM~\cite{stomakhin2014augmented} as the baseline to evaluate our model's accuracy in recovering thermal parameters and simulating thermomechanics.

\begin{figure}[t]  
    \centering\setlength{\tabcolsep}{0.1em}
    \resizebox{1.0\linewidth}{!}{%
    \begin{tabular}{@{}lcccc|cc@{}}

    & \multicolumn{4}{c|}{Reconstruction} & \multicolumn{2}{c}{Future Prediction} \\
    
    \raisebox{2.5\normalbaselineskip}[0pt][0pt]{\rotatebox[origin=c]{90}{{GT Frame}}} &\frame{\includegraphics[width=0.2\textwidth]{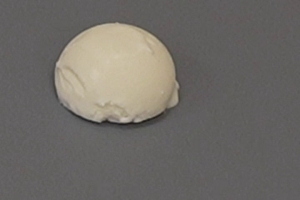}} &\frame{\includegraphics[width=0.2\textwidth]{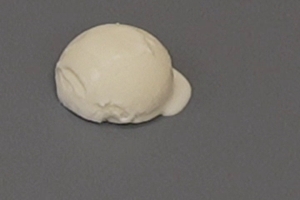}} &\frame{\includegraphics[width=0.2\textwidth]{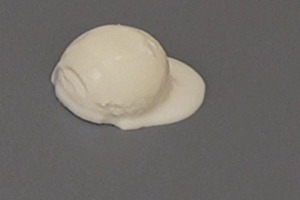}} &\frame{\includegraphics[width=0.2\textwidth]{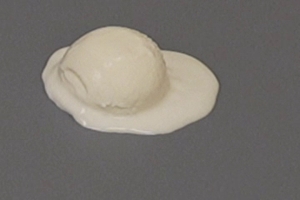}} &\frame{\includegraphics[width=0.2\textwidth]{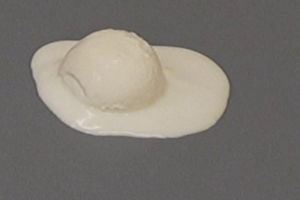}} &\frame{\includegraphics[width=0.2\textwidth]{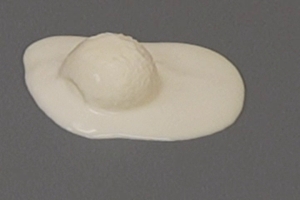}} \\

     \raisebox{2.5\normalbaselineskip}[0pt][0pt]{\rotatebox[origin=c]{90}{{Ours Frame}}} &\frame{\includegraphics[width=0.2\textwidth]{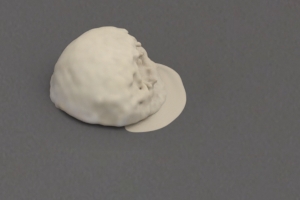}} &\frame{\includegraphics[width=0.2\textwidth]{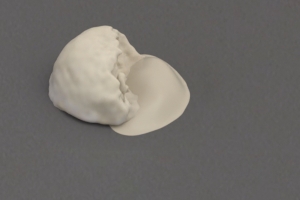}} &\frame{\includegraphics[width=0.2\textwidth]{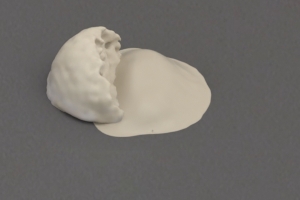}} &\frame{\includegraphics[width=0.2\textwidth]{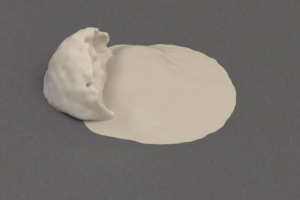}} &\frame{\includegraphics[width=0.2\textwidth]{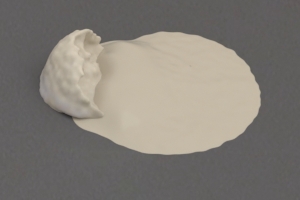}} &\frame{\includegraphics[width=0.2\textwidth]{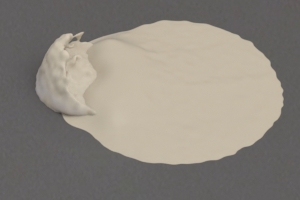}}\\

    \raisebox{2.5\normalbaselineskip}[0pt][0pt]{\rotatebox[origin=c]{90}{{GT Mask}}} &\frame{\includegraphics[width=0.2\textwidth]{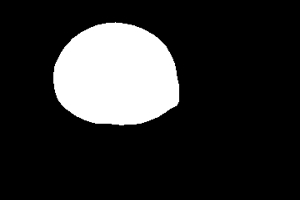}} &\frame{\includegraphics[width=0.2\textwidth]{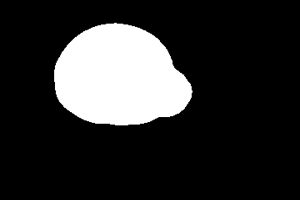}} &\frame{\includegraphics[width=0.2\textwidth]{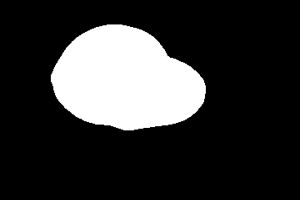}} &\frame{\includegraphics[width=0.2\textwidth]{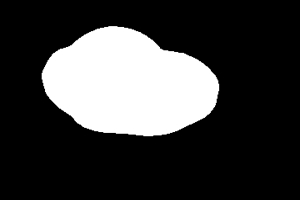}} &\frame{\includegraphics[width=0.2\textwidth]{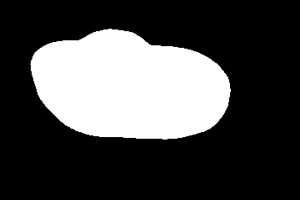}} &\frame{\includegraphics[width=0.2\textwidth]{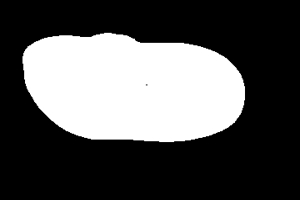}} \\

    \raisebox{2.5\normalbaselineskip}[0pt][0pt]{\rotatebox[origin=c]{90}{{Ours Mask}}} &\frame{\includegraphics[width=0.2\textwidth]{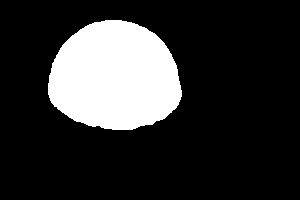}} &\frame{\includegraphics[width=0.2\textwidth]{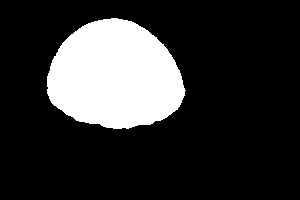}} &\frame{\includegraphics[width=0.2\textwidth]{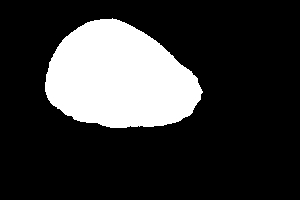}} &\frame{\includegraphics[width=0.2\textwidth]{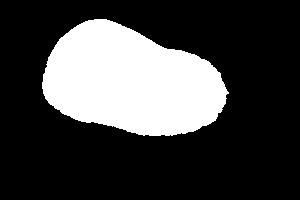}} &\frame{\includegraphics[width=0.2\textwidth]{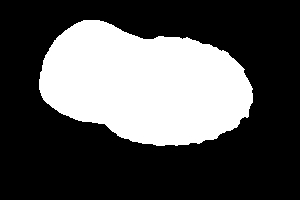}} &\frame{\includegraphics[width=0.2\textwidth]{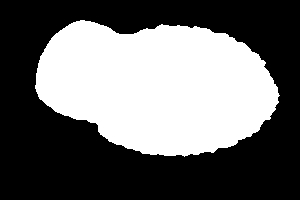}}  \\

    & $t=0 \min$ & $t=6\min$ & $t=12\min$ & $t=18\min$ & $t=24\min$ & $t=30\min$ \\[0.2em]

    \end{tabular}%
    }
   
    \caption{\bf Qualitative results of real-world reconstruction.} 
   
    \label{fig:inverse_simulation_real_1}
    \vspace{-1em}
\end{figure}

\subsection{Forward Simulation Results}
\paragraph{\textbf{Thermo-Mechanical Variations.}}
Fig.~\ref{fig:diverse_mat_env} illustrates MELT’s ability to model diverse heat-transfer and phase-transition behaviors under varying materials and boundary conditions.
In Fig.~\ref{fig:diverse_mat_env} (a), the same Stanford Bunny is assigned chocolate, ice cream, and ice properties. Despite identical ambient conditions, the simulator reproduces distinct transitions—chocolate solidifying, ice cream melting into a high-viscosity fluid, and ice becoming a low-viscosity liquid.
In Fig.~\ref{fig:diverse_mat_env} (b), the material is fixed while the heating environment varies. Bottom heating and two radiative setups produce clearly different melt initiation points and flow directions, consistent with the location and type of the heat source.
Please refer to the supplementary material for more diverse simulations.
These results demonstrate MELT’s ability to capture realistic thermo-mechanical coupling across a wide range of materials and environmental conditions.

\begin{figure}[t]
    \centering
    \begin{minipage}{1.0\columnwidth}
        \centering
        \begin{subfigure}[t]{0.42\linewidth}
            \centering
            \includegraphics[width=\linewidth]{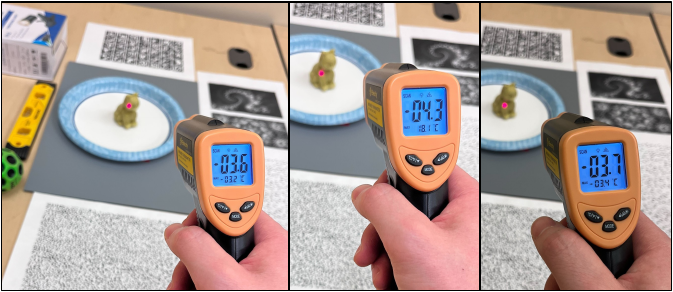}
            \caption{Real world temperature}
            \label{fig:measurement}
        \end{subfigure}
        \hfill
        \begin{subfigure}[t]{0.55\linewidth}
            \centering
            \includegraphics[width=\linewidth]{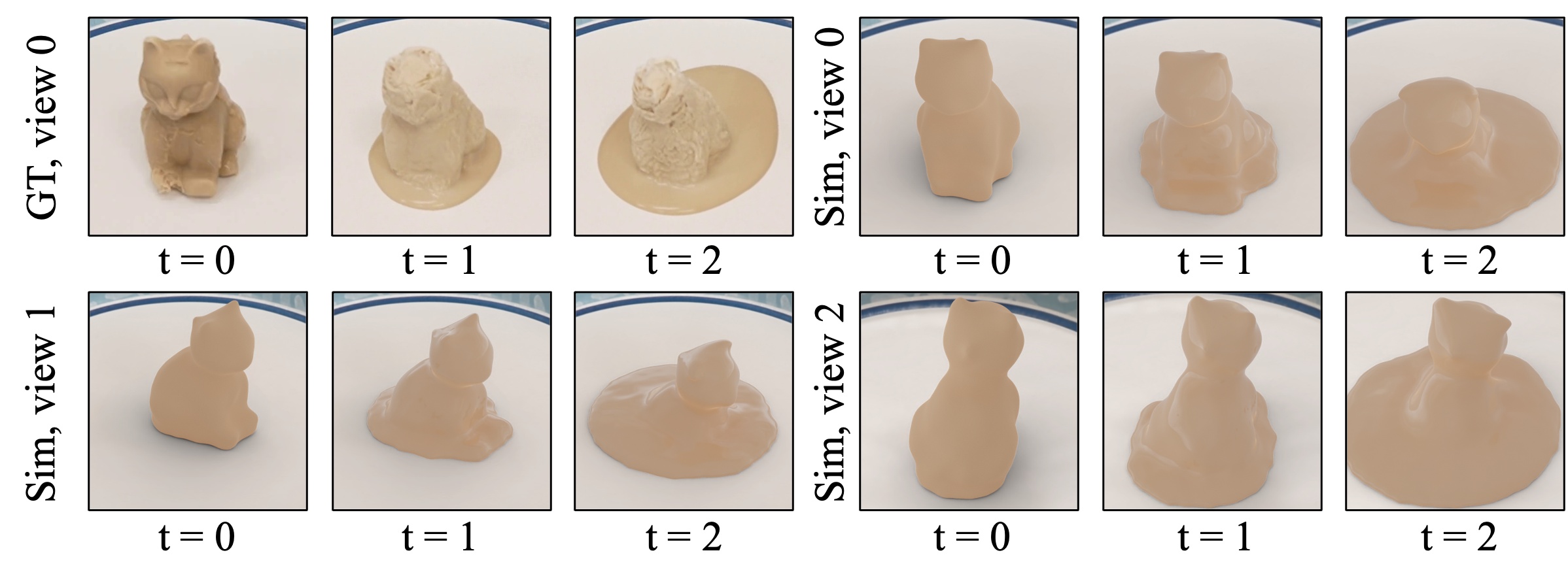}
            \caption{Zoom-in and multi-view consistent generation}
            \label{fig:kitty_multiview}
        \end{subfigure}
    \end{minipage}

    \caption{\qf{\subref{fig:measurement} We utilize an infrared thermometer to measure the real-world surface temperature of the melting ice cream. \subref{fig:kitty_multiview} Zoomed-in and multi-view renderings demonstrate that our method produces highly consistent and realistic 3D dynamics.} }
    \label{fig:kitty}
\end{figure}

\paragraph{\textbf{Physics–Grounded Image-to-Video.}}
We apply MELT’s forward simulation and rendering directly to real-world images. As shown in Fig.~\ref{fig:qual_sim}, recent video generators lack thermodynamic grounding and show physical inconsistencies, while MELT preserves both visual fidelity and physical plausibility. By modeling thermo-mechanical coupling, it captures mass loss, deformation, and phase-transition dynamics with temporally consistent, physically grounded predictions. \qf{Moreover, our method supports rendering from arbitrary views while maintaining 3D consistency (Fig.~\ref{fig:kitty_multiview}).}

\begin{table}[t]\footnotesize
\centering
\caption{\qf{{\bf Quantitative results on image-space inverse physics.} Our method achieves near-perfect reconstruction IoU on synthetic data and strong performance on real videos. The comparison with baseline Augmented-MPM~\cite{stomakhin2014augmented} ($\uparrow$ indicates higher is better) further demonstrates the effectiveness of our realistic boundary modeling and the reliability of our inverse physics.}}
\setlength{\tabcolsep}{4pt} 
\begin{tabular}{lcccc} 
\specialrule{.15em}{.1em}{.1em}
& \multicolumn{2}{c}{\textbf{Reconstruction Frames} $\uparrow$} & \multicolumn{2}{c}{\textbf{Future Frames} $\uparrow$} \\
\cmidrule(lr){2-3} \cmidrule(lr){4-5}
\textbf{Data} & \textbf{Baseline} & \textbf{Ours} & \textbf{Baseline} & \textbf{Ours} \\
\midrule
Synthetic Data & - & 97.7\% & - & 96.4\%\\
Ice cube & 84.2\% & \textbf{86.4\%} & 64.0\% & \textbf{72.9\%} \\
Ice cream hemisphere & 68.0\% & \textbf{88.3\%} & 43.5\% & \textbf{73.3\%}\\
Ice cream cube & 84.4\% & \textbf{87.1\%} & 75.3\% & \textbf{83.1\%}\\
Ice cream kitty-shaped & 78.9\% & \textbf{87.3\%} & 52.9\% & \textbf{73.0\%}\\
\specialrule{.1em}{.05em}{.05em}
\end{tabular}

\label{table:maskiou}
\vspace{-0.5em}
\end{table}

\begin{table}[t]\footnotesize
\centering
\caption{{\bf Quantitative results on physical parameter estimation via inverse physics.}~MELT estimates initial temperature with high accuracy, while larger errors in other parameters reflect inherent ill-posedness—different combinations of latent heat, viscosity, and heat-transfer coefficients can produce similar melting behavior. A detailed analysis of this parameter ambiguity is provided in the supplementary material. Except for temperature, absolute errors are in normalized simulation units.} 
\setlength{\tabcolsep}{3pt}

\begin{tabular}{lcc}
\specialrule{.15em}{.1em}{.1em}
\textbf{Params} & \textbf{Absolute Error} & \textbf{Relative Error}  \\
\midrule
Initial Temperature & 8.85K& 3.54\%\\
Latent heat & 0.0019 & 39.62\%\\
Viscosity & 0.53& 26.27\% \\
Bottom heat coefficient & 47.17 & 23.58\%  \\
\specialrule{.1em}{.05em}{.05em}
\end{tabular}

\label{table:inverse_error}
\end{table} 
\vspace{-1.5em}

\subsection{Inverse Simulation Results}

\paragraph{\textbf{Experimental Settings.}}
We evaluate the inverse framework on both synthetic and real-world data.
{\bf Synthetic benchmark}: we generate 15 scenes where $\sim$80k-particle objects melt over 2,400 simulation steps ($\Delta t = 2\times10^{-4}$s), randomizing geometry and physical parameters (Young’s modulus $E$, thermal conductivity $\kappa$, and boundary conditions). 
{\bf Real-world data:}~since melting occurs over long durations ($\approx$45 minutes), captured videos are temporally downsampled to 15 keyframes for alignment. In both settings, the first 10 frames are used for inverse reconstruction, and the remaining 5 frames evaluate temporal extrapolation and future prediction. Note that inverse thermal physics in real scenes is challenging because melting evolves slowly, making each frame represent minutes of accumulated physical change that must be accurately explained.

\paragraph{\textbf{Evaluation on Synthetic Data.}}
The goal is to estimate four unknown parameters: initial temperature $\theta^0$, bottom heat transfer coefficient $h_{\text{bot}}$, viscosity $\mu$, and latent heat $L$.
We evaluate performance at two levels. Geometrically, we use Mean Intersection over Union (mIoU) to measure visual alignment. As shown in Tab.~\ref{table:maskiou}, the method achieves high mIoU for both reconstruction and future prediction, indicating strong temporal consistency. 
We assess physics parameter recovery accuracy using relative and absolute errors (Tab.~\ref{table:inverse_error}).  The low errors confirm that our method identifies the underlying thermodynamic properties rather than overfitting to visual appearance.  

\paragraph{\textbf{Evaluation on Real-world Data.}}
We further validate our framework on real-world captures. The mIoU results in Tab.~\ref{table:maskiou} demonstrate that our inverse framework achieves high-quality reconstruction and prediction. To complement mask-based metrics, we also measure appearance quality on object-centered crops across our real scenes, obtaining an RGB PSNR of $21.78$\,dB and SSIM of $0.824$ for future prediction. We additionally compare with gradient-based optimization in the supplementary material: it remains near its initialization and yields sub-optimal fits, supporting our derivative-free design. To further validate our contributions to the simulation framework, we compare our approach against the Augmented-MPM baseline~\cite{stomakhin2014augmented}.

Qualitatively, as shown in Fig.~\ref{fig:inverse_simulation_real_1}, our simulations closely match real-world melting behaviors with accurate timing. We observe minor divergences in late-stage liquid flow primarily because the reconstructed supporting surface is perfectly flat, unlike the slightly uneven real-world surface---highlighting the extreme sensitivity of fluid dynamics to geometric accuracy. Consequently, the optimization plateaus rather than achieving perfect alignment, reflecting the inherent limits of unmodeled dynamics. Nonetheless, the stable convergence and high final mIoU confirm that MELT successfully captures the dominant thermo-mechanical behaviors in real scenes. 

To verify the accuracy of the recovered physical parameters, we measured the real-world surface temperature of the melting object using an infrared thermometer (Fig.~\ref{fig:measurement}). For the kitty-shaped ice cream, MELT estimates an initial temperature of $-5.51^\circ \mathrm{C}$ ($22.08^\circ \mathrm{F}$), which aligns closely with our real-world measurement of $-3.87^\circ\mathrm{C}$ ($25.0^\circ \mathrm{F}$).
For more qualitative results, quantitative analysis, and ablation study, please see the supplementary.

\paragraph{\textbf{Computational Cost.}}
All experiments run on a single RTX 4090 GPU (24\,GB). MPM simulation takes $\sim$0.6\,s per frame, rendering at $1024^2$ resolution takes $\sim$4.3\,s per frame, and CMA-ES optimization converges in $\sim$18 minutes.

\section{Conclusions}
\label{sec:conclusion}
We introduced MELT, the first framework to couple real-world visual input with high-fidelity thermo-mechanical simulation and inverse physics. In addition to unifying light, mechanical, and heat simulation and inversion, MELT adds a key capability in thermo-mechanical modeling: physically grounded boundary conditions that unify radiation, convection, and conduction, enabling realistic thermal interactions directly from images. 
\noindent{\textbf{Limitations.}} 
MELT’s forward simulation currently omits higher-order interface effects (e.g., Marangoni flows), and the inverse process assumes homogeneous materials, which may limit accuracy for highly heterogeneous objects and ambient conditions. Meanwhile, single-view mask supervision in our inverse framework remains ill-posed in certain cases. \qf{In addition, local surface-BRDF absorption is lumped into a single emissivity coefficient, and ambient radiative exchange with the surrounding environment is not separately modeled; both are small relative to convection in our scenes but may matter elsewhere.}

{
    \small
    \bibliographystyle{ieeenat_fullname}
    \bibliography{main}
}

\clearpage
\setcounter{page}{1}
\renewcommand{\thesection}{\Alph{section}}
\setcounter{section}{0} 
\maketitlesupplementary

\section{Overview}
\label{sec:overview}
In this supplementary material, we provide additional details of the MELT framework. Section~\ref{sec: method_detail} elaborates on the technical implementation, and Section \ref{sec:detail_result_quan} and~\ref{sec:detail_result_qual} present extensive quantitative and qualitative results.

\section{Technical Details of Methods}
\label{sec: method_detail}
Table~\ref{tab:units} summarizes the physical symbols used in the main paper together with their SI units.
\paragraph{Normalized units.} Simulations run in normalized units, where lengths are scaled to the unit-cube domain, time to the simulation clock, and the specific heat capacity is set to $c=1$. Only temperatures are kept in Kelvin. Normalization changes only units as melting depends on heat terms relative to $c$, so a literature value of $c$ can recovers SI values--energies scale by $c\,\ell^3$, heat-transfer coefficients and radiative fluxes by $c\,\ell/\tau$, and the latent-heat threshold $L$, an energy per particle, by $c/m_p$ to obtain J/kg, where $\ell$ and $\tau$ are the length and time scales and $m_p$ is the particle mass. Viscosity remains an effective quantity, since a keyframe simulates far less flow time than it represents. 
\begin{table}[ht]\footnotesize
\centering
\caption{\qf{{\bf Physical symbols and SI units} used throughout the main paper (Eqs.~1--4 and the constitutive models).}}
\setlength{\tabcolsep}{4pt}
\begin{tabular}{lll}
\toprule
\textbf{Symbol} & \textbf{Description} & \textbf{Unit} \\
\midrule
$\rho$ & density & $\mathrm{kg/m^3}$ \\
$\mathbf{v}$ & velocity & $\mathrm{m/s}$ \\
$\mathbf{g}$ & gravitational acceleration & $\mathrm{m/s^2}$ \\
$\sigma(\mathbf{F},\eta)$ & Cauchy stress & $\mathrm{Pa}$ \\
$\theta$ & temperature & $\mathrm{K}$ \\
$\bar{\theta}$, $\theta_{\text{env}}$ & ambient/environment temperature & $\mathrm{K}$ \\
$c$ & specific heat capacity & $\mathrm{J/(kg \cdot K)}$ \\
$\kappa$ & thermal conductivity & $\mathrm{W/(m \cdot K)}$ \\
$h$, $h_{\text{env}}$ & heat-transfer coefficient & $\mathrm{W/(m^2 \cdot K)}$ \\
$b$ & boundary heat flux & $\mathrm{W/m^2}$ \\
$q^{\text{ext}}$ & volumetric heat source & $\mathrm{W/m^3}$ \\
$\mathcal{Q}_i^t$, $\mathcal{R}_i^t$ & particle heat load & $\mathrm{W}$ \\
$\epsilon$ & emissivity & -- \\
$\sigma$ (in Eq.~4) & Stefan--Boltzmann constant & $\mathrm{W/(m^2 \cdot K^4)}$ \\
$T_s$ & radiation source temperature & $\mathrm{K}$ \\
$r_i$ & distance to radiation source & $\mathrm{m}$ \\
$V_i$ & particle reference volume & $\mathrm{m^3}$ \\
$A_i = V_i^{2/3}$ & effective heat-transfer area & $\mathrm{m^2}$ \\
$L$ & latent heat & $\mathrm{J/particle}$ \\
$E$ & Young's modulus & $\mathrm{Pa}$ \\
$\nu$ & Poisson's ratio & -- \\
$\eta(\theta)$, $\eta_0$ & (base) dynamic viscosity & $\mathrm{Pa \cdot s}$ \\
\bottomrule
\end{tabular}
\label{tab:units}
\end{table}

\subsection{Representation and Material Point Method}

\paragraph{\textbf{Representation.}}
We follow Material Points Method (MPM) and extensions~\cite{chen2021momentum, stomakhin2014augmented} and adopt a Lagrangian representation of the thermo-physical system. 
The continuum is discretized into material points with reference positions $\mathbf{X} \in \mathbb{R}^{3}$. The deformed position at time $t$ is given by the mechnical flow map $\mathbf{x} = \Phi(\mathbf{X},t)$, and the velocity is $\mathbf{v}(\mathbf{X},t) = \partial \Phi(\mathbf{X},t) / \partial t$. Each material point carries a vector of material parameters ${\eta}(\mathbf{X}, t)$, which may encode, for example, Young’s modulus, Poisson’s ratio, density, or viscosity. These parameters enter the model only through the constitutive law: the Cauchy stress tensor depends on the deformation and the local material parameters, e.g.
${\sigma} = {\sigma}(\mathbf{F},{\eta})$,
where $\mathbf{F}(\mathbf{X},t) = D \Phi(\mathbf{X},t) / D \mathbf{X}$ is the deformation gradient. We also define a temperature field ${\theta}(\mathbf{X},t)$, whose evolution is governed by heat diffusion and boundary heat exchange. Temperature will later influence material parameters and heat transport. 

\paragraph{\textbf{Material Point Method.}} \looseness=-1 MPM~\cite{stomakhin2013material} provides a hybrid Eulerian–Lagrangian discretization for solving the thermo-mechanical system in Eq.~\textcolor{cvprblue}{1}.
Material states such as deformation $\mathbf{F}(\mathbf{X},t)$, temperature $\theta(\mathbf{X},t)$, and parameters $\eta(\mathbf{X},t)$ are stored on Lagrangian particles, while the conservation laws for momentum, mass, and heat are evaluated on an Eulerian grid. 
This combination enables stable handling of large deformation, multi-material interactions within a unified framework. 
Augmented MPM~\cite{stomakhin2014augmented} extends MPM to handle phase change and spatially varying materials using temperature-dependent constitutive parameters and latent-heat effects, capturing melting and solidification via particle-level state transitions and grid-based thermal diffusion. However, it omits several effects critical for real-world thermo-physics—most notably air convection (often the dominant environmental heat-transfer mode), radiative coupling, and any mechanism for inverse estimation of temperature or material parameters. These gaps motivate our more general formulation.

\subsection{Forward Simulation}

\begin{figure*}[t]
\centering
\includegraphics[width=0.98\textwidth]{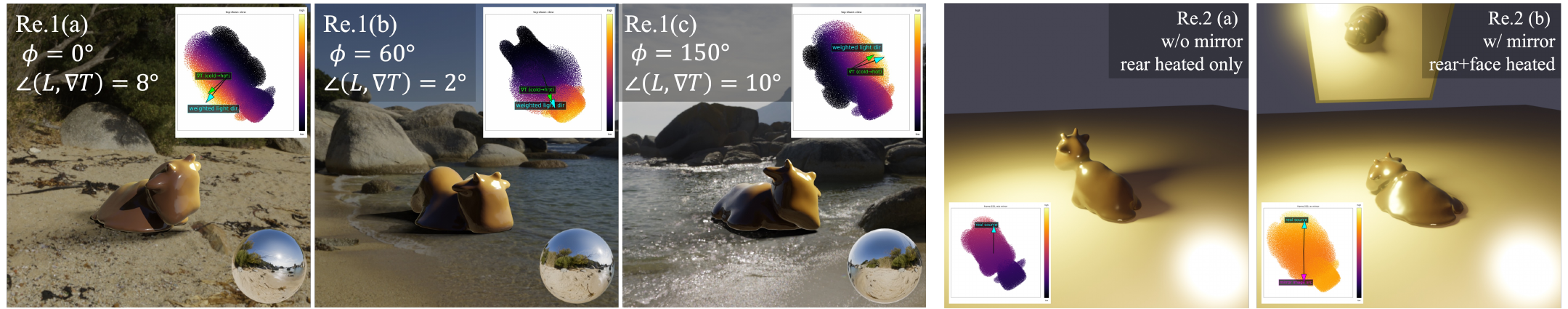}
\vspace{-0.5em}
\caption{{\bf Environment-map and reflected radiation.} Left (Re.1 a--c): MELT models HDR environment radiation by tracing multiple rays per surface particle; rotating the same HDR map by $\phi=0^\circ, 60^\circ, 150^\circ$ produces different melting dynamics, and the simulated temperature gradient $\nabla T$ (insets) closely tracks the dominant light direction $\mathbf{L}$. Right (Re.2 a--b): ray tracing also captures reflected heat flux---adding a mirror redirects radiation from the rear source onto the front face, changing where the object heats and melts.}
\label{fig:rotation_reflection}
\vspace{-0.5em}
\end{figure*}

\paragraph{Radiation}
For each surface particle $i$ with indicator $s_i^t = 1$ and effective area $A_i = V_i^{2/3}$, we model incoming thermal radiation from a point source at temperature $T_s$ using the Stefan–Boltzmann law~\cite{stefan1879}. The radiative heat load is
\begin{equation}
\label{eq:radiation}
\mathcal{R}_i^t = \epsilon A_i\sigma\frac{T_s^4 - (\theta_i^t)^4}{4\pi r_i^2}\,\max(0,\,\mathbf{n}_i^t \cdot \mathbf{d}_i^t)\,\mathcal{V}_i^t,
\end{equation}
where $\epsilon$ is the emissivity, $\sigma$ the Stefan–Boltzmann constant, $r_i = \|\mathbf{x}_s - \mathbf{x}_i^t\|$ the distance to the source, $\mathbf{d}_i^t$ the normalized direction to the source, and $\mathbf{n}_i^t$ the particle normal. To account for occlusion, we include a binary visibility term $\mathcal{V}_i^t \in \{0,1\}$, computed using a ray-marching procedure that samples the straight-line segment between $\mathbf{x}_i^t$ and $\mathbf{x}_s$; if any occupied grid cell is encountered, visibility is set to zero. \qf{While Eq.~\eqref{eq:radiation} is instantiated for a point source, the same formulation extends to environment radiation by tracing multiple rays per surface particle over the incident hemisphere and accumulating radiance from an HDR environment map, reusing the same per-particle visibility test; rotating the environment map accordingly produces different melting dynamics (Fig.~\ref{fig:rotation_reflection}, left). Ray tracing likewise captures indirect radiation reflected by specular surfaces, as in the mirror example of Fig.~\ref{fig:rotation_reflection} (right); in our main experiments this indirect term is negligible since our materials are mostly non-reflective.} We combine convection and radiation $\mathcal{Q}_i^t + \mathcal{R}_i^t$ into the boundary-flux term, instantiating RHS term in Eq.~\textcolor{cvprblue}{1d}.

\subsection{Thermo-Mechanical Material Point Method}

\paragraph{Implementation}
We implement our thermo-mechanical MPM using Warp~\cite{warp,xie2024physgaussian,10.1145/3610548.3618207}, which enables efficient parallelization on the GPU. All simulations are performed in a unit-cube domain discretized with a $256^3$ background grid, which we found sufficient to obtain stable and accurate results. The overall procedure of our thermo-mechanical MPM is summarized in \cref{alg:thermo_mech_mpm}.

\begin{algorithm}[h]
\caption{\textsc{Thermo-Mechanical MPM}}
\label{alg:thermo_mech_mpm}
\begin{algorithmic}[1]
    \State \textbf{Initialize:} particles with material parameters $\eta_i$ and initial states $\mathbf{s}_i^0$; boundary conditions $\mathcal{B}$; frame time step $\Delta t_{\text{frame}}$; maximum sub-step size $\delta t$
    \For{frame $f = 0$ \textbf{to} $n$}
        \State $t_{\text{adv}} \gets 0$ \Comment{Accumulated time within the frame}
        \While{$t_{\text{adv}} < \Delta t_{\text{frame}}$}
            \State $\delta t \gets \min(\delta t, \ \Delta t_{\text{frame}} - t_{\text{adv}})$
            \State \textsc{StepDynamics}($\mathcal{S}, \mathcal{B}, \delta t$)
            \State \textsc{StepHeatAndPhase}($\mathcal{S}, \mathcal{B}, \delta t$)
            \State $t_{\text{adv}} \gets t_{\text{adv}} + \delta t$
        \EndWhile
        \State \textsc{SurfaceParticleDetection}($\mathcal{S}$)
    \EndFor
\end{algorithmic}
\end{algorithm}

\paragraph{Dynamic Simulation}
We adopt MPM~\cite{stomakhin2013material,gao2018gpu,stomakhin2014augmented,jiang2016material} to discretize continuum materials and solve the conservation equations of mass and momentum. The resulting algorithm follows a standard particle–grid–particle loop, in which at each time step the particle states are updated as summarized in Algorithm~\ref{alg:step_dynamics}.
\begin{algorithm}[h]
\caption{\textsc{StepDynamics}}
\label{alg:step_dynamics}
\begin{algorithmic}[1]
    \State \textbf{Input:} Global particle state $\mathcal{S}^t$; boundary conditions $\mathcal{B}$; sub-step size $\delta t$
    \State \label{alg:step_dynamics:stress} Compute stress $\boldsymbol{\sigma}_p^t = \sigma(\mathbf{F}_p^t, \eta_p^t)$
    \State \label{alg:step_dynamics:p2g} Particle-to-grid (P2G) transfer
    \State \label{alg:step_dynamics:grid_update} Update grid velocities \& apply boundary conditions $\mathcal{B}$
    \State \label{alg:step_dynamics:g2p} Grid-to-particle (G2P) transfer
    \State \textbf{Return:} Global particle state $\mathcal{S}^{t+\delta t}$
\end{algorithmic}
\end{algorithm}

\indent\textbf{\textit{Compute Stress}} (lin.~\ref{alg:step_dynamics:stress}).
Based on the current material $\eta_p$ of particle, we select the appropriate constitutive model and compute the Cauchy stress $\boldsymbol{\sigma}_p^t$ from the deformation gradient $\mathbf{F}_p^t$. Our constitutive model employs variants of the fixed-corotated (FCR) hyperelastic model:
\begin{equation}
    \bm{\tau}
    = 2 h \mu (\mathbf{F} - \mathbf{R})\mathbf{F}^\top 
      + \lambda h\, J (J - 1)\mathbf{I},
\end{equation}
where $\mathbf{R}$ is the rotation matrix obtained from the polar decomposition $\mathbf{F} = \mathbf{R S}$, and $J=\det(\mathbf{F})$. Here, $h$ is a scalar modifier encoding material-dependent hardening or softening, while $\mu$ and $\lambda$ are Lamé parameters derived from Young's modulus $E$ and Poisson's ratio $\nu$:
\begin{equation}
    \mu=\frac{E}{2(1+\nu)}, \quad \lambda=\frac{E\nu}{(1+\nu)(1-2\nu)}.
\end{equation}
We adapt this formulation for specific materials as follows:
\begin{itemize}
    \item \textbf{Elastic solid.}
    We use the standard FCR model with $h=1$, yielding a purely elastic response devoid of plasticity or damage. To model objects of high stiffness, we assign a large Young's modulus (e.g., $10^6$).

    \item \textbf{Snow.}
    Following~\cite{stomakhin2013material}, we employ an FCR model with a hardening factor dependent on the plastic volume, $h(J_p)=\exp(10(1-J_p))$, where $J_p$ tracks the accumulated plastic volume change. The return-mapping step defines thresholds for critical compression $\theta_c$ and stretch $\theta_s$ to mimic snow densification and fracture.

    \item \textbf{Fluid.}
    For fluids, we retain only the volumetric term of the FCR model~\cite{stomakhin2014augmented,gao2018gpu}, $\bm{\tau}_{\text{vol}} = \lambda J (J-1)\mathbf{I}$, and augment it with a deviatoric viscous stress. 
    The symmetric part of the velocity-gradient tensor $\mathbf{D}$ is used to construct the viscous contribution 
    $2J\,\eta(\theta)\!\left(\mathbf{D} - \tfrac{1}{3}\operatorname{tr}(\mathbf{D})\mathbf{I}\right)$, 
    where the viscosity $\eta(\theta)$ decreases with temperature. The plasticity return mapping projects $\mathbf{F}$ to a volume-preserving state: $\Psi(\mathbf{F})= J^{1/3}\mathbf{I}$.

    \item \textbf{Rigid body.}
    For rigid materials, the deformation gradient is held at the identity 
    $\mathbf{F}_p \equiv \mathbf{I}$ and the stress is set to zero 
    $\boldsymbol{\sigma}_p = \mathbf{0}$. Their mechanical response is governed by rigid-body dynamics.
\end{itemize}

\indent\textbf{\textit{Particle-to-Grid Transfer}} (lin.~\ref{alg:step_dynamics:p2g}).
We transfer particle quantities to the background grid using Moving Least Squares (MLS) weighting~\cite{hu2018moving}. The grid mass $m_i$ and momentum $(m\mathbf{v})_i$ are computed as:
\begin{equation}
    m_i = \sum_{p} w_{ip} m_p, \quad (m\mathbf{v})_i = \sum_{p} w_{ip} m_p (\mathbf{v}_p + \mathbf{C}_p (\mathbf{x}_i - \mathbf{x}_p)),
\end{equation}
where $w_{ip} = N(\mathbf{x}_i - \mathbf{x}_p)$ is the quadratic B-spline kernel function, $m_p$ is the particle mass, and $\mathbf{C}_p$ is the affine velocity matrix for APIC transfers. Note that particles belonging to rigid bodies are excluded from the G2P transfer; their velocities and positions are instead updated through rigid-body kinematics.

\indent\textbf{\textit{Grid Updates \& Boundary Conditions}} (lin.~\ref{alg:step_dynamics:grid_update}).
First, we compute the discrete grid forces. The total force $\mathbf{f}_i$ on grid node $i$ consists of internal elastic forces and external forces (e.g., gravity $\mathbf{g}$):
\begin{equation}
    \mathbf{f}_i = -\sum_{p} V_p \boldsymbol{\sigma}_p \nabla w_{ip} + m_i \mathbf{g}.
\end{equation}
The intermediate grid velocities are then updated via explicit time integration: $\mathbf{v}_i^* = \mathbf{v}_i^t + (\mathbf{f}_i / m_i) \delta t$.

To handle interactions with static obstacles of arbitrary shapes, we employ a Signed Distance Field (SDF) based collision handling scheme. We leverage Warp~\cite{warp} to convert arbitrary triangle meshes into SDFs stored as sparse volumes. At each grid node $\mathbf{x}_i$, we sample the SDF value $\phi(\mathbf{x}_i)$ and the surface normal $\mathbf{n} = \nabla \phi(\mathbf{x}_i)$. If a node penetrates the boundary ($\phi(\mathbf{x}_i) < 0$), we project the velocity to satisfy the boundary condition. For a sticky surface, we set $\mathbf{v}_i^{t+\delta t} = 0$; for a slip surface with friction, we remove the normal component of the velocity:
\begin{equation}
    \mathbf{v}_i^{t+\delta t} = \mathbf{v}_i^* - \min(\mathbf{v}_i^* \cdot \mathbf{n}, 0)\mathbf{n}.
\end{equation}

\indent\textbf{\textit{Grid-to-Particle Transfer}} (lin.~\ref{alg:step_dynamics:g2p}).
Finally, the updated grid velocities are transferred back to update the particle states. The particle velocities $\mathbf{v}_p$, positions $\mathbf{x}_p$, and affine matrices $\mathbf{C}_p$ are updated as:
\begin{equation}
    \mathbf{v}_p^{t+\delta t} = \sum_{i} w_{ip} \mathbf{v}_i^{t+\delta t}, \quad \mathbf{x}_p^{t+\delta t} = \mathbf{x}_p^t + \delta t \mathbf{v}_p^{t+\delta t},
\end{equation}
\begin{equation}
    \mathbf{C}_p^{t+\delta t} = \frac{4}{\Delta x^2} \sum_{i} w_{ip} \mathbf{v}_i^{t+\delta t} (\mathbf{x}_i - \mathbf{x}_p)^\top.
\end{equation}
Simultaneously, the deformation gradient $\mathbf{F}_p$ evolves according to the velocity gradient:
\begin{equation}
    \mathbf{F}_p^{t+\delta t} = (\mathbf{I} + \delta t \mathbf{C}_p^{t+\delta t}) \mathbf{F}_p^t.
\end{equation}

\indent\textbf{\textit{Rigid-Body Coupling.}}
Particles marked as rigid are grouped into rigid bodies, 
characterized by its center-of-mass position $\mathbf{c}$, 
translational velocity $\mathbf{v}_c$, orientation quaternion 
$\mathbf{q}$, angular velocity $\boldsymbol{\omega}$, and inertia 
tensor $\mathbf{I}_{\text{body}}$. At each time step, after the 
grid velocity update, we independently collect the interaction forces and torques 
from the grid for each rigid body $\text{b}\in \{1,...,N_{rb}\}$:
\begin{equation}
    \mathbf{f}_{\text{b}} = \sum_{p \in \mathcal{B}_b} 
    m_p \frac{\tilde{\mathbf{v}}_p - \mathbf{v}_p}{\delta t}, \quad
    \boldsymbol{\tau}_{\text{b}} = \sum_{p \in \mathcal{B}_b} 
    (\mathbf{x}_p - \mathbf{c}) \times m_p 
    \frac{\tilde{\mathbf{v}}_p - \mathbf{v}_p}{\delta t},
\end{equation}
where $\tilde{\mathbf{v}}_p = \sum_i w_{ip}\mathbf{v}_i^{t+\delta t}$ 
is the velocity interpolated from the updated grid. The rigid-body 
state is then advanced via Newton--Euler equations:
\begin{equation}
    \mathbf{v}_{c,\text{b}}^{t+\delta t} = \mathbf{v}_{c,\text{b}}^t 
    + \frac{\mathbf{f}_{\text{b}} + M_\text{b}\mathbf{g}}{M_\text{b}}\,\delta t, \quad
    \boldsymbol{\omega}^{t+\delta t}_\text{b} = \boldsymbol{\omega}^t _\text{b}
    + \mathbf{I}_{\text{body}}^{-1}\boldsymbol{\tau}_{\text{b}}\,\delta t,
\end{equation}
where $M$ is the total mass of the rigid body. Finally, each rigid-body particle's world-space position is reconstructed from its 
stored local offset $\mathbf{r}_p^{\text{local}}$:
\begin{equation}
    \mathbf{x}_p^{t+\delta t} = \mathbf{c}^{t+\delta t} 
    + \mathbf{q}^{t+\delta t} \mathbf{r}_p^{\text{local}} 
    (\mathbf{q}^{t+\delta t})^{-1}.
\end{equation}
This formulation allows rigid objects to interact with deformable 
materials through the shared MPM grid while maintaining shape rigidity, 
and importantly, rigid-body particles still participate fully in the 
thermal solver, enabling heat transfer across 
rigid--deformable interfaces.

\paragraph{Thermal Simulation}
\label{para:thermal solver}
Following GPUMPM~\cite{gao2018gpu}, we employ a similar MPM-based discretization for the heat equation. The simulation step updates particle temperatures and phases as summarized in Algorithm~\ref{alg:step_heat}.

\begin{algorithm}[h]
\caption{\textsc{StepHeatAndPhase}}
\label{alg:step_heat}
\begin{algorithmic}[1]
    \State \textbf{Input:} Global particle state $\mathcal{S}^t$; boundary conditions $\mathcal{B}$; sub-step size $\delta t$
    \State \label{alg:step_dynamics:p2g_heat} Particle-to-grid (P2G) heat transfer
    \State \label{alg:step_dynamics:grid_update_heat} Grid temperature update \& boundary conditions
    \State \label{alg:step_dynamics:g2p_heat} Grid-to-particle (G2P) temperature transfer
    \State \label{alg:step_dynamics:phase_change} Phase transition update
    \State \textbf{Return:} Global particle state $\mathcal{S}^{t+\delta t}$
\end{algorithmic}
\end{algorithm}

\indent\textbf{\textit{Particle-to-Grid Transfer}} (lin.~\ref{alg:step_dynamics:p2g_heat}).
We transfer thermal properties to the grid using the same B-spline weighting $w_{ip}$ as in the dynamic step. Specifically, we accumulate the grid thermal mass $M_i$ and the thermal energy $H_i$:
\begin{equation}
    M_i = \sum_{p} w_{ip} m_p c_p, \quad H_i = \sum_{p} w_{ip} m_p c_p \theta_p^t,
\end{equation}
where $c_p$ is the specific heat capacity and $\theta_p^t$ is the particle temperature. The initial grid temperature is $\theta_i = H_i / M_i$.

\indent\textbf{\textit{Grid Heat Update}} (lin.~\ref{alg:step_dynamics:grid_update_heat}).
We solve the heat equation on the grid by computing the rate of temperature change $\dot{\theta}_i$. The heat flux consists of internal conduction and external boundary sources:
\begin{equation}
    \dot{\theta}_i = \frac{1}{M_i} \left( \sum_{p} V_p \mathbf{q}_p \cdot \nabla w_{ip} + f_{ext, i} \right),
\end{equation}
where $\mathbf{q}_p = - \kappa_p \nabla \theta_p$ is the particle heat flux computed via MLS gradient approximation ($\nabla \theta_p = \sum_i \theta_i \nabla w_{ip}$), and $\kappa_p$ is the thermal conductivity. The external term $f_{ext, i}$ accounts for boundary conditions such as air convection and bottom heating, which are integrated over the grid nodes based on particle boundary flags:
\begin{equation}
    f_{ext, i} = \sum_{p \in \partial \Omega} w_{ip} A_p \left[ h_{env}(T_{env} - \theta_p)  \right],
\end{equation}
where $h$ denotes the heat transfer coefficient and $A_p$ is the effective particle surface area. The grid temperature is updated explicitly: $\theta_i^{t+\delta t} = \theta_i + \delta t \dot{\theta}_i$.

\indent\textbf{\textit{Grid-to-Particle Transfer}} (lin.~\ref{alg:step_dynamics:g2p_heat}).
We transfer the updated temperatures back to particles using a FLIP-PIC blending scheme to minimize numerical dissipation while maintaining stability:
\begin{equation}
    \theta_p^{PIC} = \sum_{i} w_{ip} \theta_i^{t+\delta t}, \quad \theta_p^{FLIP} = \theta_p^t + \sum_{i} w_{ip} (\theta_i^{t+\delta t} - \theta_i).
\end{equation}
The final particle temperature is $\theta_p^{t+\delta t} = (1-\alpha)\theta_p^{FLIP} + \alpha \theta_p^{PIC}$. In practice, we assign higher PIC weights for boundary particles (e.g., $\alpha_i=0.1$) to suppress surface noise, and lower PIC weights in the interior (e.g., $\alpha_i=0.01$) to preserve accurate conductive behavior. This spatially adaptive blending yields stable boundary evolution without sacrificing the fidelity of interior heat transport.

\indent\textbf{\textit{Phase Transition}} (lin.~\ref{alg:step_dynamics:phase_change}).
Finally, we model the phase change based on latent heat accumulation. If a particle's temperature exceeds the melting point $T_m$, the excess sensible heat is converted into latent heat $U_p$:
\begin{equation}
    \Delta U_p = m_p c_p (\theta_p^{t+\delta t} - T_m), \quad U_p \leftarrow U_p + \Delta U_p.
\end{equation}
The particle temperature is clamped to $T_m$ until the accumulated latent heat $U_p$ reaches the material's specific latent heat threshold $L$. Once $U_p \ge L$, the particle changes its phase from solid to liquid, updating its constitutive model and material parameters accordingly. Conversely, if a liquid particle's temperature drops below $T_m$, latent heat is released back as sensible heat until $U_p$ is depleted, and the particle solidifies, reverting to its solid constitutive model.

\subsection{Inverse Physics From Videos}
\paragraph{Discussion on Optimization Strategy: Zero-Order vs. First-Order.}
We identify the necessity of employing zero-order optimization (CMA-ES~\cite{cmaes}) instead of first-order gradient-based methods (e.g., Adam~\cite{kingma2014adam}) for this specific inverse physics problem from visual observation.
To illustrate this, we analyze the optimization landscape of the \textit{Initial Temperature} ($\theta_0$), a governing parameter for phase change timing.
\begin{figure}[t]
    \centering

        \centering

        \includegraphics[width=\linewidth]{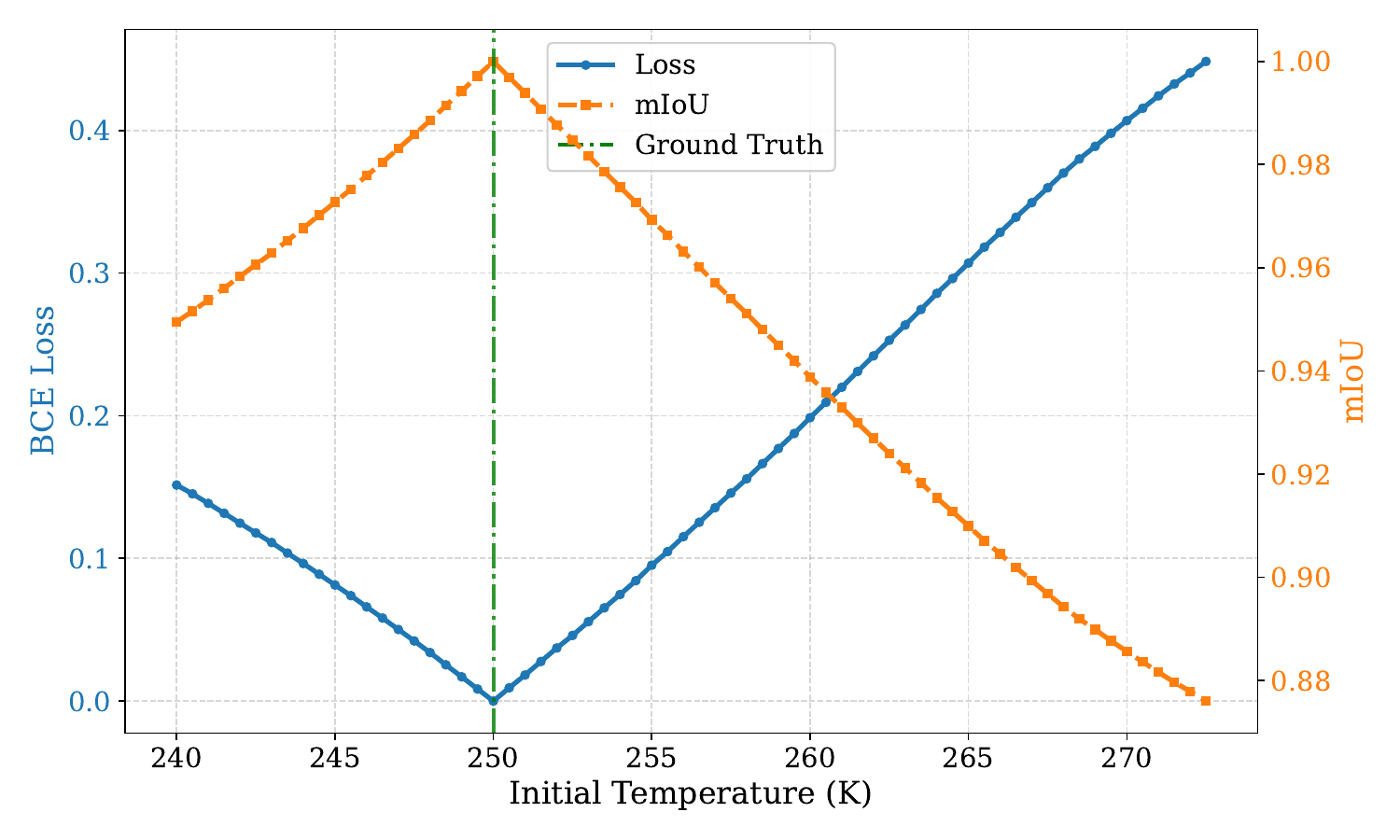} 
        \vspace{-1.5em}
    \vspace{-0.5em}
    \caption{\textbf{Loss Landscape of Initial Temperature.} We visualize the loss (blue) and mIoU (orange) by varying the initial temperature around the ground truth (250K). The landscape exhibits a distinct convex basin, indicating that the inverse problem is globally well-posed. However, traditional gradient-based methods fail to exploit this structure due to vanishing gradients arising from discrete phase transitions (see text), which supports the use of zero-order optimization methods like CMA-ES.
    }
    \label{fig:opt_discussion}
    \vspace{-1em}
\end{figure}
As shown in Fig.~\ref{fig:opt_discussion}, the macroscopic loss landscape exhibits a clear, convex ``valley'' structure centered around the ground truth, suggesting that the problem is globally well-posed.
However, the microscopic gradient information is severely compromised by the discrete nature of the binary phase transition logic (solid-fluid switching). 
Specifically, the derivative of the discrete phase state with respect to temperature is zero almost everywhere ($\partial S / \partial \theta_0 \approx 0$), creating extensive zero-gradient plateaus. 
Consequently, first-order optimizers fail to perceive the descent direction on these plateaus, leading to stagnation despite the favorable global landscape.
In contrast, zero-order evolution strategies like CMA-ES rely solely on function evaluations rather than local derivatives. By sampling loss values across multiple samples, CMA-ES effectively captures the macroscopic "valley" structure and smooths over the microscopic discontinuities caused by discrete physics, demonstrating superior robustness and convergence efficiency in our experiments.

\paragraph{Optimization Space Reduction.}
\begin{figure*}[t]
    \centering
    \begin{subfigure}{0.3\linewidth}
        \centering
        \includegraphics[width=\linewidth]{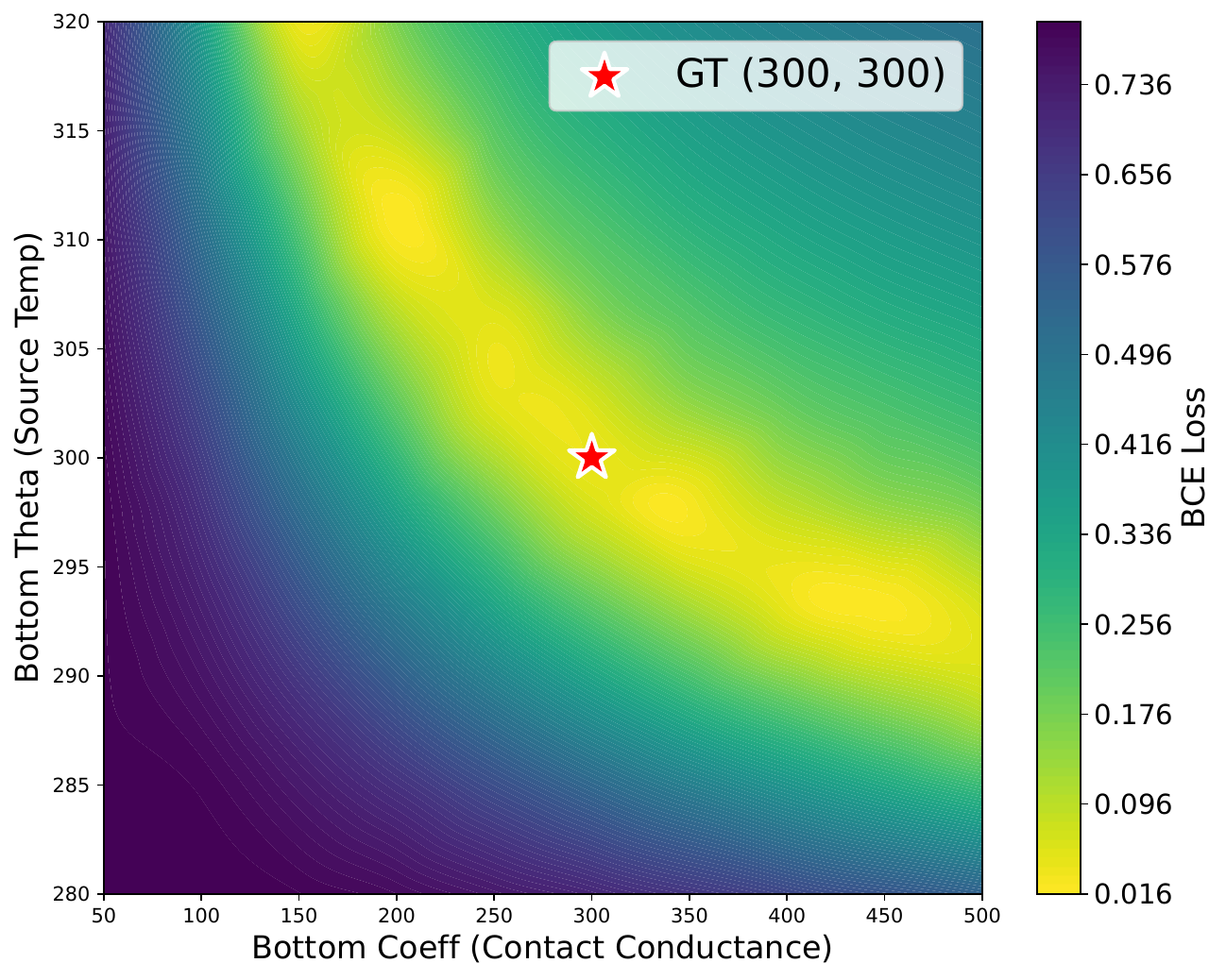} 
    
        \caption{Ambiguity: $T_{src}$ vs. $h$}
        \label{fig:landscape_ambiguity}
    \end{subfigure}
    \hfill
    \begin{subfigure}{0.3\linewidth}
        \centering
        \includegraphics[width=\linewidth]{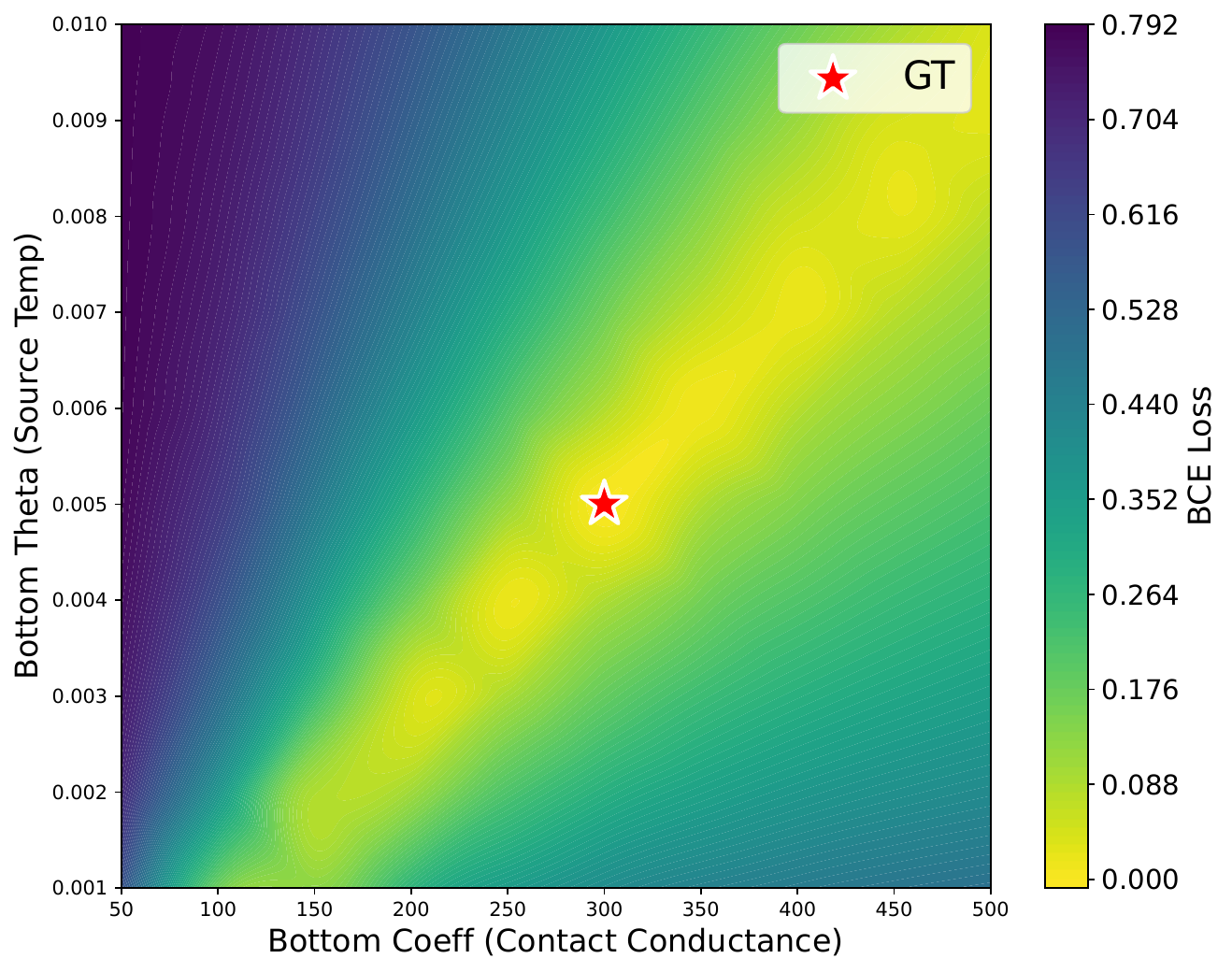} 
    
        \caption{Coupling: $L$ vs. $h$}
        \label{fig:landscape_bias}
    \end{subfigure}
    \hfill
    \begin{subfigure}{0.3\linewidth}
        \centering
        \includegraphics[width=\linewidth]{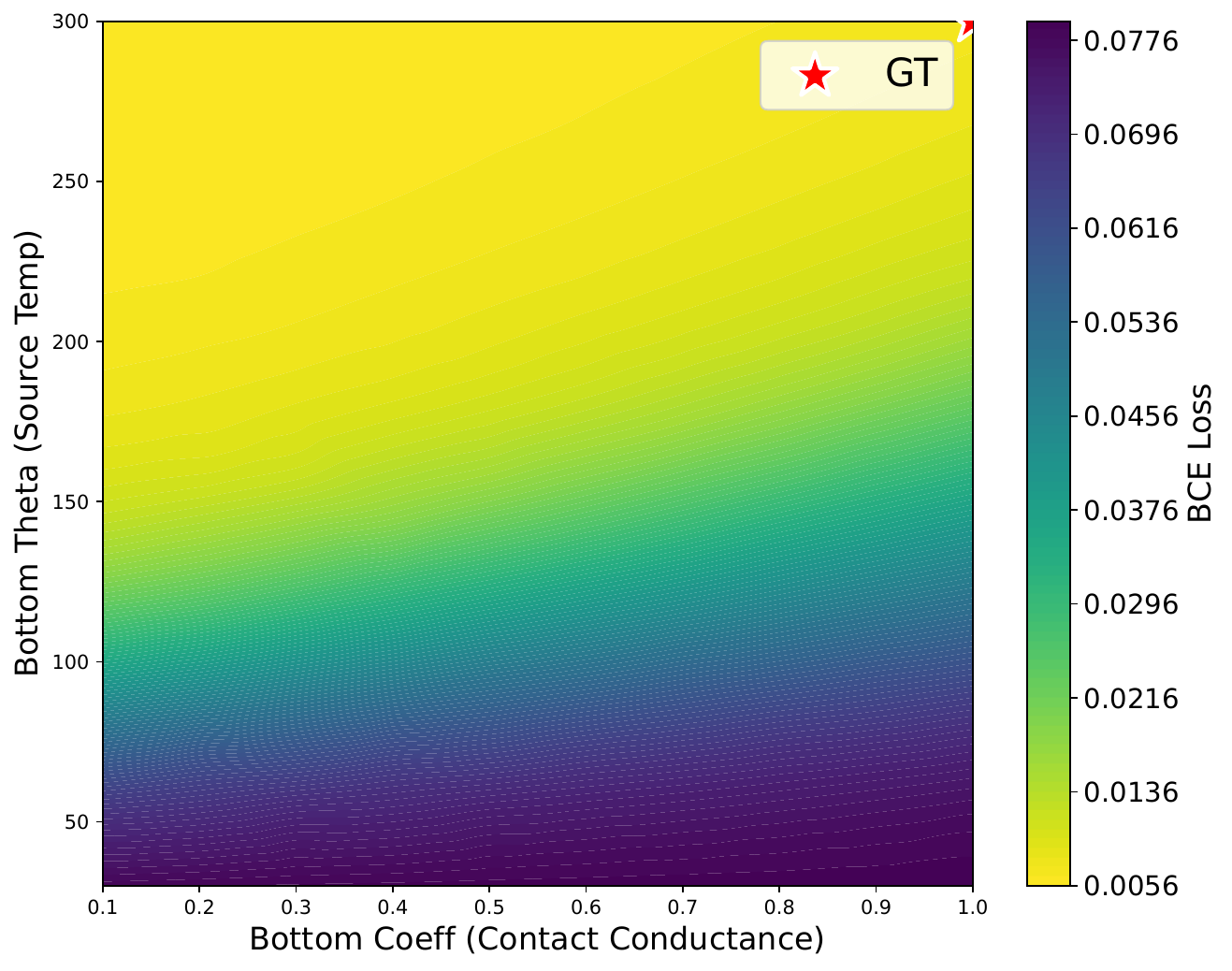} 
      
        \caption{Scaling: $c_p$ vs. $h$}
        \label{fig:landscape_scaling}
    \end{subfigure}

    \caption{\textbf{Loss landscapes illustrating parameter couplings and the reduction strategy.} 
    (a) The landscape between source temperature $T_{src}$ and coefficient $h$ exhibits a hyperbolic valley ($q \propto h \Delta T$), necessitating fixing $T_{src}$ as a prior.
    (b) The landscape between latent heat $L$ and $h$ also shows coupling. However, unlike (a) and (b), we jointly optimize both parameters here to prevent systematic bias in material estimation ($L$) caused by the unknown contact resistance ($h$). (c) The landscape between specific heat $c_p$ and $h$ shows a linear correlation ($h \propto c_p$), indicating scaling ambiguity; we fix $c_p$ to establish a thermal inertia baseline.
    }
    \label{fig:inverse_ablation_landscapes}
\end{figure*}
Estimating thermal dynamics parameters solely from visual observations is a highly ill-posed problem due to the high dimensionality and inter-parameter coupling of the physical model. Our forward simulator involves a comprehensive set of thermodynamic parameters, being categorized into
\begin{itemize}

    \item  \textit{intrinsic material properties}: initial temperature $\theta_0$, base viscosity $\eta_0$, thermal conductivity $\kappa$, specific heat capacity $c$, and latent heat $L$
    \item \textit{extrinsic boundary conditions}: ambient/bottom temperatures ($T_{air}, T_{bottom}$) and their corresponding convection/contact coefficients ($h_{air}, h_{bottom}$)
\end{itemize}
Simultaneously optimizing this full parameter set often leads to non-unique solutions and convergence instability. To ensure tractability and identifiability, we reduce the optimization space based on physical analysis:

\indent (1) \textbf{Decoupling Heat Flux.} The boundary heat flux is determined by the product of the transfer coefficient and the temperature difference ($q \propto h \Delta T$), introducing inherent bilinear ambiguity. As illustrated in Fig.~\ref{fig:landscape_ambiguity}, the loss landscape regarding the bottom boundary conditions lacks a distinct global minimum, presenting instead a continuous ``valley''. In this manifold, a decrease in the heat transfer coefficient $h$ can be offset by increasing the source temperature $T_{src}$, maintaining constant energy input. This coupling causes the optimization trajectory to drift along the valley floor rather than converging to a unique solution. To resolve this ill-posedness, we treat boundary temperatures as known priors (e.g., fixed instrumental settings) and optimize solely for the contact coefficient $h_{bottom}$ to capture the uncertain thermal resistance.

\indent (2) \textbf{Joint Identification of Intrinsic and Extrinsic Parameters.} 
While the correlation between the latent heat $L$ (intrinsic) and the bottom contact coefficient $h$ (extrinsic) also presents a valley-like landscape (Fig.~\ref{fig:landscape_bias}) due to energy conservation constraints (where variations in energy input $h$ compensate for the phase-change energy barrier $L$), simply fixing $h$ to avoid this ambiguity is perilous. 
Since the contact thermal resistance ($h$) varies drastically in real-world scenarios and is unknown a priori, fixing it to an arbitrary value would introduce systematic bias into the estimation of $L$ (e.g., an underestimated $h$ would force the optimizer to underestimate $L$ to match the melting rate).
Therefore, we treat both as active optimization targets. By jointly traversing the coupled manifold, our method locates the parameter set that best explains the observed visual dynamics, ensuring that the estimated material properties are physically consistent with the unknown environmental conditions.

\indent (3) \textbf{Establishing Thermal Baseline.} The specific heat $c_p$ determines the material's thermal inertia. As visualized in Fig.~\ref{fig:landscape_scaling}, the loss landscape between $c_p$ and the contact coefficient $h$ exhibits a distinct linear correlation. This structure confirms a scaling ambiguity: since the temperature evolution rate is governed by the ratio of heat flux to heat capacity ($\dot{T} \propto h/c_p$), a proportional increase in both parameters yields identical dynamics. To resolve this ill-posedness, we fix $c_p$ to a standard value to provide a stable reference frame, effectively grounding the thermal scale and forcing the optimizer to uniquely determine the energy input $h$.

\indent (4) \textbf{Dominant Factors:} Since the system is driven by bottom heat, the effects of air convection ($h_{air}$) and internal conductivity ($\kappa$) are marginal compared to the phase change dynamics.
Consequently, we narrow our optimization target to the four most governing parameters: \textbf{initial temperature $\theta_0$, base viscosity $\eta_0$, latent heat $L$, and bottom contact coefficient $h_{bottom}$}.

\newcommand{\bsPanelW}{0.32\linewidth}

\begin{figure}[t]
\centering
\setlength{\tabcolsep}{1pt}
\renewcommand{\arraystretch}{0.9}
\begin{tabular}{@{}ccc@{}}
\includegraphics[width=\bsPanelW]{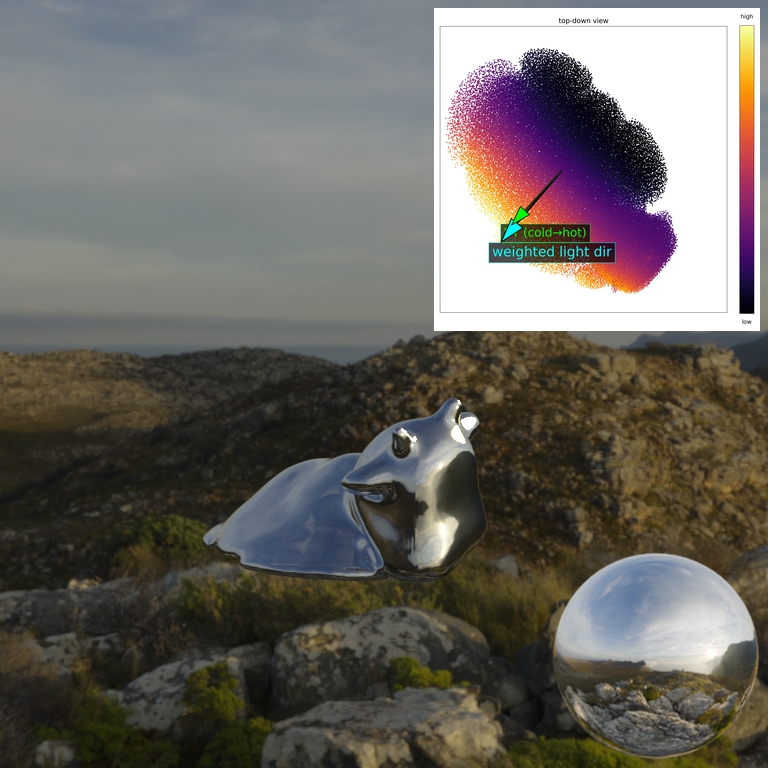} &
\includegraphics[width=\bsPanelW]{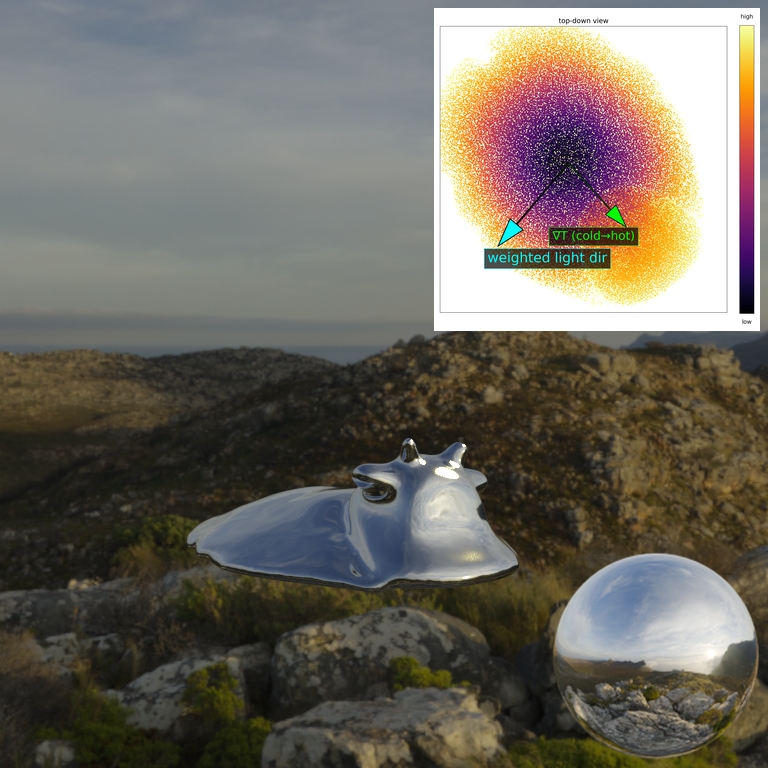} &
\includegraphics[width=\bsPanelW]{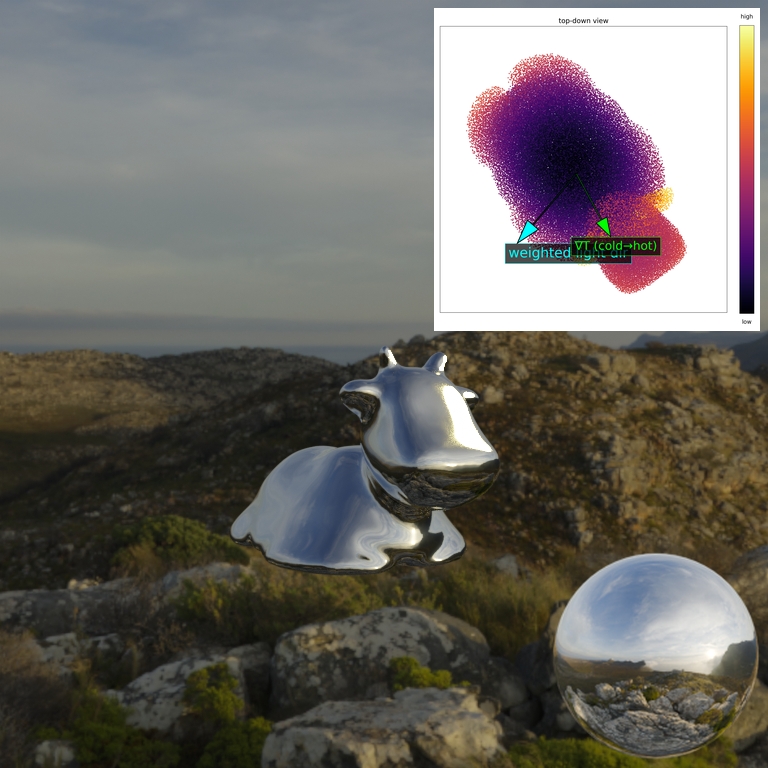} \\
{\scriptsize (a) \textbf{Ours.}} &
{\scriptsize (b) Dirichlet boundary.} &
{\scriptsize (c) Ambient convection.} \\
\end{tabular}
\caption{{\bf Ablation on boundary conditions.} Same object, HDR environment, and time step: (a) our full method, (b) Dirichlet boundary that prescribes surface temperature as in prior thermo-MPM~\cite{stomakhin2014augmented}, and (c) ambient-convection-only heating similar to~\cite{chen2021momentum}. Unlike ours, the simulated temperature distributions of (b) and (c) do not realistically align with the radiative direction.}
\label{fig:ablation_bc}
\vspace{-0.5em}
\end{figure}

\section{Ablation Study}
\paragraph{\textbf{Boundary-Condition.}}
Fig.~\ref{fig:ablation_bc} compares our full boundary model with (b) a Dirichlet boundary that prescribes surface temperature, as in prior thermo-MPM~\cite{stomakhin2014augmented}, and (c) ambient-convection-only heating, similar to~\cite{chen2021momentum}, under the same object, HDR environment, and time step. Unlike ours, the simulated temperature distribution does not realistically align with the radiative direction in the other two cases: the Dirichlet boundary quickly equilibrates the surface toward a uniform temperature, while ambient convection heats the object isotropically from all sides. For parameter sensitivity, Fig.~\textcolor{cvprblue}{3} in main shows that varying thermal parameters and boundary conditions produces clearly different melting behaviors.

\begin{figure}[t]
    \centering
        \includegraphics[width=\linewidth]{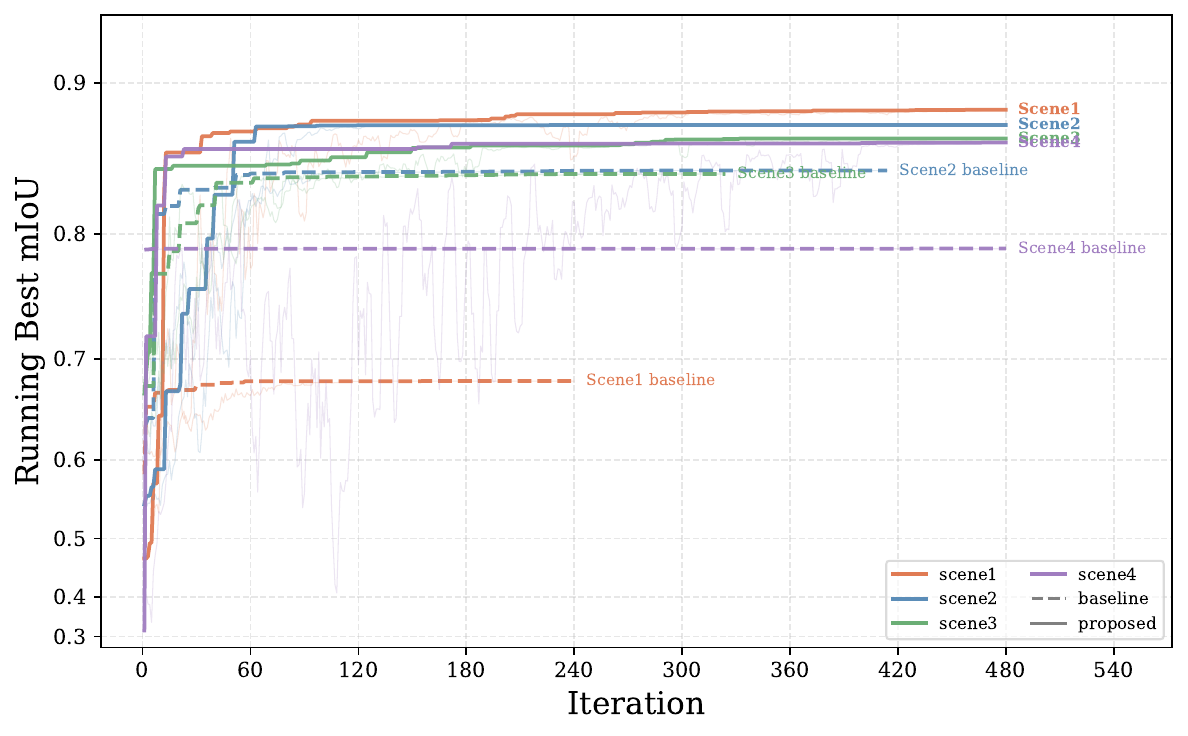}

    \caption{
{\bf Convergence behavior of our inverse physics.}
Evolution of the running best mIoU during optimization. Compared to the baseline~\cite{stomakhin2014augmented}, our inverse framework achieves a higher upper bound and exhibits more stable convergence.}

    \label{fig:inverse_simulation_train}
   
\end{figure}

\section{Additional Quantitative Results}
\label{sec:detail_result_quan}
We provide additional quantitative results to further validate the effectiveness of our inverse physics framework. Fig.~\ref{fig:inverse_simulation_train} shows the running best mIoU curves over optimization iterations on real-world captures, comparing our method against the Augmented-MPM baseline~\cite{stomakhin2014augmented}. The baseline prematurely converges to a lower performance bound, whereas our method converges steadily and more accurately recovers the underlying thermal dynamics.

\section{Additional Qualitative Results}
\label{sec:detail_result_qual}

\begin{figure}[htbp]
    \centering
    \begin{subfigure}{\linewidth}
        \centering
        \includegraphics[width=0.16\linewidth]{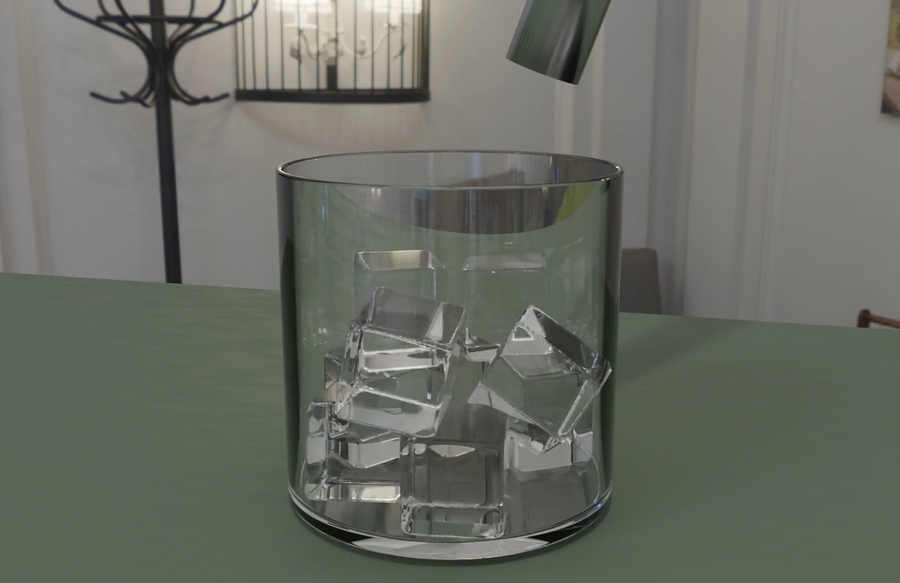}\hfill
        \includegraphics[width=0.16\linewidth]{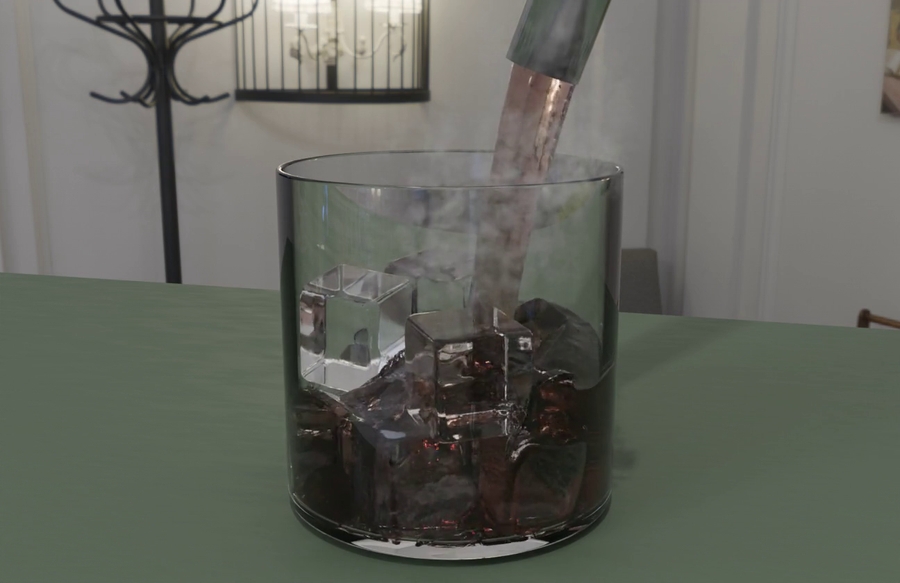}\hfill
        \includegraphics[width=0.16\linewidth]{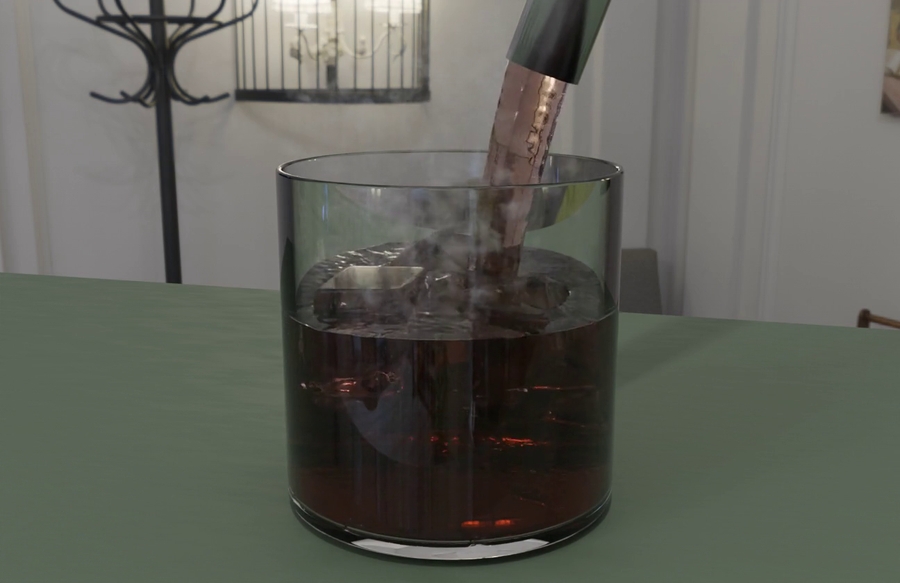}\hfill
        \includegraphics[width=0.16\linewidth]{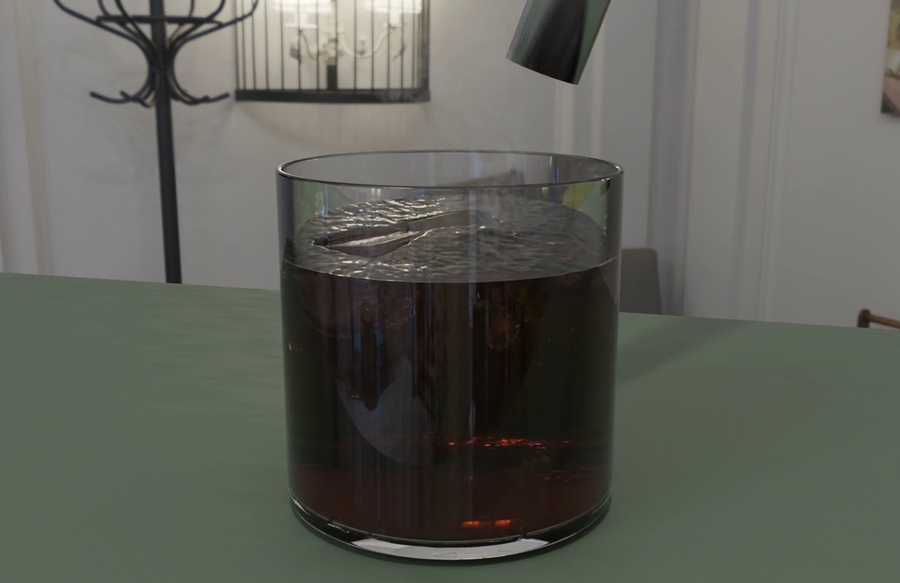}\hfill
        \includegraphics[width=0.16\linewidth]{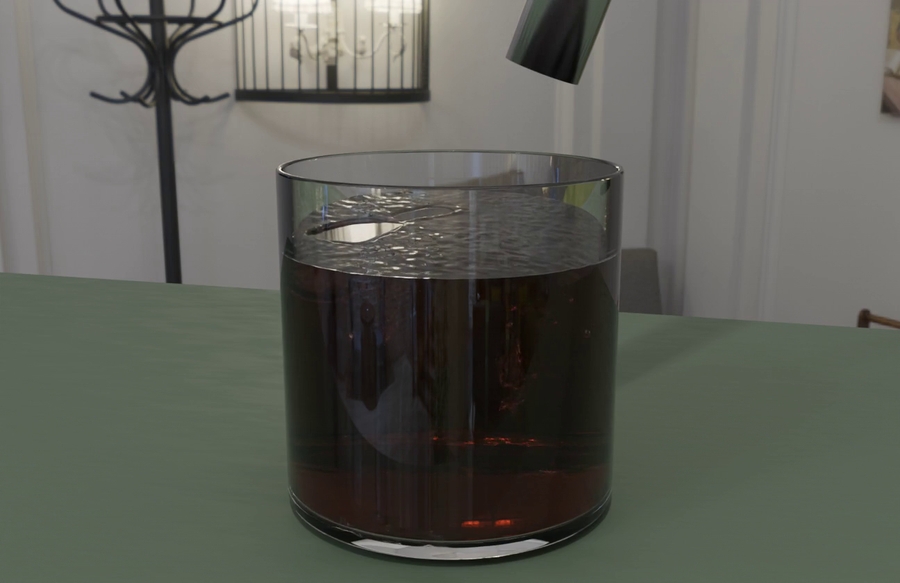}\hfill
        \includegraphics[width=0.16\linewidth]{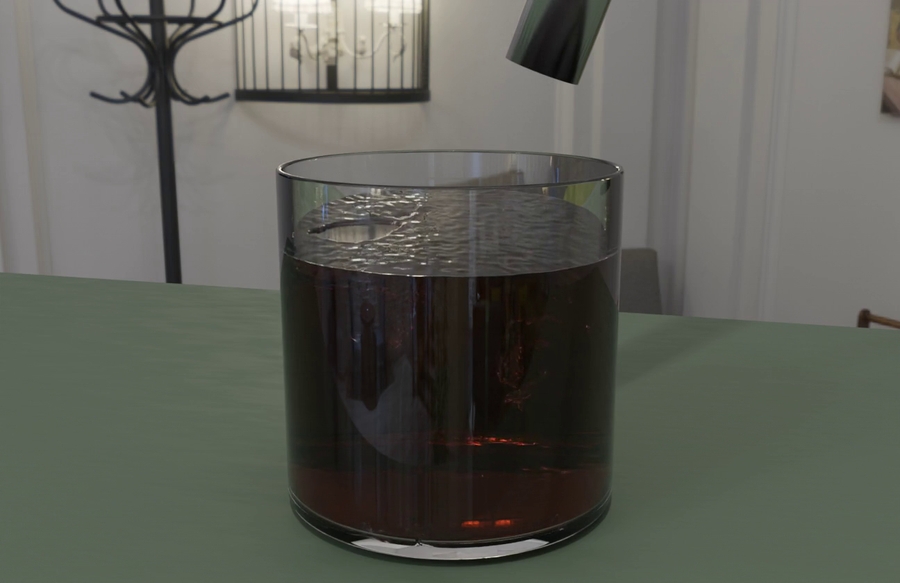}
        \caption{Hot coffee is poured over ice cubes in a glass. The ice melts where the coffee touches it, vapour rises, and the surviving cubes float in the cooled drink.}
        \label{fig:coffee}
    \end{subfigure}

    \begin{subfigure}{\linewidth}
        \centering
        \includegraphics[width=0.24\linewidth]{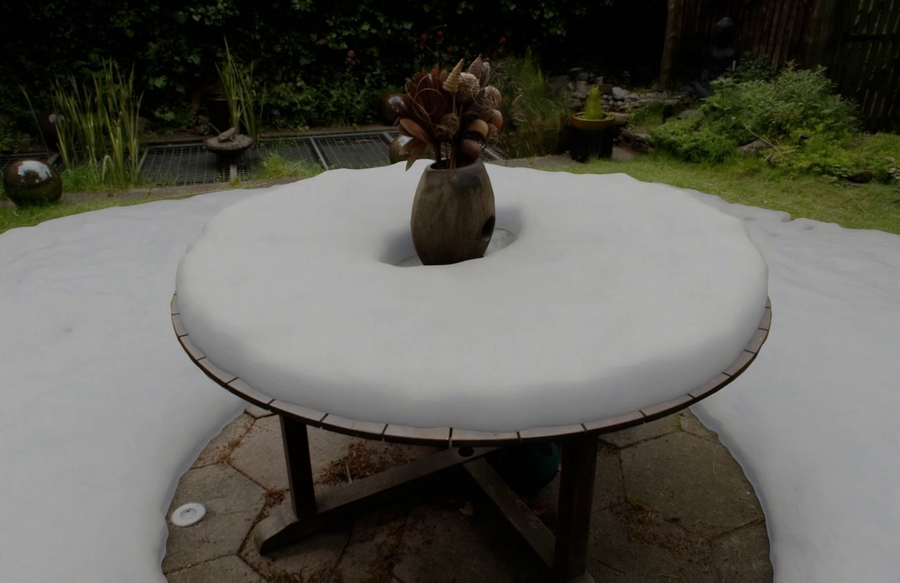}\hfill
        \includegraphics[width=0.24\linewidth]{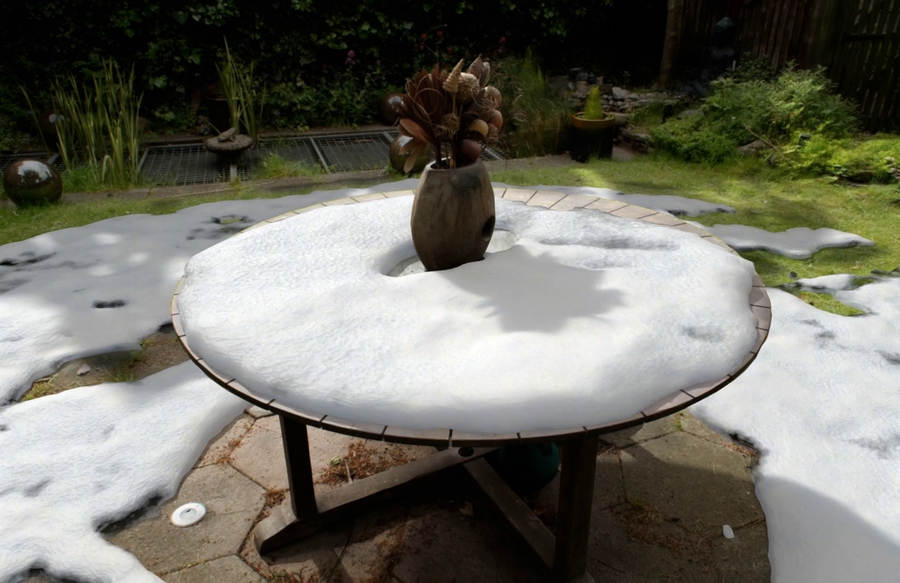}\hfill
        \includegraphics[width=0.24\linewidth]{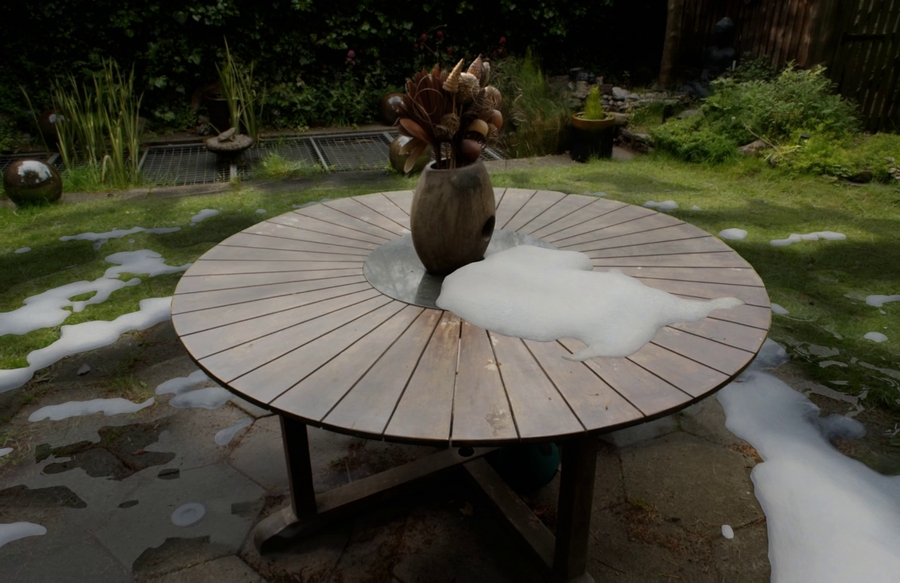}\hfill
        \includegraphics[width=0.24\linewidth]{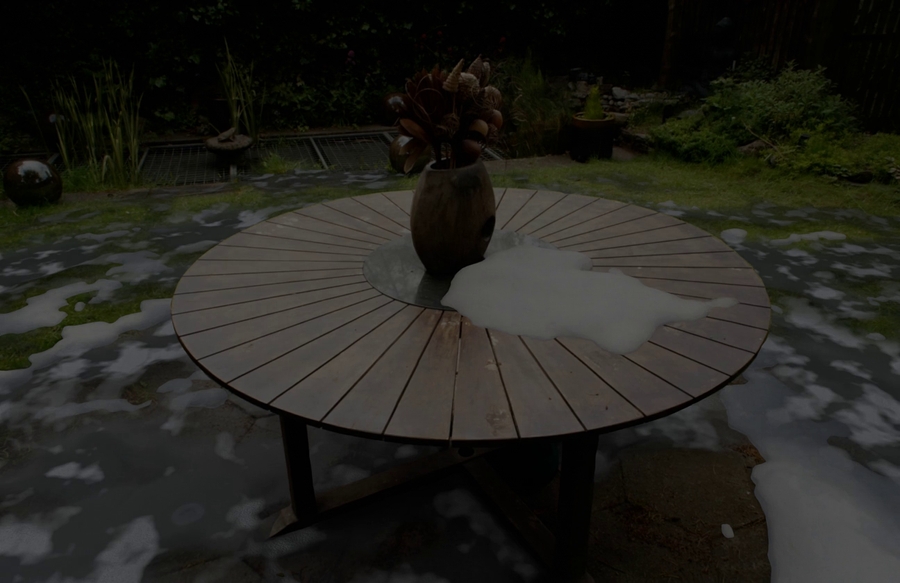}
        \caption{Snow in a garden from noon to night. The sunlit side melts first, meltwater on the table mostly evaporates while drops fall from its edge, puddles form on the ground, and shaded remains refreeze after sunset.}
        \label{fig:garden_snow}
    \end{subfigure}

    \caption{Results of diverse thermo-mechanical phenomena.}
    \label{fig:exp_sim_diverse}
\end{figure}

\paragraph{Diverse Simulations}
Our framework is highly versatile, capable of simulating complex thermodynamic interactions, such as multiple ice cubes melting beneath poured liquid(Fig.~\ref{fig:coffee}) and large-scale snow melting in outdoor environments(Fig.~\ref{fig:garden_snow}).

\begin{figure}[t]
\centering
\includegraphics[width=0.85\linewidth]{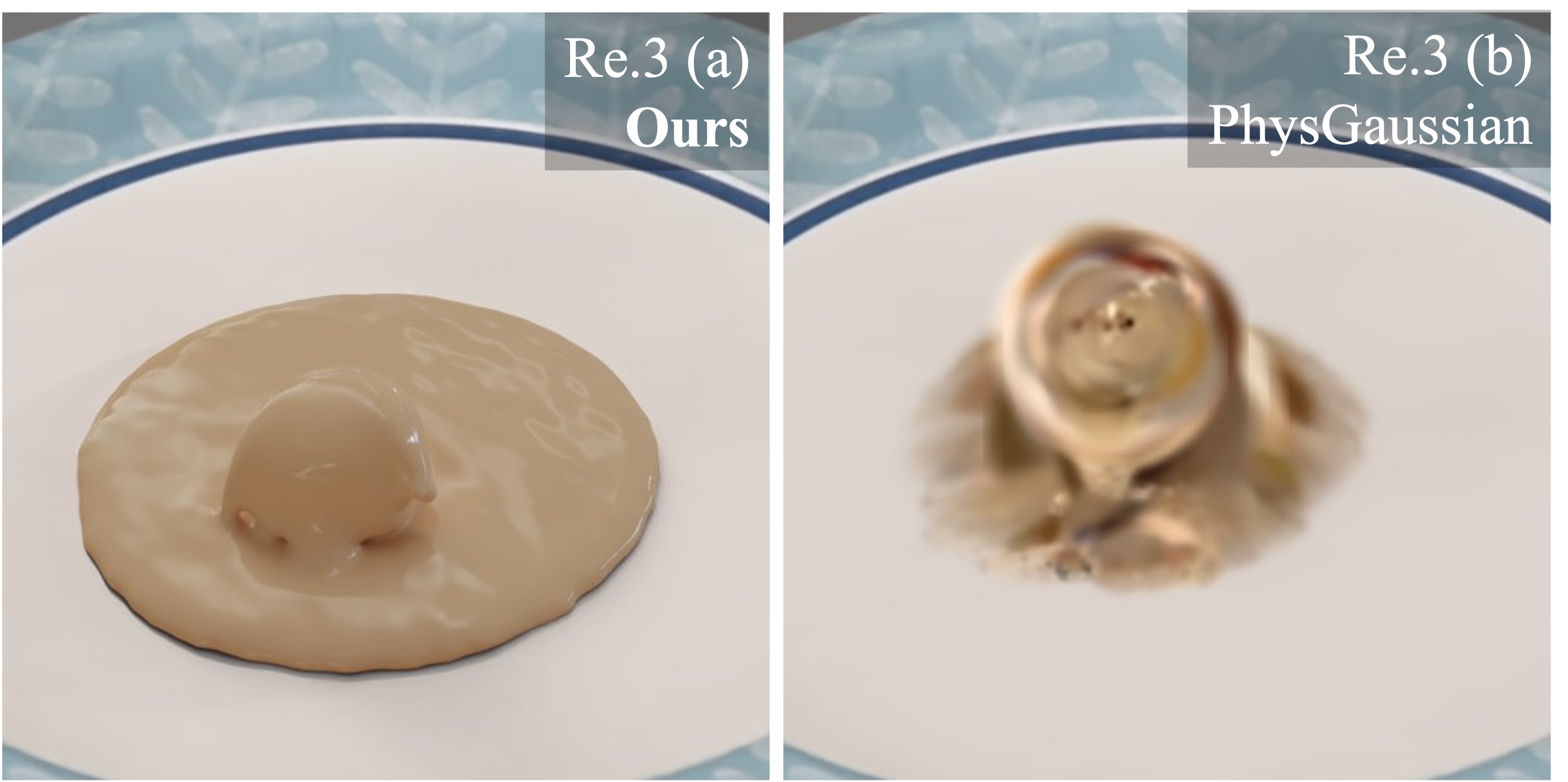}
\caption{{\bf Rendering representation.} Directly rendering deforming material points as Gaussians causes severe artifacts under fluid-like phase change; MELT instead extracts a surface mesh and renders it with PBR.}
\label{fig:gsrender}
\vspace{-0.5em}
\end{figure}

\paragraph{Representation for Rendering}
In forward simulation, we leverage mesh-based rendering rather than forcing a single 3DGS representation throughout the whole pipeline.  
Directly rendering deforming material points as Gaussians causes severe artifacts under fluid-like phase change, as observed in PhysGaussian~\cite{xie2024physgaussian} and Fig.~\ref{fig:gsrender}.

\begin{figure*}[t]
    \centering\setlength{\tabcolsep}{0.1em}
    \resizebox{1.0\textwidth}{!}{%
    \begin{tabular}{@{}lccccc@{}}

     \raisebox{1.5\normalbaselineskip}[0pt][0pt]{\rotatebox[origin=c]{90}{\scriptsize Reference}} &\frame{\includegraphics[width=0.2\textwidth]{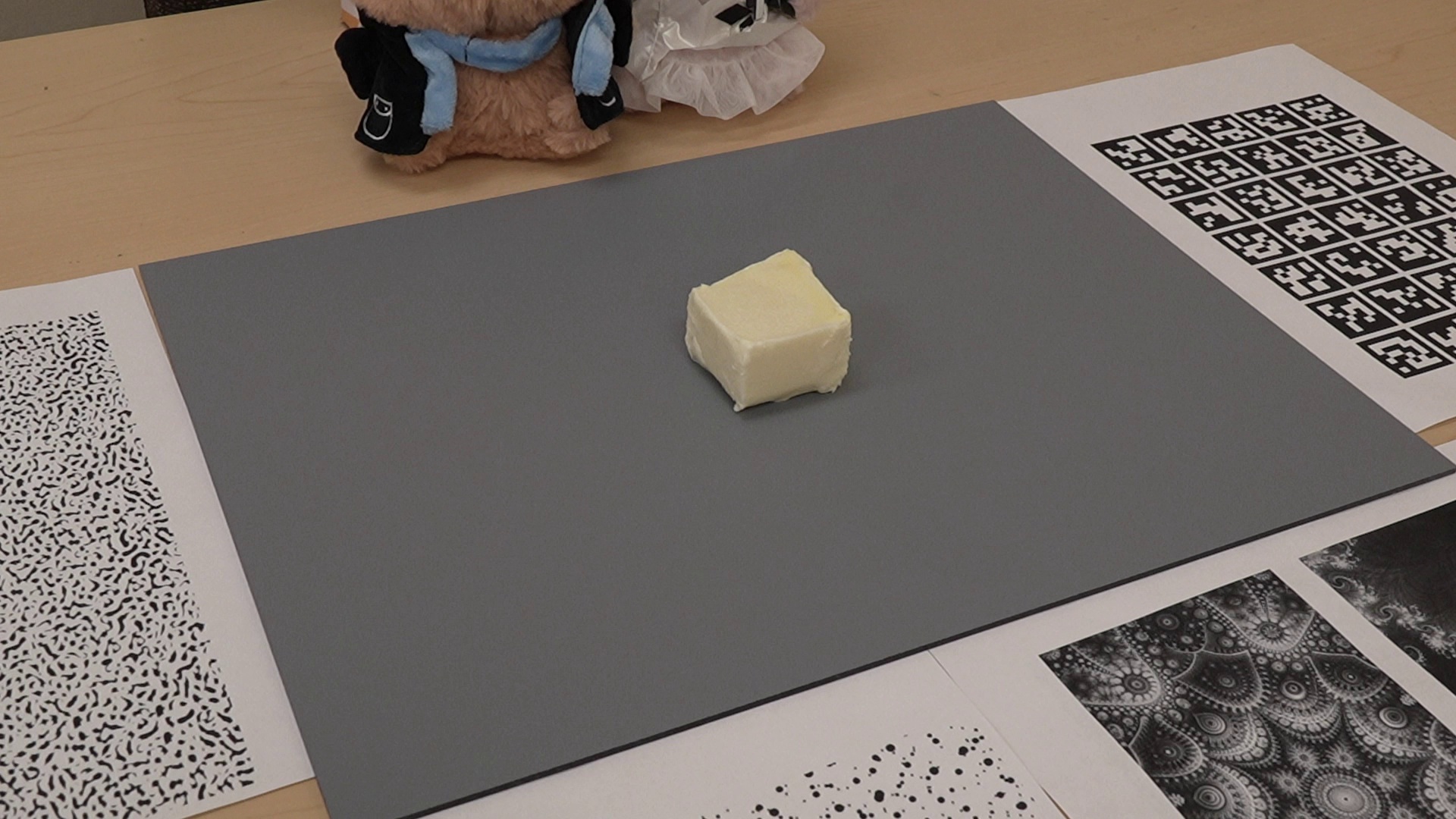}} & \frame{\includegraphics[width=0.2\textwidth]{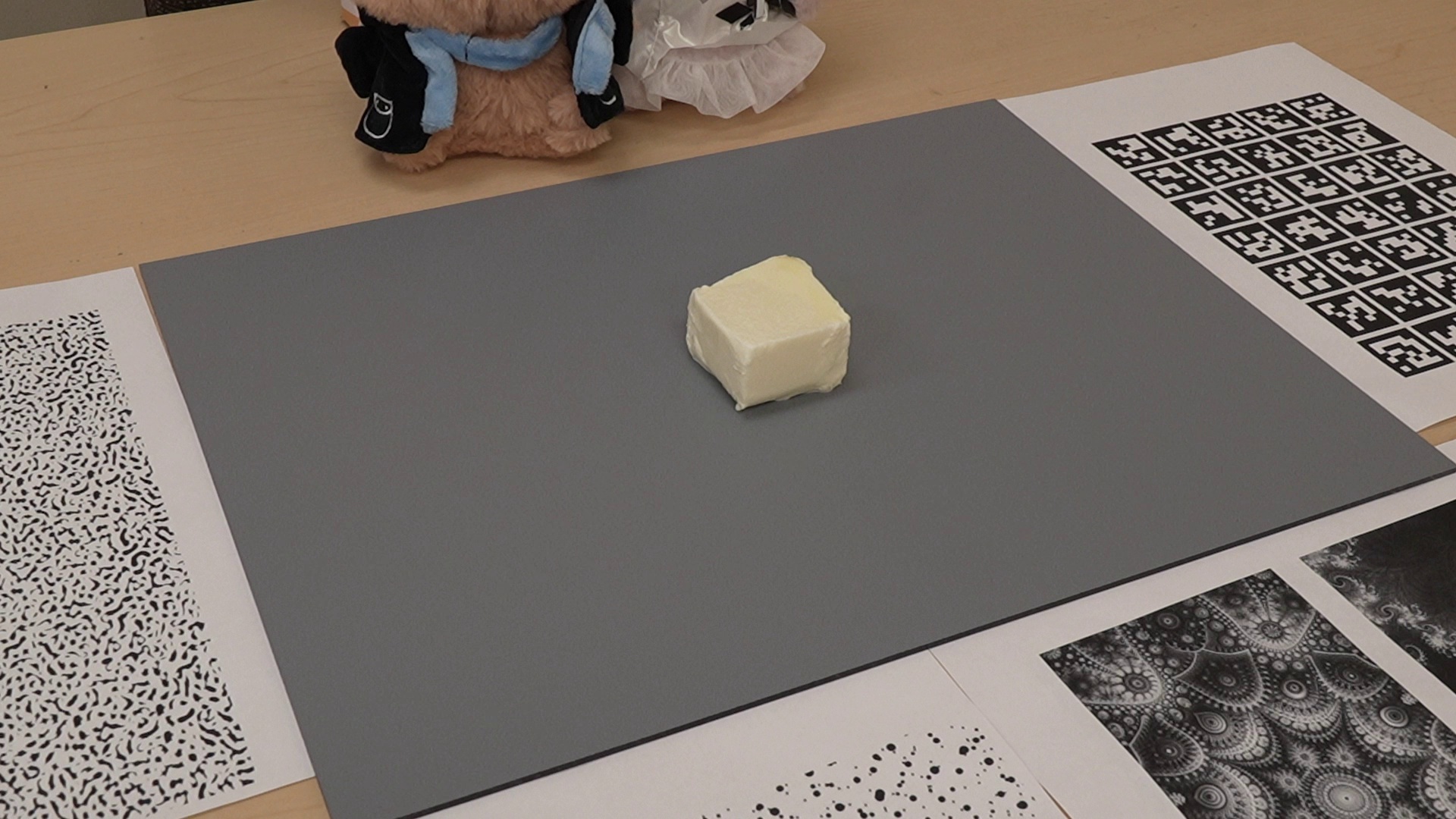}} & \frame{\includegraphics[width=0.2\textwidth]{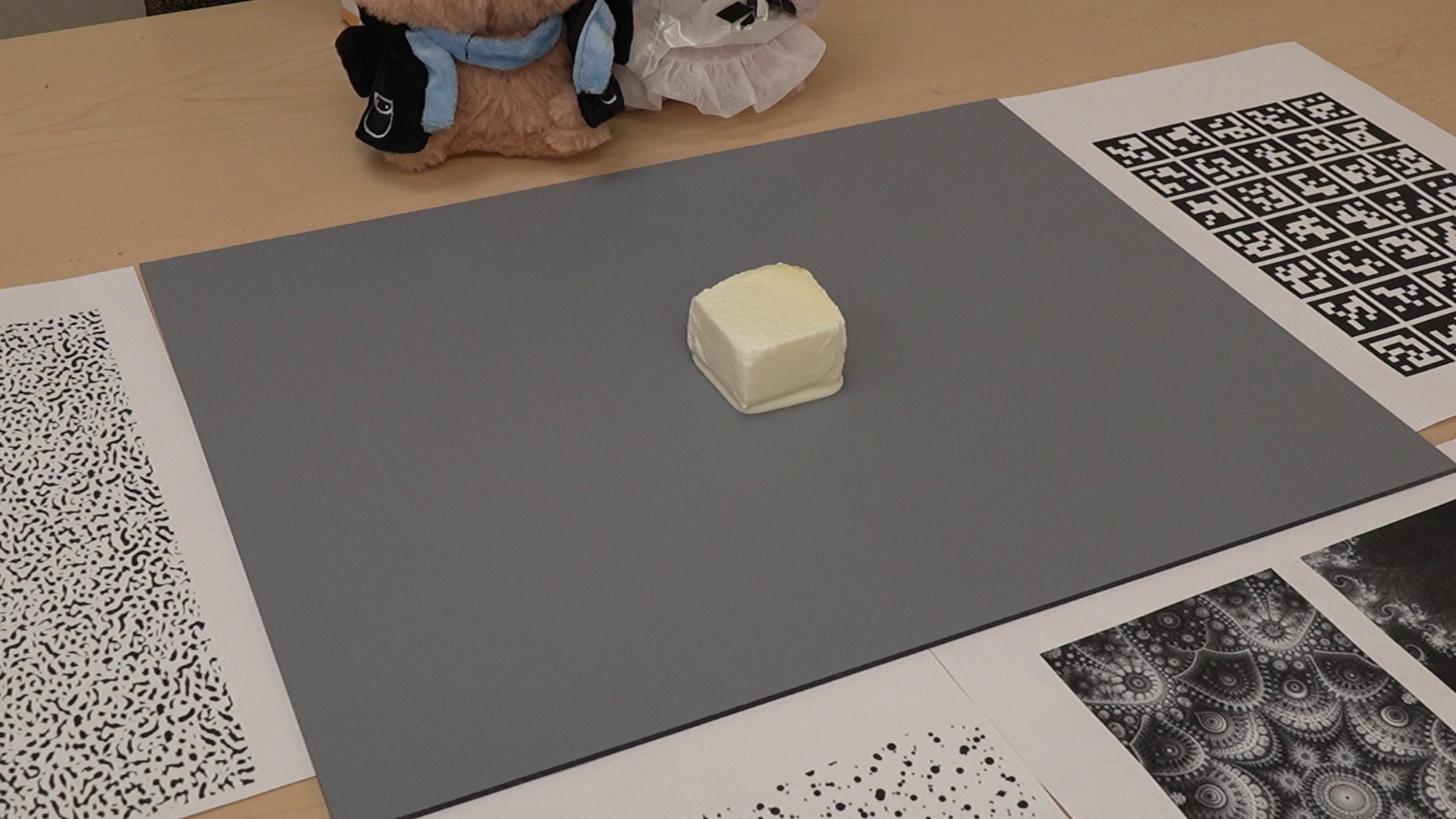}} & \frame{\includegraphics[width=0.2\textwidth]{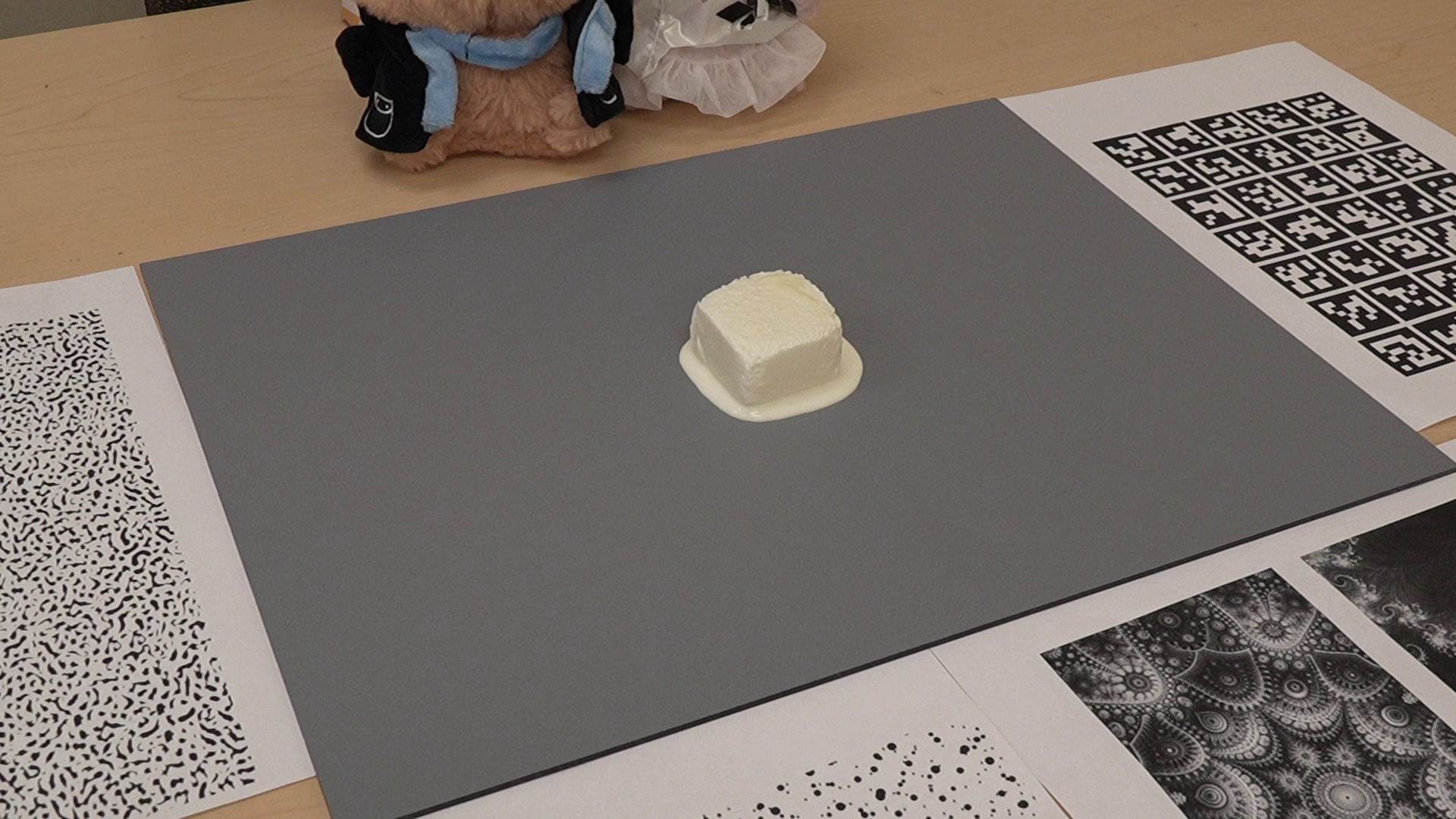}} & \frame{\includegraphics[width=0.2\textwidth]{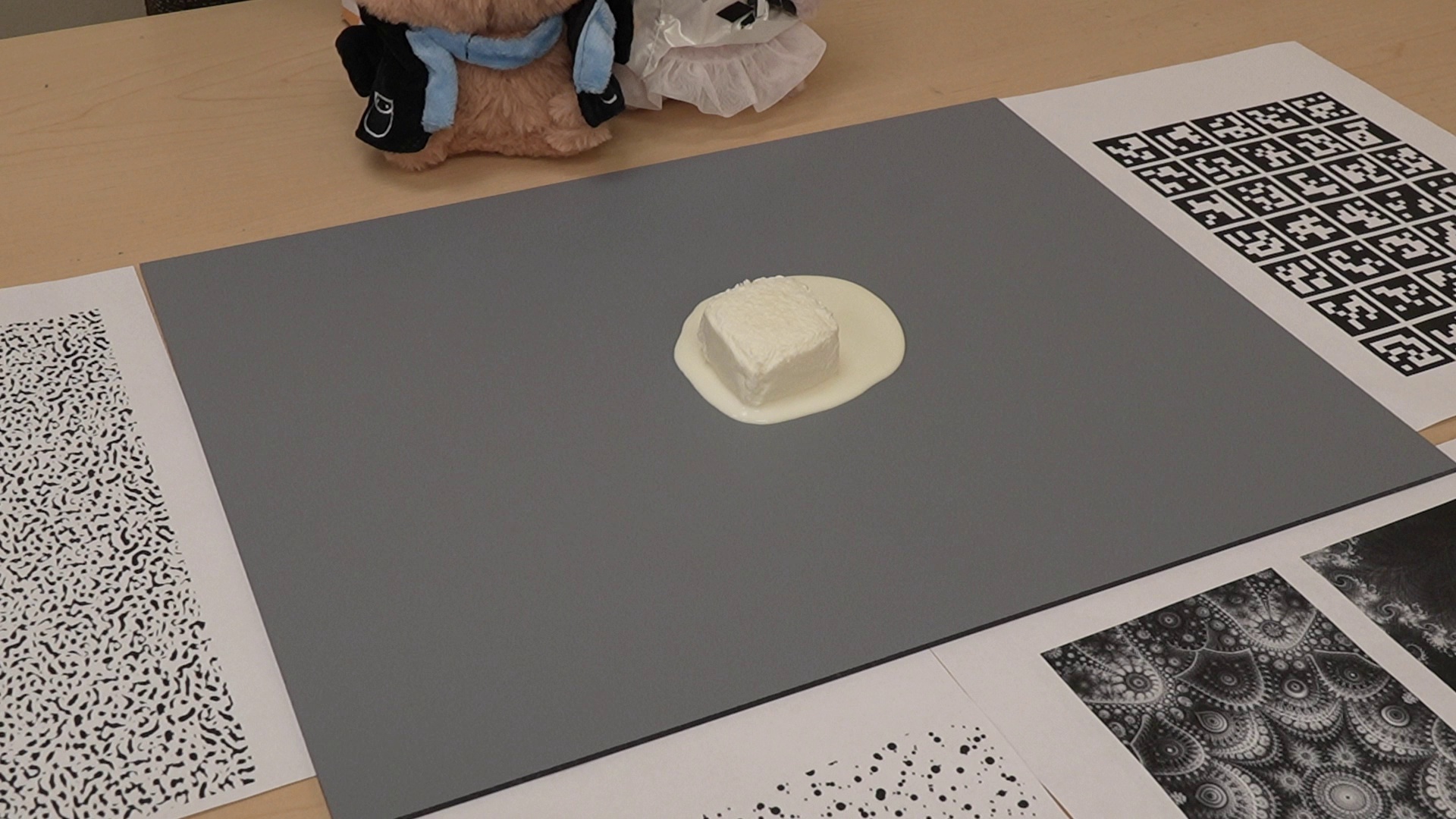}} \\

     \raisebox{1.5\normalbaselineskip}[0pt][0pt]{\rotatebox[origin=c]{90}{\scriptsize Ours}} &\frame{\includegraphics[width=0.2\textwidth]{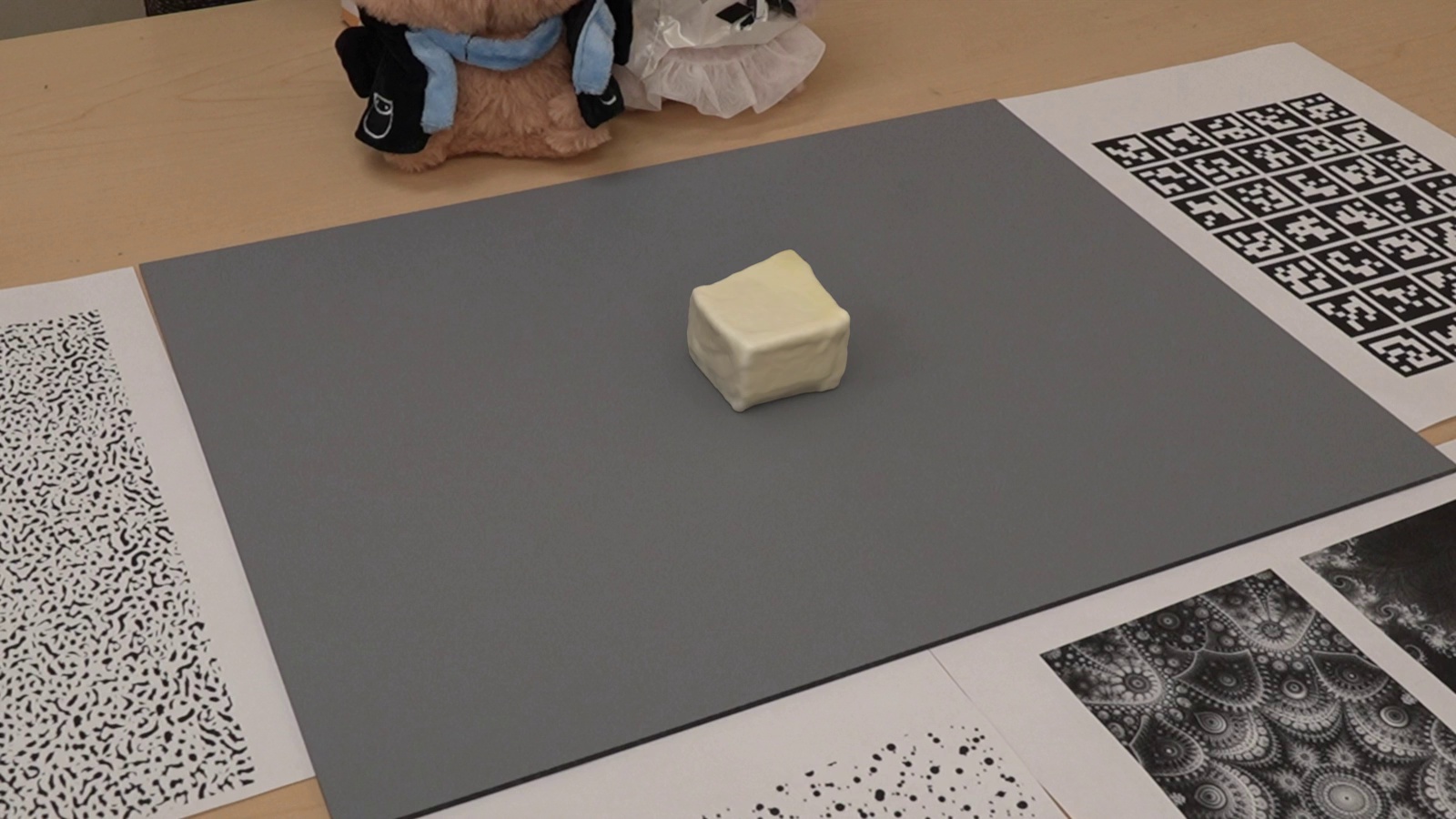}} &\frame{\includegraphics[width=0.2\textwidth]{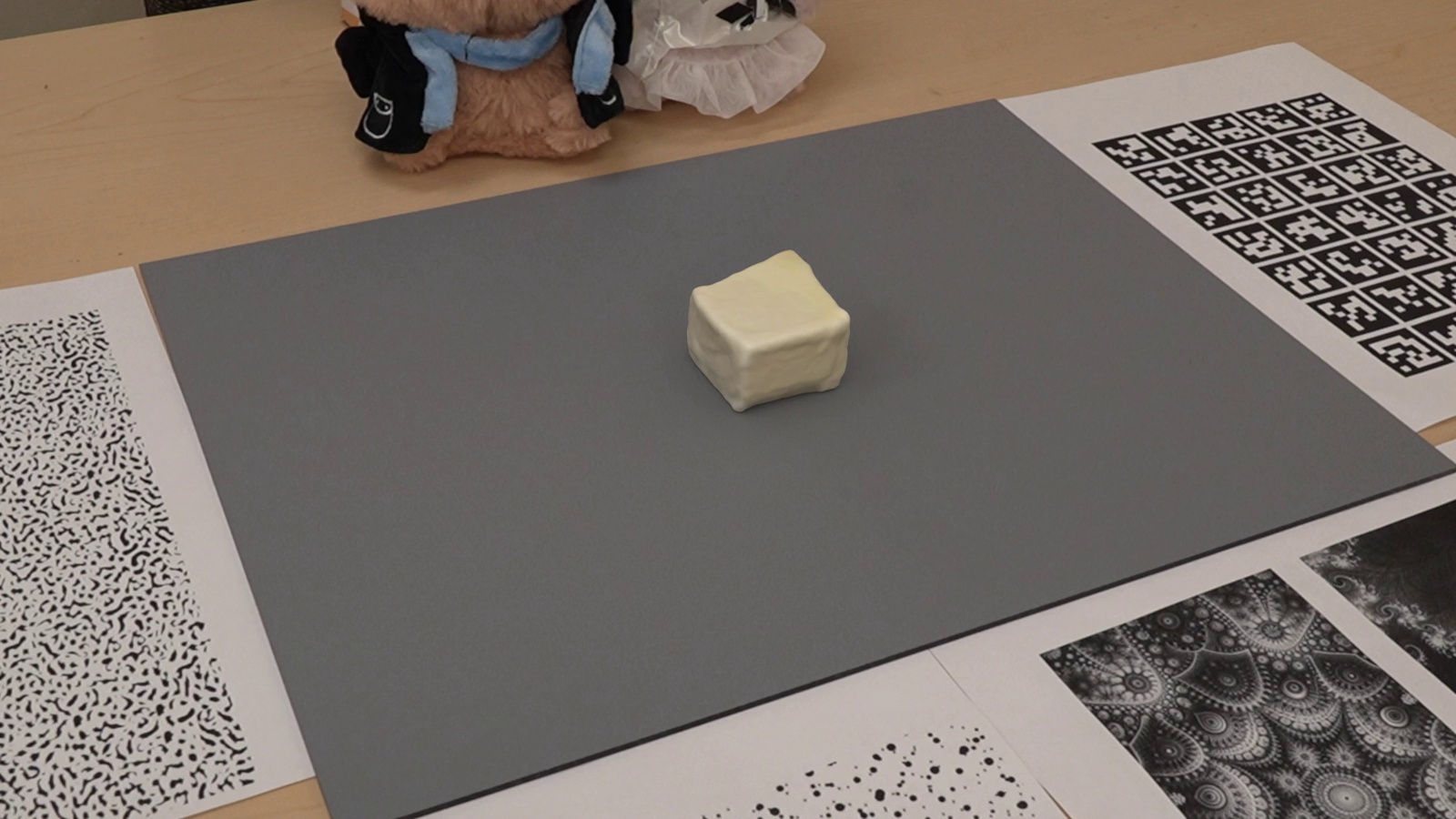}} &\frame{\includegraphics[width=0.2\textwidth]{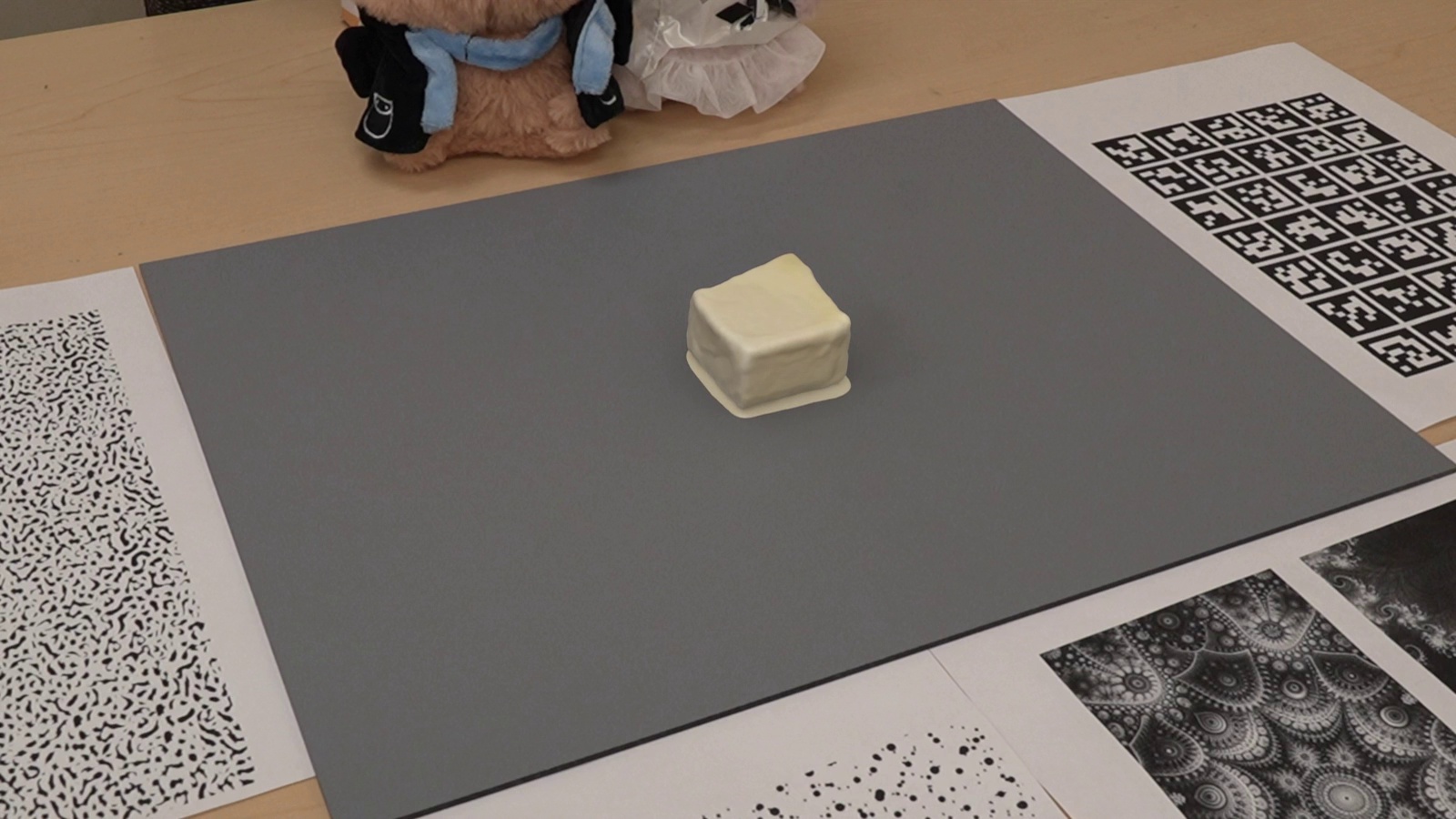}} &\frame{\includegraphics[width=0.2\textwidth]{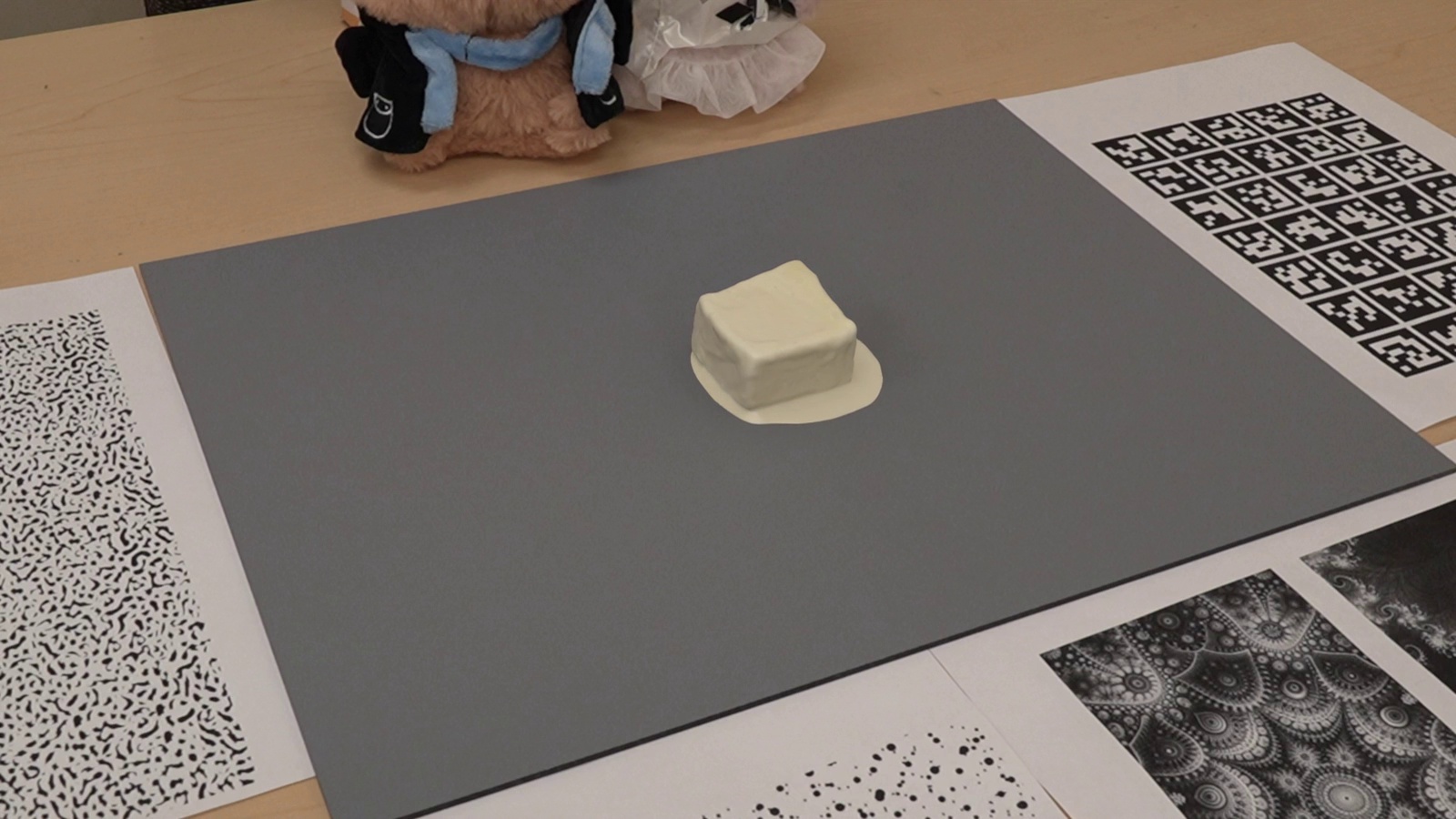}} &\frame{\includegraphics[width=0.2\textwidth]{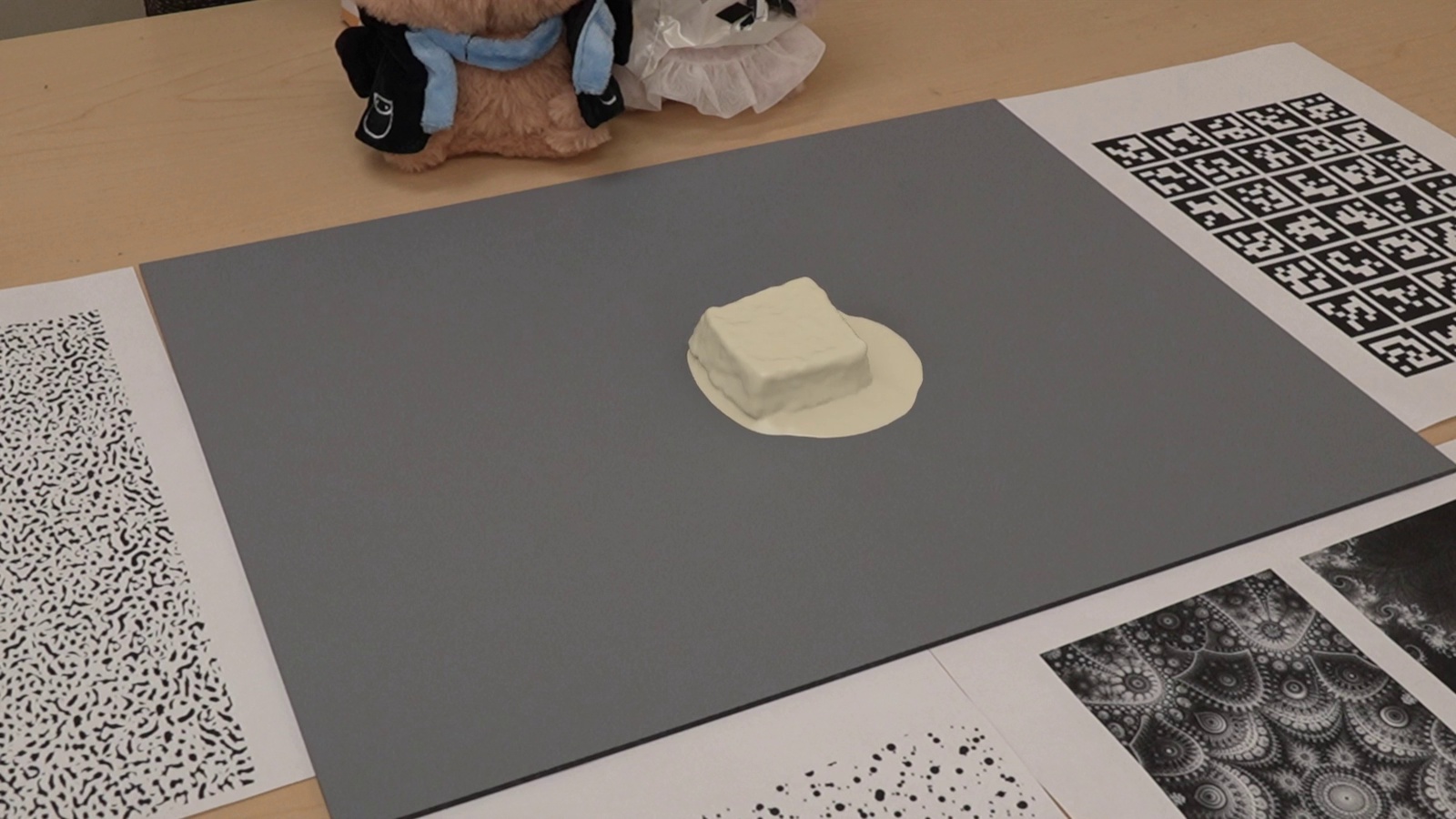}} \\

    \raisebox{1.5\normalbaselineskip}[0pt][0pt]{\rotatebox[origin=c]{90}{\scriptsize Gen-4}} &\frame{\includegraphics[width=0.2\textwidth]{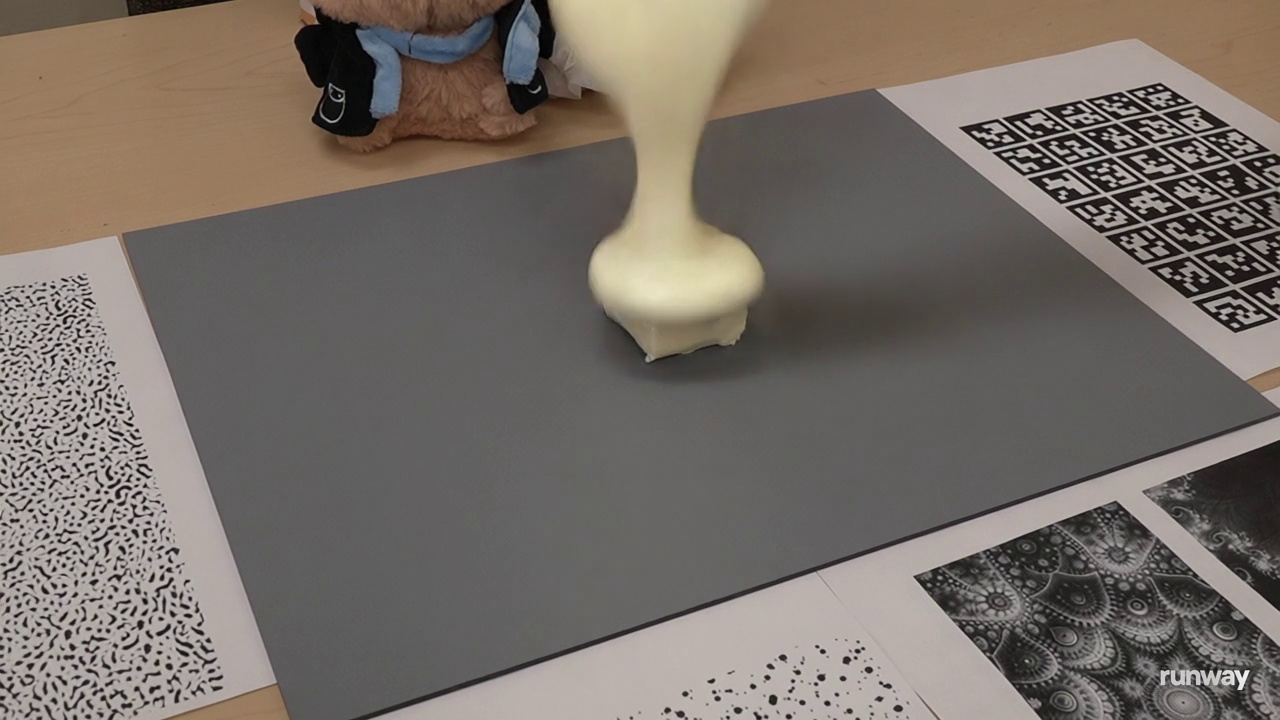}} &\frame{\includegraphics[width=0.2\textwidth]{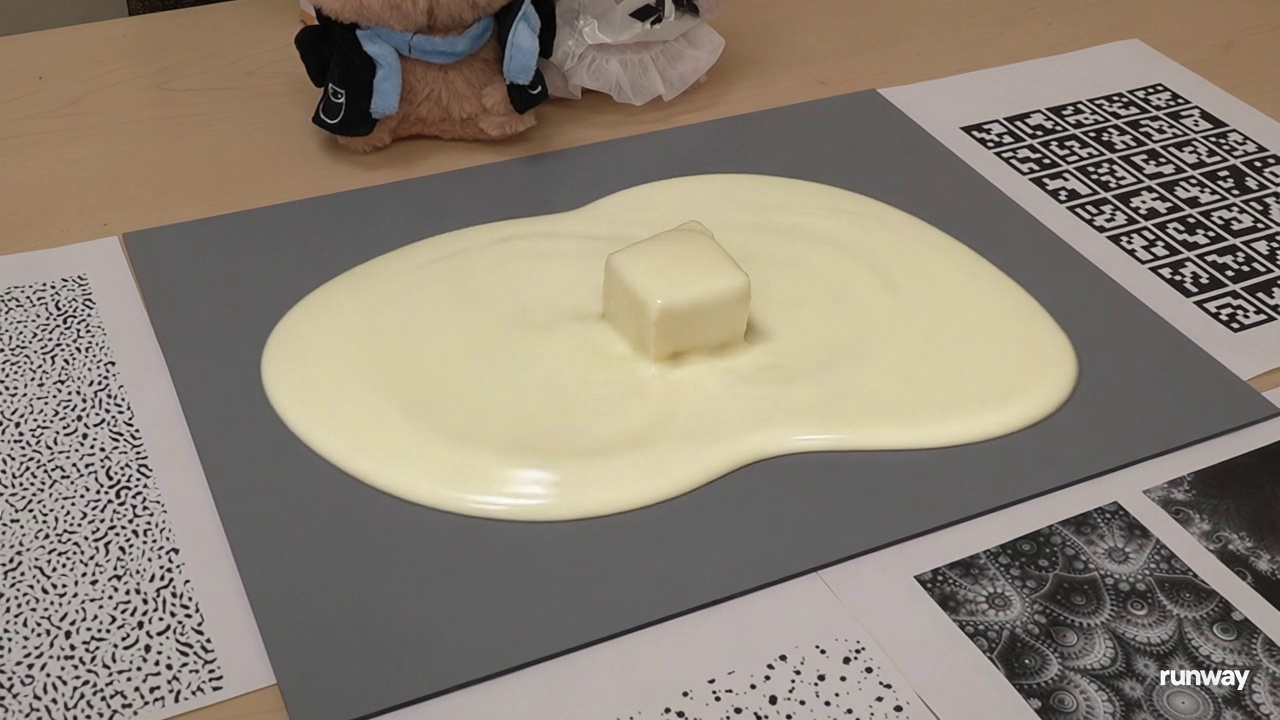}} &\frame{\includegraphics[width=0.2\textwidth]{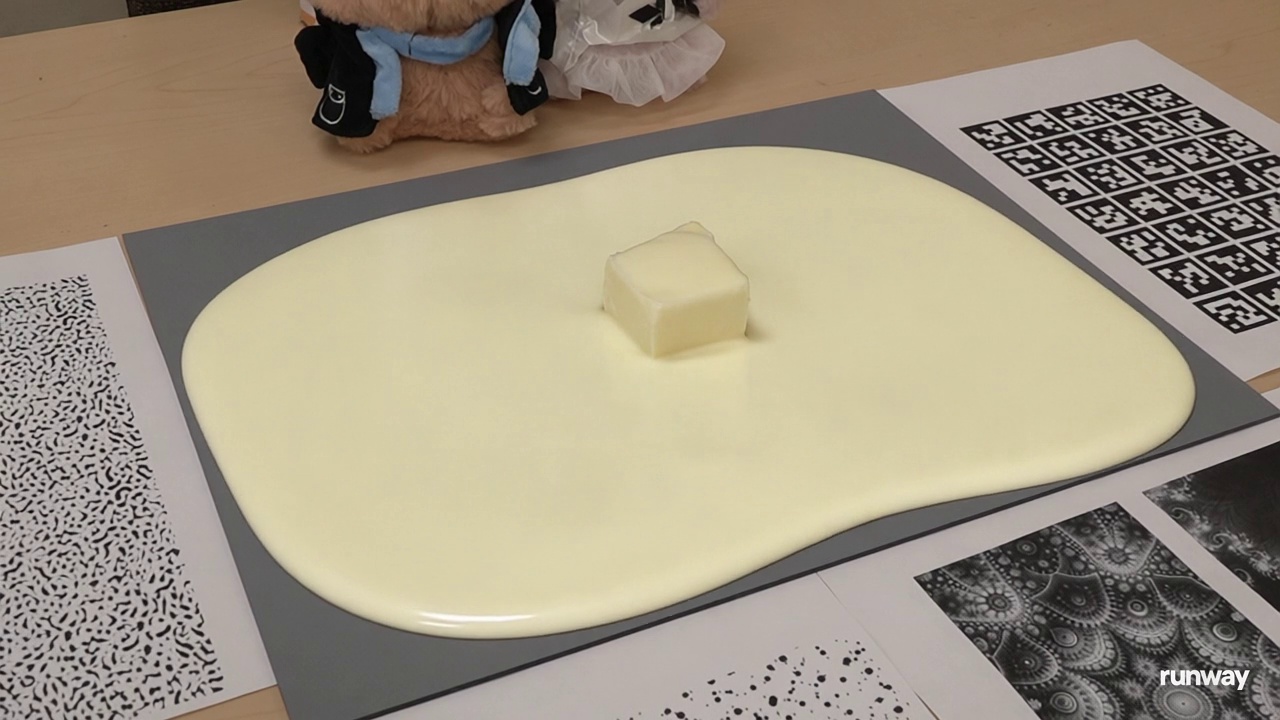}} &\frame{\includegraphics[width=0.2\textwidth]{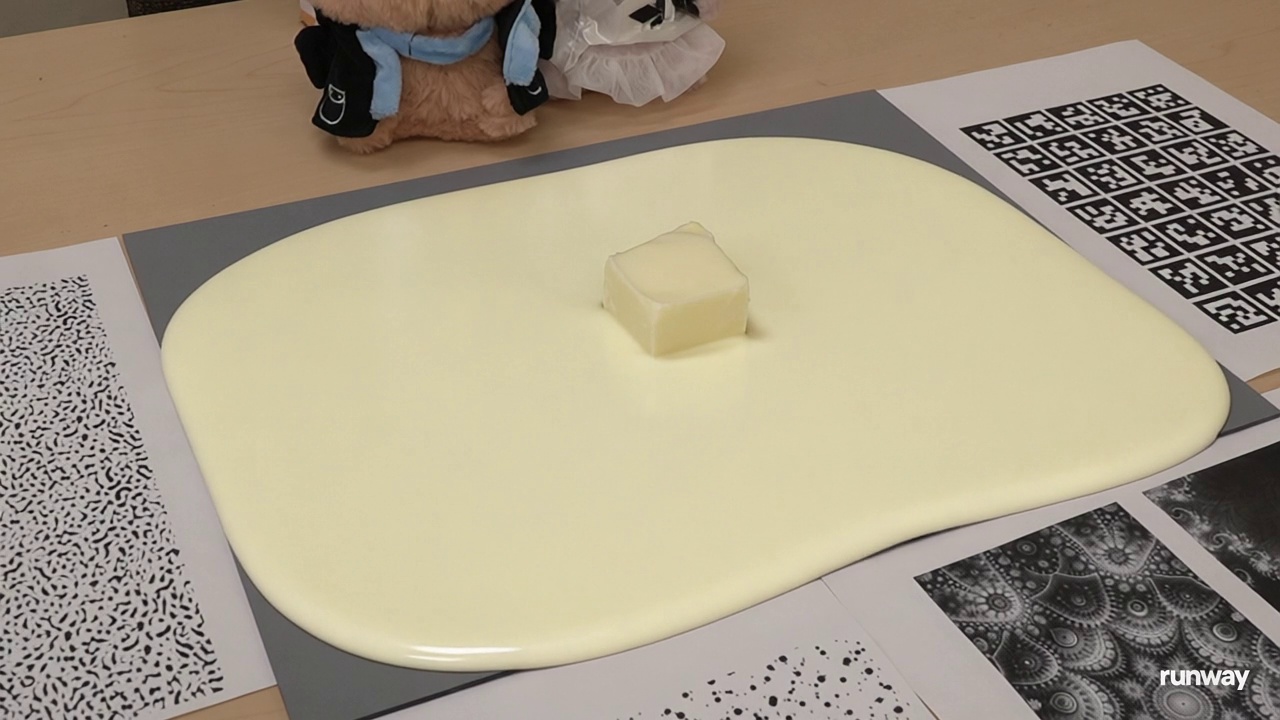}} &\frame{\includegraphics[width=0.2\textwidth]{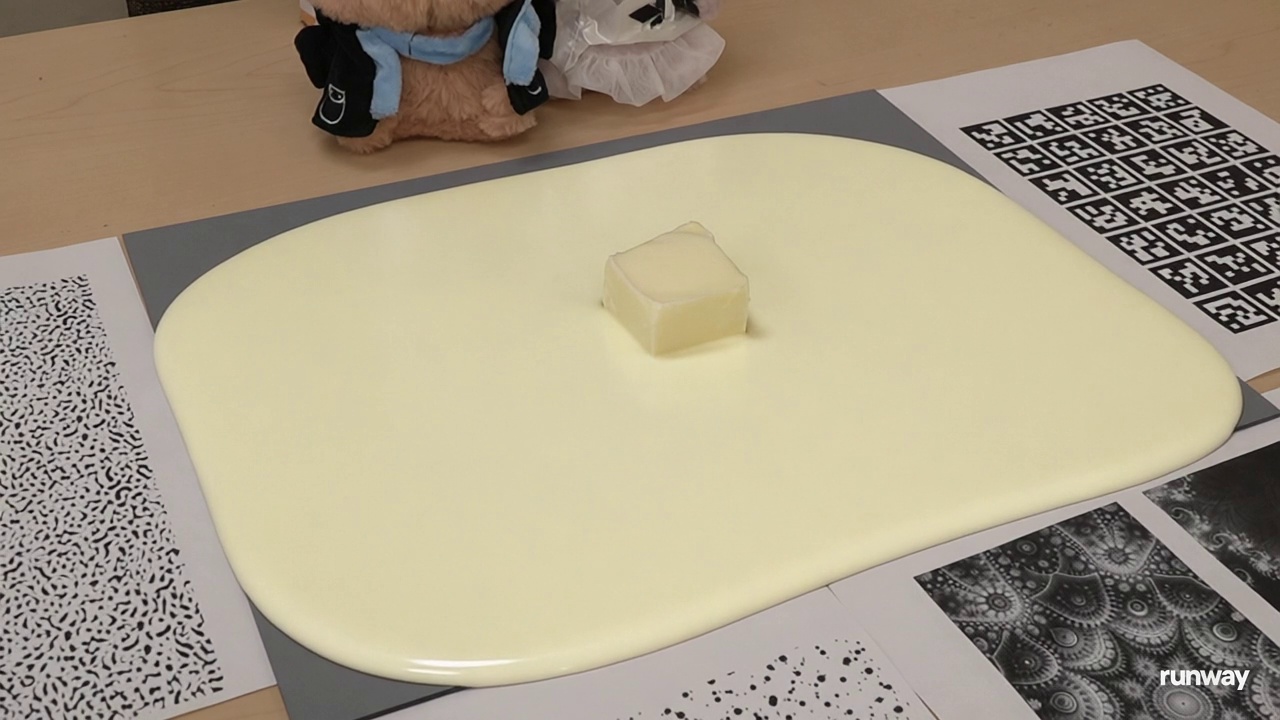}} \\

    \raisebox{1.5\normalbaselineskip}[0pt][0pt]{\rotatebox[origin=c]{90}{\scriptsize{CogVideoX~\cite{yang2024cogvideox}}}} &\frame{\includegraphics[width=0.2\textwidth]{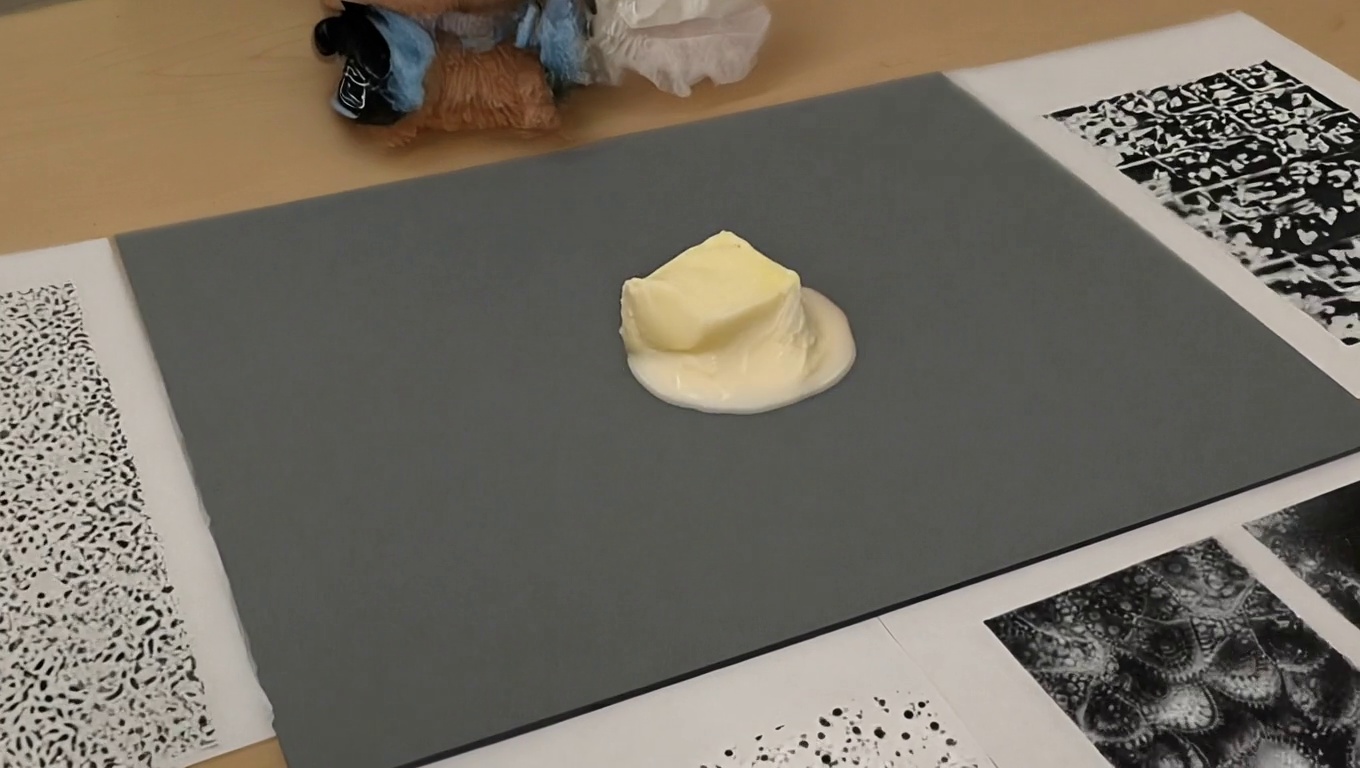}} &\frame{\includegraphics[width=0.2\textwidth]{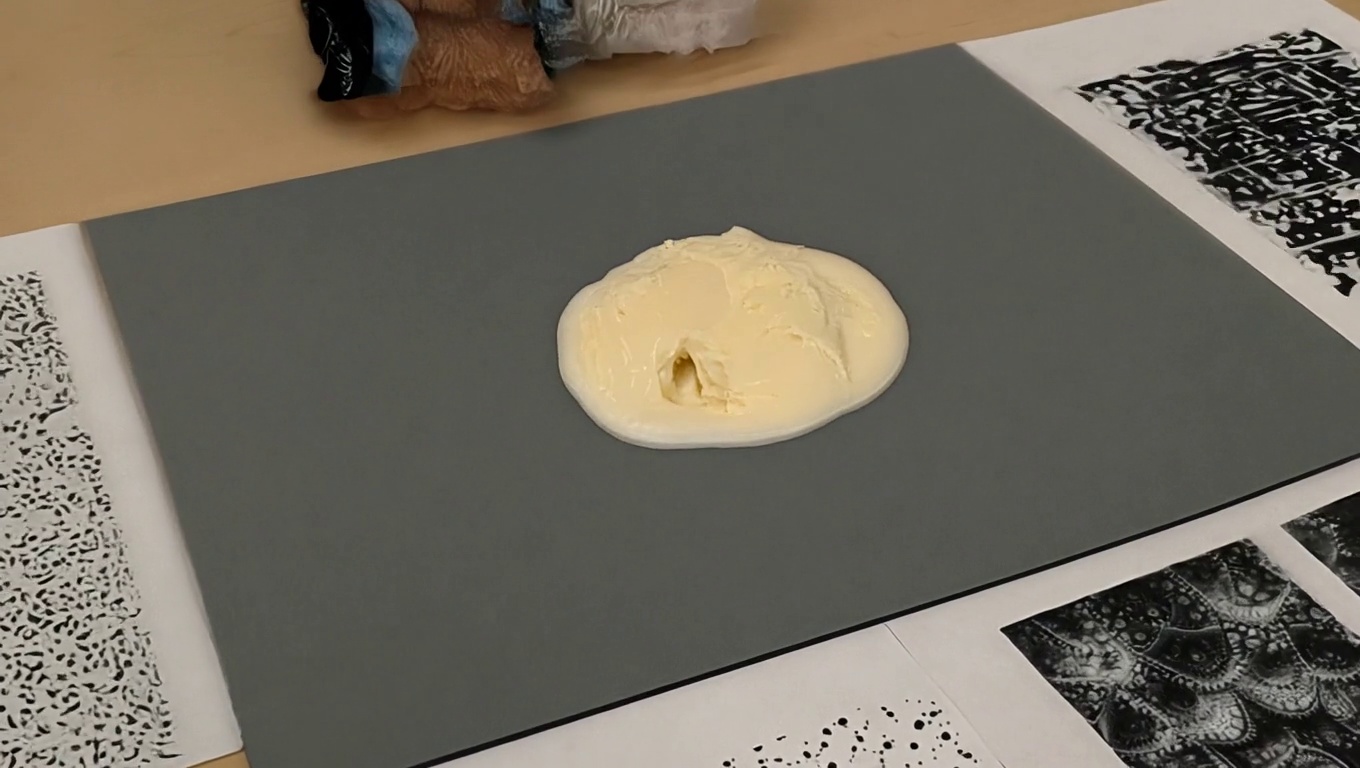}} &\frame{\includegraphics[width=0.2\textwidth]{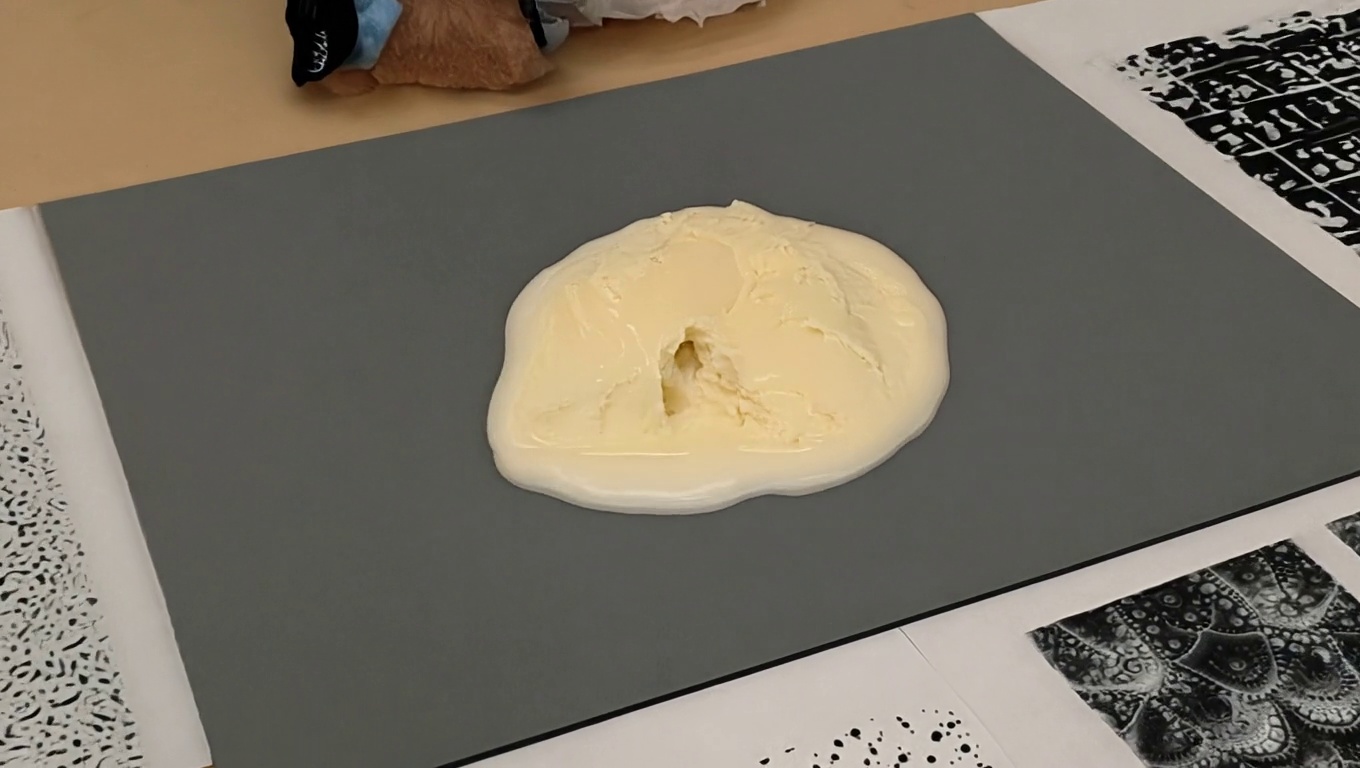}} &\frame{\includegraphics[width=0.2\textwidth]{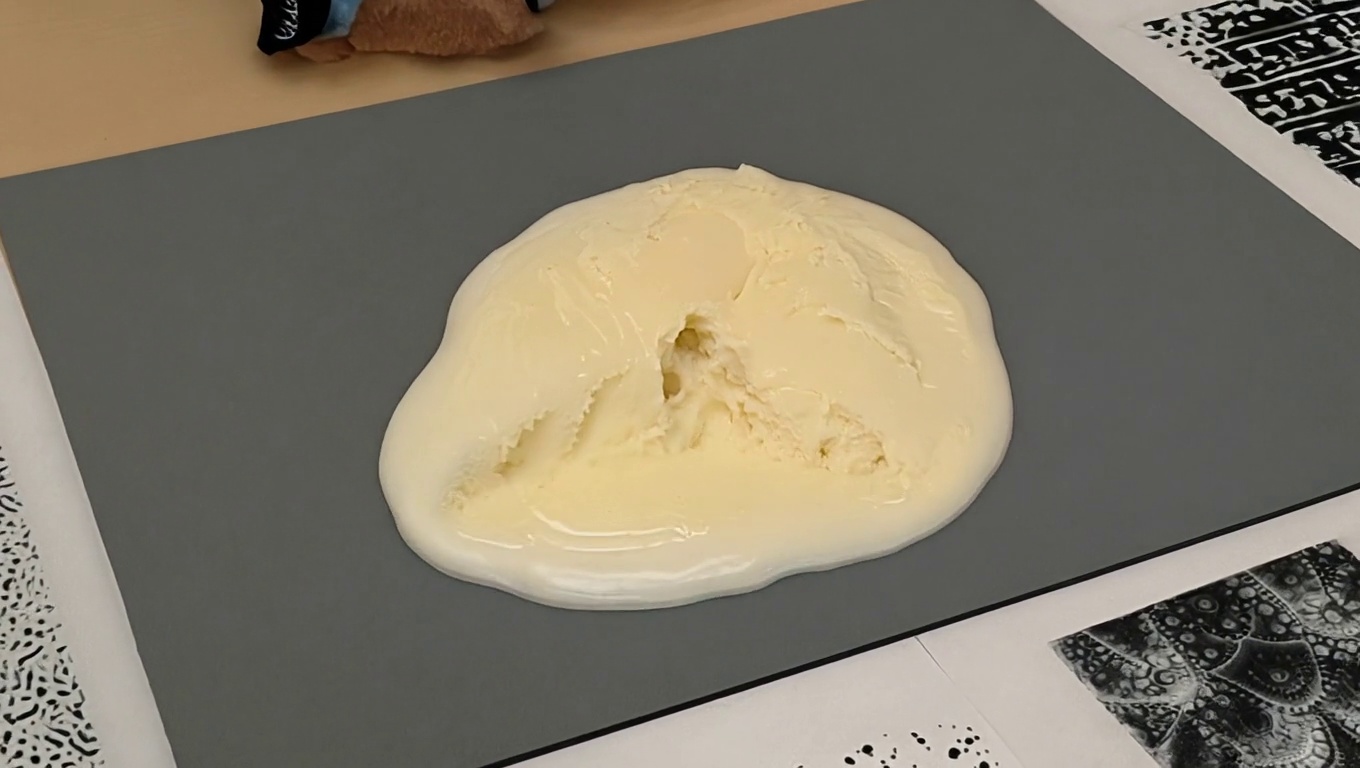}} &\frame{\includegraphics[width=0.2\textwidth]{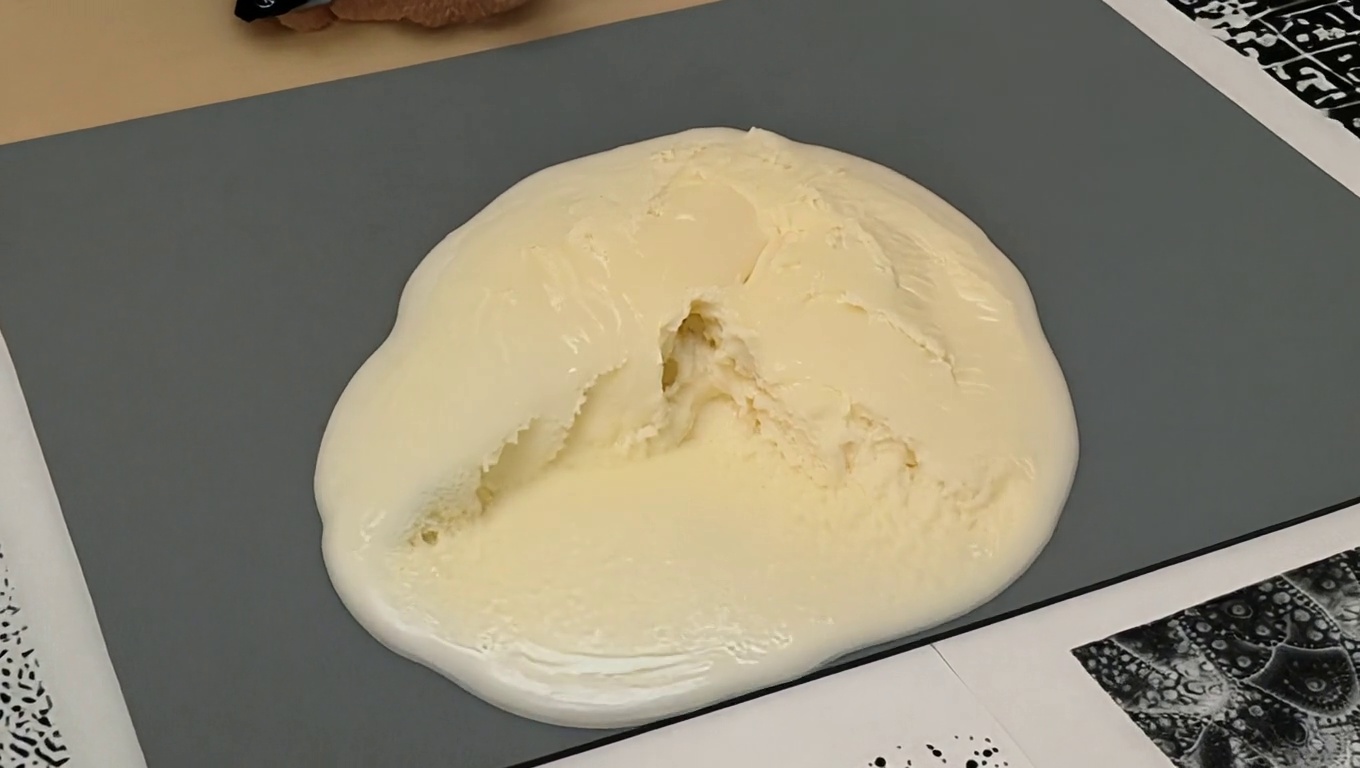}}  \\

    \raisebox{1.5\normalbaselineskip}[0pt][0pt]{\rotatebox[origin=c]{90}{\scriptsize{LTX~\cite{hacohen2024ltx}}}} &\frame{\includegraphics[width=0.2\textwidth]{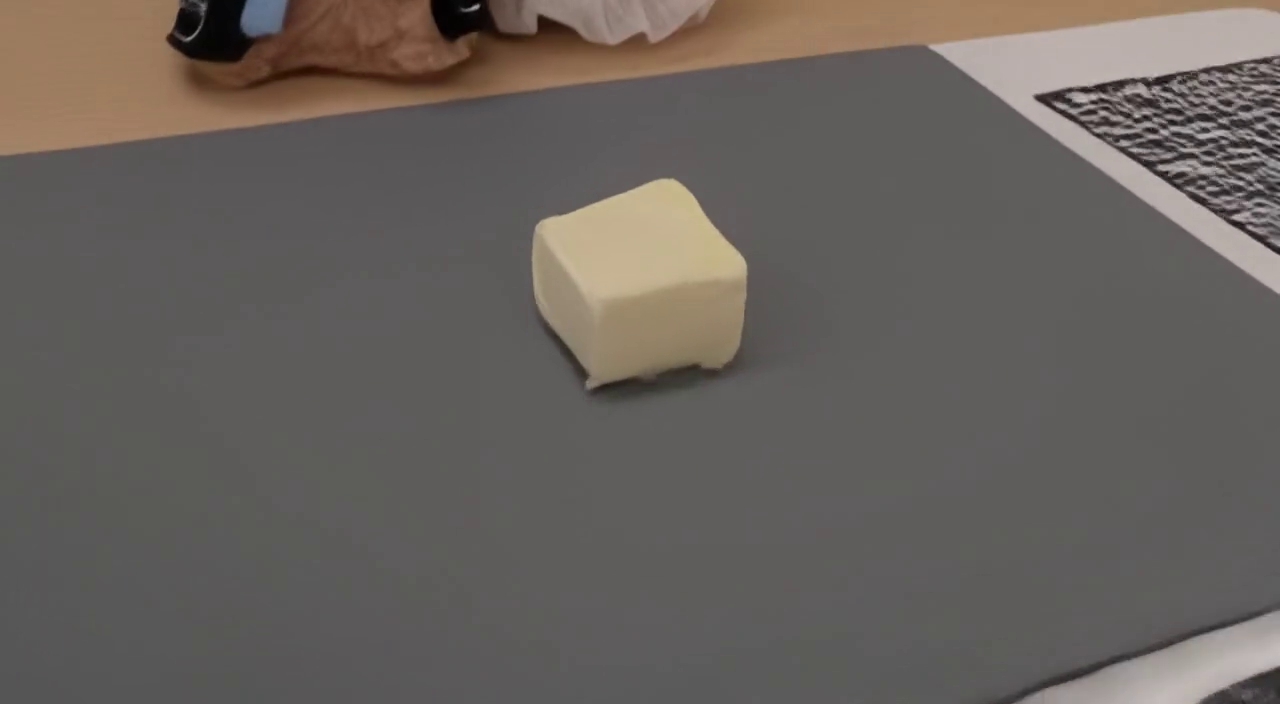}} &\frame{\includegraphics[width=0.2\textwidth]{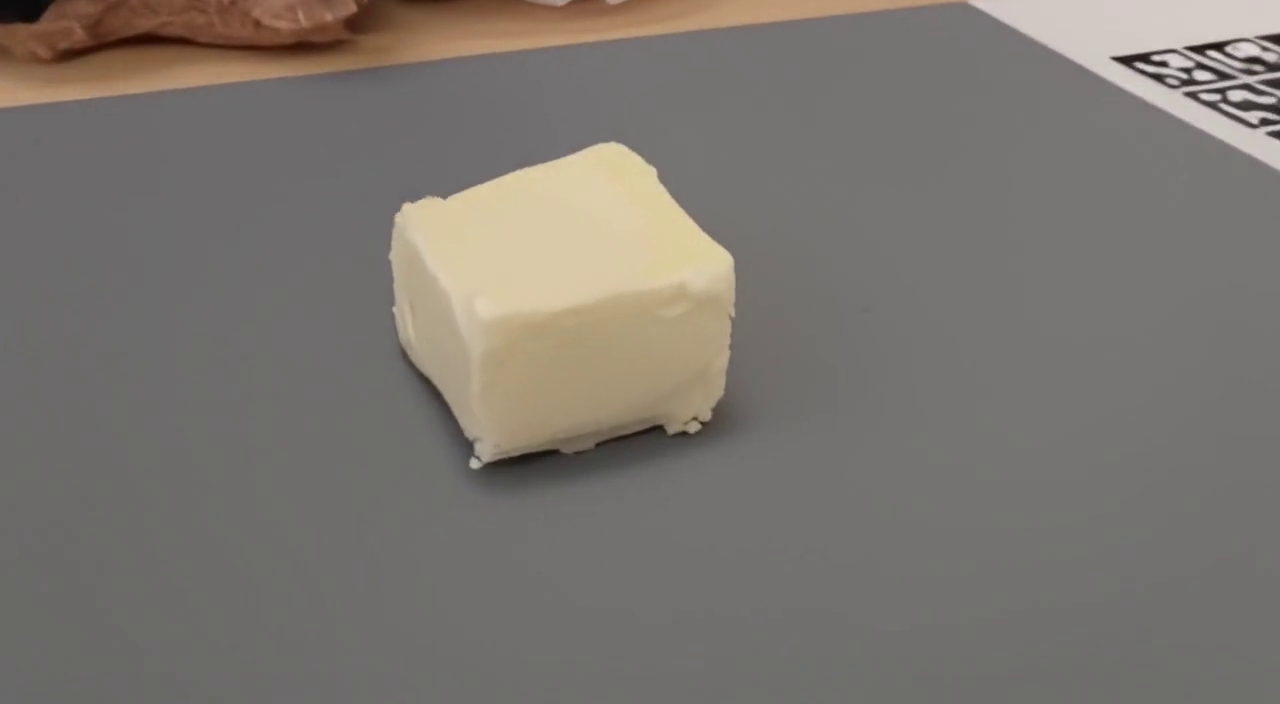}} &\frame{\includegraphics[width=0.2\textwidth]{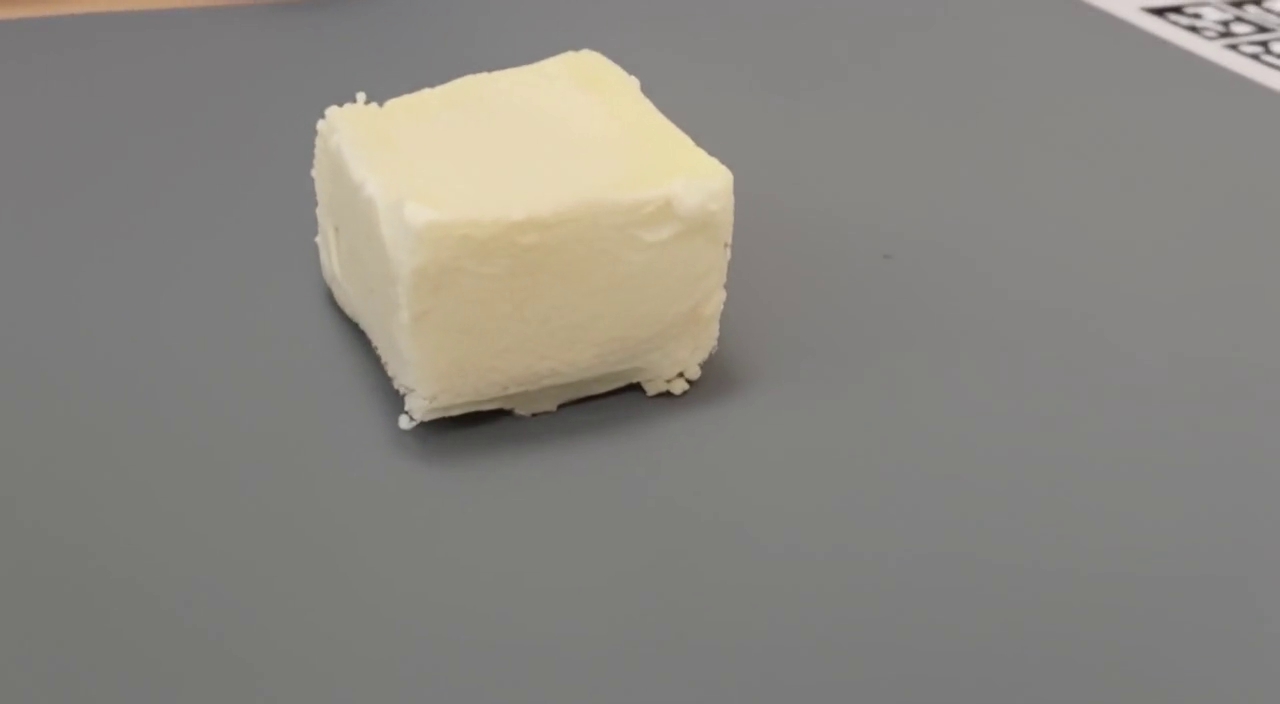}} &\frame{\includegraphics[width=0.2\textwidth]{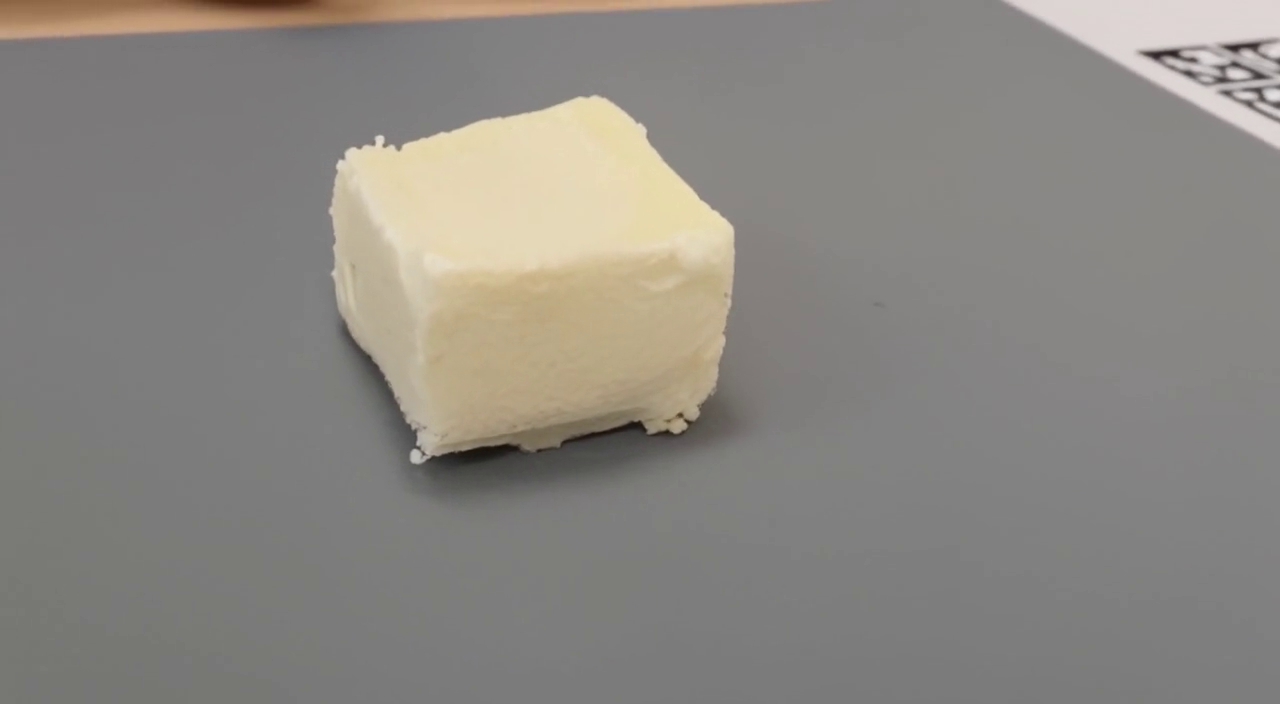}} &\frame{\includegraphics[width=0.2\textwidth]{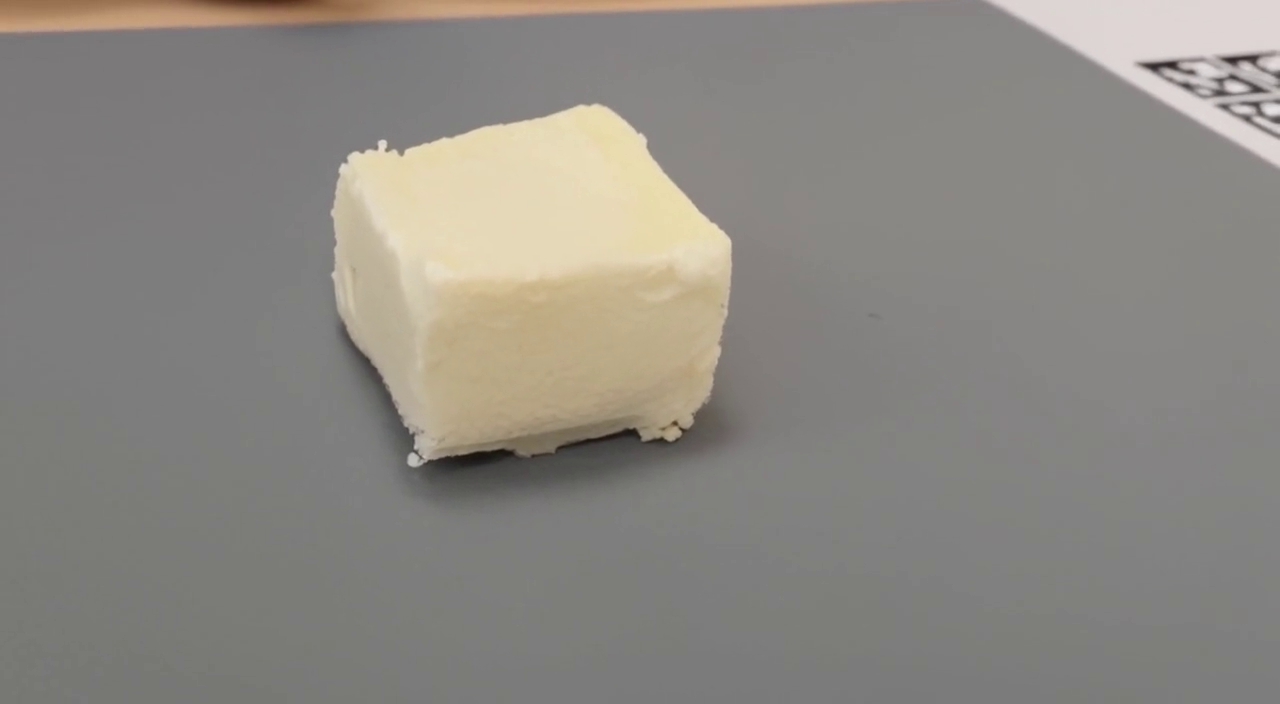}} \\

    \raisebox{1.5\normalbaselineskip}[0pt][0pt]{\rotatebox[origin=c]{90}{\scriptsize KlingAI}} &\frame{\includegraphics[width=0.2\textwidth]{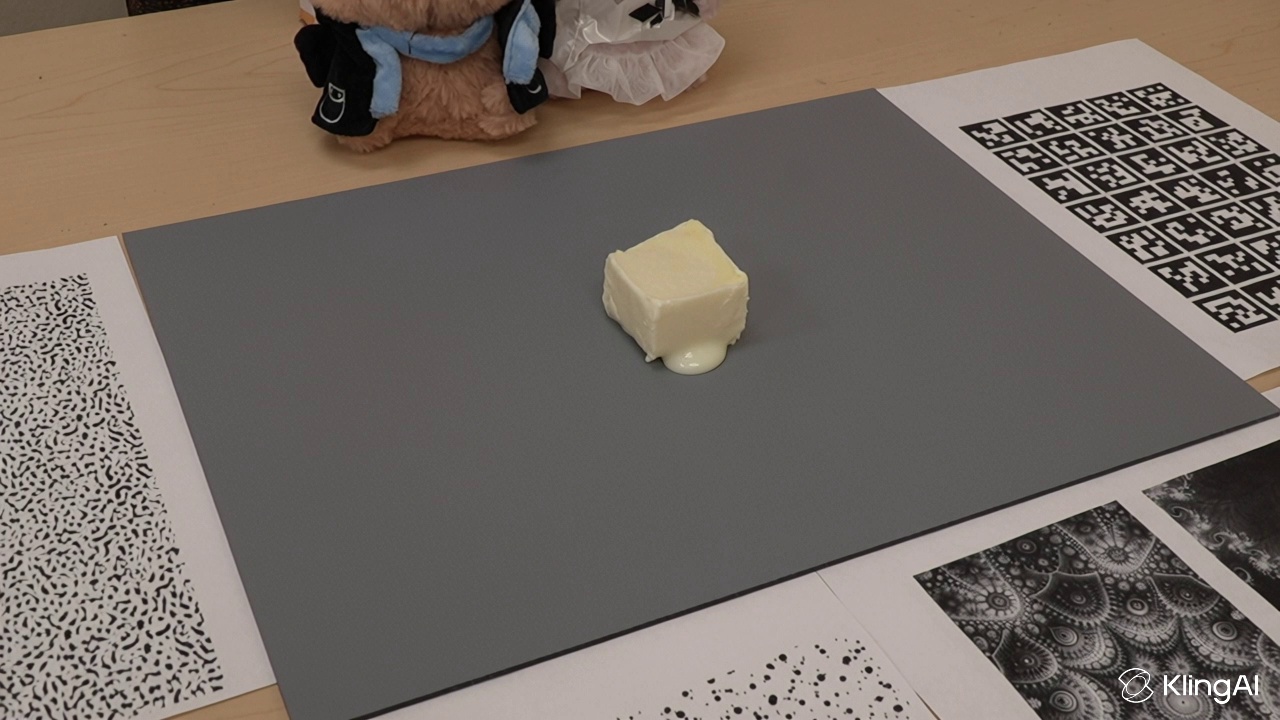}} &\frame{\includegraphics[width=0.2\textwidth]{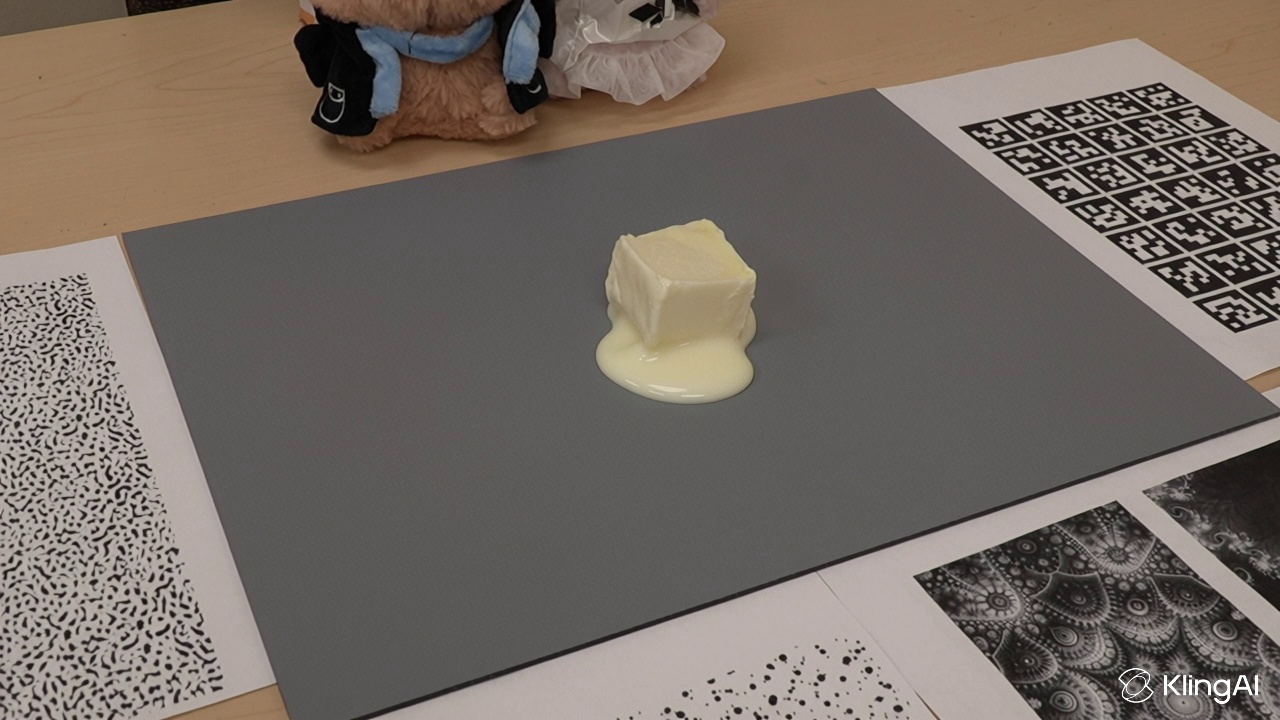}} &\frame{\includegraphics[width=0.2\textwidth]{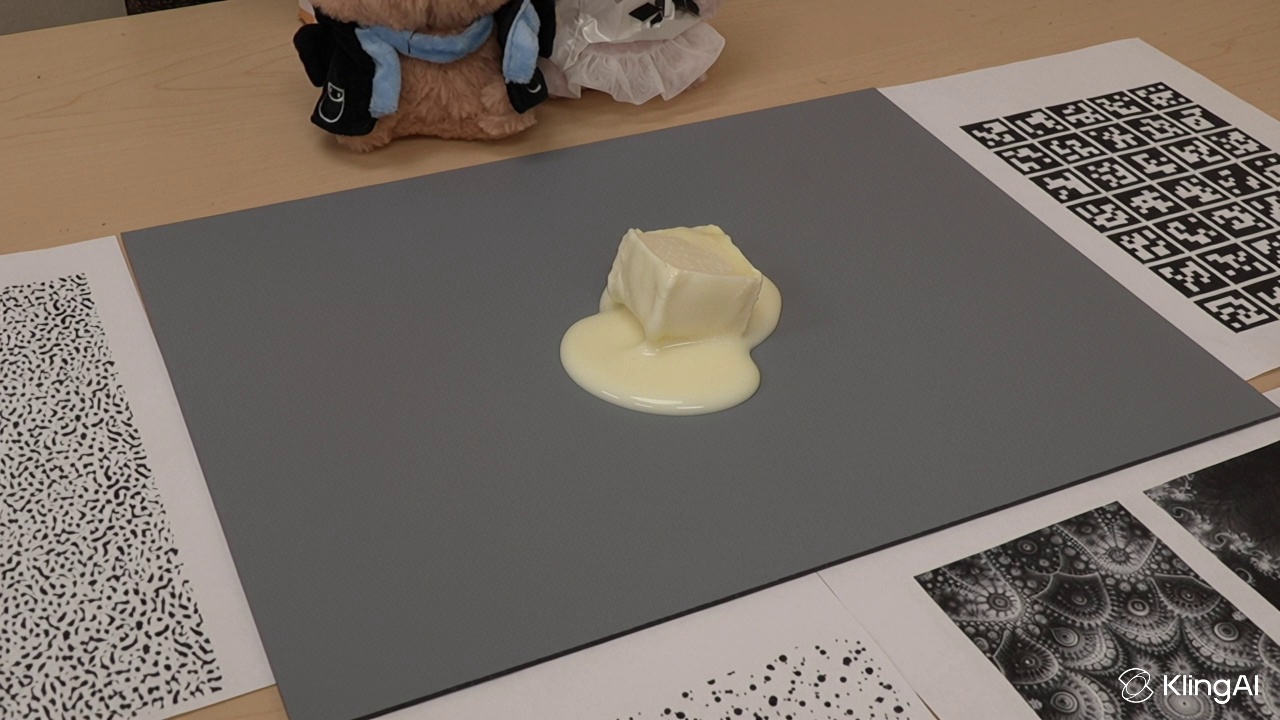}} &\frame{\includegraphics[width=0.2\textwidth]{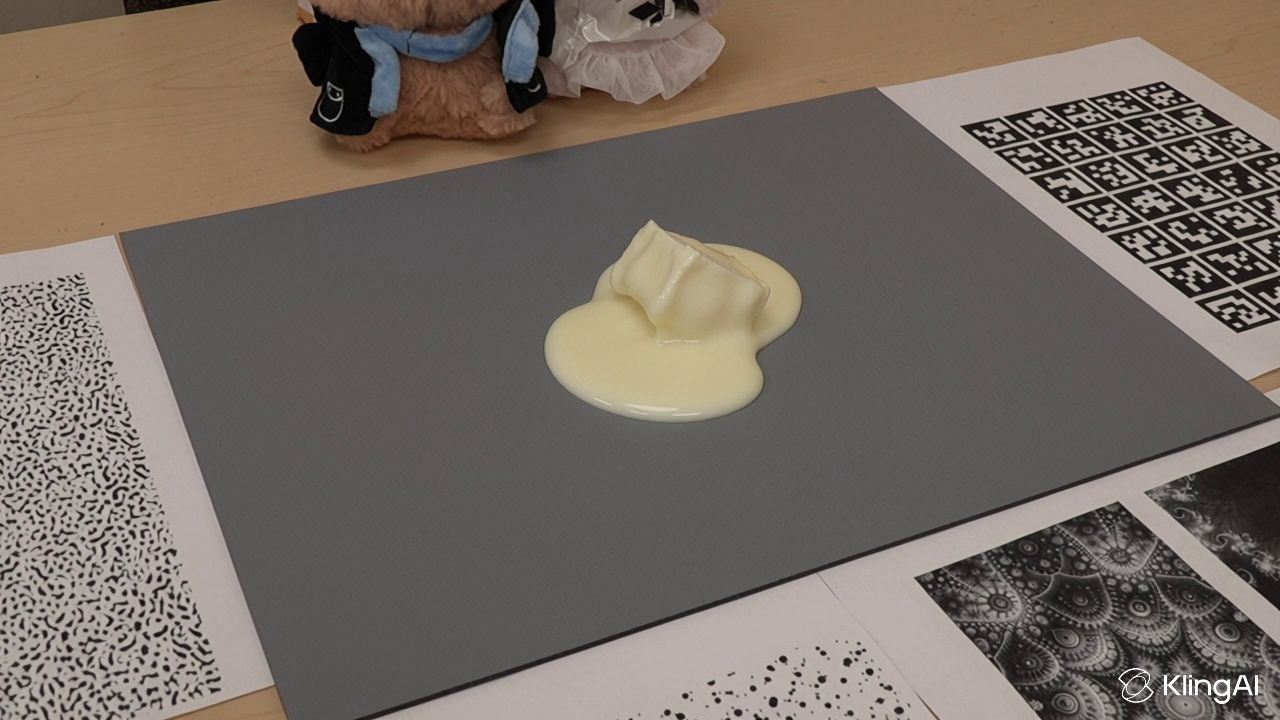}} &\frame{\includegraphics[width=0.2\textwidth]{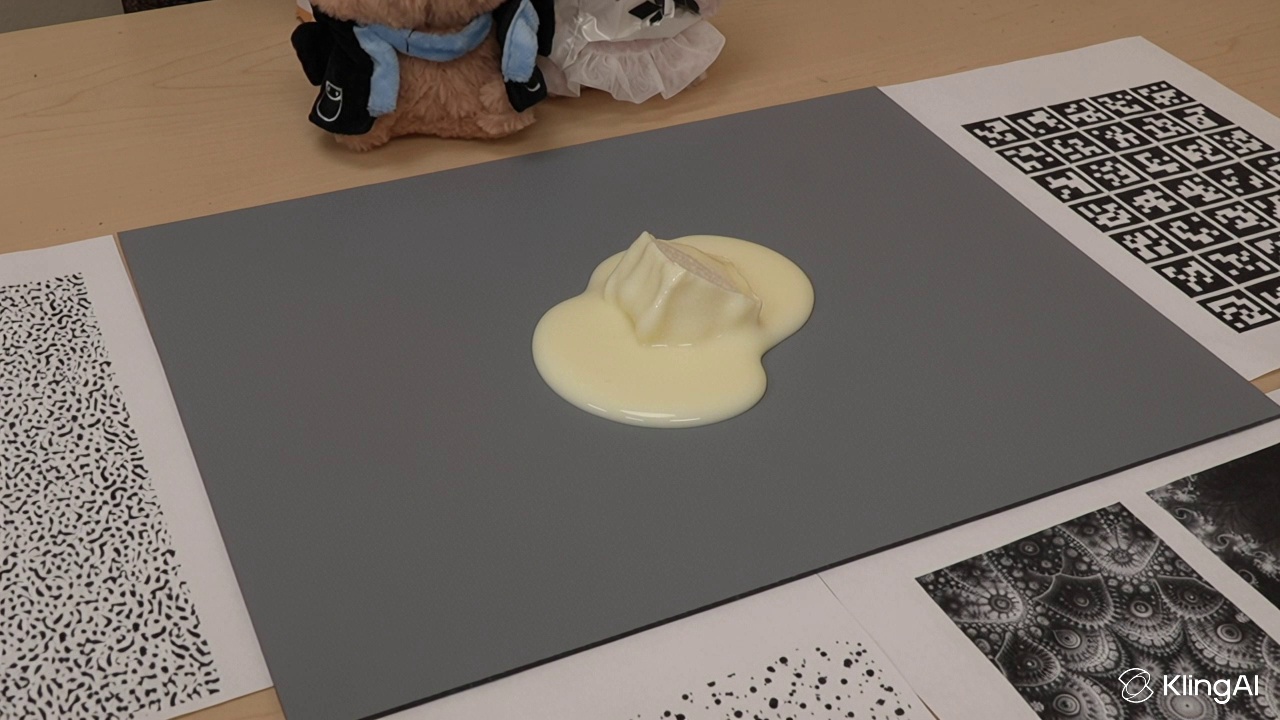}} \\

    \raisebox{1.5\normalbaselineskip}[0pt][0pt]{\rotatebox[origin=c]{90}{\scriptsize Wan2.1~\cite{wan21}}} &\frame{\includegraphics[width=0.2\textwidth]{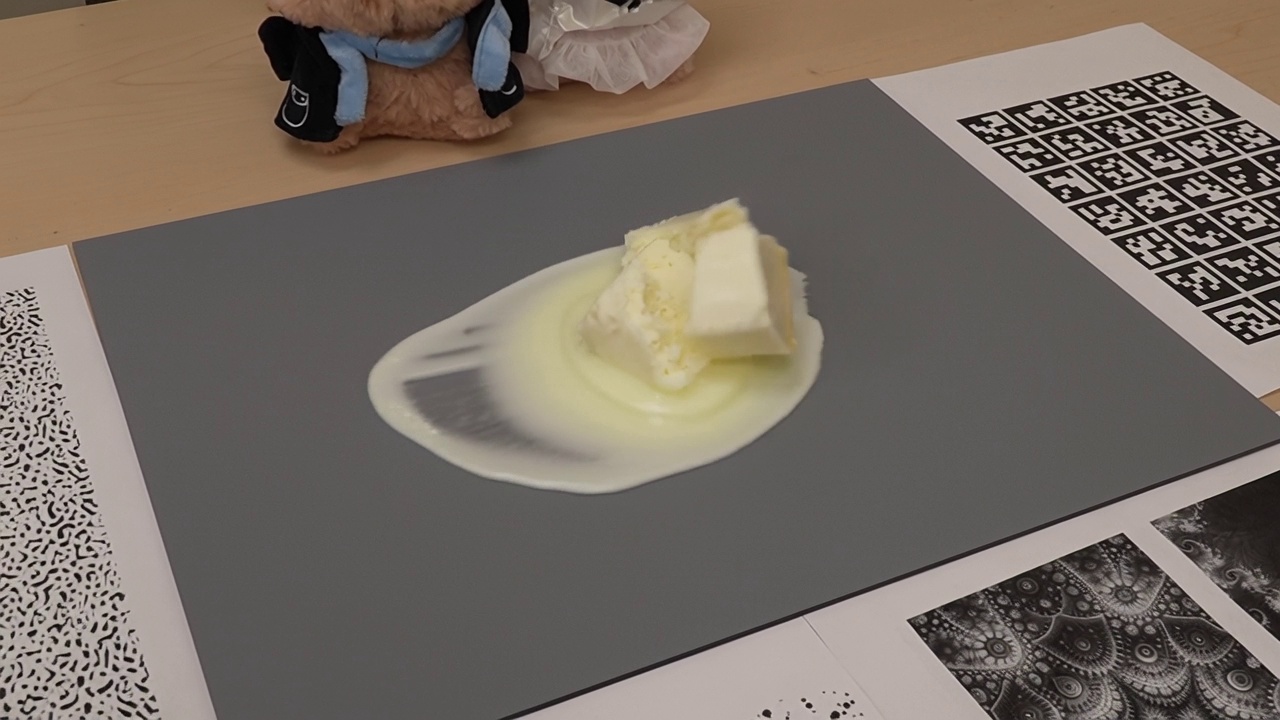}} &\frame{\includegraphics[width=0.2\textwidth]{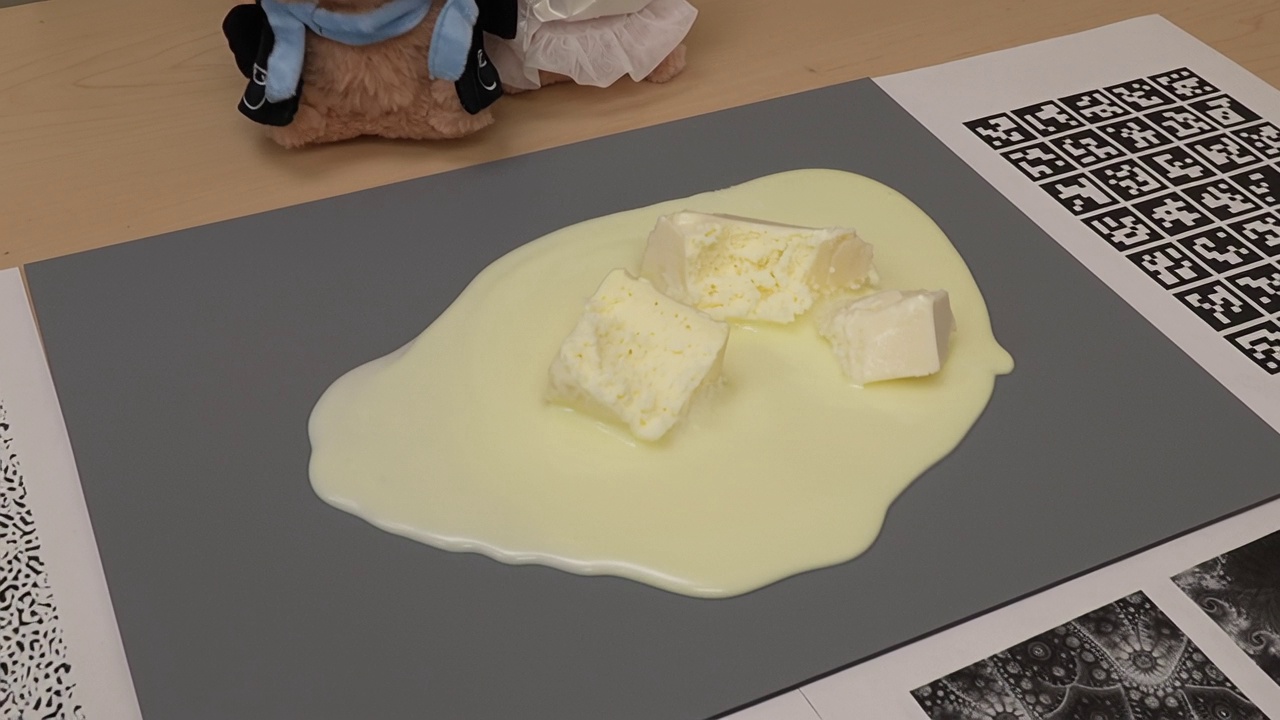}} &\frame{\includegraphics[width=0.2\textwidth]{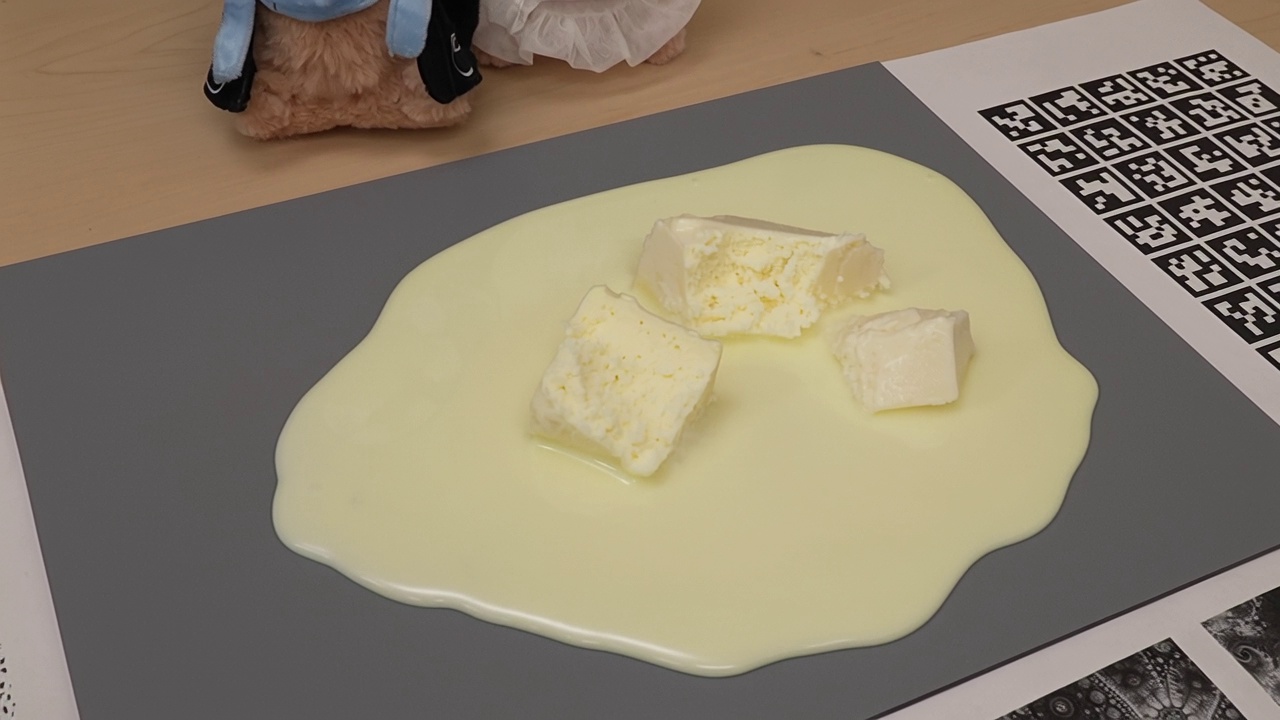}} &\frame{\includegraphics[width=0.2\textwidth]{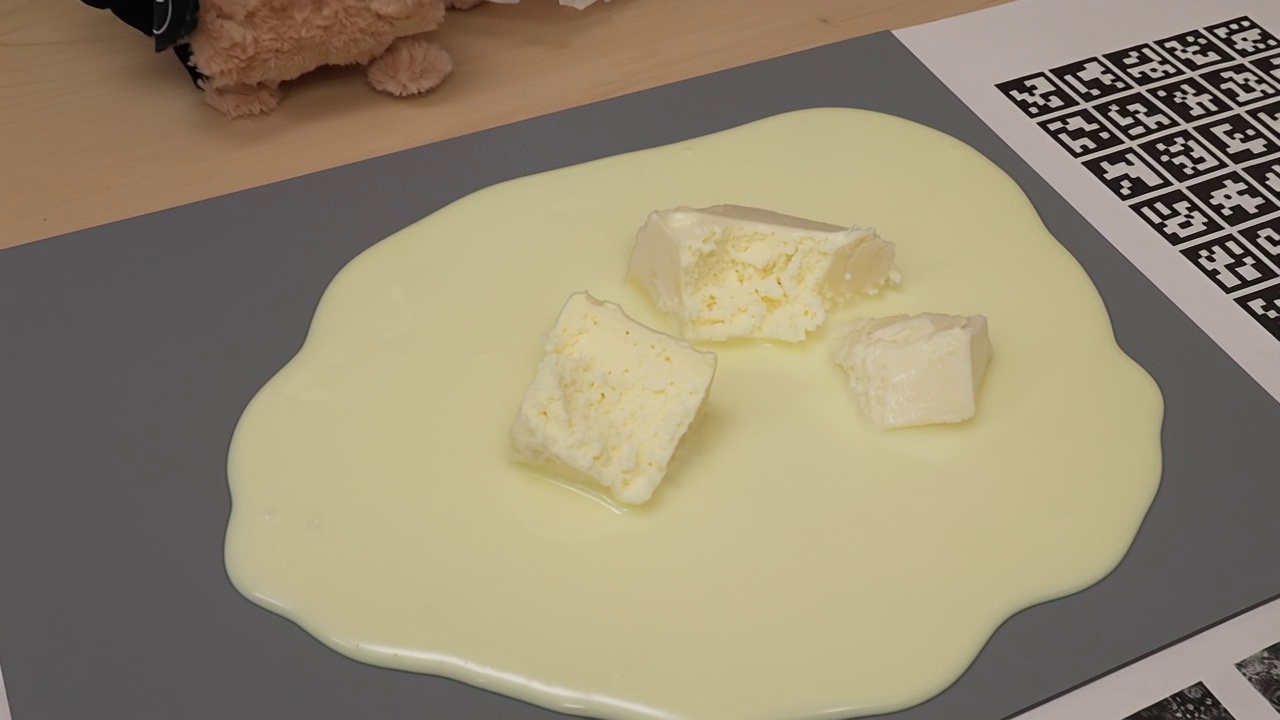}} &\frame{\includegraphics[width=0.2\textwidth]{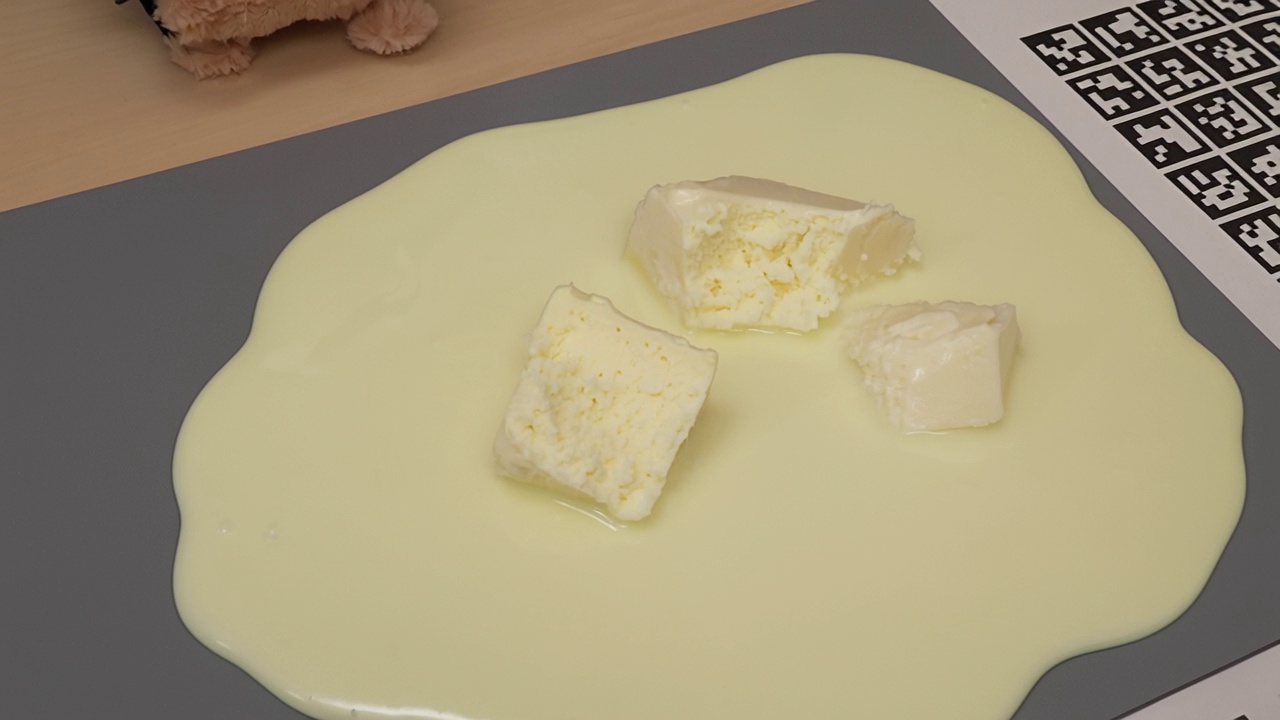}} \\

    & $t=10$ & $t=20$ & $t=30$ & $t=40$ & $t=50$  \\
    \end{tabular}%
    }
    \vspace{-1em}
    \caption{\textbf{Qualitative results of forward simulation.} MELT produces realistic melting with consistent volume loss, stable geometry, and physically plausible dynamics.}
     \vspace{-1em}
    \label{fig:qual_sim_ice_cream}
\end{figure*}

\begin{figure*}[t]
    \centering\setlength{\tabcolsep}{0.1em}
    \resizebox{1.0\textwidth}{!}{%
    \begin{tabular}{@{}lccccc@{}}

     \raisebox{1.5\normalbaselineskip}[0pt][0pt]{\rotatebox[origin=c]{90}{\scriptsize Reference}} &\frame{\includegraphics[width=0.2\textwidth]{figs/qual_sim/ice_cube_071/gt/00000.jpg}} & \frame{\includegraphics[width=0.2\textwidth]{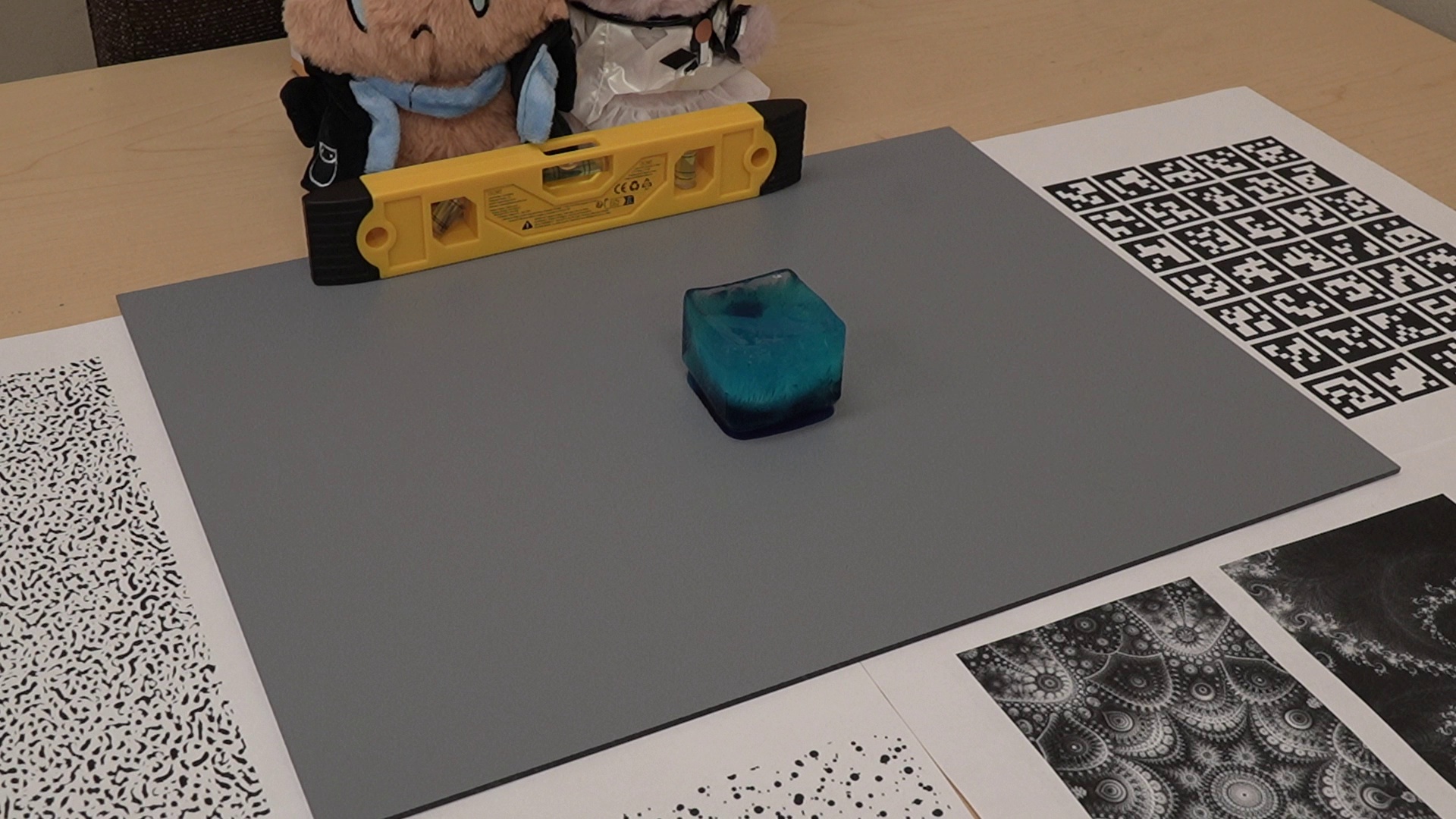}} & \frame{\includegraphics[width=0.2\textwidth]{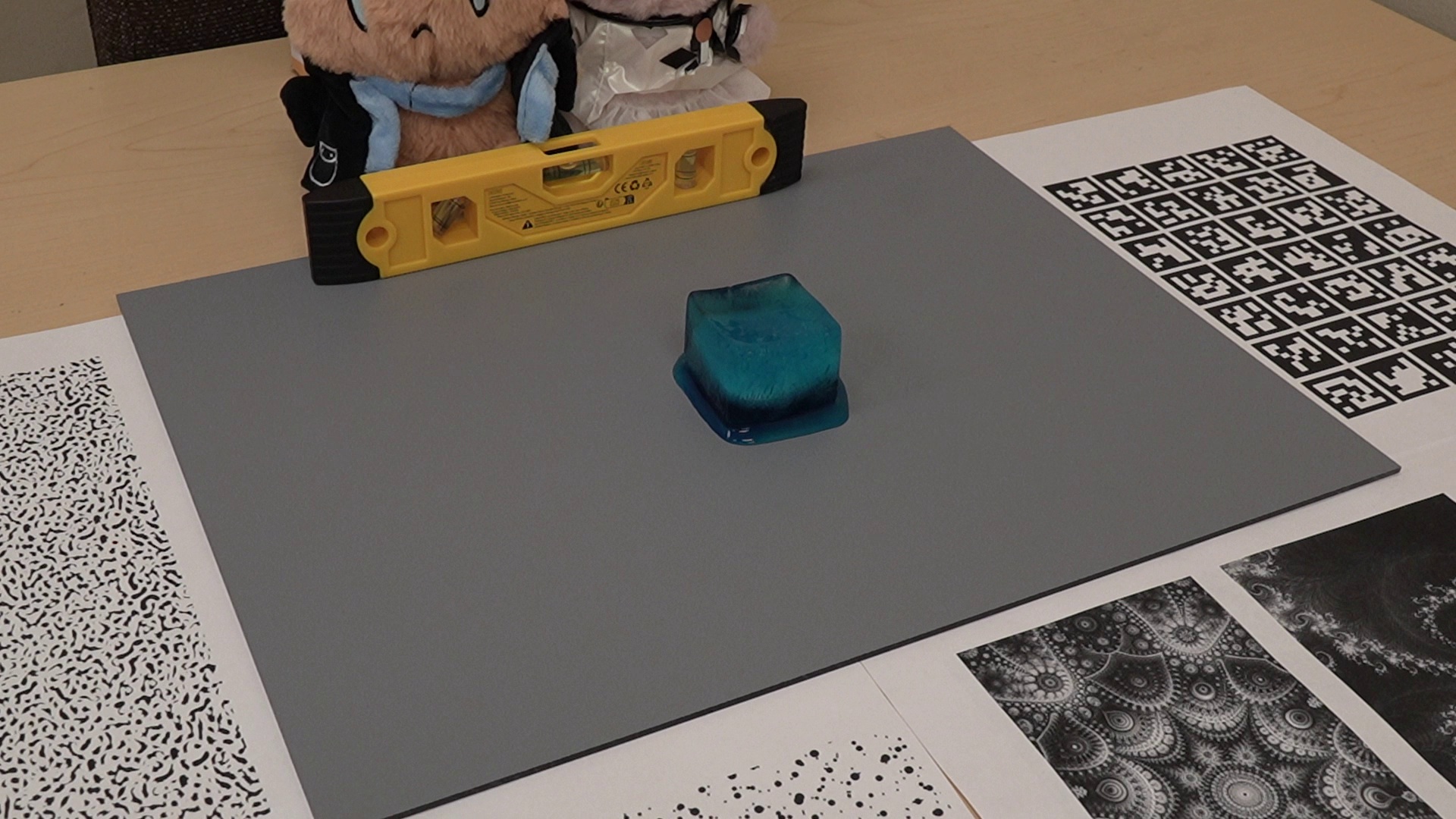}} & \frame{\includegraphics[width=0.2\textwidth]{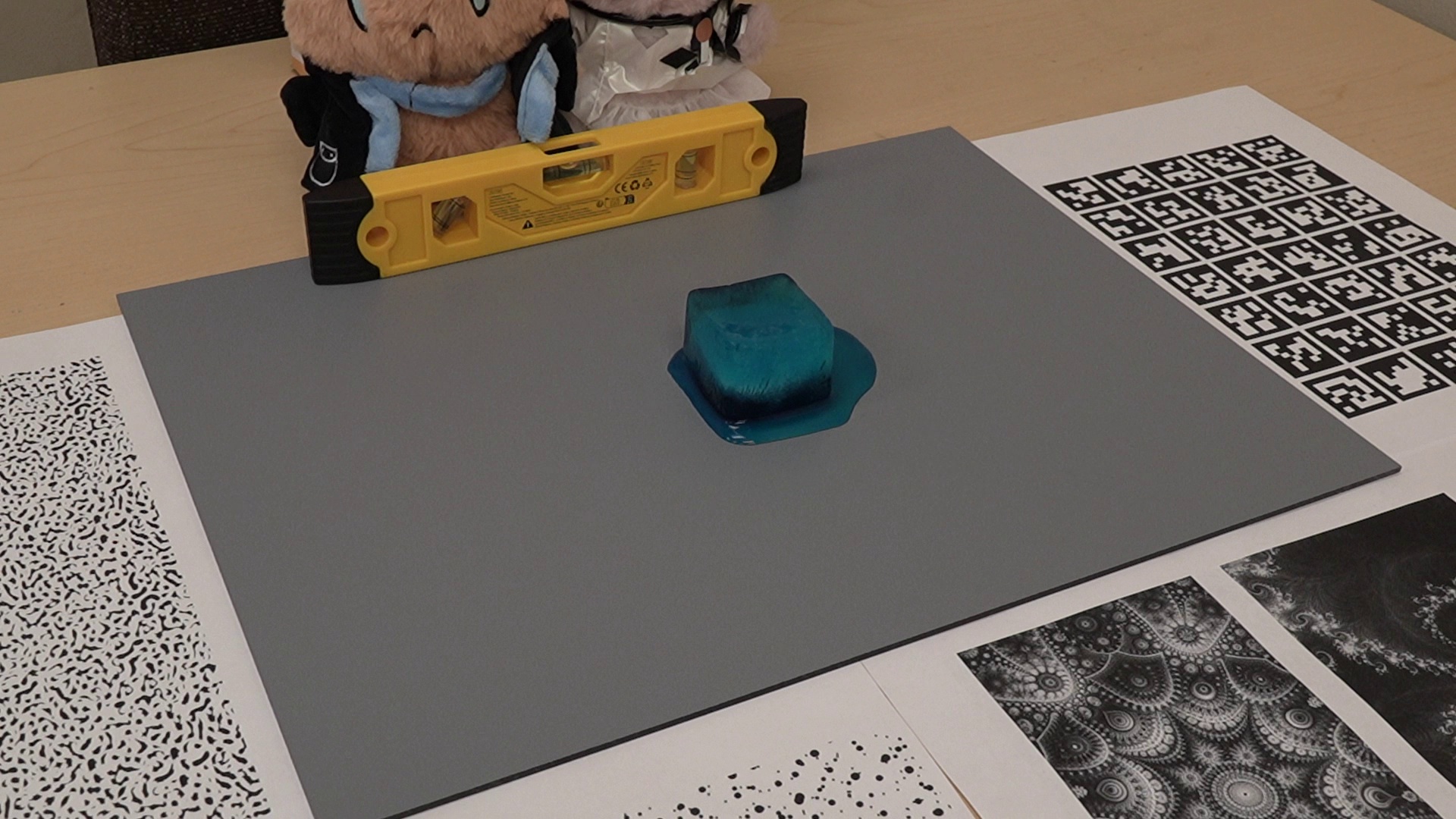}} & \frame{\includegraphics[width=0.2\textwidth]{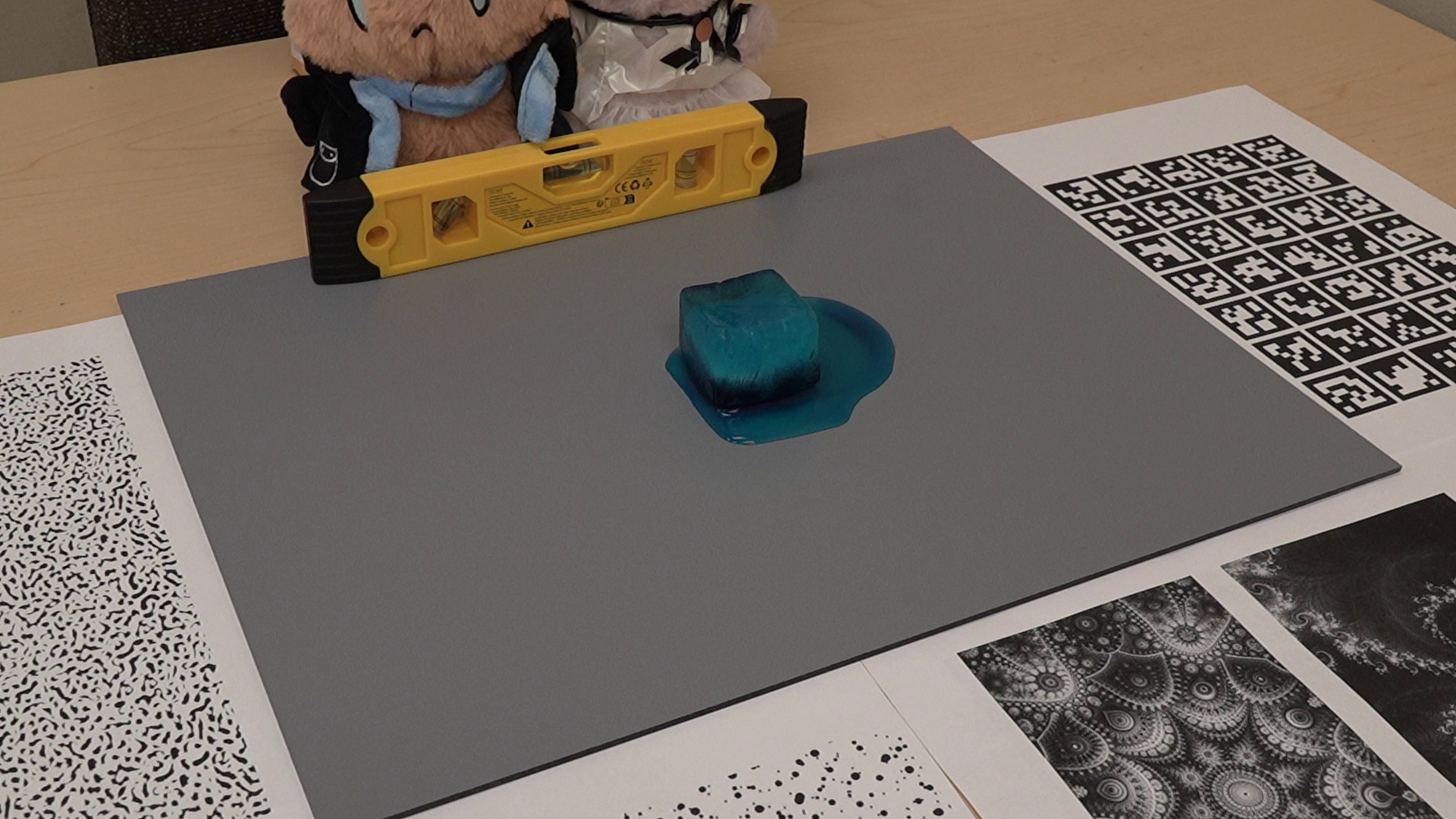}} \\

     \raisebox{1.5\normalbaselineskip}[0pt][0pt]{\rotatebox[origin=c]{90}{\scriptsize Ours}} &\frame{\includegraphics[width=0.2\textwidth]{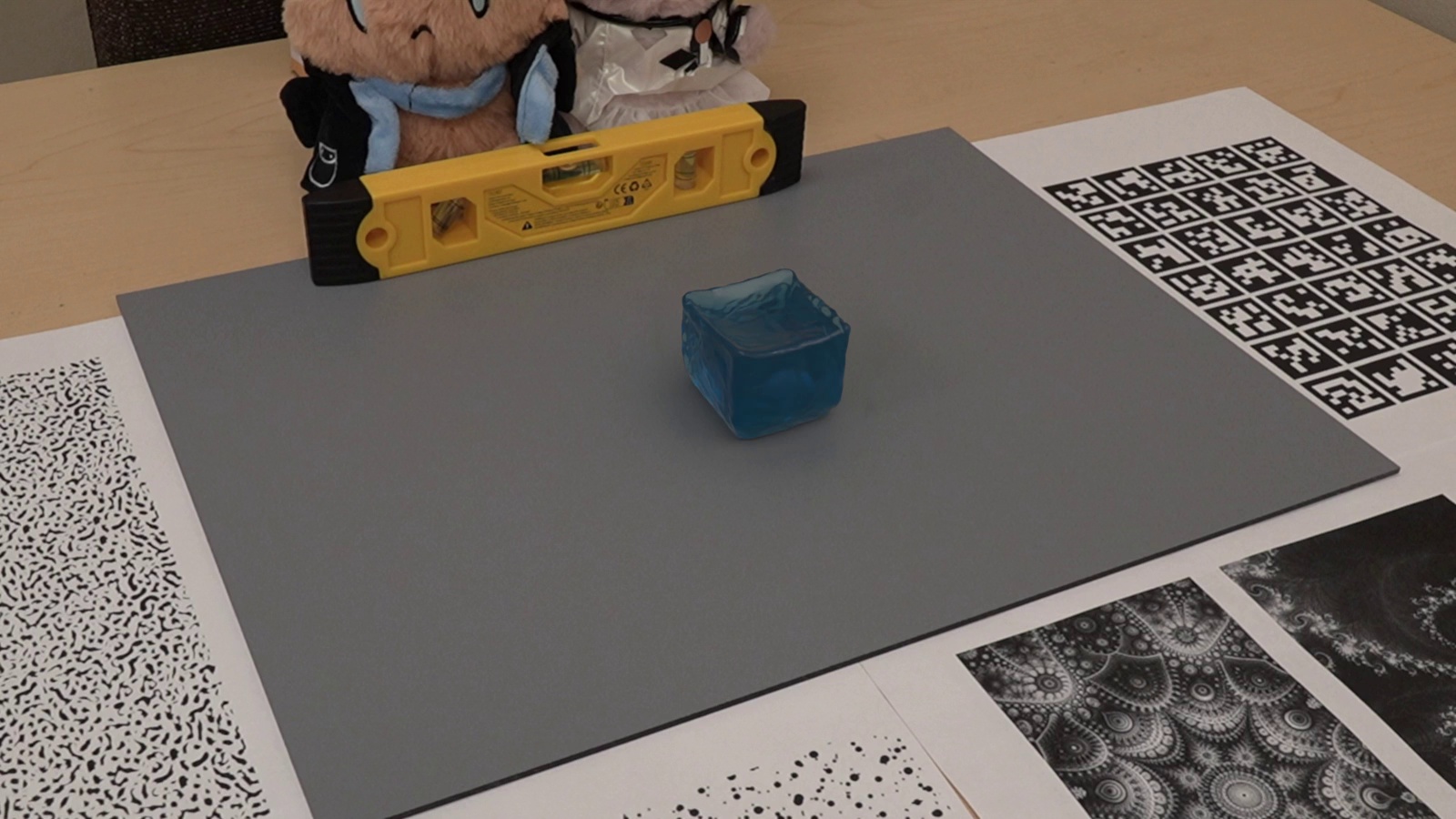}} &\frame{\includegraphics[width=0.2\textwidth]{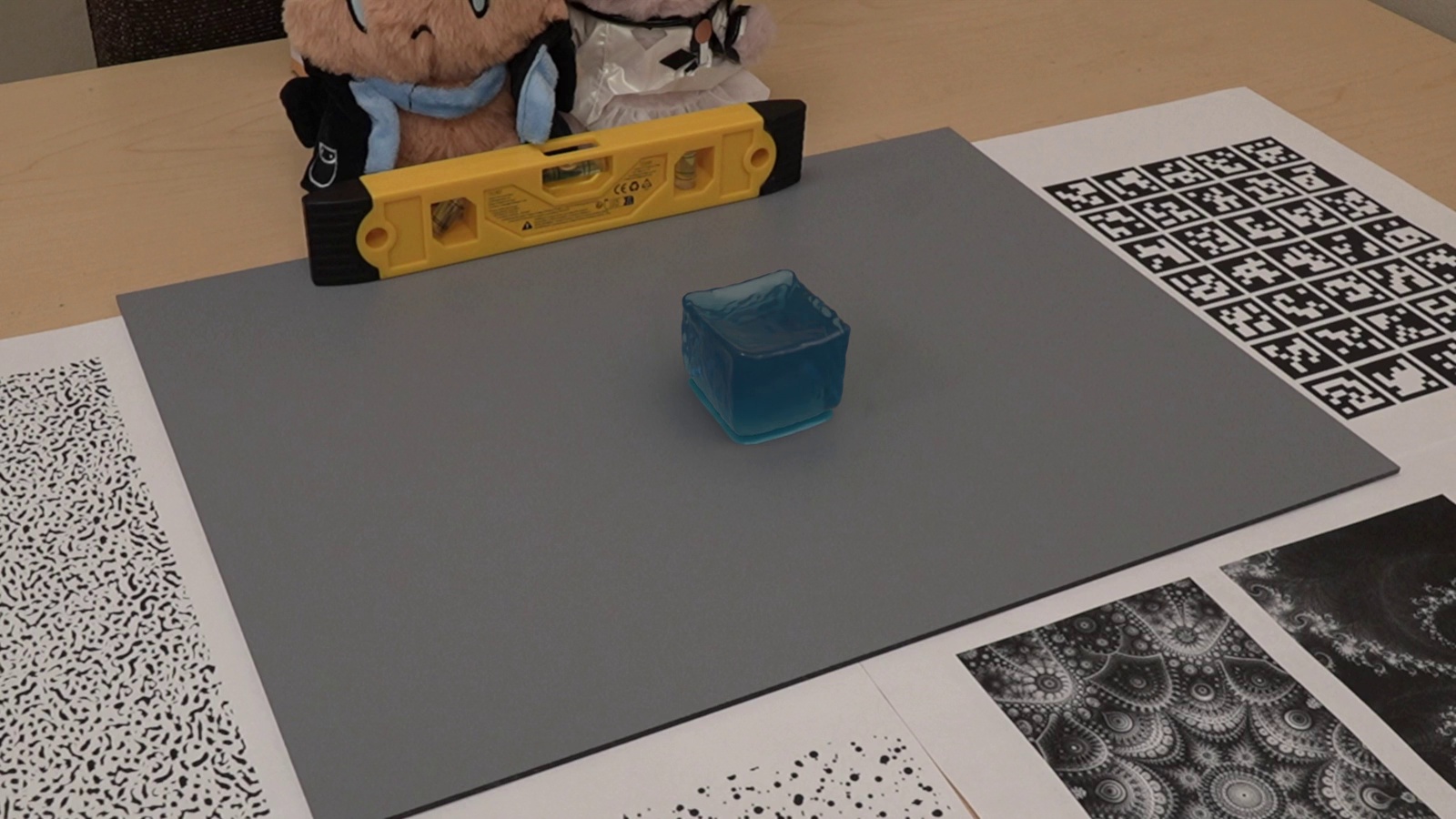}} &\frame{\includegraphics[width=0.2\textwidth]{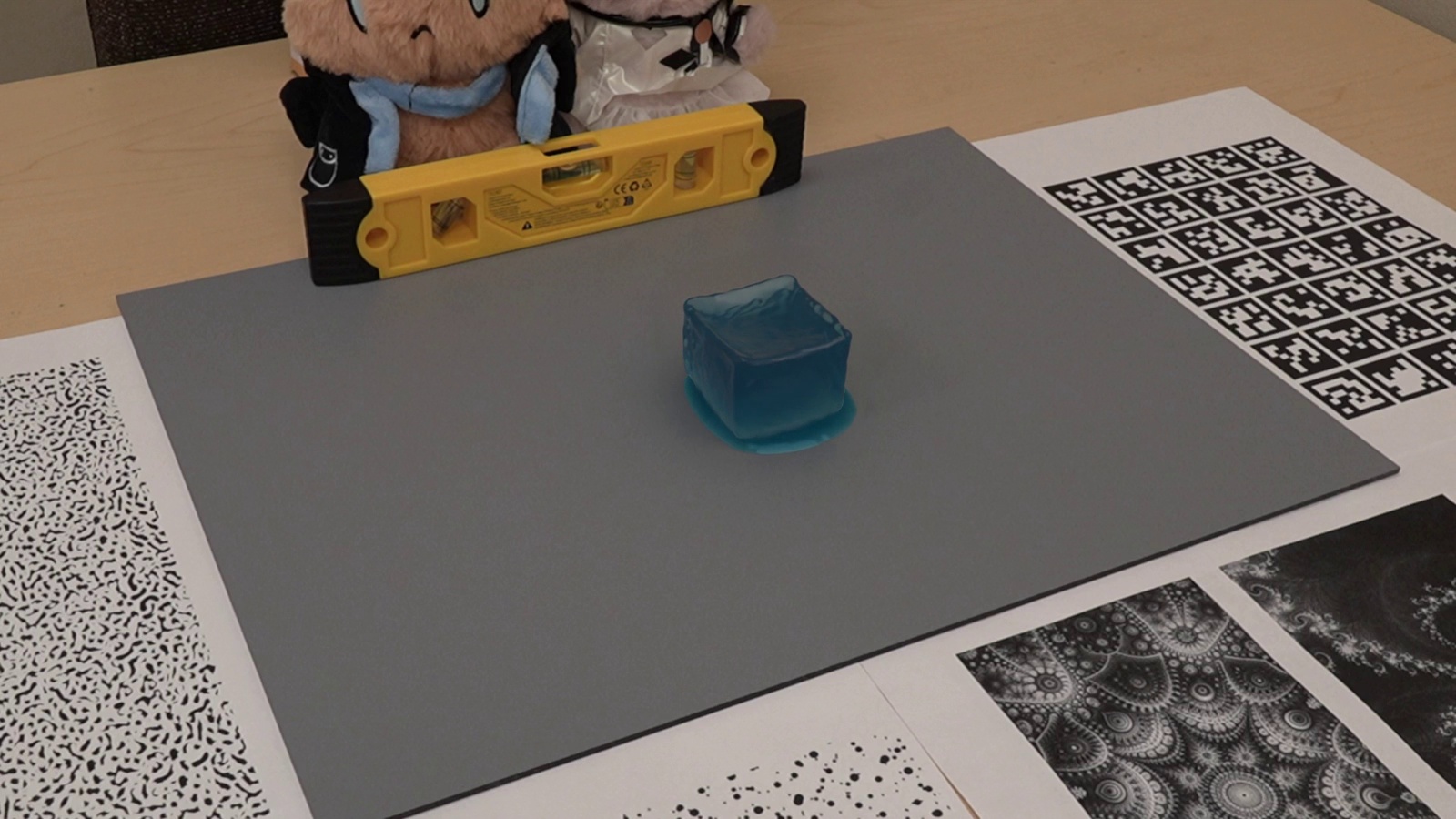}} &\frame{\includegraphics[width=0.2\textwidth]{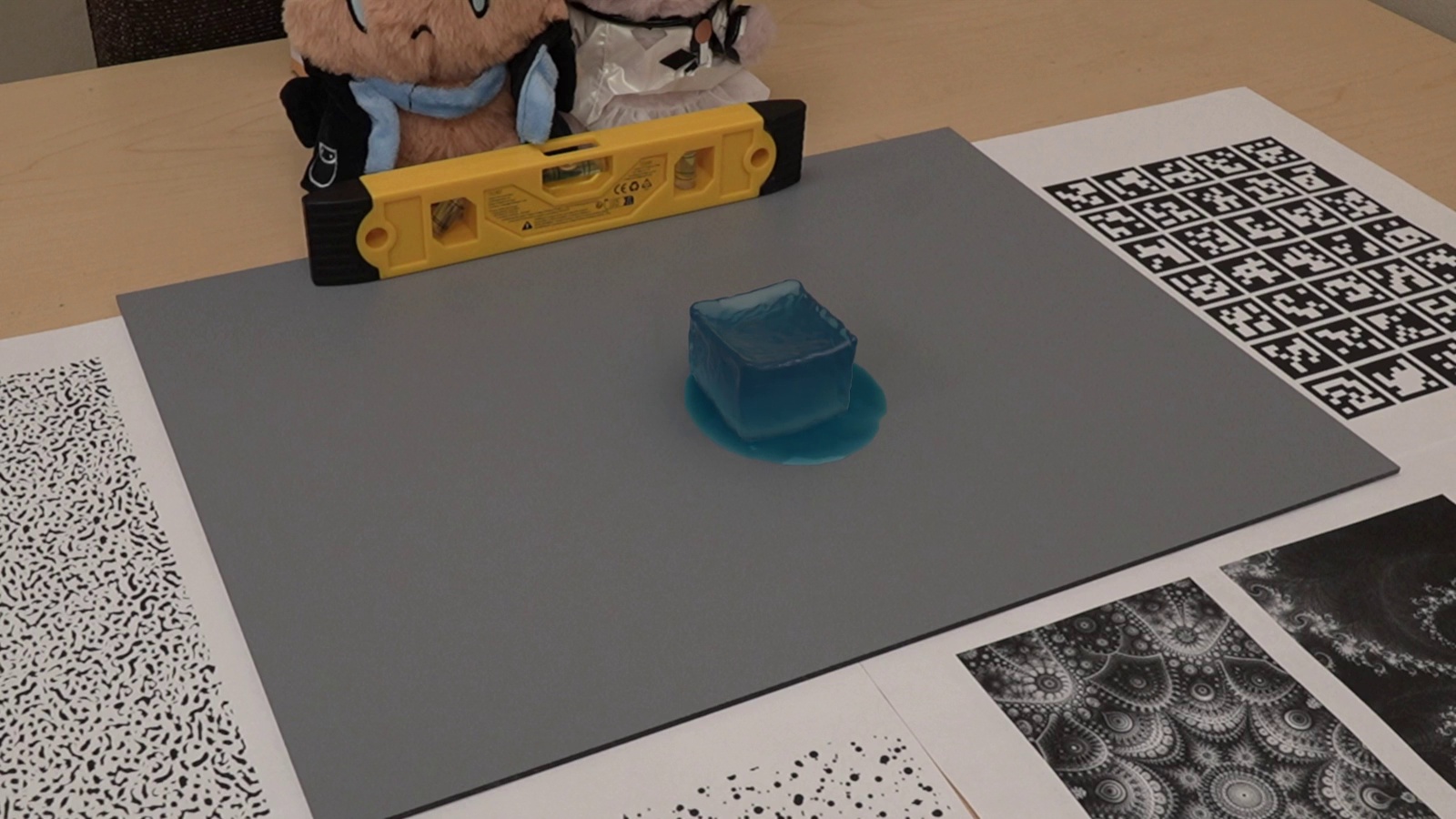}} &\frame{\includegraphics[width=0.2\textwidth]{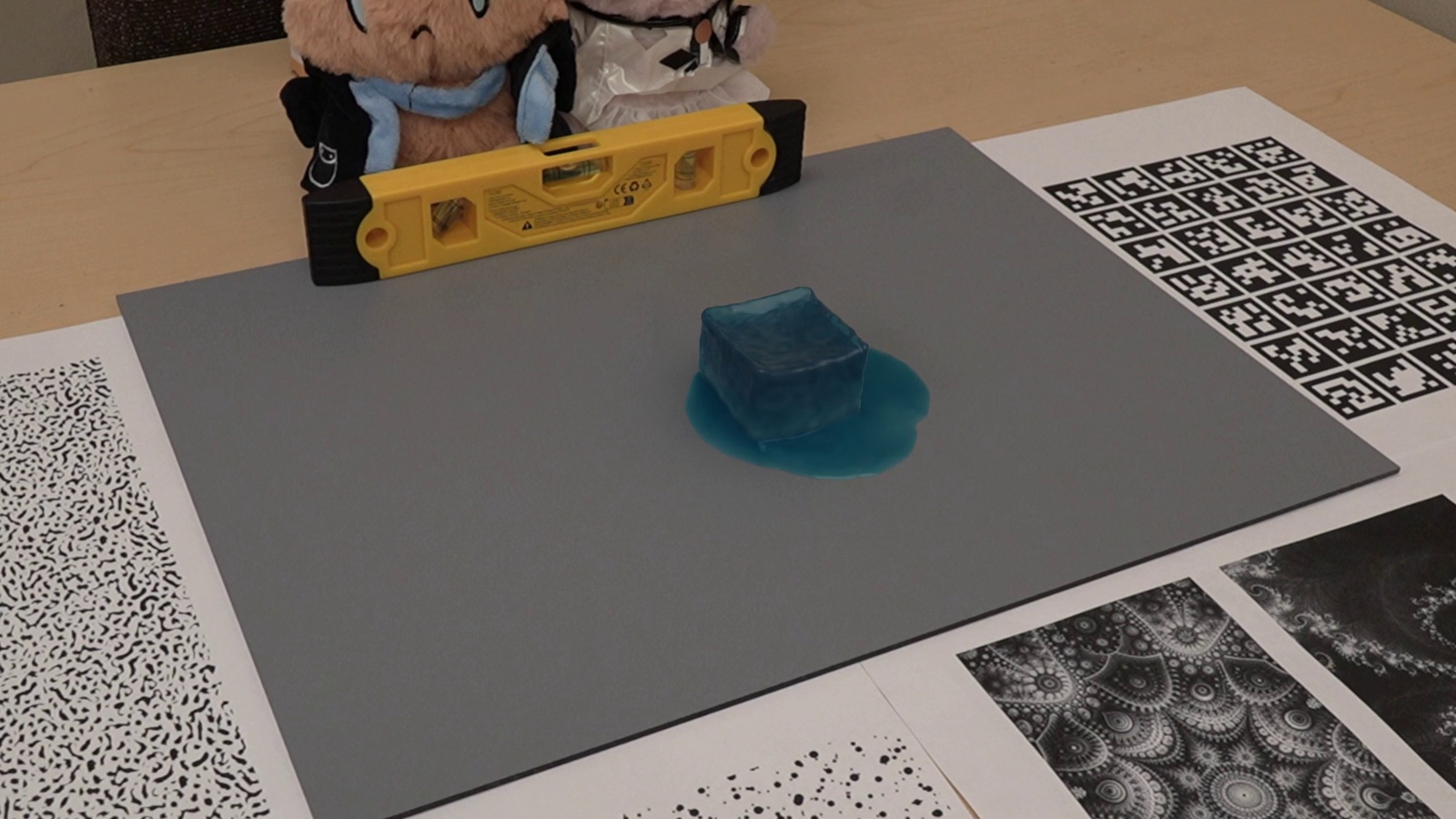}} \\

    \raisebox{1.5\normalbaselineskip}[0pt][0pt]{\rotatebox[origin=c]{90}{\scriptsize Gen-4}} &\frame{\includegraphics[width=0.2\textwidth]{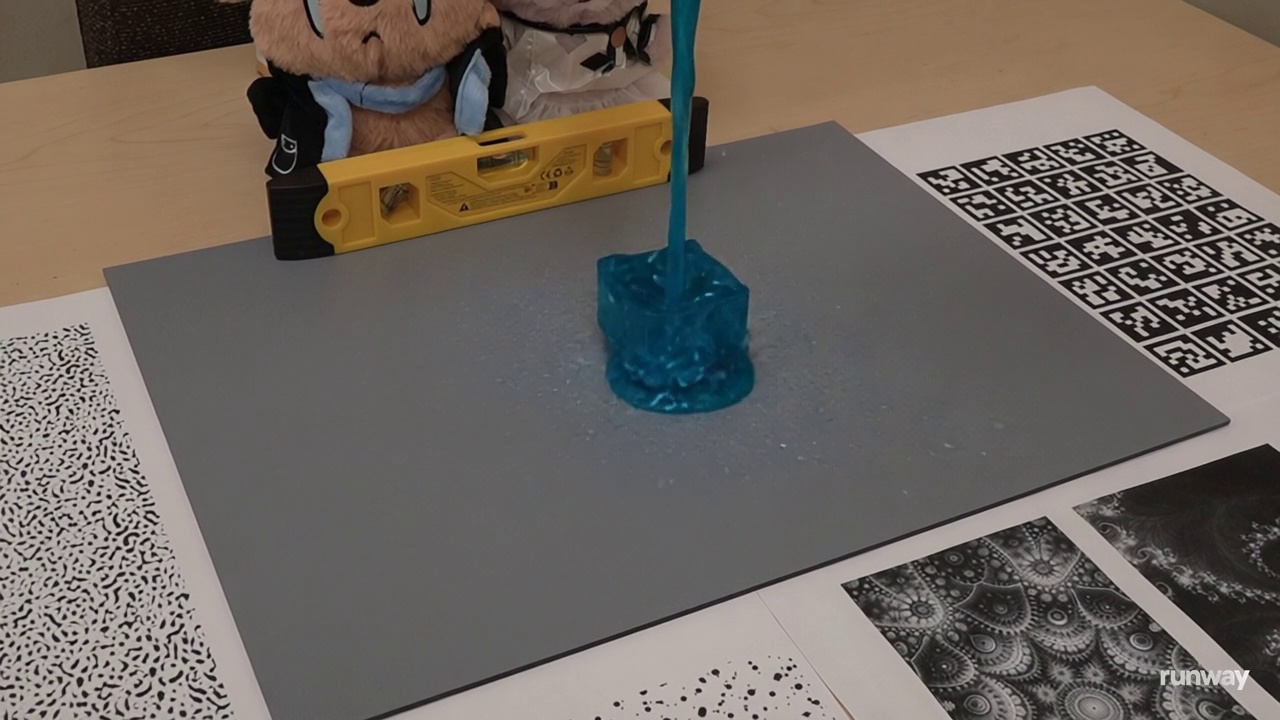}} &\frame{\includegraphics[width=0.2\textwidth]{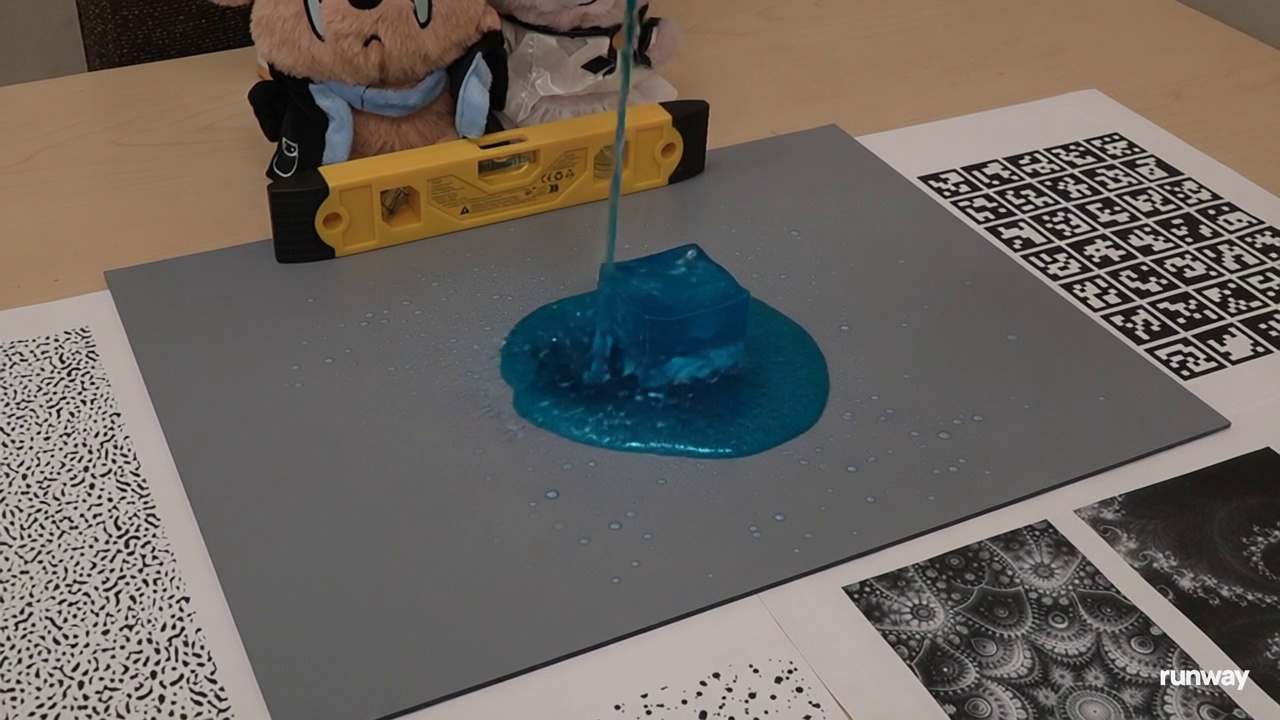}} &\frame{\includegraphics[width=0.2\textwidth]{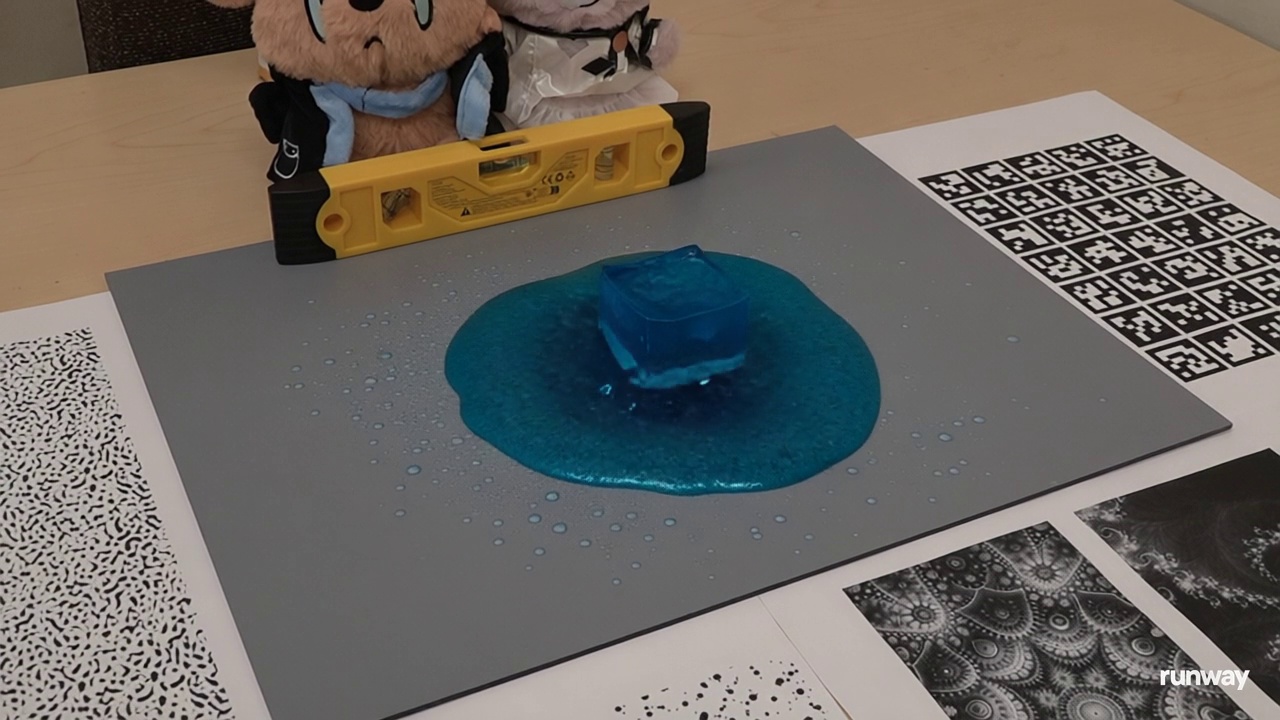}} &\frame{\includegraphics[width=0.2\textwidth]{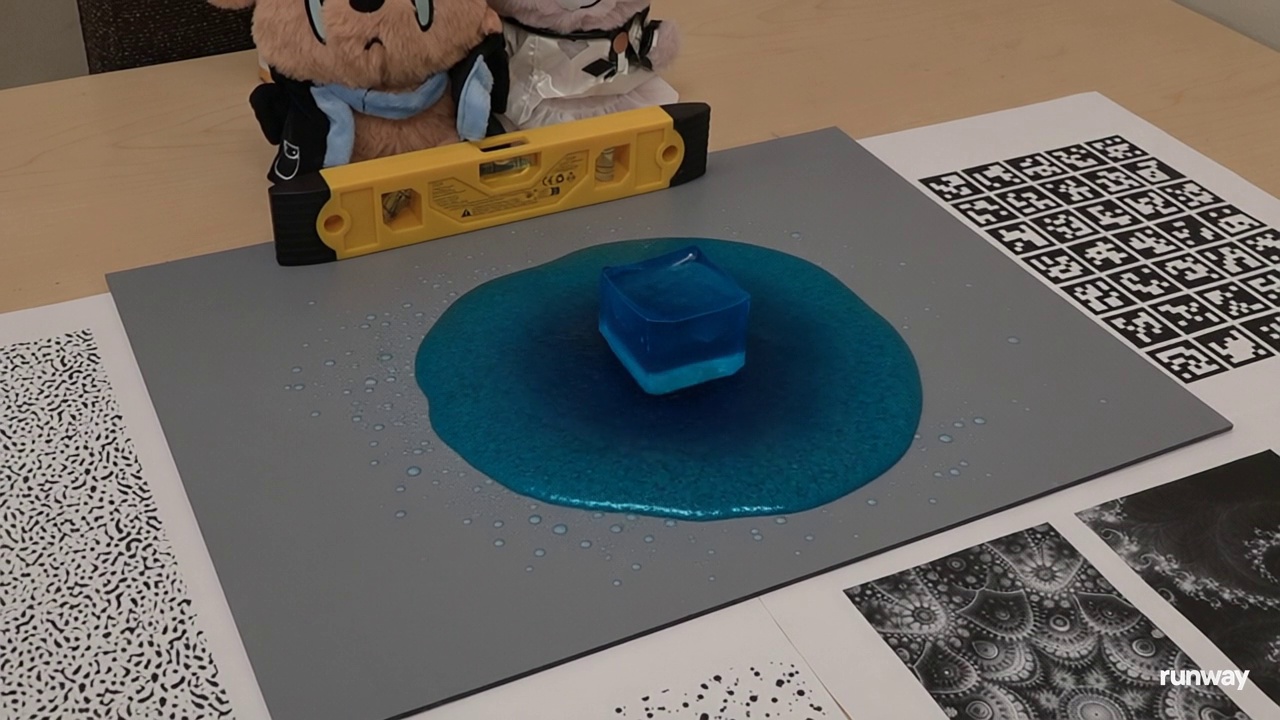}} &\frame{\includegraphics[width=0.2\textwidth]{figs/qual_sim/ice_cube_071/gen4/00120.jpg}} \\

    \raisebox{1.5\normalbaselineskip}[0pt][0pt]{\rotatebox[origin=c]{90}{\scriptsize{CogVideoX~\cite{yang2024cogvideox}}}} &\frame{\includegraphics[width=0.2\textwidth]{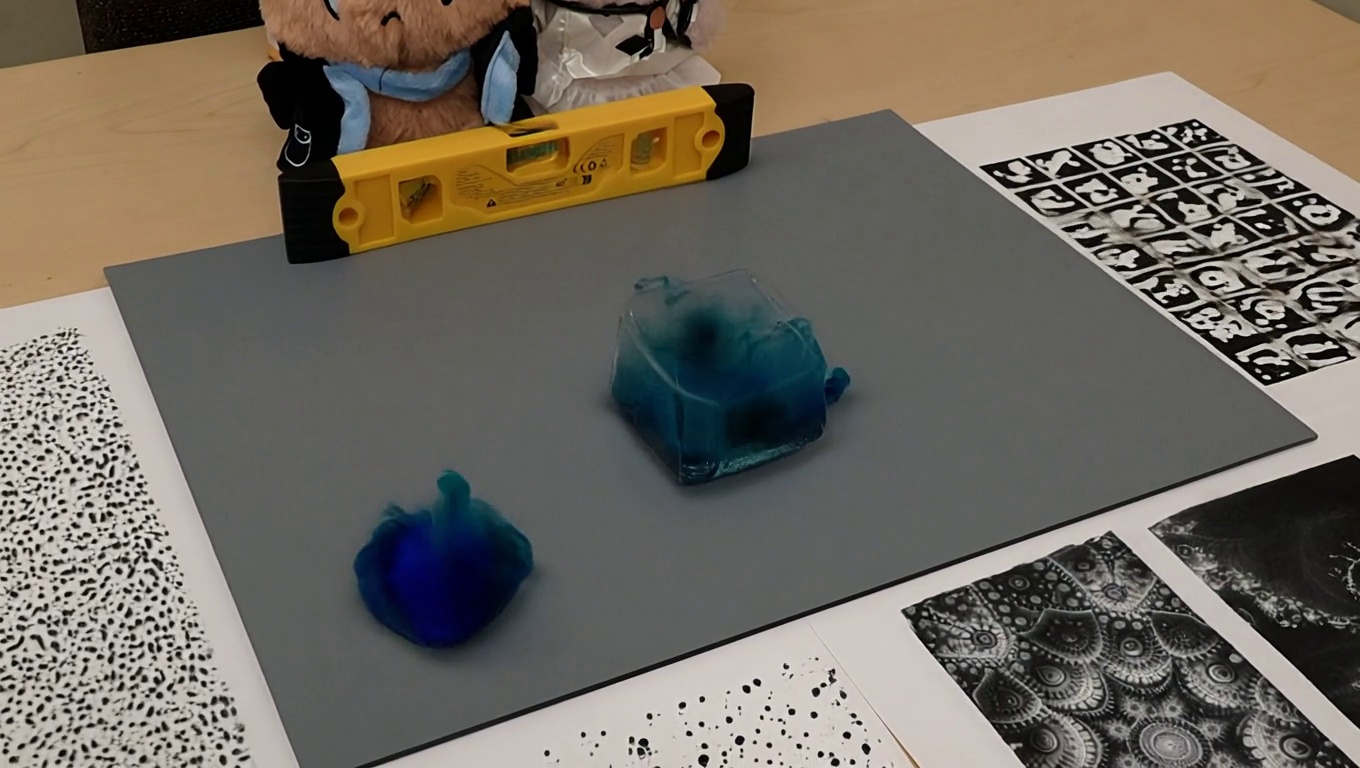}} &\frame{\includegraphics[width=0.2\textwidth]{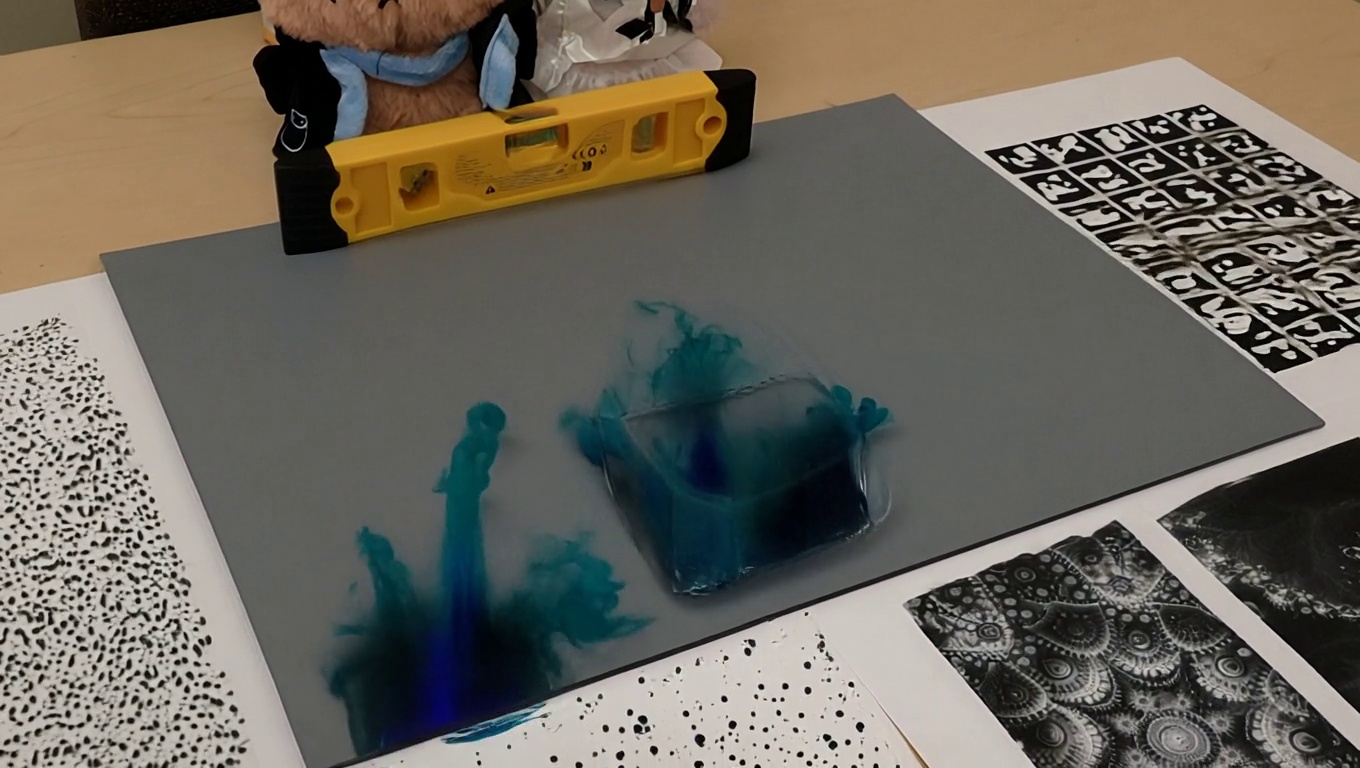}} &\frame{\includegraphics[width=0.2\textwidth]{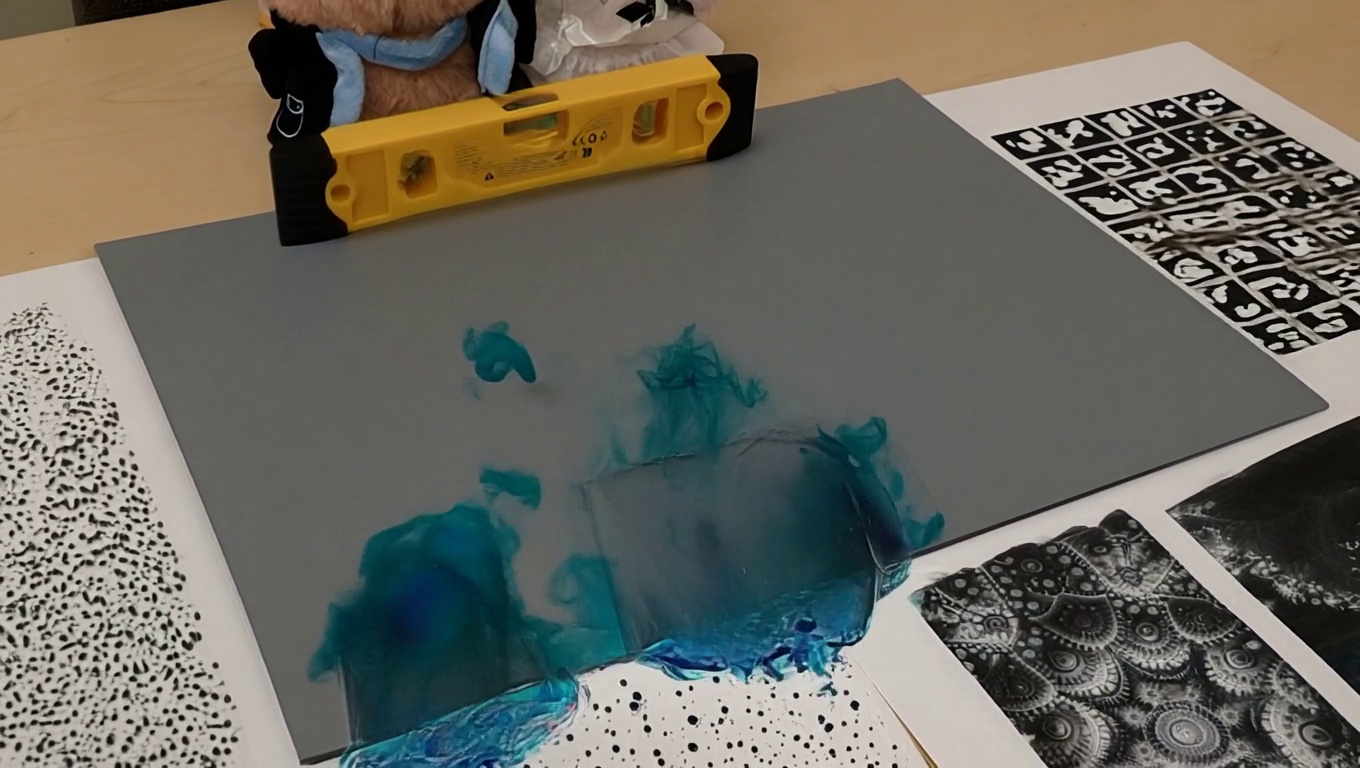}} &\frame{\includegraphics[width=0.2\textwidth]{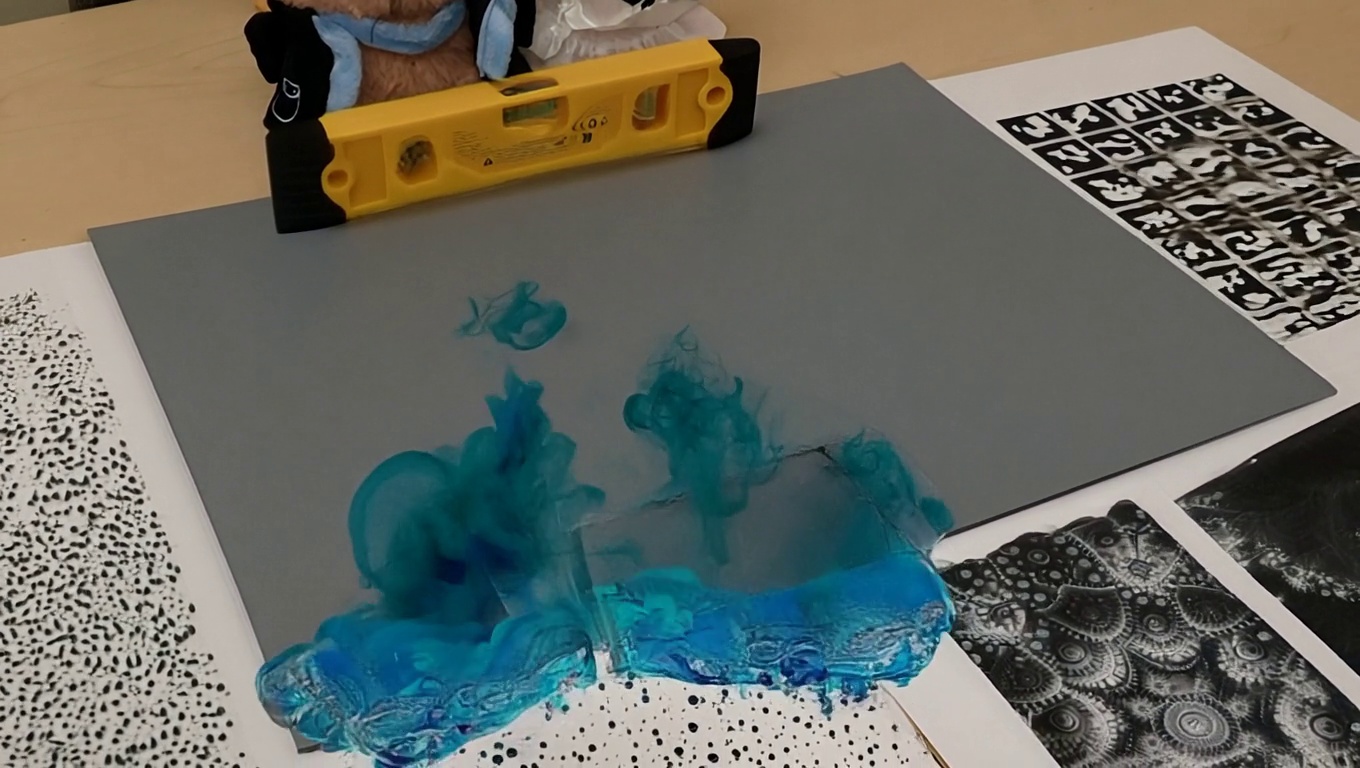}} &\frame{\includegraphics[width=0.2\textwidth]{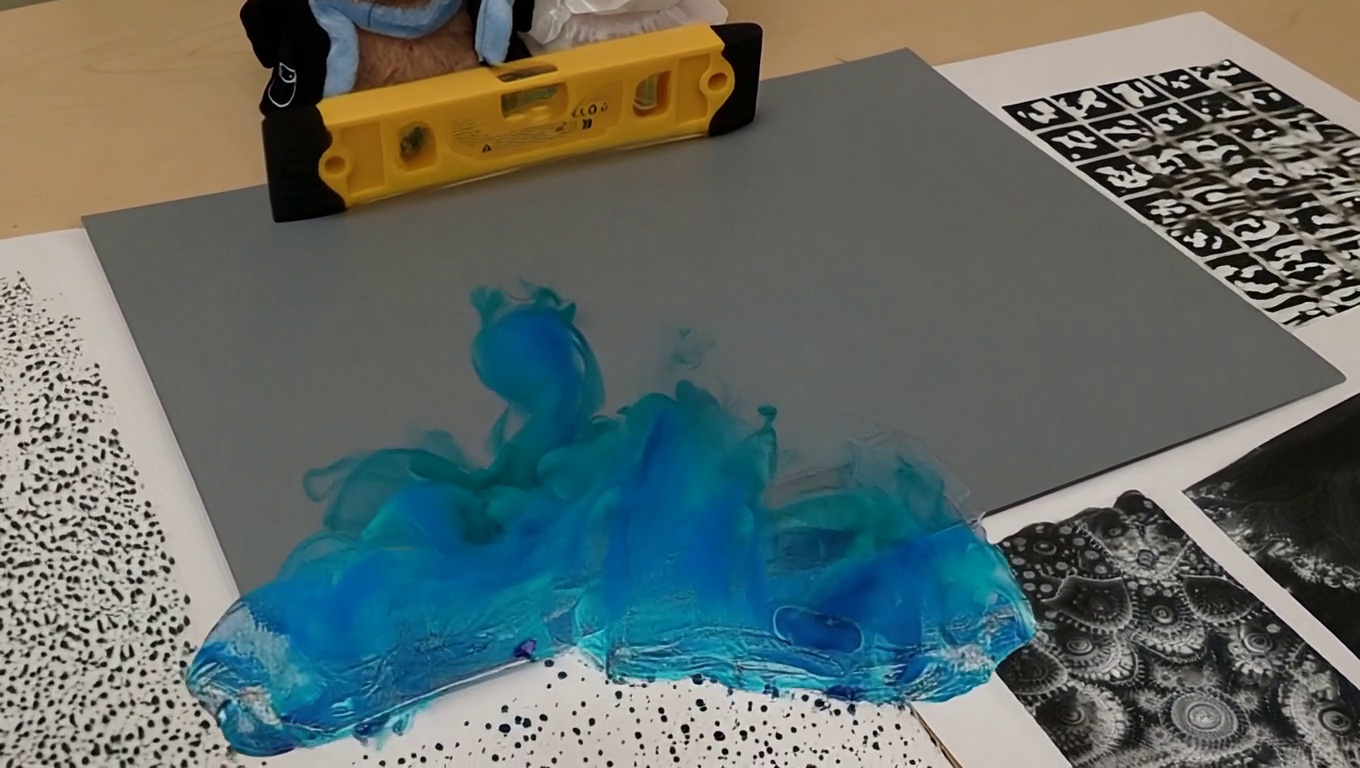}}  \\

    \raisebox{1.5\normalbaselineskip}[0pt][0pt]{\rotatebox[origin=c]{90}{\small{\scriptsize LTX~\cite{hacohen2024ltx}}}} &\frame{\includegraphics[width=0.2\textwidth]{figs/qual_sim/ice_cube_071/ltx_video/0024.jpg}} &\frame{\includegraphics[width=0.2\textwidth]{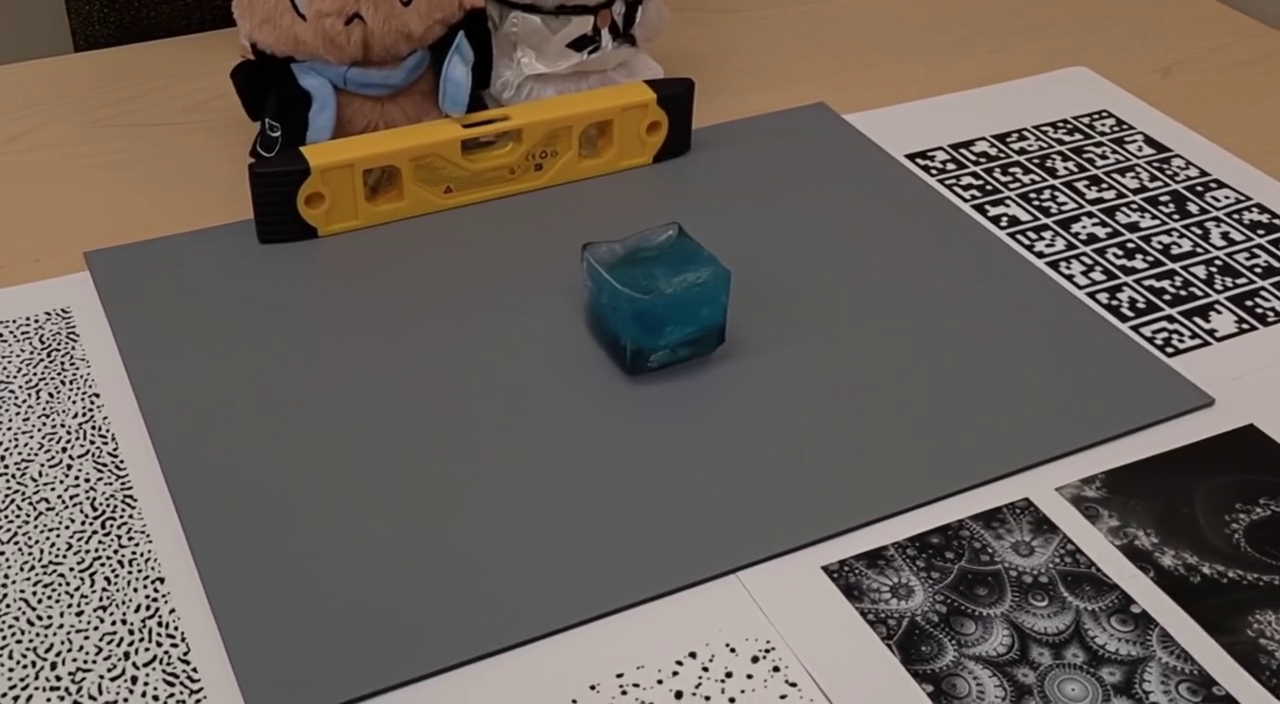}} &\frame{\includegraphics[width=0.2\textwidth]{figs/qual_sim/ice_cube_071/ltx_video/0072.jpg}} &\frame{\includegraphics[width=0.2\textwidth]{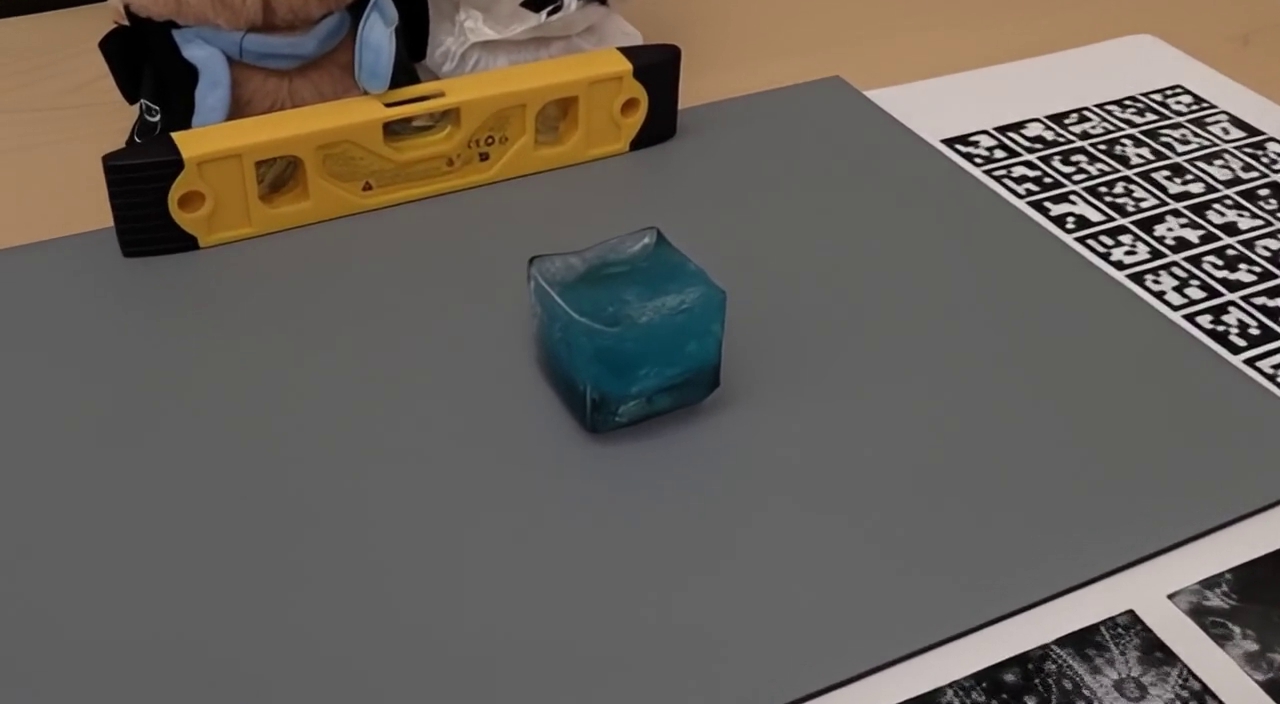}} &\frame{\includegraphics[width=0.2\textwidth]{figs/qual_sim/ice_cube_071/ltx_video/0120.jpg}} \\

    \raisebox{1.5\normalbaselineskip}[0pt][0pt]{\rotatebox[origin=c]{90}{\scriptsize KlingAI}} &\frame{\includegraphics[width=0.2\textwidth]{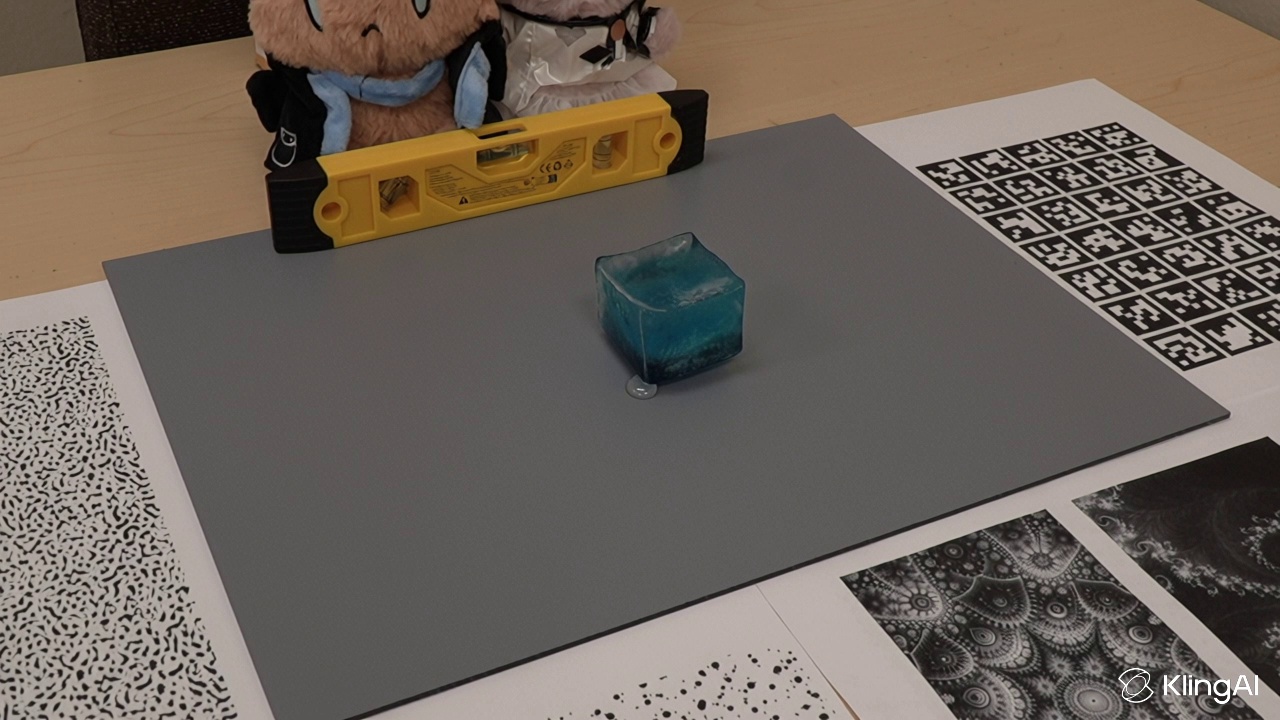}} &\frame{\includegraphics[width=0.2\textwidth]{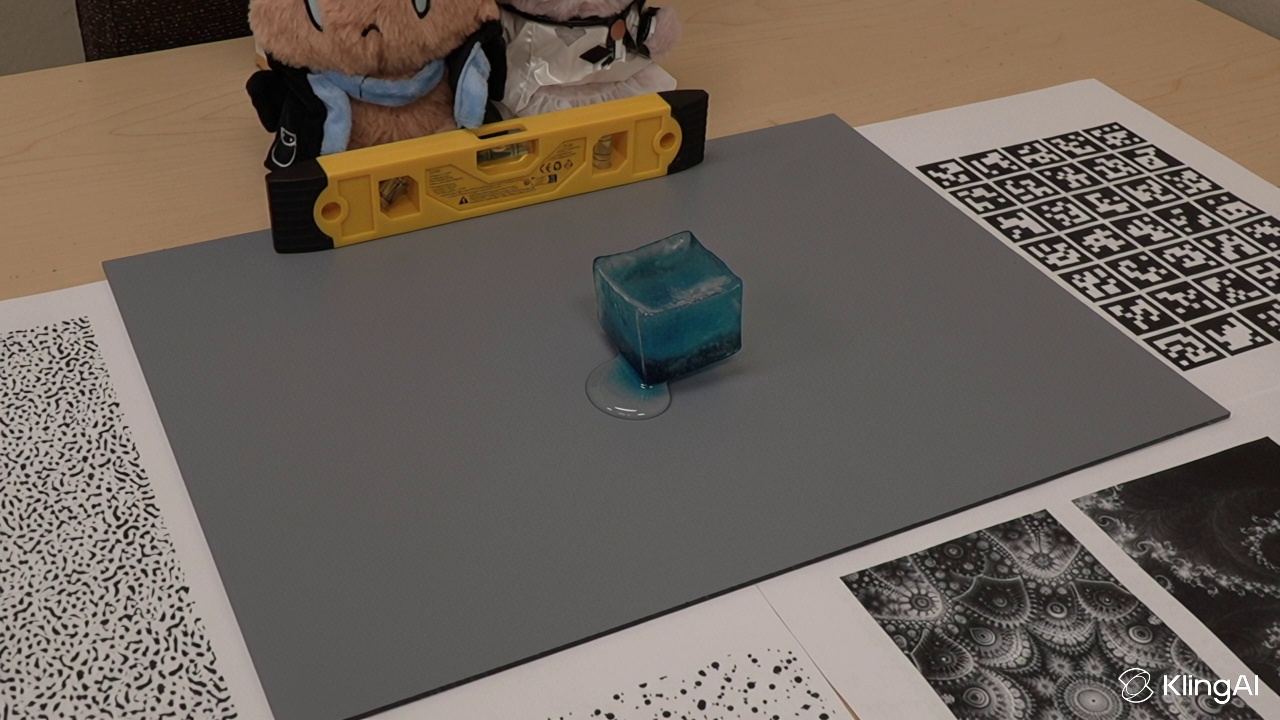}} &\frame{\includegraphics[width=0.2\textwidth]{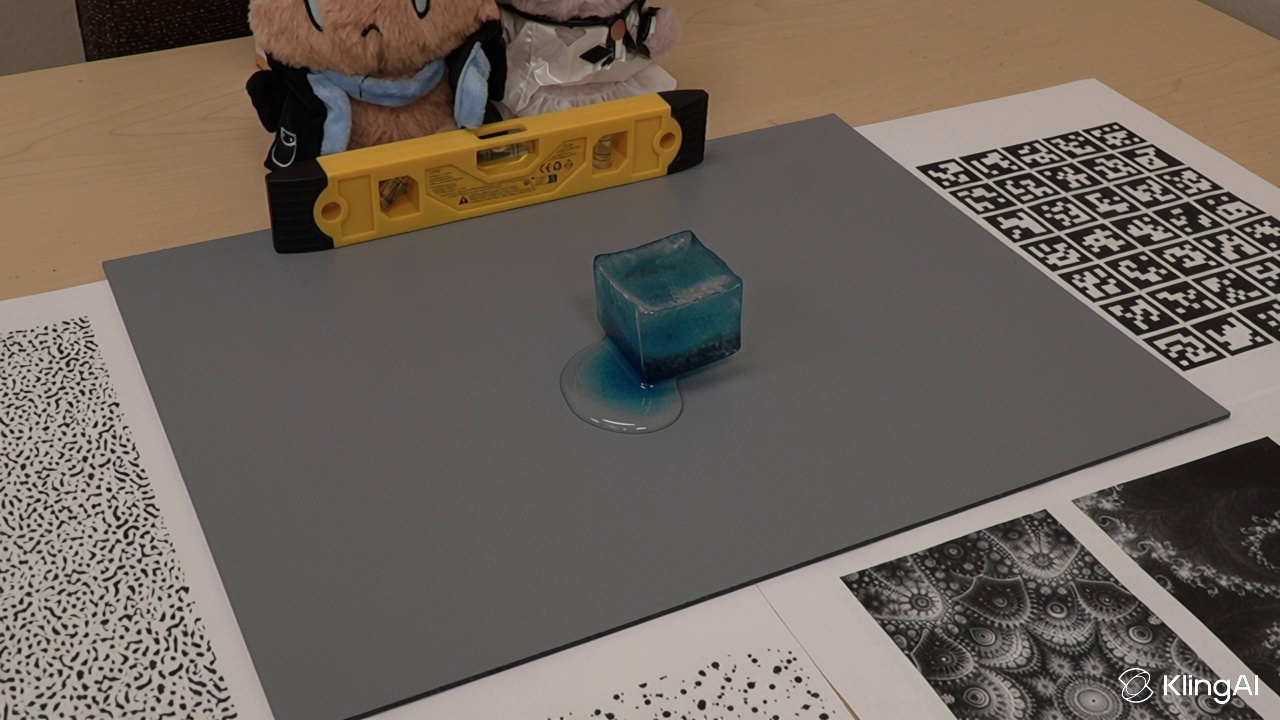}} &\frame{\includegraphics[width=0.2\textwidth]{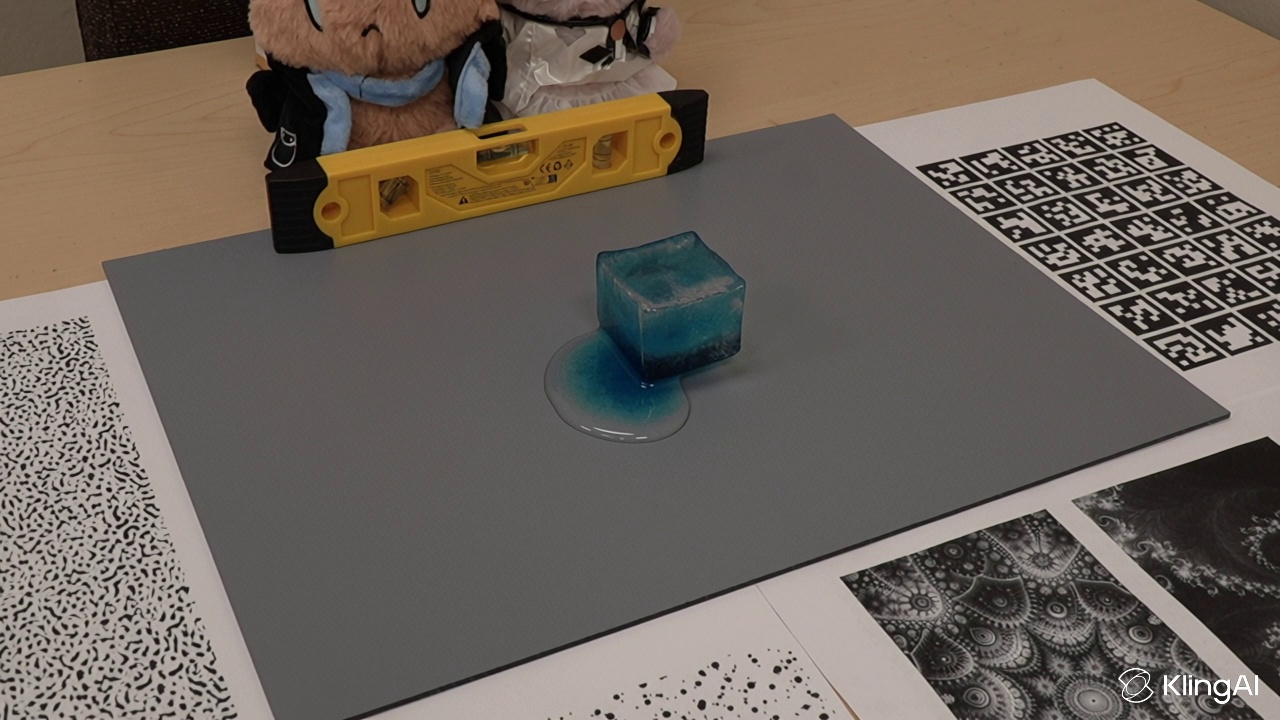}} &\frame{\includegraphics[width=0.2\textwidth]{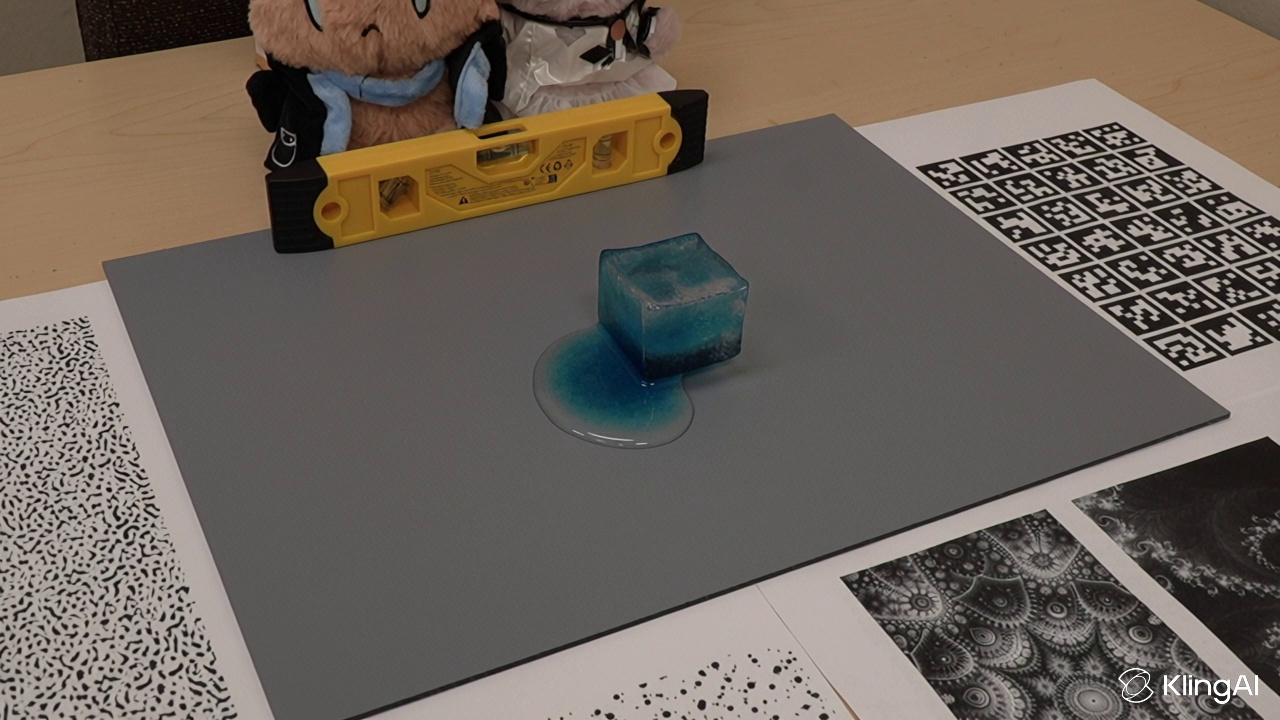}} \\

    \raisebox{1.5\normalbaselineskip}[0pt][0pt]{\rotatebox[origin=c]{90}{\scriptsize Wan2.1~\cite{wan21}}} &\frame{\includegraphics[width=0.2\textwidth]{figs/qual_sim/ice_cube_071/wan2.1/0016.jpg}} &\frame{\includegraphics[width=0.2\textwidth]{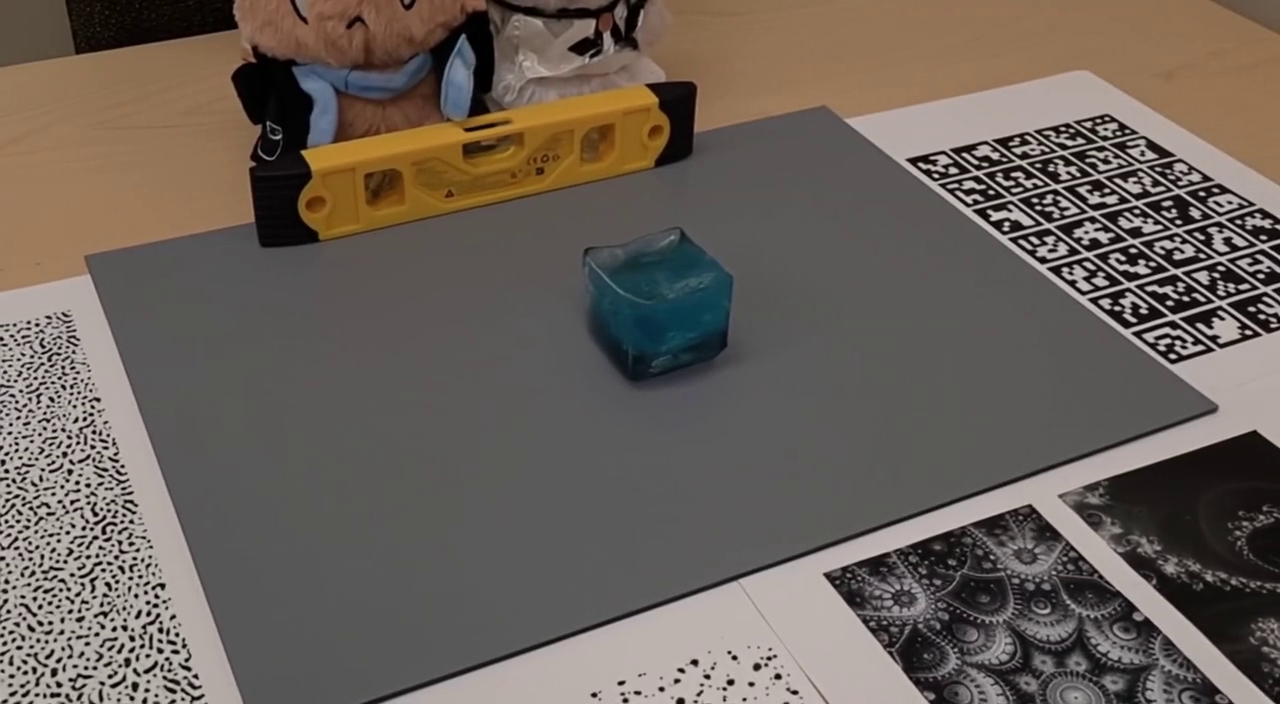}} &\frame{\includegraphics[width=0.2\textwidth]{figs/qual_sim/ice_cube_071/wan2.1/0048.jpg}} &\frame{\includegraphics[width=0.2\textwidth]{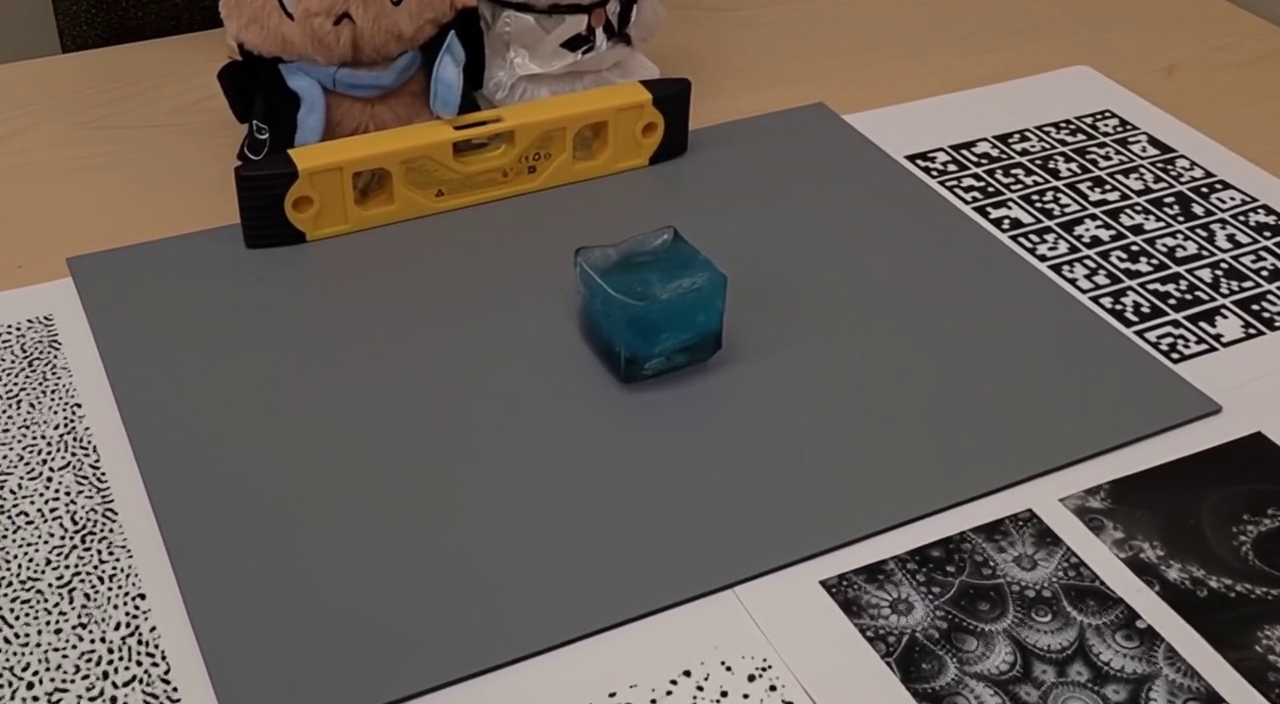}} &\frame{\includegraphics[width=0.2\textwidth]{figs/qual_sim/ice_cube_071/wan2.1/0080.jpg}} \\

    & $t=10$ & $t=20$ & $t=30$ & $t=40$ & $t=50$  \\
    \end{tabular}%
    }
    \vspace{-1em}
    \caption{\textbf{Qualitative results of forward simulation.} MELT produces realistic melting with consistent volume loss, stable geometry, and physically plausible dynamics. Please note that in our real-world capture, the blue ink is not uniformly distributed in the ice cube, making it challenging to model the melting pattern perfectly.}
     \vspace{-1em}
    \label{fig:qual_sim_ice_cube}
\end{figure*}

\paragraph{Forward Simulation in Real World Scenes.}
We present additional qualitative comparisons between our forward simulation and baseline methods in Figs.\ref{fig:qual_sim_ice_cream} and \ref{fig:qual_sim_ice_cube}. Video generation models such as CogVideoX\cite{yang2024cogvideox}, LTX-Video~\cite{hacohen2024ltx}, and Wan2.1~\cite{wan2025wan} fail to preserve the original camera viewpoint and background details. On the other hand, Runway-Gen4~\cite{runway_gen4} and KlingAI~\cite{kling_25_turbo} often generate dynamics that are not physically plausible and violate the conservation of mass and momentum. Common artifacts include the unnatural creation of large fluid masses, violations of mass conservation during melting, or sudden upward motion that defies gravity. In contrast, our MELT framework addresses these limitations by integrating thermo-mechanical coupling to maintain both visual fidelity and physical realism. This guarantees accurate simulation of mass loss, deformation, and phase transitions, resulting in temporally consistent and physically grounded simulations. We encourage the readers to check the video results on the local webpage.

\begin{figure*}[!ht]  
    \centering\setlength{\tabcolsep}{0.1em}
    \resizebox{1.0\textwidth}{!}{%
    \begin{tabular}{@{}lcccc|cc@{}}

    & \multicolumn{4}{c}{Reconstruction} & \multicolumn{2}{c}{Future Prediction} \\
    
    \raisebox{1.5\normalbaselineskip}[0pt][0pt]{\rotatebox[origin=c]{90}{\footnotesize{GT}}}&\frame{\includegraphics[width=0.2\textwidth]{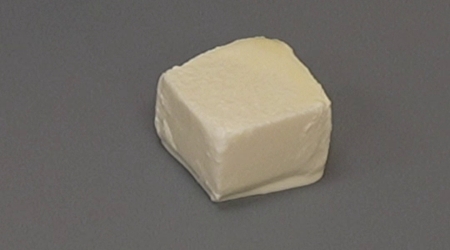}} &\frame{\includegraphics[width=0.2\textwidth]{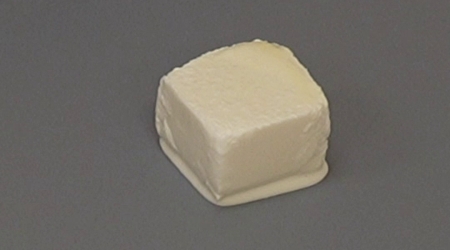}} &\frame{\includegraphics[width=0.2\textwidth]{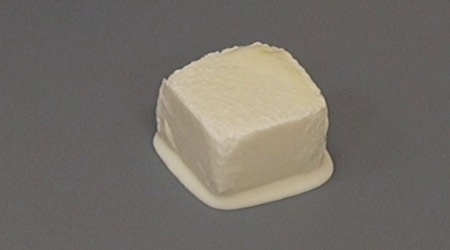}} &\frame{\includegraphics[width=0.2\textwidth]{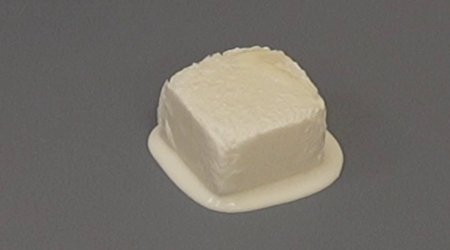}} &\frame{\includegraphics[width=0.2\textwidth]{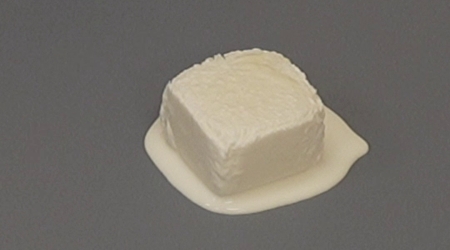}} &\frame{\includegraphics[width=0.2\textwidth]{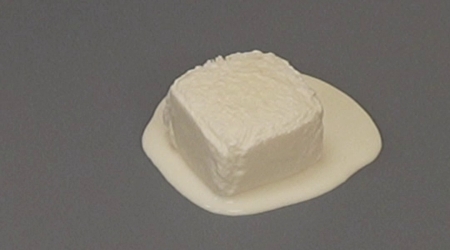}} \\

     \raisebox{1.5\normalbaselineskip}[0pt][0pt]{\rotatebox[origin=c]{90}{\footnotesize{Ours}}} &\frame{\includegraphics[width=0.2\textwidth]{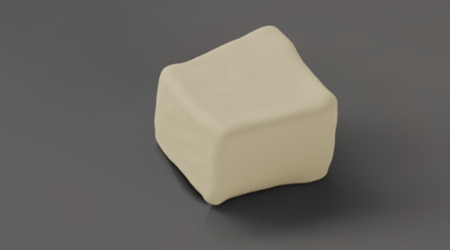}} &\frame{\includegraphics[width=0.2\textwidth]{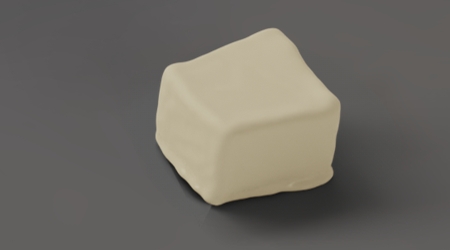}} &\frame{\includegraphics[width=0.2\textwidth]{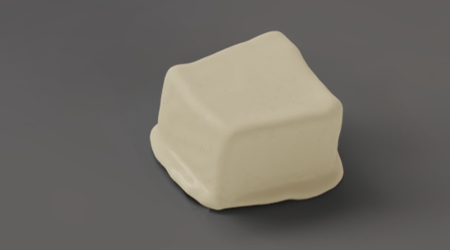}} &\frame{\includegraphics[width=0.2\textwidth]{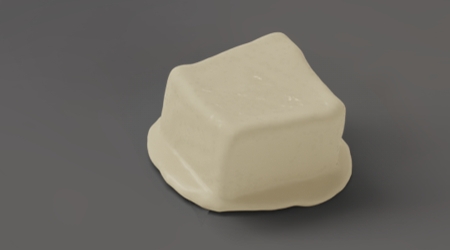}} &\frame{\includegraphics[width=0.2\textwidth]{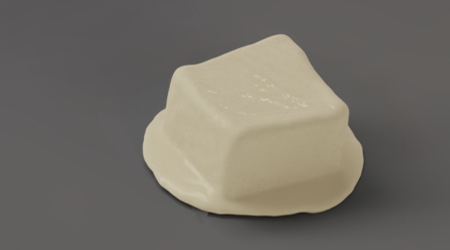}} &\frame{\includegraphics[width=0.2\textwidth]{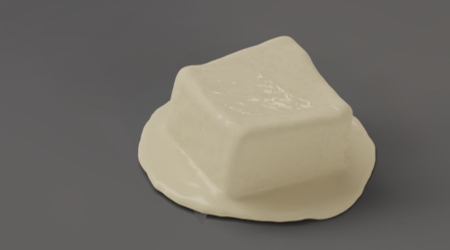}}\\

    \raisebox{1.5\normalbaselineskip}[0pt][0pt]{\rotatebox[origin=c]{90}{\footnotesize{GT Mask}}} &\frame{\includegraphics[width=0.2\textwidth]{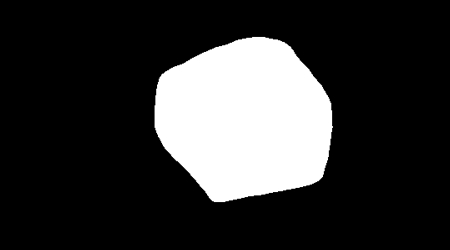}} &\frame{\includegraphics[width=0.2\textwidth]{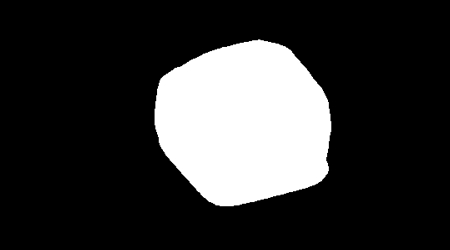}} &\frame{\includegraphics[width=0.2\textwidth]{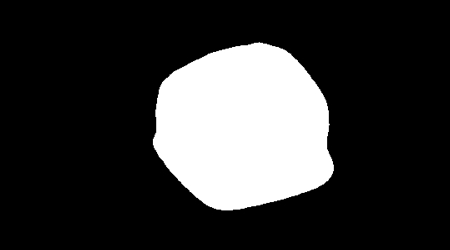}} &\frame{\includegraphics[width=0.2\textwidth]{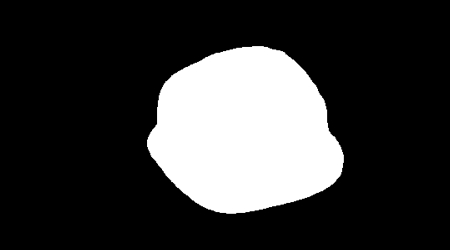}} &\frame{\includegraphics[width=0.2\textwidth]{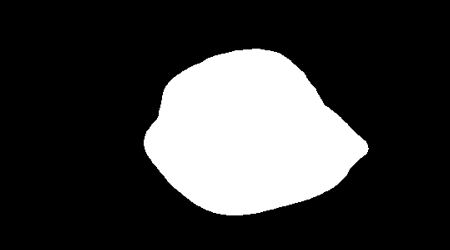}} &\frame{\includegraphics[width=0.2\textwidth]{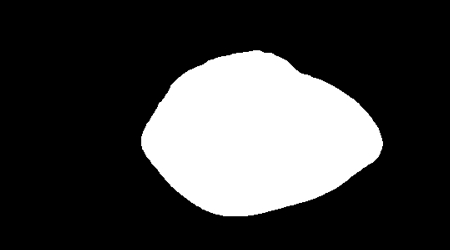}} \\

    \raisebox{1.5\normalbaselineskip}[0pt][0pt]{\rotatebox[origin=c]{90}{\footnotesize{Ours Mask}}} &\frame{\includegraphics[width=0.2\textwidth]{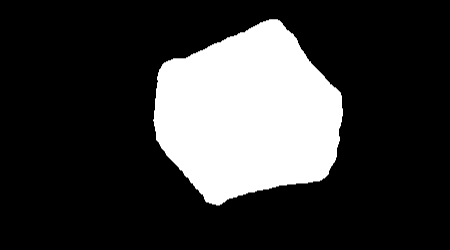}} &\frame{\includegraphics[width=0.2\textwidth]{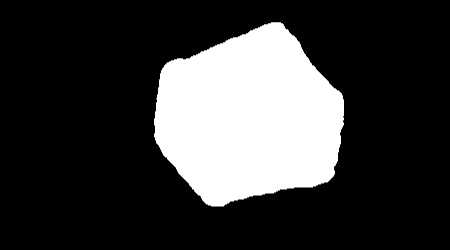}} &\frame{\includegraphics[width=0.2\textwidth]{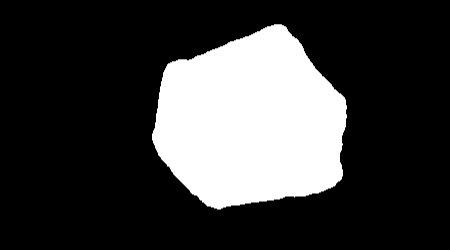}} &\frame{\includegraphics[width=0.2\textwidth]{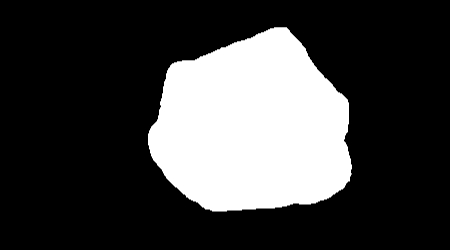}} &\frame{\includegraphics[width=0.2\textwidth]{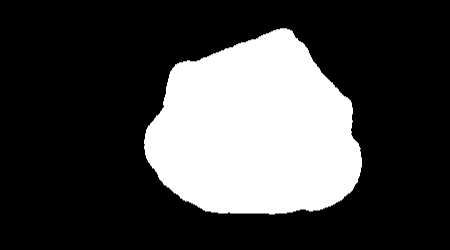}} &\frame{\includegraphics[width=0.2\textwidth]{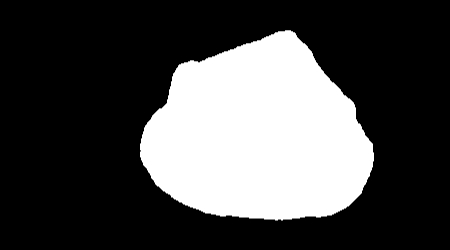}}  \\

  & $t=0 \min$ & $t=6\min$ & $t=12\min$ & $t=18\min$ & $t=24\min$ & $t=30\min$\\[0.2em]

    \end{tabular}%
    }
    \caption{Qualitative results of inverse physics and future prediction of real-world videos} 
    \label{fig:inverse_simulation_real_2}
\end{figure*}

\begin{figure*}[!ht]  
    \centering\setlength{\tabcolsep}{0.1em}
    \resizebox{1.0\textwidth}{!}{%
    \begin{tabular}{@{}lcccc|cc@{}}

    & \multicolumn{4}{c}{Reconstruction} & \multicolumn{2}{c}{Future Prediction} \\
    
    \raisebox{1.5\normalbaselineskip}[0pt][0pt]{\rotatebox[origin=c]{90}{\footnotesize GT}} &\frame{\includegraphics[width=0.2\textwidth]{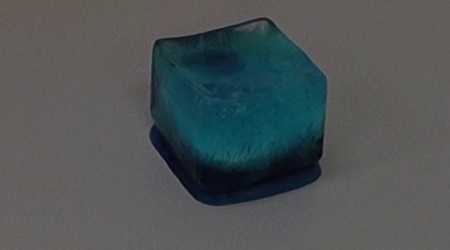}} &\frame{\includegraphics[width=0.2\textwidth]{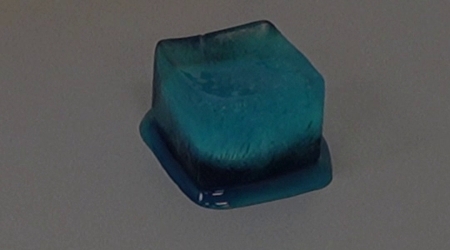}} &\frame{\includegraphics[width=0.2\textwidth]{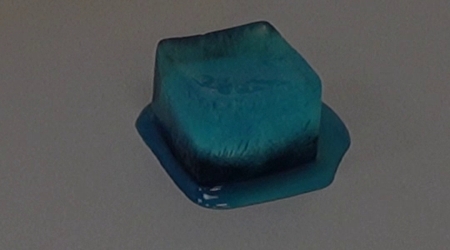}} &\frame{\includegraphics[width=0.2\textwidth]{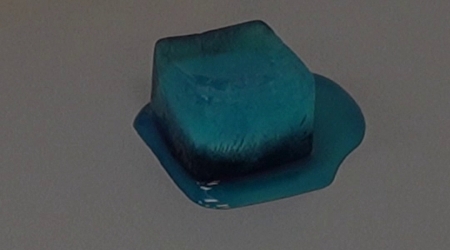}} &\frame{\includegraphics[width=0.2\textwidth]{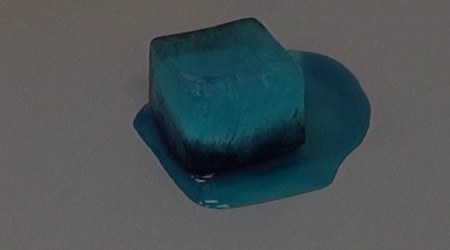}} &\frame{\includegraphics[width=0.2\textwidth]{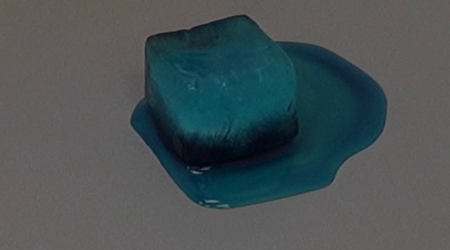}} \\

     \raisebox{1.5\normalbaselineskip}[0pt][0pt]{\rotatebox[origin=c]{90}{\footnotesize Ours}} &\frame{\includegraphics[width=0.2\textwidth]{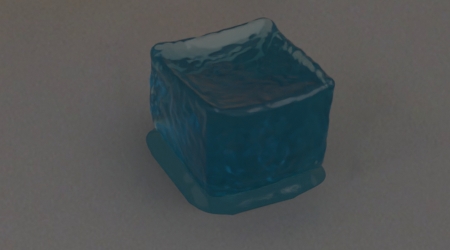}} &\frame{\includegraphics[width=0.2\textwidth]{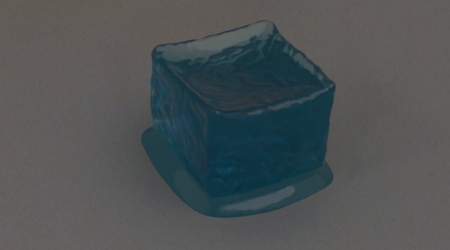}} &\frame{\includegraphics[width=0.2\textwidth]{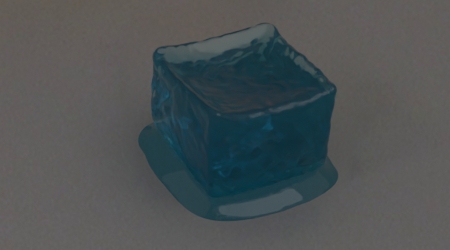}} &\frame{\includegraphics[width=0.2\textwidth]{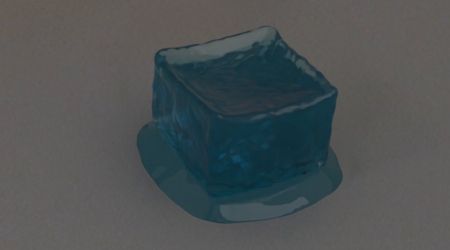}} &\frame{\includegraphics[width=0.2\textwidth]{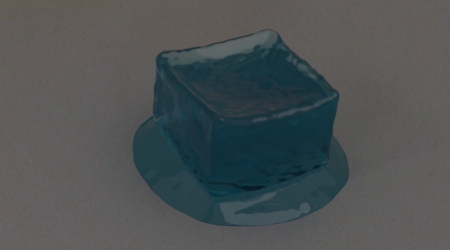}} &\frame{\includegraphics[width=0.2\textwidth]{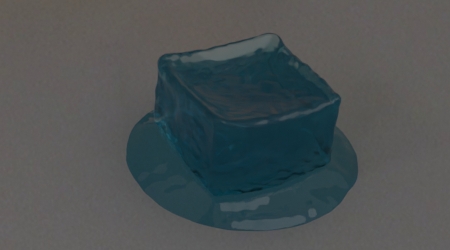}}\\

    \raisebox{1.5\normalbaselineskip}[0pt][0pt]{\rotatebox[origin=c]{90}{\footnotesize GT Mask}} &\frame{\includegraphics[width=0.2\textwidth]{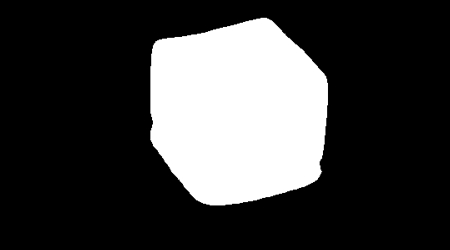}} &\frame{\includegraphics[width=0.2\textwidth]{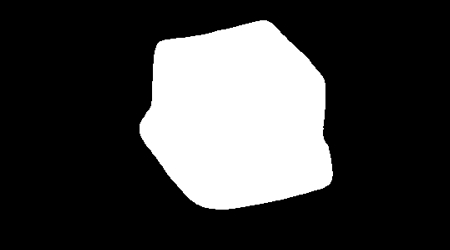}} &\frame{\includegraphics[width=0.2\textwidth]{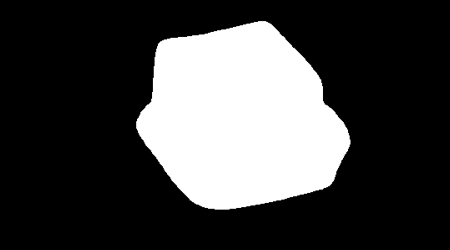}} &\frame{\includegraphics[width=0.2\textwidth]{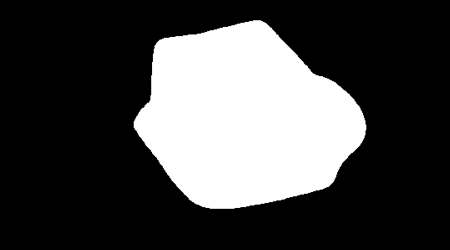}} &\frame{\includegraphics[width=0.2\textwidth]{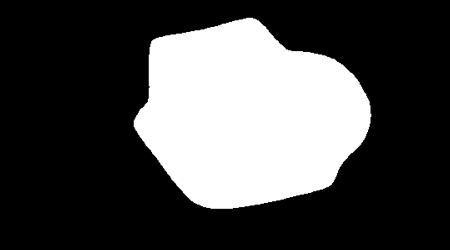}} &\frame{\includegraphics[width=0.2\textwidth]{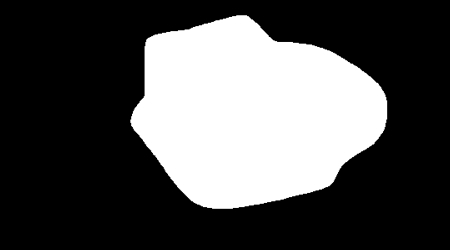}} \\

    \raisebox{1.5\normalbaselineskip}[0pt][0pt]{\rotatebox[origin=c]{90}{\footnotesize Ours}} &\frame{\includegraphics[width=0.2\textwidth]{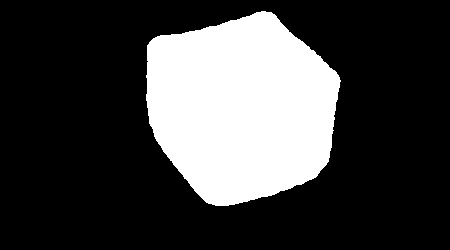}} &\frame{\includegraphics[width=0.2\textwidth]{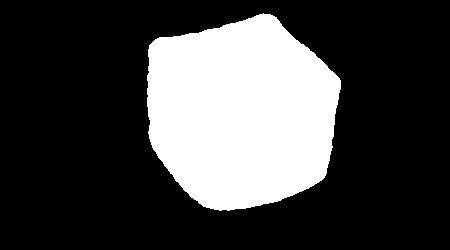}} &\frame{\includegraphics[width=0.2\textwidth]{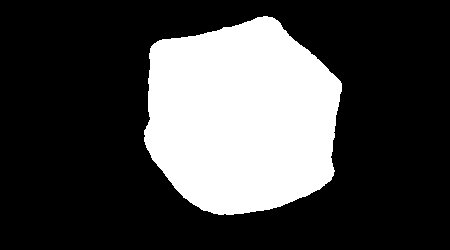}} &\frame{\includegraphics[width=0.2\textwidth]{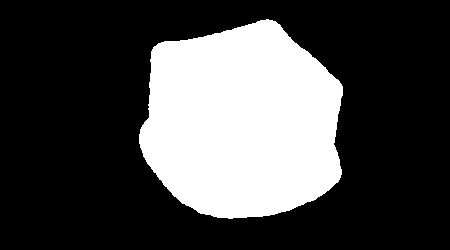}} &\frame{\includegraphics[width=0.2\textwidth]{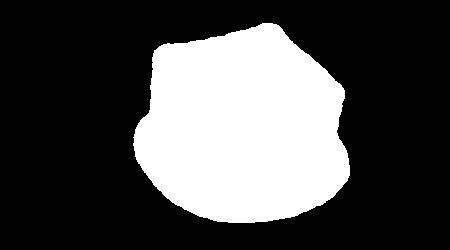}} &\frame{\includegraphics[width=0.2\textwidth]{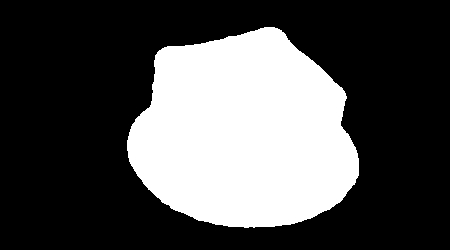}}\\

    & $t=0\min$ & $t=6\min$ & $t=12\min$ & $t=18\min$ & $t=24\min$ & $t=30\min$ \\[0.2em]

    \end{tabular}%
    }
 
    \caption{Qualitative results of inverse physics and future prediction of real-world videos} 
    \label{fig:inverse_simulation_real_3}
\end{figure*}

\paragraph{Inverse Simulation in Real World Scenes.}
We evaluate inverse physics on three additional real-world scenarios, and provide the reconstructed RGB images and segmentation masks in Figs.~\ref{fig:inverse_simulation_real_2} and~\ref{fig:inverse_simulation_real_3}. Our framework faithfully reconstructs the complex melting dynamics, capturing the timing of phase changes and deformation with high faithfulness to the real-world reference. While the simplified flat-surface assumption leads to minor deviations in the final spreading pattern of the fluid, the primary thermo-mechanical behavior and melting progression remain highly accurate.

\end{document}